\documentclass[10pt,a4paper,oneside,notitlepage]{report}
\usepackage[a4paper,left=24mm,right=24mm,top=24mm,bottom=26mm]{geometry}
\usepackage{XCharter}
\usepackage{graphicx,booktabs,array,xcolor,float,enumitem,caption,titlesec,fancyhdr,tabularx,amsmath,microtype}
\usepackage{tikz,pgfplots}\usepgfplotslibrary{groupplots}\usetikzlibrary{positioning,arrows.meta,fit,calc}\pgfplotsset{compat=1.18}
\usepackage{tcolorbox,needspace}
\usepackage[unicode,hidelinks,bookmarksnumbered,hypertexnames=false,bookmarksopen,bookmarksopenlevel=0,pdftitle={From Solving to Understanding: An Empirical Study of a Solver-Connected Language Model in No-Limit Hold'em},pdfauthor={Alex Lin and Andrew Cooper}]{hyperref}
\definecolor{ink}{HTML}{191919}\definecolor{ink2}{HTML}{5F6672}\definecolor{rulec}{HTML}{C2C8D2}\definecolor{wash}{HTML}{EEF3FA}\definecolor{cardred}{HTML}{C62828}
\definecolor{c1}{HTML}{257DE0}\definecolor{c2}{HTML}{F47230}\definecolor{c3}{HTML}{00B894}\definecolor{cg}{HTML}{A9B0BC}
\newfontfamily\cardfont{texgyredejavu-math.otf}[Scale=0.86]
\DeclareRobustCommand{\spade}{{\mdseries\cardfont ♠}}\DeclareRobustCommand{\club}{{\mdseries\cardfont ♣}}
\DeclareRobustCommand{\heart}{{\mdseries\cardfont\color{cardred}♥}}\DeclareRobustCommand{\diamo}{{\mdseries\cardfont\color{cardred}♦}}
\newcommand{\tool}[1]{\texttt{#1}}
\newcolumntype{L}[1]{>{\raggedright\arraybackslash}p{#1}}\newcolumntype{Y}{>{\raggedright\arraybackslash}X}

\newcommand{\BBbHundred}{21.2}
\newcommand{\BBest}{61}
\newcommand{\BBetCheckedM}{54}
\newcommand{\BBetCheckedS}{52}
\newcommand{\BCiHi}{27.2}
\newcommand{\BCiLo}{16.0}
\newcommand{\BConcFive}{55}
\newcommand{\BDec}{1{,}277}
\newcommand{\BFoldM}{49}
\newcommand{\BFoldS}{41}
\newcommand{\BLowLoss}{74}
\newcommand{\BPtFbp}{0.35}
\newcommand{\BPtSrp}{0.12}
\newcommand{\BPtTbp}{0.31}
\newcommand{\BRaiseCntM}{13}
\newcommand{\BRaiseCntS}{37}
\newcommand{\BStFlop}{0.041}
\newcommand{\BStRiver}{0.168}
\newcommand{\BStTurn}{0.094}
\newcommand{\BStopInvalid}{12}
\newcommand{\BStopNoEv}{14}
\newcommand{\BStopped}{26}
\newcommand{\BZero}{8}
\newcommand{\BetCheckedM}{69}
\newcommand{\BetCheckedS}{53}
\newcommand{\BigN}{27}
\newcommand{\BigShare}{56}
\newcommand{\CalBatch}{0.066}
\newcommand{\CalDiff}{$+$0.005}
\newcommand{\CalHi}{$+$0.029}
\newcommand{\CalLo}{$-$0.013}
\newcommand{\CalN}{40}
\newcommand{\CalSame}{34}
\newcommand{\CalSamePct}{85}
\newcommand{\CalSingle}{0.071}
\newcommand{\ConcFive}{55}
\newcommand{\ConcMedian}{0.038}
\newcommand{\ConcSmall}{166}
\newcommand{\ConcTen}{71}
\newcommand{\ErrBetCheck}{23}
\newcommand{\ErrCallFold}{28}
\newcommand{\ErrCheckBet}{17}
\newcommand{\ErrFoldCall}{19}
\newcommand{\ErrSize}{8}
\newcommand{\FacingN}{380}
\newcommand{\FreqLowN}{146}
\newcommand{\FreqNeverDec}{11}
\newcommand{\FreqNeverLoss}{77}
\newcommand{\FreqZeroLoss}{21}
\newcommand{\FreqZeroN}{18}
\newcommand{\GBbHundred}{1.7}
\newcommand{\GBest}{77}
\newcommand{\GCiHi}{2.1}
\newcommand{\GCiLo}{1.4}
\newcommand{\GDec}{1{,}344}
\newcommand{\GStopped}{2}
\newcommand{\GZero}{0}
\newcommand{\KdA}{0.066}
\newcommand{\KdC}{0.204}
\newcommand{\MBbDec}{0.114}
\newcommand{\MBbHand}{0.300}
\newcommand{\MBbHundred}{30.0}
\newcommand{\MBest}{57}
\newcommand{\MCiHi}{40.4}
\newcommand{\MCiLo}{21.7}
\newcommand{\MDec}{1{,}316}
\newcommand{\MDecPerHand}{2.6}
\newcommand{\MFoldM}{33}
\newcommand{\MFoldS}{46}
\newcommand{\MInMix}{81}
\newcommand{\MNoFbp}{21.2}
\newcommand{\MOptions}{4.6}
\newcommand{\MPctPot}{0.45}
\newcommand{\MStopped}{54}
\newcommand{\MStoppedPct}{11}
\newcommand{\MZero}{11}
\newcommand{\MixLgFoldM}{64}
\newcommand{\MixLgFoldS}{65}
\newcommand{\MixSmCallM}{81}
\newcommand{\MixSmCallS}{49}
\newcommand{\MixSmFoldM}{15}
\newcommand{\MixSmFoldS}{37}
\newcommand{\PairDiffS}{$-$8.8}
\newcommand{\PairHiS}{$+$0.4}
\newcommand{\PairLoS}{$-$19.5}
\newcommand{\PtA}{0.07}
\newcommand{\PtC}{0.16}
\newcommand{\PtD}{0.33}
\newcommand{\PtE}{0.94}
\newcommand{\QaActN}{16}
\newcommand{\QaActOk}{14}
\newcommand{\QaFlopBias}{+13.0}
\newcommand{\QaFlopHigh}{7}
\newcommand{\QaFlopMae}{17.2}
\newcommand{\QaFlopN}{10}
\newcommand{\QaFreqN}{22}
\newcommand{\QaMae}{10.8}
\newcommand{\QaMcpMae}{0.0}
\newcommand{\QaN}{40}
\newcommand{\QaRiverMae}{3.0}
\newcommand{\QaRiverN}{6}
\newcommand{\QaSizeN}{16}
\newcommand{\QaSizeOk}{8}
\newcommand{\QaTurnMae}{8.0}
\newcommand{\QaTurnN}{6}
\newcommand{\QaWhichN}{8}
\newcommand{\QaWhichOk}{8}
\newcommand{\QaWithin}{50}
\newcommand{\RaiseCntM}{9}
\newcommand{\RaiseCntS}{36}
\newcommand{\SeA}{0.29}
\newcommand{\SeB}{0.31}
\newcommand{\StA}{0.079}
\newcommand{\StB}{0.108}
\newcommand{\StC}{0.205}
\newcommand{\StFlops}{5{,}857}
\newcommand{\StHours}{21.7}
\newcommand{\StJobs}{22{,}793}
\newcommand{\StNodes}{112{,}473}
\newcommand{\StPilot}{54}
\newcommand{\StRivers}{6{,}915}
\newcommand{\StSecFlop}{0.8}
\newcommand{\StSecRiver}{0.8}
\newcommand{\StSecTurn}{1.0}
\newcommand{\StSkipped}{912}
\newcommand{\StTrees}{20{,}204}
\newcommand{\StTurns}{7{,}432}
\newcommand{\StWaves}{15}
\newcommand{\StopAfterLow}{47}
\newcommand{\StopInvalid}{19}
\newcommand{\StopNoEv}{35}
\newcommand{\StopNoLow}{7}
\newcommand{\TsFbp}{60}
\newcommand{\TsFbpPct}{12}
\newcommand{\TsIp}{243}
\newcommand{\TsLimp}{31}
\newcommand{\TsLimpRaise}{28}
\newcommand{\TsN}{500}
\newcommand{\TsOop}{257}
\newcommand{\TsSrp}{224}
\newcommand{\TsTbp}{157}
\newcommand{\WorstLoss}{17.55}
\newcommand{\WorstPot}{137}
\newcommand{\TabErrors}{%
Called where folding was best & 61 & 28\% \\
Bet where checking was best & 171 & 23\% \\
Folded where calling was best & 18 & 19\% \\
Checked where betting was best & 135 & 17\% \\
Right action, wrong size & 125 & 8\% \\
Other (mostly called or folded where raising was best) & 54 & 4\% \\
}
\newcommand{\TabWaves}{%
1 & 1{,}116 & 62 sampled flops in all 18 matchups & map differences in frequency, size and defence \\
2 & 1{,}755 & all 1{,}755 flops, button against big blind & test a weighted 184-flop sample against full coverage \\
3 & 1{,}239 & turns on 10 flops across three flop lines & flop bets needed the next street to be explained \\
4 & 3{,}128 & the 184-flop subset in the 17 other matchups & compare positions on the same boards \\
5 & 6{,}688 & turns in seven more matchups & compare turn decisions across seats \\
6 & 3{,}784 & rivers, button against big blind & follow one matchup through all three streets \\
7 & 700 & restricted bet-size menus on 25 flops & estimate the EV cost of a simpler menu \\
8 & 265 & changed seats, rake, stacks, ranges & separate the effect of position from that of the ranges \\
9 & 205 & exact-suit reads on solved trees & class-level output had averaged the suits \\
10 & 2{,}880 & rivers in five other matchups & compare river strategies across seats \\
11--13 & 256 & additional representative flops & compare individual textures across matchups \\
14 & 288 & three-bet pots on 16 turn boards & study river decisions at different stack depths \\
15 & 435 & additional river samples & extend coverage of selected river lines \\
}
\newcommand{\TabLines}{%
Single-raised & UTG raises to 2.5bb. Everyone folds to the big blind, who calls. & 5.5 & 97.5 & UTG \\
 & HJ raises to 2.5bb. Everyone folds to the big blind, who calls. & 5.5 & 97.5 & HJ \\
 & CO raises to 2.5bb. Everyone folds to the big blind, who calls. & 5.5 & 97.5 & CO \\
 & BTN raises to 2.5bb. The small blind folds and the big blind calls. & 5.5 & 97.5 & BTN \\
 & Everyone folds to the small blind, who raises to 3bb. The big blind calls. & 6 & 97 & BB \\
Cold-call & CO raises to 2.5bb. BTN calls. Both blinds fold. & 6.5 & 97.5 & BTN \\
 & UTG raises to 2.5bb. BTN calls. Both blinds fold. & 6.5 & 97.5 & BTN \\
 & BTN raises to 2.5bb. The small blind calls and the big blind folds. & 6 & 97.5 & BTN \\
Limped & Everyone folds to the small blind, who limps (completes to 1bb). The big blind checks. & 2 & 99 & BB \\
Limp-raised & Everyone folds to the small blind, who limps. The big blind raises to 4bb and the small blind calls. & 8 & 96 & BB \\
3-bet & BTN raises to 2.5bb. The small blind folds. The big blind 3-bets to 12bb and BTN calls. & 24.5 & 88 & BTN \\
 & BTN raises to 2.5bb. The small blind 3-bets to 11bb. The big blind folds and BTN calls. & 23 & 89 & BTN \\
 & CO raises to 2.5bb. BTN 3-bets to 7.5bb. Both blinds fold and CO calls. & 16.5 & 92.5 & BTN \\
 & UTG raises to 2.5bb. BTN 3-bets to 7.5bb. Both blinds fold and UTG calls. & 16.5 & 92.5 & BTN \\
 & CO raises to 2.5bb. Everyone folds to the big blind, who 3-bets to 12bb. CO calls. & 24.5 & 88 & CO \\
 & Everyone folds to the small blind, who raises to 3bb. The big blind 3-bets to 10bb and the small blind calls. & 20 & 90 & BB \\
4-bet & BTN raises to 2.5bb. The small blind folds. The big blind 3-bets to 12bb, BTN 4-bets to 24bb and the big blind calls. & 48.5 & 76 & BTN \\
 & CO raises to 2.5bb. BTN 3-bets to 7.5bb. Both blinds fold. CO 4-bets to 20bb and BTN calls. & 41.5 & 80 & BTN \\
}

\definecolor{sea}{HTML}{126562}\definecolor{gold}{HTML}{D7B35C}
\definecolor{tang}{HTML}{D98942}\definecolor{coral}{HTML}{B23232}\definecolor{berry}{HTML}{712B4C}
\definecolor{dim}{HTML}{415063}\definecolor{navy}{HTML}{152338}
\newfontfamily\studycardfont{texgyredejavu-math.otf}[Scale=0.90]
\DeclareRobustCommand{\StudySpade}{{\mdseries\upshape\studycardfont ♠}}\DeclareRobustCommand{\StudyClub}{{\mdseries\upshape\studycardfont ♣}}
\DeclareRobustCommand{\StudyHeart}{{\mdseries\upshape\studycardfont\color{coral}♥}}\DeclareRobustCommand{\StudyDiamond}{{\mdseries\upshape\studycardfont\color{coral}♦}}
\hypersetup{pdfsubject={Research article and supplementary study of NL50 at 100 big blinds}}
\begin{document}
\pdfbookmark[-1]{From Solving to Understanding}{article}
\pdfbookmark[0]{Title and abstract}{article-title}
\begingroup
\makeatletter
\let\addtocontents\@gobbletwo
\def\toclevel@section{0}\def\toclevel@subsection{1}
\makeatother
\renewcommand{\thesection}{\arabic{section}}
\setcounter{secnumdepth}{3}
\setcounter{tocdepth}{2}
\color{ink}
\emergencystretch=1.5em
\renewcommand{\topfraction}{0.9}\renewcommand{\bottomfraction}{0.8}\renewcommand{\textfraction}{0.08}\renewcommand{\floatpagefraction}{0.85}\setcounter{topnumber}{3}\setcounter{totalnumber}{4}
\setlength{\parindent}{0pt}\setlength{\parskip}{0.55em}\linespread{1.06}
\captionsetup{font={small,sf},labelfont=bf,labelsep=period,justification=raggedright,singlelinecheck=false,skip=6pt}
\titleformat{\section}{\sffamily\bfseries\Large}{\thesection}{0.7em}{}
\titleformat{\subsection}{\sffamily\bfseries\large}{\thesubsection}{0.7em}{}
\titleformat{\paragraph}[runin]{\sffamily\bfseries}{}{0pt}{}[.]
\titlespacing*{\section}{0pt}{1.5em}{0.5em}\titlespacing*{\subsection}{0pt}{1.1em}{0.3em}\titlespacing*{\paragraph}{0pt}{0.5em}{0.6em}
\pagestyle{fancy}\fancyhf{}\renewcommand{\headrulewidth}{0pt}\fancyfoot[C]{\small\sffamily\thepage}
\setlist{itemsep=0.15em,topsep=0.3em,leftmargin=1.5em}

\normalsize

\begin{center}
{\sffamily\bfseries\fontsize{19}{23}\selectfont From Solving to Understanding:\\[1mm] An Empirical Study of a Solver-Connected\\[1mm] Language Model in No-Limit Hold'em\par}\vspace{3mm}
\setlength{\parskip}{0.3em}
{\large\makebox[55mm]{Alex Lin}\makebox[55mm]{Andrew Cooper}\par}
{\small\makebox[55mm]{GTO Fisher}\makebox[55mm]{GTO Fisher}\par}
{\small\color{ink2}\ttfamily\makebox[55mm]{alex.lin@gtofisher.com}\makebox[55mm]{andrew@gtofisher.com}\par}\vspace{1mm}
{\small\color{ink2}December 2026\par}
\end{center}

\begin{abstract}
\noindent How reliable is the poker advice that large language models give? We evaluated Claude Fable~5.2 on postflop decisions in six-handed no-limit hold'em with starting stacks of 100 big blinds (bb). We tested Fable with and without access to GTO Fisher through the Model Context Protocol (MCP) as it answered strategy questions and reviewed real hands.
\textbf{Without a solver, Fable's qualitative understanding of poker was insufficient for reliable quantitative analysis.} In \TsN{} simulated postflop scenarios against a solver opponent, Fable's cumulative decision loss, measured in solver-estimated expected value, was \MBbHundred{} bb per 100 hands (95\% bootstrap interval \MCiLo{} to \MCiHi{}). A script that always chose the solver's most frequent action lost approximately zero. Fable folded too rarely to small bets and almost never raised. Actions the solver took less than 0.5\% of the time with the same hand accounted for \FreqNeverDec\% of Fable's decisions and \FreqNeverLoss\% of its loss. GPT-6.3 Astra lost \BBbHundred{} bb per 100 hands (\BCiLo{} to \BCiHi{}) on the same benchmark. Fable's frequency estimates were off by \QaMae{} percentage points on average. It identified the most common bet size half the time. In three hand reviews, it identified both costly decisions but overstated their cost by factors of two to five.
\textbf{With the solver, the same model's numbers are the solver's, and it does work it could not do at all without it.} It answers all \QaN{} questions exactly, reports the solver's own figures in hand reviews, and plans and runs a study of \StTrees{} solved decision trees. The findings appear in a \hyperref[study:start]{supplementary report}.
Solver access made Fable's poker analysis numerically reliable and enabled strategy research on a scale impractical by hand. Errors remained in formulating queries, transcribing hands and aggregating results.
\end{abstract}

\section{Introduction}

Game-theory-optimal (GTO) solvers changed how serious players study no-limit hold'em. A solver takes two ranges of hands, a board, a pot and a menu of bet sizes, and returns a strategy that neither player can exploit: for every hand, at every decision, a probability for each action and an expected value. The output is an approximate equilibrium of the game as it was modelled, and it is not knowledge. One flop produces thousands of numbers, a player has seconds to decide and can carry a few dozen rules to the table, and turning the one into the other has been the slow work of coaches and authors.

Players already ask large language models (LLMs) for advice. These models explain poker strategy fluently and can also query a solver through interfaces such as the Model Context Protocol (MCP) \cite{mcp}. For anyone building or using a poker assistant, the practical question is simple. \emph{Can a frontier model give reliable advice from its own knowledge, or does it need a solver?}

\paragraph{Thesis} It needs a solver. A frontier model can often predict the direction of an effect but struggles to estimate its magnitude. That gap matters when choosing an action, describing a strategy or assessing the cost of a mistake. In our experiments, connecting the model to a solver through MCP made its numerical analysis reliable. Solver access also enabled the model to conduct a large-scale strategy study and turn the results into study material for players.

We evaluated Claude Fable~5.2 in all four experiments and repeated the closed-book playing benchmark with GPT-6.3 Astra. Three findings support our thesis.

\begin{enumerate}
\item \textbf{Without a solver, the model made systematic errors across three tasks.}
  \emph{Play.} Against a solver opponent, Fable lost \MBbHundred{} bb/100. Actions the solver took less than 0.5\% of the time with the same hand accounted for \FreqNeverDec\% of Fable's decisions and \FreqNeverLoss\% of its loss. Astra lost \BBbHundred{} bb/100, with a similar concentration of losses (Section~\ref{sec:bench}).
  \emph{Numbers:} its estimates of equilibrium frequencies are off by \QaMae{} points on average, by \QaFlopMae{} for flop betting, and it names the most-used bet size in \QaSizeOk{} of \QaSizeN{} cases, although it ranks situations correctly in \QaWhichOk{} of \QaWhichN{} (Section~\ref{sec:qa}).
  \emph{Hand review.} Fable identified both costly decisions but overstated their cost by factors of two to five. In one case, it also recommended a costly alternative (Section~\ref{sec:review}).
\item \textbf{With the solver the numerical limits disappear in our tests.} The model answers all \QaN{} questions exactly, which requires turning a question in words into the right preflop line, bet sizes, action history and chain of streets. In hand reviews every figure it reports is the solver's own.
\item \textbf{With solver access, Fable conducted an adaptive strategy study.} With a budget of about 20,000 solves, Fable built a batch client, selected queries over \StWaves{} waves, analysed \StTrees{} decision trees and revised its conclusions when later results contradicted them (Section~\ref{sec:study}).
\end{enumerate}

With the solver connected, errors arose when Fable translated a real hand into a solver query or summarised results across many solves. Section~\ref{sec:limits} examines these failures.

\paragraph{Contributions}
\begin{itemize}
\item A \emph{fixed benchmark} of \TsN{} postflop scenarios across 18 preflop lines in a six-handed cash game with rake. We score each decision against a solver opponent using EV differences, which removes the need to average over realised showdown outcomes.
\item An evaluation of two frontier models on this benchmark, including each model's systematic biases and a breakdown of losses by street, decision type and pot type.
\item Paired comparisons of Fable's performance with and without solver access on strategy questions and reviews of real hands presented as screenshots.
\item A case study of how Fable used a solver to conduct research, including solve counts and examples of follow-up analyses.
\item An analysis of errors that Fable detected during the study and those we identified in subsequent checks.
\end{itemize}

\paragraph{Scope} We studied one game and one solver. We evaluated two models in simulated play without tools. Only Fable took part in the paired comparisons, and the hand-review pilot covered three hands. We did not test whether the material improved learning.

\section{Background and related work}

\paragraph{Solvers} Counterfactual regret minimisation (CFR) \cite{cfr} and its variants (Monte Carlo sampling \cite{mccfr}, CFR+ \cite{cfrplus}, discounted CFR \cite{dcfr}) are the standard way to approximate Nash equilibria of large two-player zero-sum games with hidden information. They underlie the solution of heads-up limit hold'em \cite{cepheus} and the agents that beat professionals at heads-up and six-player no-limit hold'em \cite{deepstack,libratus,pluribus}. Commercial ``solvers'' apply the same methods to one postflop situation at a time: given two ranges and a bet-size menu, they return an equilibrium of that subgame. Their output is what players call GTO play. It depends on the ranges and the menu supplied, and it is an approximation whose quality is set by the number of iterations.

\paragraph{Language models and poker} Early evaluations found that general-purpose LLMs deviate from equilibrium play even before the flop \cite{gupta}. Researchers have tested prompted agents with theory-of-mind planning in small games \cite{suspicion} and improved play by fine-tuning models on hand histories or solver labels \cite{pokergpt,pokerbench}. PokerBench \cite{pokerbench} measures agreement with solver actions in 11,000 situations. More recent work evaluates full games against a near-equilibrium agent using variance reduction \cite{gtowbench}, gives models access to solvers during play \cite{toolpoker}, substitutes hand-written skills for solver calls \cite{pokerskill} or distils solver output into rules a model can follow \cite{mdt}. Our closed-book benchmark measures the cost of unaided decisions in a six-handed cash game with rake. Play begins on the flop after one of 18 preflop lines. Scoring each choice by the expected value it gives up means that two equally valuable actions incur the same loss, even when the solver chooses them at different frequencies.

\paragraph{Strategies people can use} Prior work derived compact decision rules from equilibrium strategies in simplified poker games \cite{ganzfried}. Section~\ref{sec:study} examines how far comparable rules transfer across positions, boards and action histories in no-limit hold'em.

\paragraph{Tools and autonomous research} Language models can interleave reasoning with tool calls \cite{react,toolformer}. MCP \cite{mcp} standardises how tools describe their capabilities to a model. In machine learning, automated systems have carried out research projects from the initial idea to the manuscript \cite{aiscientist}. We examine how a model selects experiments adaptively under a fixed budget of solver calls.

\paragraph{Evaluation with value estimates} Estimating a win rate from realised winnings requires many hands because of card variance. AIVAT \cite{aivat} uses value estimates as control variates. Our benchmark instead scores each choice by the difference between the solver values of the best and chosen actions. The runout still affects which decisions a player reaches.

\section{System: a solver behind a protocol}\label{sec:system}

\begin{figure}[t]
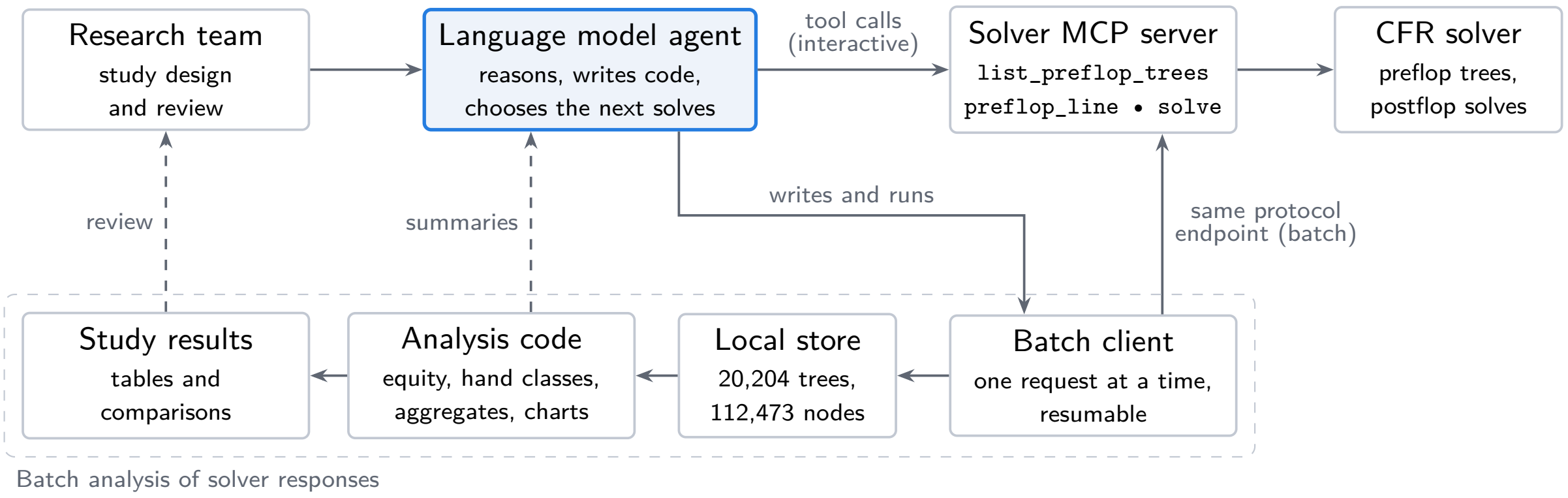

\centering

\caption{Two uses of the same MCP connection. For a single hand the model queries GTO Fisher directly. For a study it writes a client, compares results across hands and uses the comparisons to choose what to solve next.}\label{fig:arch}
\end{figure}

\paragraph{The solver} GTO Fisher uses discounted CFR \cite{dcfr} for heads-up postflop decisions. It expands river subtrees in full. On the flop and turn a neural network estimates counterfactual values at the next card, following the approach of DeepStack \cite{deepstack}. Preflop ranges come from a six-handed tree at 100 big blinds (bb), with cold calls and small-blind limps enabled. The NL50 rake is 5\% of the pot, capped at 4 bb, with no rake on hands ending preflop.

\paragraph{The MCP interface} The solver exposes three tools. The first, \tool{list\_preflop\_trees}, lists the available games. The second, \tool{preflop\_line}, walks the available preflop actions and identifies the next player to act. The third, \tool{solve}, takes a board, preflop sequence, bet sizes and action history. It returns strategies and EVs for the acting range and, on request, for individual hands and actions. The server uses the completed streets to reconstruct both ranges, the pot and the remaining stacks.

\paragraph{Computational constraints} Requests ran sequentially under a daily solve allowance, with cached responses available for repeated queries. The mean times for a flop, turn and river tree were \StSecFlop{}, \StSecTurn{} and \StSecRiver{} seconds, respectively. The interface returned strategies and EVs. Computing equity and classifying hands required separate analysis. A later street could be unavailable when too little range weight survived the preceding actions.

\paragraph{Two modes of use} For the questions in Section~\ref{sec:qa}, the model called the tools directly. For the larger study in Section~\ref{sec:study}, the model implemented a resumable client that issued one request at a time and stored results locally. This made it possible to compare distant nodes, change the aggregation and revisit a board without repeating the entire calculation.

\section{Experimental design}\label{sec:design}

We conducted all four experiments off the table. Neither language model had access to solver tools during simulated play (Section~\ref{sec:bench}). We compared Fable's responses to the same strategy questions and hand histories with and without solver access (Sections~\ref{sec:qa} and~\ref{sec:review}). For the strategy study, we gave Fable a research question and a solve budget and let it select the queries (Section~\ref{sec:study}).

\paragraph{Isolation of the tested models} Claude Fable~5.2 helped construct the benchmark and question set using solver output. Separate instances saw only their assigned inputs and, in the assisted conditions, the three tools in Section~\ref{sec:system}. We evaluated GPT-6.3 Astra only on the playing benchmark, using a separate client without access to tools or study files. Both models ran at high reasoning effort with one sample per independent request. Section~\ref{sec:calib} tests the effect of batching.

\paragraph{Use of generative AI in writing} We used large language models to draft and edit this article and its supplement. We reviewed the text and take full responsibility for its content.

\section{Experiment 1: playing without a solver}\label{sec:bench}

\subsection{Test set}

We generated \TsN{} scenarios once using a fixed seed. For each scenario, we sampled a preflop line uniformly from the 18 lines in Appendix~\ref{app:lines} and assigned the model to either seat on the flop with equal probability. We dealt a random flop and sampled each player's hole cards from that player's flop range, accounting for card removal. We dealt the turn and river in advance and fixed the opponent's random choices with a seed. The set contains \TsSrp{} single-raised pots (including cold calls), \TsTbp{} 3-bet pots, \TsFbp{} 4-bet pots, \TsLimp{} limped pots and \TsLimpRaise{} limp-raised pots. The model was out of position in \TsOop{} hands and in position in \TsIp{}.

Uniform sampling gave us enough hands to analyse each pot type separately. It also overrepresented large pots relative to real play. For example, 4-bet pots made up \TsFbpPct\% of the test set. The reported average describes this particular mix of scenarios and should not be interpreted as a predicted win rate at a real table.

\subsection{Protocol}

\paragraph{Information available} Each decision included positions, preflop actions, the pot, stacks, the acting player's cards, the board and the full action history. A letter identified each legal action (Appendix~\ref{app:format}). The objective was to maximise expected value against an equilibrium opponent. The opponent's hole cards, future cards, solver frequencies and EVs were hidden. Each request contained up to twenty decisions from unrelated hands.

\paragraph{The opponent} At each decision, we sampled the opponent's action from the solver's strategy for its actual holding. The scenario seed, street and action history determined the random draw. Both models therefore faced the same opponent action whenever they reached the same node in the same scenario.

\paragraph{Scoring} Let $q(n,h,a)$ be the solver's expected value of action $a$ for the model's hand $h$ at node $n$, with both players following the solver from there on. We define the loss for that decision as
\[ \ell(n,h,a) \;=\; \max_{a'} q(n,h,a') - q(n,h,a), \]
and sum these losses over the model's decisions in each hand. This cumulative, solver-estimated regret approximates the value the model gives up. If continuation values are consistent and the reference strategy is an exact best response, the expected sum along the model's own path equals the gap in policy value against this opponent. In practice, finite solver precision, neural estimates at truncated leaves, street-by-street re-solving and early stopping make the estimate approximate. The opponent's cards and the runout affect the score only through the nodes visited. We report loss in big blinds (bb) per hand and per 100 hands, with 95\% bootstrap intervals obtained by resampling hands \cite{bootstrap}.

\paragraph{Stopping criteria} To solve the next street, the solver needs sufficient weight in the ranges that reach it. We stopped a hand if the model's actions left its holding with negligible or zero weight in its own range, or if too little weight remained in the range as a whole. A rare opponent action could also cause the latter. We scored all decisions up to the stopping point. Since each loss is nonnegative, the partial sum is a lower bound on the full hand's cumulative loss. Table~\ref{tab:two} reports both causes separately for each model.

\paragraph{Reference player} A script takes the solver's most frequent action for its hand at every decision. At exact equilibrium each action in the mix would have equal value. The script measures the residual cost under the solver's numerical approximations.

\subsection{Results}

\begin{table}[ht]
\centering\small
\begin{tabularx}{\linewidth}{@{}Yrrrrr@{}}
\toprule
Player & bb/100 lost & 95\% interval & Best action & Under 0.5\% & Stopped \\
\midrule
Solver's own most frequent action & \GBbHundred & \GCiLo--\GCiHi & \GBest\% & \GZero\% & \GStopped \\
\textbf{Claude Fable 5.2, no solver} & \textbf{\MBbHundred} & \MCiLo--\MCiHi & \MBest\% & \MZero\% & \MStopped \\
GPT-6.3 Astra, no solver & \BBbHundred & \BCiLo--\BCiHi & \BBest\% & \BZero\% & \BStopped \\
\bottomrule
\end{tabularx}
\caption{Expected loss against the solver on the \TsN{} scenarios. ``Best action'': share of decisions with the highest solver EV. ``Under 0.5\%'': share of decisions where the solver takes the chosen action with that hand less than 0.5\% of the time. ``Stopped'': hands the solver could not continue to the next street. The reference row uses a script with direct access to the solver. Neither language model used tools in this test.}\label{tab:players}
\end{table}

Fable returned a valid action label for all \MDec{} decisions across \TsN{} hands, averaging \MDecPerHand{} decisions per hand and \MOptions{} legal actions per decision. Its mean loss was \MBbHand{} bb per hand, or \MBbHundred{} bb/100 (Table~\ref{tab:players}). Per decision, the mean loss was \MBbDec{} bb, or \MPctPot\% of the current pot. Fable chose the action with the highest solver EV in \MBest\% of decisions. In \MInMix\% of decisions, it chose an action the solver used at least 5\% of the time with that hand.

The reference script lost \GBbHundred{} bb/100 across \GDec{} decisions, approximately zero relative to the two models' losses. Finite precision leaves small EV gaps between mixed actions. The script's largest single loss was 0.424 bb. We stopped \MStopped{} of Fable's hands early (\MStoppedPct\%). In \StopNoEv{} cases, Fable's holding had no weight on the next street. In \StopInvalid{} cases, the remaining range had too little weight to solve. Of these stops, \StopAfterLow{} followed an action with a solver frequency below 0.5\% and \StopNoLow{} did not. In two of the latter cases, the opponent's line also caused the reference script's hand to stop.

\paragraph{Loss by situation} Figure~\ref{fig:breakdown} breaks down losses by street, decision type and pot type. Fable loses more per decision on later streets (\StA{} bb on the flop, \StB{} on the turn, \StC{} on the river), where pots are larger, and three times as much when facing a bet as when acting first (\KdC{} against \KdA{}). Mean loss per hand increases with the size of the pot on the flop, from \PtA{} bb in limped pots to \PtC{} in single-raised pots, \PtD{} in 3-bet pots and \PtE{} in 4-bet pots. Position makes no measurable difference (\SeA{} bb per hand in position, \SeB{} out of position). Excluding 4-bet pots reduces the overall loss to \MNoFbp{} bb/100, illustrating how strongly the estimate depends on the mix of pots.

\begin{figure}[ht]
\centering\begin{tikzpicture}\begin{groupplot}[group style={group size=3 by 1,horizontal sep=1.45cm},height=4.1cm,x tick label style={font=\scriptsize,align=center},title style={font=\small\bfseries\sffamily,yshift=-2pt},ylabel style={font=\scriptsize},axis lines*=left,ymajorgrids,grid style={rulec!60},tick style={draw=none},enlarge x limits=false,scaled y ticks=false,y tick label style={font=\scriptsize,/pgf/number format/fixed}]
\nextgroupplot[width=4.9cm,title={By street},ylabel={bb lost per decision},ymin=0,ymax=0.37,xtick={0,1,2},xticklabels={{Flop\\[-1pt]{\scriptsize\color{ink2}$n$=639}},{Turn\\[-1pt]{\scriptsize\color{ink2}$n$=410}},{River\\[-1pt]{\scriptsize\color{ink2}$n$=267}}},xmin=-0.6,xmax=2.6]
\addplot+[ybar,bar width=12pt,draw=none,mark=none,fill=c1,error bars/.cd,y dir=both,y explicit,error bar style={ink2,line width=0.5pt}] coordinates {(0,0.0795) += (0,0.0630) -= (0,0.0417) (1,0.1080) += (0,0.0442) -= (0,0.0371) (2,0.2054) += (0,0.0981) -= (0,0.0779)};
\node[font=\scriptsize,anchor=south] at (axis cs:0,0.1425) {0.08};\node[font=\scriptsize,anchor=south] at (axis cs:1,0.1522) {0.11};\node[font=\scriptsize,anchor=south] at (axis cs:2,0.3035) {0.21};
\nextgroupplot[width=4.9cm,title={By situation},ylabel={bb lost per decision},ymin=0,ymax=0.4,xtick={0,1,2},xticklabels={{First\\to act\\[-1pt]{\scriptsize\color{ink2}$n$=594}},{Checked\\to\\[-1pt]{\scriptsize\color{ink2}$n$=342}},{Facing\\a bet\\[-1pt]{\scriptsize\color{ink2}$n$=380}}},xmin=-0.6,xmax=2.6]
\addplot+[ybar,bar width=12pt,draw=none,mark=none,fill=c1,error bars/.cd,y dir=both,y explicit,error bar style={ink2,line width=0.5pt}] coordinates {(0,0.0656) += (0,0.0257) -= (0,0.0194) (1,0.0978) += (0,0.0416) -= (0,0.0352) (2,0.2039) += (0,0.1247) -= (0,0.0962)};
\node[font=\scriptsize,anchor=south] at (axis cs:0,0.0913) {0.07};\node[font=\scriptsize,anchor=south] at (axis cs:1,0.1394) {0.10};\node[font=\scriptsize,anchor=south] at (axis cs:2,0.3287) {0.20};
\nextgroupplot[width=6.9cm,title={By pot type},ylabel={bb lost per hand},ymin=0,ymax=2.07,xtick={0,1,2,3,4},xticklabels={{Limped\\pot\\[-1pt]{\scriptsize\color{ink2}$n$=31}},{Limp-\\raised\\[-1pt]{\scriptsize\color{ink2}$n$=28}},{Single-\\raised\\[-1pt]{\scriptsize\color{ink2}$n$=224}},{3-bet\\pot\\[-1pt]{\scriptsize\color{ink2}$n$=157}},{4-bet\\pot\\[-1pt]{\scriptsize\color{ink2}$n$=60}}},xmin=-0.6,xmax=4.6]
\addplot+[ybar,bar width=12pt,draw=none,mark=none,fill=c1,error bars/.cd,y dir=both,y explicit,error bar style={ink2,line width=0.5pt}] coordinates {(0,0.0655) += (0,0.0609) -= (0,0.0438) (1,0.1383) += (0,0.0765) -= (0,0.0654) (2,0.1622) += (0,0.0498) -= (0,0.0439) (3,0.3262) += (0,0.1544) -= (0,0.1146) (4,0.9413) += (0,0.7546) -= (0,0.5162)};
\node[font=\scriptsize,anchor=south] at (axis cs:0,0.1264) {0.07};\node[font=\scriptsize,anchor=south] at (axis cs:1,0.2148) {0.14};\node[font=\scriptsize,anchor=south] at (axis cs:2,0.2120) {0.16};\node[font=\scriptsize,anchor=south] at (axis cs:3,0.4805) {0.33};\node[font=\scriptsize,anchor=south] at (axis cs:4,1.6959) {0.94};
\end{groupplot}\end{tikzpicture}
\caption{Loss of the model without a solver, by street and by situation (per decision) and by pot type (per hand). Whiskers: 95\% bootstrap intervals from resampling hands.}\label{fig:breakdown}
\end{figure}
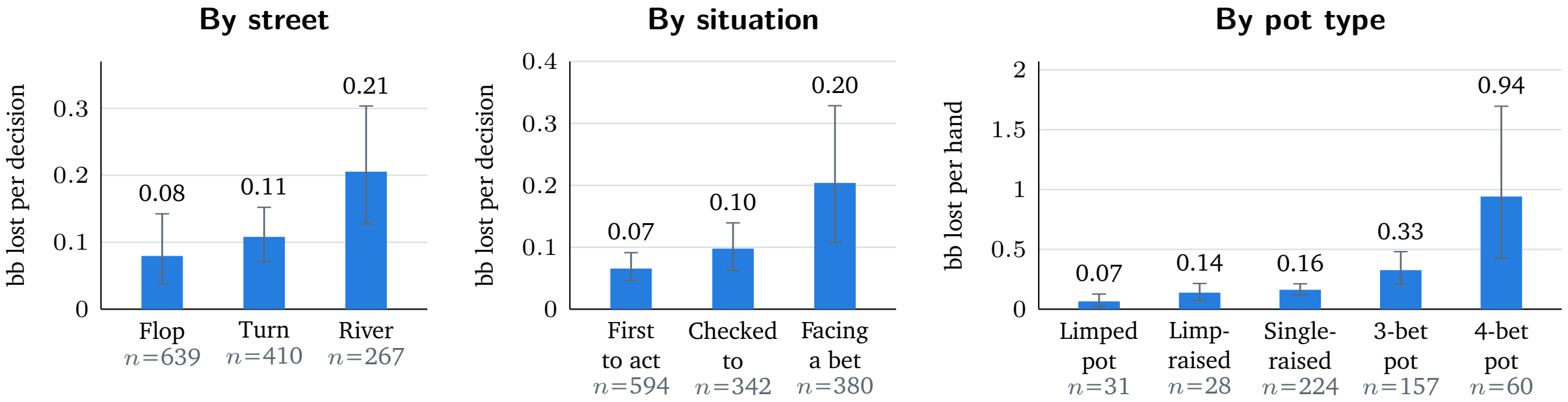

\paragraph{Concentration of losses} Fable lost less than 0.01 bb in a third of hands (\ConcSmall{} of \TsN). The median loss was \ConcMedian{} bb per hand. The worst 5\% of hands accounted for \ConcFive\% of total loss and the worst 10\% for \ConcTen\% (Figure~\ref{fig:conc}a). The \BigN{} decisions that each cost more than one big blind accounted for \BigShare\% of the loss. The largest single loss was \WorstLoss{} bb, when Fable folded to an all-in raise on the flop in a 4-bet pot of \WorstPot{} bb.

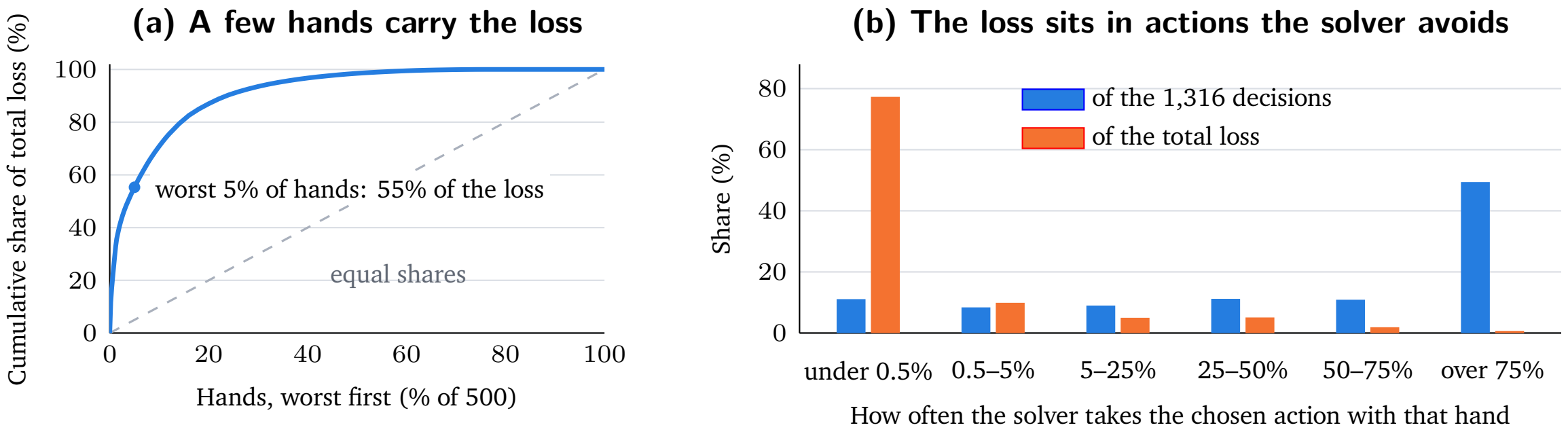
\begin{figure}[ht]
\centering\begin{tikzpicture}\begin{groupplot}[group style={group size=2 by 1,horizontal sep=1.9cm},height=4.2cm,title style={font=\small\bfseries\sffamily,yshift=-3pt},xlabel style={font=\scriptsize},ylabel style={font=\scriptsize},x tick label style={font=\scriptsize},y tick label style={font=\scriptsize},axis lines*=left,ymajorgrids,grid style={rulec!60},tick style={draw=none}]
\nextgroupplot[width=6.4cm,title={(a) A few hands carry the loss},xlabel={Hands, worst first (\% of 500)},ylabel={Cumulative share of total loss (\%)},xmin=0,xmax=100,ymin=0,ymax=102]
\addplot[cg,dashed,line width=0.6pt] coordinates {(0,0) (100,100)};
\addplot[c1,line width=1.3pt] coordinates {(0,0) (0.2,11.71) (0.4,17.17) (0.6,21.31) (0.8,25.32) (1.0,29.18) (1.2,32.91) (1.4,35.71) (1.6,37.51) (1.8,39.21) (2.0,40.77) (2.2,42.17) (2.4,43.43) (2.6,44.67) (2.8,45.78) (3.0,46.84) (3.2,47.80) (3.4,48.75) (3.6,49.60) (3.8,50.45) (4.0,51.30) (4.2,52.14) (4.4,52.96) (4.6,53.76) (4.8,54.55) (5.0,55.31) (5.2,56.07) (5.4,56.81) (5.6,57.55) (5.8,58.29) (6.0,58.99) (6.2,59.68) (6.4,60.35) (6.6,61.00) (6.8,61.66) (7.0,62.32) (7.2,62.97) (7.4,63.61) (7.6,64.25) (7.8,64.86) (8.0,65.46) (8.2,66.06) (8.4,66.62) (8.6,67.18) (8.8,67.73) (9.0,68.28) (9.2,68.83) (9.4,69.35) (9.6,69.86) (9.8,70.38) (10.0,70.88) (10.2,71.37) (10.4,71.87) (10.6,72.35) (10.8,72.83) (11.0,73.30) (11.2,73.77) (11.4,74.21) (11.6,74.65) (11.8,75.08) (12.0,75.51) (14.0,79.38) (16.0,82.57) (18.0,84.97) (20.0,86.99) (22.0,88.79) (24.0,90.31) (26.0,91.53) (28.0,92.59) (30.0,93.53) (32.0,94.35) (34.0,95.06) (36.0,95.68) (38.0,96.25) (40.0,96.74) (42.0,97.18) (44.0,97.56) (46.0,97.92) (48.0,98.24) (50.0,98.52) (52.0,98.76) (54.0,98.97) (56.0,99.16) (58.0,99.33) (60.0,99.49) (62.0,99.62) (64.0,99.72) (66.0,99.80) (68.0,99.86) (70.0,99.92) (72.0,99.96) (74.0,99.99) (76.0,100.00) (78.0,100.00) (80.0,100.00) (82.0,100.00) (84.0,100.00) (86.0,100.00) (88.0,100.00) (90.0,100.00) (92.0,100.00) (94.0,100.00) (96.0,100.00) (98.0,100.00) (100.0,100.00)};
\node[font=\scriptsize,anchor=west,fill=white,inner sep=1.5pt] at (axis cs:8,55) {worst 5\% of hands: 55\% of the loss};\fill[c1] (axis cs:5,55.3) circle (1.6pt);
\node[font=\scriptsize,color=ink2,anchor=north west] at (axis cs:42,31) {equal shares};
\nextgroupplot[width=9.0cm,title={(b) The loss sits in actions the solver avoids},xlabel={How often the solver takes the chosen action with that hand},ylabel={Share (\%)},ymin=0,ymax=88,ybar=1.5pt,bar width=8pt,symbolic x coords={{under 0.5\%},{0.5--5\%},{5--25\%},{25--50\%},{50--75\%},{over 75\%}},xtick=data,enlarge x limits=0.11,legend style={at={(0.5,0.97)},anchor=north,draw=none,font=\scriptsize,legend columns=1,fill=none},legend cell align=left]
\addplot+[ybar,area legend,draw=none,mark=none,fill=c1] coordinates {({under 0.5\%},11.1) ({0.5--5\%},8.4) ({5--25\%},9.0) ({25--50\%},11.2) ({50--75\%},10.9) ({over 75\%},49.4)};\addlegendentry{of the 1{,}316 decisions}
\addplot+[ybar,area legend,draw=none,mark=none,fill=c2] coordinates {({under 0.5\%},77.3) ({0.5--5\%},9.9) ({5--25\%},5.0) ({25--50\%},5.1) ({50--75\%},1.9) ({over 75\%},0.7)};\addlegendentry{of the total loss}
\end{groupplot}\end{tikzpicture}
\caption{(a) Hands ordered from the largest loss down. (b) Decisions grouped by how often the solver takes the action the model chose, with that hand: the \FreqNeverDec\% of decisions below 0.5\% carry \FreqNeverLoss\% of the loss.}\label{fig:conc}
\end{figure}

\paragraph{Loss by solver frequency} Actions the solver used at least a quarter of the time with the same hand accounted for over 70\% of Fable's decisions and under 10\% of its loss. At the other extreme, Fable chose actions with a solver frequency below 0.5\% on \FreqLowN{} occasions. These represented \FreqNeverDec\% of decisions but accounted for \FreqNeverLoss\% of total loss (Figure~\ref{fig:conc}b). Within this group, the \FreqZeroN{} decisions with a recorded frequency of zero accounted for \FreqZeroLoss\% of total loss.

\paragraph{Systematic biases} Table~\ref{tab:errors} in Appendix~\ref{app:errors} sorts the loss by kind of error and Figure~\ref{fig:mix} compares the model's action frequencies with the solver's on the same decisions. Three tendencies stand out.

\begin{itemize}
\item \emph{Fable folds too rarely to small bets.} Against bets of 40\% of the pot or less, Fable folds \MixSmFoldM\% of the time and calls \MixSmCallM\%. With the same hands, the solver folds \MixSmFoldS\% and calls \MixSmCallS\%. Against bets above 80\% of the pot, fold rates are similar (\MixLgFoldM\% and \MixLgFoldS\%, respectively). Calling when folding has higher EV is the largest source of loss (\ErrCallFold\%). The reverse error occurs only 18 times but accounts for \ErrFoldCall\% of total loss.
\item \emph{Fable rarely raises.} Fable raised \RaiseCntM{} times in \FacingN{} decisions facing a bet. The solver's raise frequencies imply about \RaiseCntS{} raises across those decisions.
\item \emph{Fable bets too often when checked to.} After an opponent check, Fable bets \BetCheckedM\% of the time, compared with \BetCheckedS\% for the solver. Betting when checking has higher EV accounts for \ErrBetCheck\% of total loss. The reverse error accounts for \ErrCheckBet\%.
\end{itemize}
Bet sizing, given that betting was right, accounts for only \ErrSize\% of the loss.

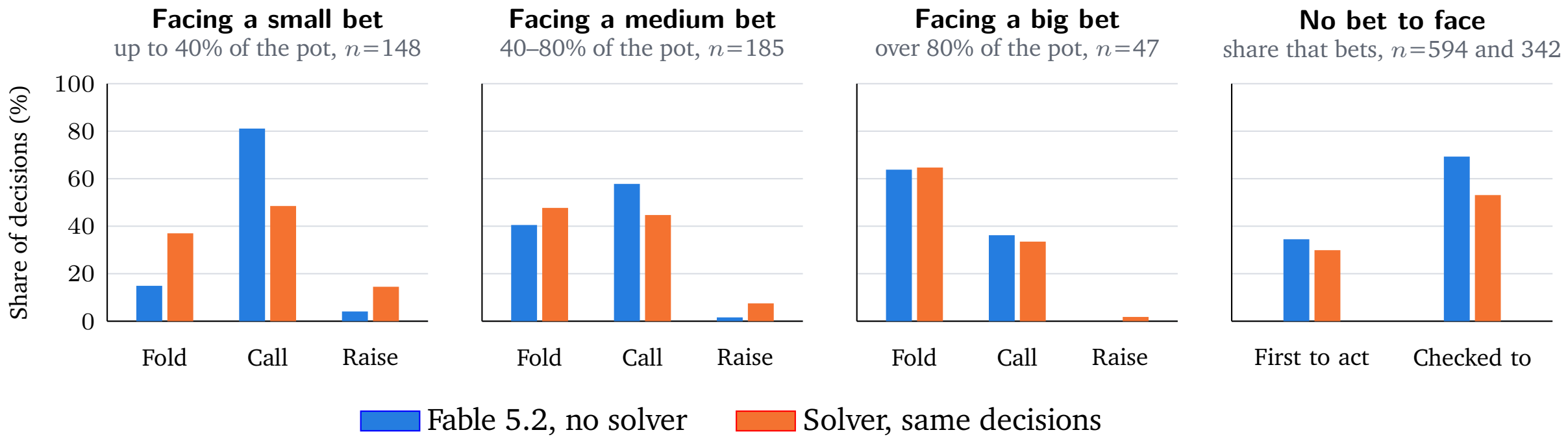
\begin{figure}[ht]
\centering\begin{tikzpicture}\begin{groupplot}[group style={group size=4 by 1,horizontal sep=0.55cm,ylabels at=edge left,yticklabels at=edge left},width=4.85cm,height=4.0cm,ymin=0,ymax=100,enlarge x limits=0.28,title style={font=\footnotesize\bfseries\sffamily,align=center,yshift=-3pt},ylabel={Share of decisions (\%)},ylabel style={font=\scriptsize},x tick label style={font=\scriptsize},y tick label style={font=\scriptsize},axis lines*=left,ymajorgrids,grid style={rulec!60},tick style={draw=none},legend style={at={(-1.55,-0.30)},anchor=north,legend columns=2,draw=none,font=\small,/tikz/every even column/.append style={column sep=1.2em}}]
\nextgroupplot[title={Facing a small bet\\[-2pt]{\scriptsize\normalfont\color{ink2}up to 40\% of the pot, $n$=148}},symbolic x coords={Fold,Call,Raise},xtick=data,ybar=1.5pt,bar width=7.5pt]
\addplot+[ybar,area legend,draw=none,mark=none,fill=c1] coordinates {(Fold,14.9) (Call,81.1) (Raise,4.1)};
\addplot+[ybar,area legend,draw=none,mark=none,fill=c2] coordinates {(Fold,37.0) (Call,48.5) (Raise,14.5)};
\nextgroupplot[title={Facing a medium bet\\[-2pt]{\scriptsize\normalfont\color{ink2}40--80\% of the pot, $n$=185}},symbolic x coords={Fold,Call,Raise},xtick=data,ybar=1.5pt,bar width=7.5pt]
\addplot+[ybar,area legend,draw=none,mark=none,fill=c1] coordinates {(Fold,40.5) (Call,57.8) (Raise,1.6)};
\addplot+[ybar,area legend,draw=none,mark=none,fill=c2] coordinates {(Fold,47.7) (Call,44.7) (Raise,7.5)};
\nextgroupplot[title={Facing a big bet\\[-2pt]{\scriptsize\normalfont\color{ink2}over 80\% of the pot, $n$=47}},symbolic x coords={Fold,Call,Raise},xtick=data,ybar=1.5pt,bar width=7.5pt]
\addplot+[ybar,area legend,draw=none,mark=none,fill=c1] coordinates {(Fold,63.8) (Call,36.2) (Raise,0.0)};
\addplot+[ybar,area legend,draw=none,mark=none,fill=c2] coordinates {(Fold,64.7) (Call,33.5) (Raise,1.8)};
\nextgroupplot[title={No bet to face\\[-2pt]{\scriptsize\normalfont\color{ink2}share that bets, $n$=594 and 342}},symbolic x coords={First to act,Checked to},xtick=data,ybar=1.5pt,bar width=7.5pt,x tick label style={font=\scriptsize,align=center,text width=1.7cm},enlarge x limits=0.5]
\addplot+[ybar,area legend,draw=none,mark=none,fill=c1] coordinates {(First to act,34.5) (Checked to,69.3)};\addlegendentry{Fable 5.2, no solver}
\addplot+[ybar,area legend,draw=none,mark=none,fill=c2] coordinates {(First to act,29.9) (Checked to,53.1)};\addlegendentry{Solver, same decisions}
\end{groupplot}\end{tikzpicture}
\caption{Action frequencies of the model without a solver and of the solver on the same decisions. Three panels: facing a bet, by bet size. Fourth panel: how often each bets when no bet is faced.}\label{fig:mix}
\end{figure}

\paragraph{A second model} We evaluated GPT-6.3 Astra at high reasoning effort on the same scenarios, using the same decision format, batch size of 20 and scoring code (Section~\ref{sec:design}). We reran one batch after a check in the evaluation software failed and discarded the initial answers. The client logged an error event in every batch without recording the cause. All batches returned a complete set of answers without any tool calls. We replayed Astra's \BDec{} answers using a separate copy of the scoring code and reproduced the loss for every decision.

\begin{table}[ht]
\centering\small
\begin{tabular}{@{}lrr@{}}
\toprule
Without a solver, same \TsN{} scenarios & Claude Fable 5.2 & GPT-6.3 Astra \\
\midrule
Loss, bb/100 (95\% interval) & \MBbHundred{} (\MCiLo--\MCiHi) & \BBbHundred{} (\BCiLo--\BCiHi) \\
Best action chosen & \MBest\% & \BBest\% \\
Decisions under 0.5\% in the solver's strategy (share of loss) & \MZero\% (\FreqNeverLoss\%) & \BZero\% (\BLowLoss\%) \\
Worst 5\% of hands, share of the loss & \ConcFive\% & \BConcFive\% \\
Loss per decision: flop / turn / river, bb & \StA{} / \StB{} / \StC & \BStFlop{} / \BStTurn{} / \BStRiver \\
Loss per hand: single-raised / 3-bet / 4-bet, bb & \PtC{} / \PtD{} / \PtE & \BPtSrp{} / \BPtTbp{} / \BPtFbp \\
Folds when facing a bet (solver, same decisions) & \MFoldM\% (\MFoldS\%) & \BFoldM\% (\BFoldS\%) \\
Raises when facing a bet (solver expects) & \RaiseCntM{} (\RaiseCntS) & \BRaiseCntM{} (\BRaiseCntS) \\
Bets when checked to (solver) & \BetCheckedM\% (\BetCheckedS\%) & \BBetCheckedM\% (\BBetCheckedS\%) \\
Hands stopped (no weight left / range too thin) & \MStopped{} (\StopNoEv{} / \StopInvalid) & \BStopped{} (\BStopNoEv{} / \BStopInvalid) \\
\bottomrule
\end{tabular}
\caption{Two frontier models on the benchmark, both without a solver. Each model's solver figures are computed on the decisions that model reached.}\label{tab:two}
\end{table}

GPT-6.3 Astra lost \BBbHundred{} bb/100 (Table~\ref{tab:two}). The mean paired difference in loss by scenario (Astra minus Fable) was \PairDiffS{} bb/100. The 95\% bootstrap interval (\PairLoS{} to \PairHiS{}) includes zero, so the benchmark does not establish an overall difference between the models. For both models, most decisions cost nothing, actions with solver frequencies below 0.5\% accounted for about three quarters of total loss, and the worst 5\% of hands accounted for \BConcFive\% of total loss. Both models lost more on later streets and raised only a quarter to a third as often as the solver. Their other biases differed. Facing a bet, Fable folded too rarely (\MFoldM\% versus \MFoldS\% for the solver), while Astra folded too often (\BFoldM\% versus \BFoldS\%). After a check, Fable bet too often and Astra bet at the solver's rate.

\subsection{Does batching change the answers?}\label{sec:calib}

Fable answered in six rounds, with up to 20 unrelated decisions per request and at most one decision per hand in each round. To assess the effect of batching, we randomly sampled \CalN{} of the \MDec{} decisions and presented each to a fresh instance in a separate request. Fable chose the same action in \CalSame{} of \CalN{} cases (\CalSamePct\%). Mean loss was \CalBatch{} bb in batches and \CalSingle{} bb for individual requests. The difference was \CalDiff{} bb per decision (95\% interval \CalLo{} to \CalHi{}). We found no evidence that batching inflated the loss. The 15\% disagreement rate also illustrates how much individual answers can vary across requests.

\subsection{Interpreting the benchmark}

Four features of the protocol affect interpretation. First, the score excludes any further losses after a hand stops. Second, uniform sampling of preflop lines gives large pots more weight than in real play. Third, both models chose from the solver's bet sizes, eliminating errors from choosing a size outside that menu. Finally, we told the models that the opponent followed an equilibrium strategy. The benchmark therefore leaves performance against human players unmeasured.

Full-game evaluations against a heads-up agent report losses of roughly 6 to 9 bb/100 for leading LLM agents with hand-written skills \cite{pokerskill}. Differences in game, sampling and scoring preclude a direct comparison.

\section{Experiment 2: questions with and without the solver}\label{sec:qa}

\subsection{Questions}

We sampled \QaN{} questions from solver output with a fixed seed. The five tasks covered flop frequency and size, an individual flop decision, comparing two flops, turn betting after a flop call, and river defence after two calls (Appendix~\ref{app:questions}). We measured absolute error in percentage points for frequencies and accuracy for discrete choices.

The model answered each question with and without solver access. Each independent request contained ten questions.

\subsection{Results}

\begin{table}[ht]
\centering\small
\begin{tabular}{@{}lrr@{}}
\toprule
Measure & Without solver & With solver (MCP) \\
\midrule
Frequency questions (\QaFreqN): mean absolute error & \QaMae{} points & \QaMcpMae{} points \\
\quad flop bet frequency (\QaFlopN) & \QaFlopMae{} points & 0.0 \\
\quad turn bet frequency (\QaTurnN) & \QaTurnMae{} points & 0.0 \\
\quad river fold frequency (\QaRiverN) & \QaRiverMae{} points & 0.0 \\
Frequency within 10 points & \QaWithin\% & 100\% \\
Most-used bet size right (\QaSizeN) & \QaSizeOk{} of \QaSizeN & \QaSizeN{} of \QaSizeN \\
Best action for a given hand right (\QaActN) & \QaActOk{} of \QaActN & \QaActN{} of \QaActN \\
Which of two flops is bet more (\QaWhichN) & \QaWhichOk{} of \QaWhichN & \QaWhichN{} of \QaWhichN \\
\bottomrule
\end{tabular}
\caption{The same \QaN{} questions answered by the model closed book and with the solver tools.}\label{tab:qa}
\end{table}

Fable correctly predicted which flop drew more bets in all \QaWhichN{} comparisons. Yet without tools it missed the flop betting frequency by \QaFlopMae{} percentage points on average and chose the most-used size in only \QaSizeOk{} of \QaSizeN{} flop and turn cases (Table~\ref{tab:qa}). It overestimated betting on \QaFlopHigh{} of \QaFlopN{} flops, with a mean signed error of \QaFlopBias{} points (Figure~\ref{fig:qa}).

\begin{figure}[ht]
\centering\begin{tikzpicture}\begin{axis}[width=6.6cm,height=6.6cm,xmin=0,xmax=100,ymin=0,ymax=100,xlabel={Solver frequency (\%)},ylabel={Model's estimate without the solver (\%)},xlabel style={font=\small},ylabel style={font=\small},tick label style={font=\scriptsize},axis lines*=left,grid=major,grid style={rulec!50},tick style={draw=none},legend style={at={(1.06,0.5)},anchor=west,draw=none,font=\small},legend cell align=left]
\addplot[draw=none,fill=rulec!45,forget plot] coordinates {(0,10) (90,100) (100,100) (100,90) (10,0) (0,0)} \closedcycle;
\addplot[ink2,line width=0.6pt,forget plot] coordinates {(0,0) (100,100)};
\addplot[only marks,mark=*,mark size=2.4pt,c1,mark options={draw=white,line width=0.5pt,fill=c1}] coordinates {(58.1,85.0) (54.2,72.0) (52.2,50.0) (27.1,38.0) (31.7,65.0) (42.9,55.0) (38.3,58.0) (62.3,60.0) (66.6,50.0) (49.4,80.0)};\addlegendentry{Flop bet frequency ($n$=10)}
\addplot[only marks,mark=square*,mark size=2.4pt,c2,mark options={draw=white,line width=0.5pt,fill=c2}] coordinates {(52.2,48.0) (43.9,48.0) (29.3,48.0) (41.4,42.0) (35.4,50.0) (45.7,40.0)};\addlegendentry{Turn bet frequency ($n$=6)}
\addplot[only marks,mark=triangle*,mark size=3.2pt,c3,mark options={draw=white,line width=0.5pt,fill=c3}] coordinates {(56.3,55.0) (45.4,46.0) (57.9,56.0) (56.7,57.0) (27.0,28.0) (30.9,18.0)};\addlegendentry{River fold frequency ($n$=6)}
\node[font=\scriptsize,color=ink2,rotate=45,anchor=south] at (axis cs:80,80) {exact};
\end{axis}\end{tikzpicture}
\caption{Closed-book estimates against solver frequencies. The shaded band marks errors of at most 10 percentage points. With solver access through MCP, Fable matched all \QaFreqN{} frequencies exactly (Table~\ref{tab:qa}).}\label{fig:qa}
\end{figure}
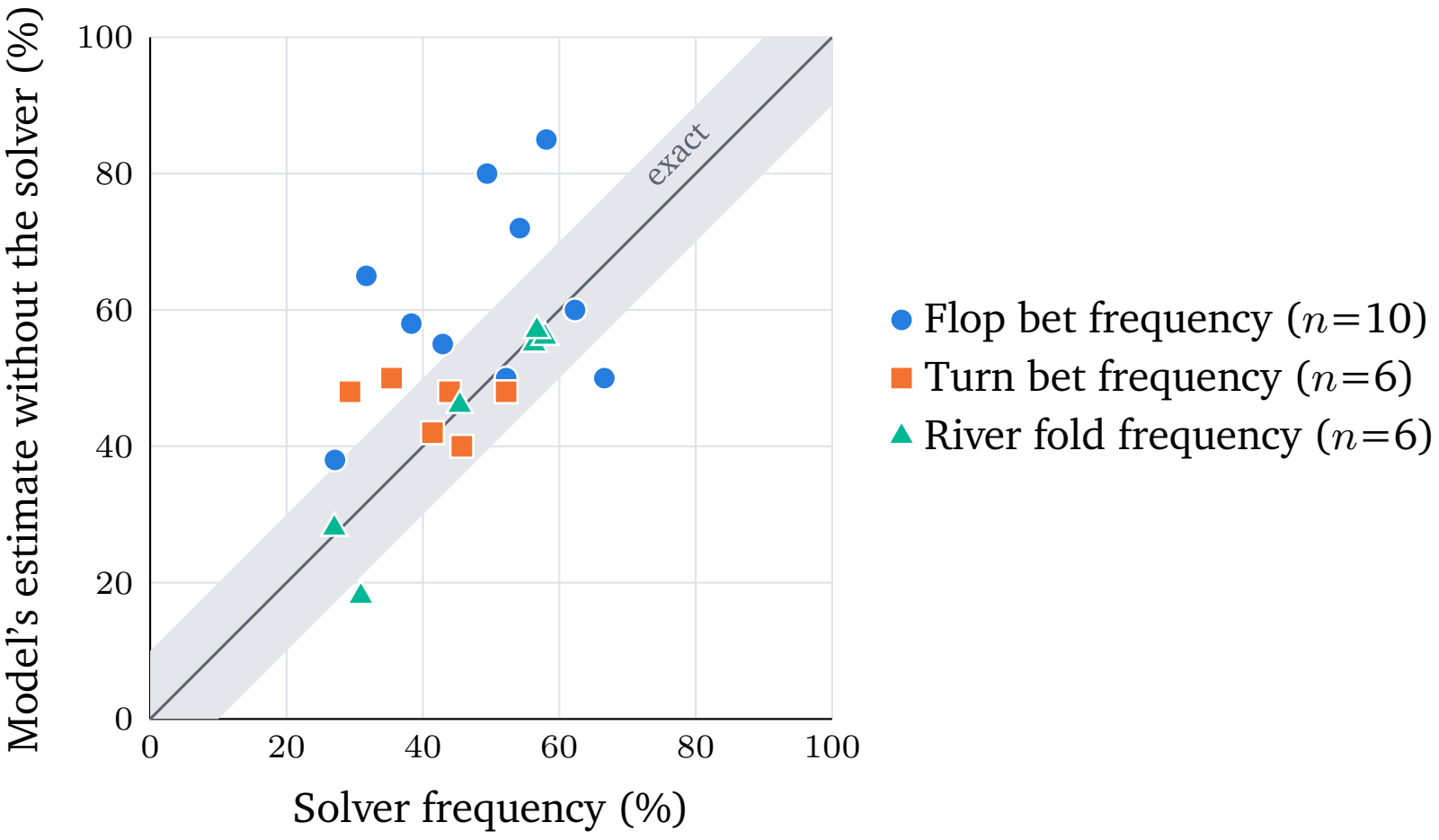

With GTO Fisher available through MCP, the same model matched all \QaN{} reference answers. Mean absolute frequency error fell from \QaMae{} to \QaMcpMae{} points. The solver supplied the values. Fable had to turn each question into the right preflop line, sizes and action history, then select the right result. It made 67 \tool{solve}, 17 \tool{preflop\_line} and 4 \tool{list\_preflop\_trees} calls, all successful. Ten questions took about 2.3 minutes.

\section{Experiment 3: from answering questions to running a solver study}\label{sec:study}

\subsection{Study design}

We asked Fable to identify strategic patterns that generalise across boards and positions in six-handed NL50 at 100 bb. Fable selected boards and action histories over \StWaves{} waves, with a budget of about 20,000 solves through MCP. Human feedback focused on the scope of the study and the presentation of its findings.

\subsection{Sampling and analysis}

\paragraph{Infrastructure} The model used \tool{preflop\_line} to identify the 18 lines in Appendix~\ref{app:lines}, implemented the batch client in Figure~\ref{fig:arch} and ran a pilot of \StPilot{} jobs. Separate routines computed equity, classified made hands and draws, and aggregated results by board and action. Spot checks compared individual holdings with the classifications used in the summaries.

\paragraph{Adaptive sampling} To reserve more of the budget for later streets, Fable checked a weighted sample of 184 flops against all 1,755 suit classes for the button against the big blind (wave~2 in Table~\ref{tab:waves}). The selected aggregate frequencies differed by about one percentage point or less. It used the sample for the other 17 matchups, where the error, particularly within small board families, remains uncertain. Wave~10 extended the river study from one matchup to six.

\begin{table}[ht]
\centering\small
\begin{tabularx}{\linewidth}{@{}rrL{63mm}Y@{}}
\toprule
Wave & Jobs & What was solved & Why it was chosen \\
\midrule
\TabWaves
\bottomrule
\end{tabularx}
\caption{Primary queries after the pilot. A job requests one tree. A cache hit or a line too rare to continue yields no new tree.}\label{tab:waves}
\end{table}

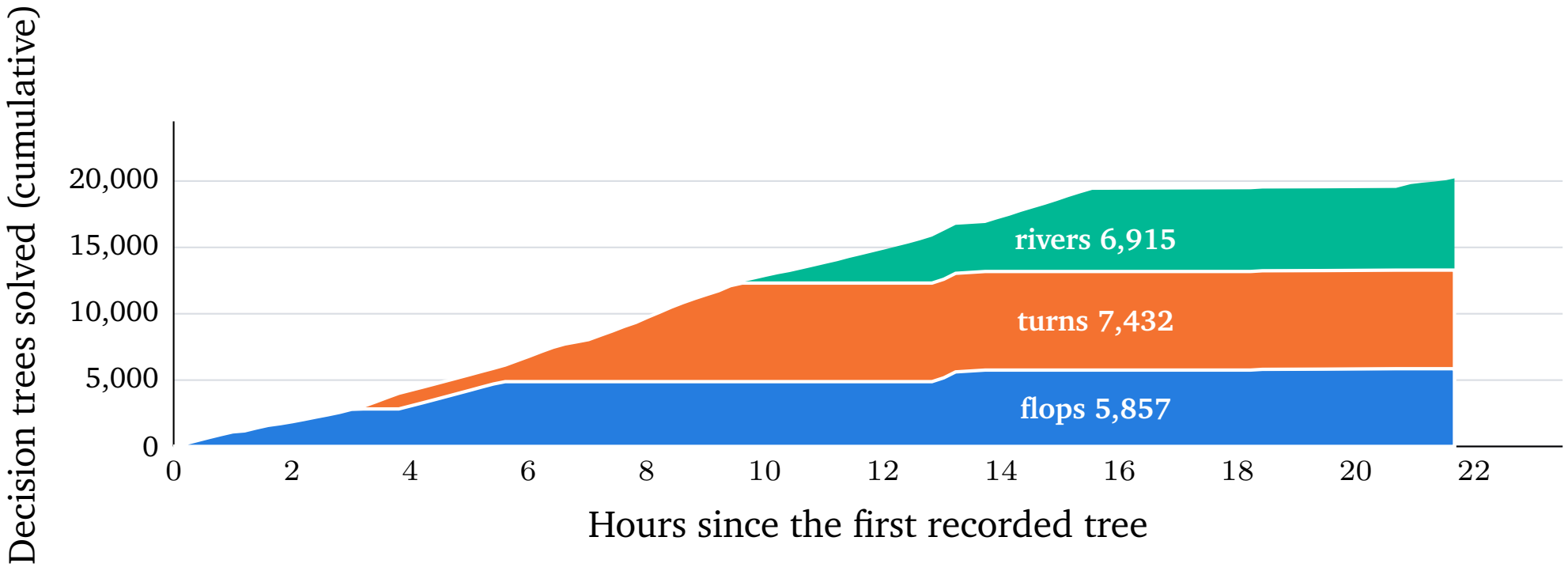
\begin{figure}[ht]
\centering\begin{tikzpicture}\begin{axis}[width=13.2cm,height=4.3cm,xmin=0,xmax=23.5,ymin=0,ymax=24500,xlabel={Hours since the first recorded tree},ylabel={Decision trees solved (cumulative)},xlabel style={font=\small},ylabel style={font=\small},tick label style={font=\scriptsize},scaled y ticks=false,ytick={0,5000,10000,15000,20000},yticklabels={0,{5,000},{10,000},{15,000},{20,000}},axis lines*=left,ymajorgrids,grid style={rulec!60},tick style={draw=none},clip=false]
\addplot[draw=none,fill=c3] coordinates {(0.00,1) (0.20,212) (0.40,442) (0.60,672) (0.80,890) (1.00,1096) (1.20,1171) (1.40,1390) (1.60,1588) (1.81,1717) (2.01,1866) (2.21,2034) (2.41,2213) (2.61,2383) (2.81,2568) (3.01,2795) (3.21,3026) (3.41,3346) (3.61,3682) (3.81,4006) (4.01,4234) (4.21,4462) (4.41,4696) (4.61,4932) (4.81,5170) (5.01,5407) (5.21,5650) (5.41,5885) (5.61,6134) (5.81,6461) (6.02,6803) (6.22,7147) (6.42,7471) (6.62,7721) (6.82,7883) (7.02,8051) (7.22,8377) (7.42,8696) (7.62,9041) (7.82,9345) (8.02,9740) (8.22,10111) (8.42,10498) (8.62,10843) (8.82,11157) (9.02,11448) (9.22,11731) (9.42,12114) (9.62,12382) (9.82,12576) (10.02,12781) (10.22,12976) (10.42,13139) (10.63,13350) (10.83,13555) (11.03,13763) (11.23,13966) (11.43,14205) (11.63,14415) (11.83,14632) (12.03,14849) (12.23,15073) (12.43,15295) (12.63,15540) (12.83,15815) (13.03,16254) (13.23,16700) (13.73,16838) (13.93,17115) (14.14,17385) (14.34,17682) (14.54,17947) (14.74,18209) (14.94,18493) (15.14,18798) (15.34,19076) (15.54,19336) (18.22,19380) (18.42,19434) (19.47,19450) (20.68,19482) (20.93,19770) (21.13,19878) (21.33,19960) (21.53,20067) (21.67,20204) (21.67,0) (0,0)};
\addplot[draw=white,line width=0.8pt,fill=c2] coordinates {(0.00,1) (0.20,212) (0.40,442) (0.60,672) (0.80,890) (1.00,1096) (1.20,1171) (1.40,1390) (1.60,1588) (1.81,1717) (2.01,1866) (2.21,2034) (2.41,2213) (2.61,2383) (2.81,2568) (3.01,2795) (3.21,3026) (3.41,3346) (3.61,3682) (3.81,4006) (4.01,4234) (4.21,4462) (4.41,4696) (4.61,4932) (4.81,5170) (5.01,5407) (5.21,5650) (5.41,5885) (5.61,6134) (5.81,6461) (6.02,6803) (6.22,7147) (6.42,7471) (6.62,7721) (6.82,7883) (7.02,8051) (7.22,8377) (7.42,8696) (7.62,9041) (7.82,9345) (8.02,9740) (8.22,10111) (8.42,10498) (8.62,10843) (8.82,11157) (9.02,11448) (9.22,11731) (9.42,12114) (9.62,12312) (9.82,12312) (10.02,12312) (10.22,12312) (10.42,12312) (10.63,12312) (10.83,12312) (11.03,12312) (11.23,12312) (11.43,12312) (11.63,12312) (11.83,12312) (12.03,12312) (12.23,12312) (12.43,12312) (12.63,12312) (12.83,12312) (13.03,12601) (13.23,13047) (13.73,13184) (13.93,13184) (14.14,13184) (14.34,13184) (14.54,13184) (14.74,13184) (14.94,13184) (15.14,13184) (15.34,13184) (15.54,13184) (18.22,13185) (18.42,13239) (19.47,13255) (20.68,13286) (20.93,13287) (21.13,13289) (21.33,13289) (21.53,13289) (21.67,13289) (21.67,0) (0,0)};
\addplot[draw=white,line width=0.8pt,fill=c1] coordinates {(0.00,1) (0.20,212) (0.40,442) (0.60,672) (0.80,890) (1.00,1096) (1.20,1171) (1.40,1390) (1.60,1588) (1.81,1717) (2.01,1866) (2.21,2034) (2.41,2213) (2.61,2383) (2.81,2568) (3.01,2795) (3.21,2826) (3.41,2826) (3.61,2826) (3.81,2827) (4.01,3055) (4.21,3283) (4.41,3517) (4.61,3753) (4.81,3991) (5.01,4228) (5.21,4471) (5.41,4706) (5.61,4883) (5.81,4883) (6.02,4883) (6.22,4883) (6.42,4883) (6.62,4883) (6.82,4883) (7.02,4883) (7.22,4883) (7.42,4883) (7.62,4883) (7.82,4883) (8.02,4883) (8.22,4883) (8.42,4883) (8.62,4883) (8.82,4883) (9.02,4883) (9.22,4883) (9.42,4883) (9.62,4883) (9.82,4883) (10.02,4883) (10.22,4883) (10.42,4883) (10.63,4883) (10.83,4883) (11.03,4883) (11.23,4883) (11.43,4883) (11.63,4883) (11.83,4883) (12.03,4883) (12.23,4883) (12.43,4883) (12.63,4883) (12.83,4883) (13.03,5172) (13.23,5618) (13.73,5755) (13.93,5755) (14.14,5755) (14.34,5755) (14.54,5755) (14.74,5755) (14.94,5755) (15.14,5755) (15.34,5755) (15.54,5755) (18.22,5756) (18.42,5810) (19.47,5826) (20.68,5857) (20.93,5857) (21.13,5857) (21.33,5857) (21.53,5857) (21.67,5857) (21.67,0) (0,0)};
\node[font=\scriptsize\bfseries,color=white] at (axis cs:15.6,2700) {flops 5{,}857};\node[font=\scriptsize\bfseries,color=white] at (axis cs:15.6,9300) {turns 7{,}432};\node[font=\scriptsize\bfseries,color=white] at (axis cs:15.6,15500) {rivers 6{,}915};
\end{axis}\end{tikzpicture}
\caption{Cumulative number of trees in the primary archive by street. Time is measured from the first recorded tree. The plot excludes supplementary queries.}\label{fig:timeline}
\end{figure}

\paragraph{Coverage} The \StJobs{} jobs, including the pilot, yielded \StTrees{} distinct trees over \StHours{} hours (Table~\ref{tab:process} and Figure~\ref{fig:timeline}). The supplement also draws on 469 responses covering 357 configurations. Multiple queries can revisit a tree, so we report these counts separately.

\begin{table}[ht]
\centering\small
\begin{tabularx}{\linewidth}{@{}YrYr@{}}
\toprule
Primary archive & Count & Sampling and coverage & Count \\
\midrule
Flop trees & \StFlops & Preflop lines & 18 \\
Turn trees & \StTurns & Adaptive waves & \StWaves \\
River trees & \StRivers & Jobs including pilot & \StJobs \\
Total trees & \StTrees & Lines too rare to continue & \StSkipped \\
Decision nodes read & \StNodes & Supplementary responses & 469 \\
Distinct starting flops, turn & 13 & Matched turn decisions & 600 \\
Distinct starting flops, river & 11 & Matched river decisions & 240 \\
\bottomrule
\end{tabularx}
\caption{Strategy study coverage. The flop total includes 5,017 primary trees, 575 alternative menus and 265 experimental trees. Multiple responses can refer to one tree.}\label{tab:process}
\end{table}

\paragraph{Checks on interpretation} To check a pattern in the averages, Fable could change the matchup, reweight stored results or ask the solver for individual hands. Each check answered a different question.
\begin{itemize}
\item \emph{Matchup.} On 27 of 29 matched unpaired flops nine-high or lower, the big blind led over five percentage points more against an under-the-gun open than against a button open. Both ranges change (supplementary Table \ref{data:lowlead}).
\item \emph{Opportunity weighting.} In limped pots the big blind bet 34.3\% on average after a check. Weighting each flop by the small blind's check rate raised this to 42.0\% (supplementary Table \ref{data:event0}).
\item \emph{Suit texture.} Across 286 matched rank triples, the button bet 8.3 percentage points less often on two-tone flops than on rainbow flops. The frequency of bets of at least 60\% of the pot rose by 0.5 points (supplementary Table \ref{data:suitpair}).
\end{itemize}

\subsection{Which findings transfer across boards?}

The \hyperref[study:start]{supplementary report}, \emph{Postflop Strategy in Six-Handed No-Limit Hold'em}, distinguishes a new action history from a new starting flop. The primary archive contains \StTurns{} turn trees and \StRivers{} river trees, but those trees start on only 13 and 11 flops, respectively. They show how later cards change a decision within a line. Testing a rule on new starting ranks requires a different sample. Table numbers in the rest of this subsection refer to the supplement.

\paragraph{Position and price} On the same 184 equally weighted flops spanning 162 rank patterns, the cutoff bet 53.7\% after a big-blind check and 21.0\% when first to act against a button caller. The decline exceeded five points on 169 flops covering 150 rank patterns (Tables \ref{data:seatmix} and \ref{data:seatmoves}). Both the caller's range and the order of play changed. A separate experiment held ranges fixed and reversed action order. Moving the button range out of position reduced its EV on all 25 matched flops, from 53.8\% to 43.9\% of the starting pot on average (Tables \ref{data:swap} and \ref{data:posgain}).

\paragraph{Predicting frequency and size} For the button against the big blind, we held out all suit layouts of each of 455 rank patterns in turn to reduce leakage between training and test cases. Using board texture to predict betting frequencies reduced mean absolute error relative to a prediction based on the overall mean. Error fell from 8.3 to 3.9 percentage points for any bet and from 12.7 to 5.5 for bets of at least 60\% of the pot (Table \ref{data:predict}). The two targets can move in opposite directions. Among 1,144 unpaired rainbow and two-tone flops, the button bet 50.1\% when a straight was possible and 46.7\% otherwise. Conversely, the large-bet frequency was 9.5\% when a straight was possible and 20.5\% otherwise. The same decline appeared in all eight comparable high-card groups (Tables \ref{data:runpool} and \ref{data:runs}).

\paragraph{Which hands to bet} A rule that works on many layouts can still fail when the suits change. We required a betting advantage of more than five points on the rainbow flop and on each of the three two-tone layouts. The lowest overpair met that test against aces on 158 of 165 eligible rank triples. Bottom set met it against top set on 222 of 286 triples, including 65 of 66 ace-high triples but only 23 of 64 allowing a straight (Table \ref{data:suitvotes}). Top set removes many top pairs that might call. A board that permits straights gives the caller other strong hands.

\paragraph{Testing a turn prediction} We selected unpaired rainbow and two-tone flops on which the button bet both one third and three quarters of the pot at least 2\% of the time each. Excluding rank triples already studied on later streets left 222 triples. On 120 of them we compared five turn decisions and two river decisions per triple. These 840 decisions are separate from the primary archive and the 469 supplementary responses.

\begin{tcolorbox}[colback=wash,colframe=wash,boxrule=0pt,arc=1.5mm,left=3.5mm,right=3.5mm,top=2.5mm,bottom=2.5mm,fontupper=\small]
\textbf{\sffamily Same turn, three flop histories}\par
The middle flop rank paired in a suit absent from the flop. The big blind acted first on the turn. Each of the 120 starting flops received equal weight (Table \ref{data:turnhistory}).
\par\smallskip
\begin{tabularx}{\linewidth}{@{}Yrrr@{}}
\toprule
Flop action & Mean bet rate & Median & At least 20\% \\
\midrule
Called one third & 4.7\% & 2.1\% & 3 of 120 \\
Called three quarters & 33.1\% & 29.5\% & 70 of 120 \\
Both checked & 27.7\% & 27.9\% & 98 of 120 \\
\bottomrule
\end{tabularx}
\par\smallskip
Calling the larger bet raised the lead by over five points on 93 flops and lowered it by that much on one. After two checks, probing cleared the 20\% threshold more often than leading after the large call, despite the lower mean.
\end{tcolorbox}

After the large bet, we measured how much more often the big blind's calls contained the middle rank than the button's bets did. A gap of at least ten percentage points predicted a lead rate of at least 20\%. On 60 held-out triples this rule detected 36 of 37 frequent leads with four false alarms, giving 55 correct classifications (Tables \ref{data:promotion} and \ref{data:test60}). A simpler observation emerged from the full panel. The gap tended to be wider when the middle rank was closer to the top rank. We tested this association on the remaining 102 triples using only flop ranges (Table \ref{data:visible}). The 55-of-60 score applies solely to the range comparison.

\paragraph{River decisions} After the big blind called a third-pot flop bet, its mean river betting frequency was 44.9\% when both players checked the turn and 6.7\% when it called a three-quarter-pot turn bet. The difference exceeded five points on 116 of 120 matched runouts (Table \ref{data:skipwide}). A separate replay of 500 benchmark deals reached 252 rivers. Of those, 218 came from single-raised and three-bet pots across 15 matchups and 171 starting rank patterns. In the three-bet group the first player's shove rate was higher (9.3\% versus 1.6\%) while total betting was lower (30.5\% versus 36.7\%). The groups differ in surviving ranges as well as stack depth (Tables \ref{data:stackpaths} and \ref{data:riverprices}).

\paragraph{Testing the cost of simplification} On 75 separately sampled deals, allowing one regular button size per board family cost an estimated 0.019\% of the flop pot on average, against 0.077\% for a fixed half-pot bet (Tables \ref{data:random} and \ref{data:sampleStats}). These 225 responses form part of the 469 supplementary responses. Each deal was solved with the full menu and each restriction. The blind retained its lead sizes. Both players could adjust and go all-in. This measures the cost of restricting the menu under re-optimisation. A learner's cost of implementing the resulting strategy remains unknown.

\section{Experiment 4: hand reviews from screenshots}\label{sec:review}

In this pilot, separate instances of Fable reviewed three hands shown in screenshots from two multilingual poker clients. Each hand received two reviews in the same format, one with solver access and one without.

\paragraph{Reading the hand} We asked Fable to transcribe the blinds, seats, hero's cards, stacks, board and all actions and amounts on every street. We checked 74 fields per condition against our own transcription. Fable transcribed all 74 fields correctly without tools and 73 with solver access. In the assisted review of hand~3, it misread the hero's 9\club{} as 9\spade{}.

\paragraph{Using the solver} Fable located the closest preflop line and bet sizes, chained \tool{solve} calls across streets and reported the strategy and action EVs for the holding it had transcribed. Across the three hands, it made 15 \tool{solve}, 9 \tool{preflop\_line} and 3 \tool{list\_preflop\_trees} calls. All succeeded, and each review took about two minutes. Fable documented its approximations without prompting. It mapped a 2 bb open to 2.5 bb, a 136 bb stack to 100 bb and bets of 78\% and 70\% of the pot to 75\%. It also located the cold 4-bet line in the tree. We independently queried all ten reported nodes and reproduced every strategy and EV loss to the last reported digit.

\begin{table}[ht]
\centering\small
\begin{tabularx}{\linewidth}{@{}L{43mm}YY@{}}
\toprule
Hand (hero's decisions) & With the solver & From the model's own knowledge \\
\midrule
1. Big blind against CO; Q\heart{}4\heart{} on 2\heart{}6\heart{}4\diamo{} 4\spade{} 4\club{} (5) & River: the quarter-pot bet with quads gives up 3.8 bb; the solver checks 99.9\% of the time. Turn check-raise: 0.7 bb. Other decisions under 0.1 bb. & River bet named as the mistake, at 8 bb, with all-in as the remedy; the solver puts all-in within 0.1 bb of the small bet and 3.7 bb below a check. Turn raise judged correct. \\
2. CO against the big blind's cold 4-bet; Q\spade{}Q\club{} on 5\diamo{}7\diamo{}2\diamo{} (1) & Flop all-in raise gives up 2.2 bb; the solver takes it 2\% of the time and calls 81\%. & Same mistake named, same remedy (call), loss put at 12 bb. \\
3. Big blind against SB; 9\club{}7\club{} on T\club{}8\club{}4\heart{} 5\spade{} 6\spade{} (4) & As read (9\spade{}7\club{}): turn check flagged as a 0.56 bb loss. With the right cards, same setup: every decision costs 0.05 bb or less. & All four decisions judged sound; turn check a small-cost mix. \\
\bottomrule
\end{tabularx}
\caption{Paired reviews of three hands. Losses are differences in expected value (bb) under the tree and bet sizes Fable selected for each review.}\label{tab:review}
\end{table}

\paragraph{Identifying and evaluating mistakes} Without tools, Fable identified both costly decisions among the ten and raised no false alarms (Table~\ref{tab:review}). It estimated losses of 8 and 12 bb, compared with solver estimates of 3.8 and 2.2 bb in the selected trees. In hand~1, Fable initially recommended shoving with quads. The solver comparison showed that shoving still cost 3.7 bb relative to checking, which gives the opponent a chance to bet.

\paragraph{One misread card} The suit error in hand~3 changed the analysis. With 9\spade{}7\club{}, the hero had no flush draw. This holding was absent from the big blind's calling range in both raked trees Fable queried. Fable noted the discrepancy and switched to a rake-free tree that included the holding without rechecking the screenshot. It flagged the turn check as a clear mistake. For the transcribed hand, the solver checked only 0.1\% of the time and checking cost 0.56 bb. For the actual hand, the solver checked about half the time and checking cost 0.05 bb. The closed-book instance read the suit correctly.

\paragraph{Sensitivity to the choice of tree and bet sizes} We also solved the three hands using the benchmark's tree and bet-size menus. The shove in hand~2 still cost 5.3 bb, up from 2.2. In hand~1 the turn raise cost 0.14 bb, down from 0.71, and the river line was too rare to value. Reviews should state the tree and sizes and flag small losses as sensitive to those choices.

\section{Boundaries and failure cases}\label{sec:limits}

Solver access changes what needs checking. A closed-book answer can misprice a correctly read hand. Fable can also report the solver's values accurately for the wrong cards. Table~\ref{tab:fail} traces these errors from the input through the final comparison.

\begin{table}[!t]
\centering\footnotesize
\begin{tabularx}{\linewidth}{@{}L{36mm}YL{40mm}@{}}
\toprule
Boundary & What happened & How it was found \\
\midrule
\multicolumn{3}{@{}l}{\textbf{The model without the solver}}\\
Quantitative estimates & Mean absolute error was \QaMae{} points. Fable overestimated betting on \QaFlopHigh{} of \QaFlopN{} flops and identified the most common size half the time & question set \\
Systematic biases & Against small bets, Fable folded \MixSmFoldM\% of the time versus \MixSmFoldS\% for the solver. It raised \RaiseCntM{} times versus an expected \RaiseCntS{} and bet \BetCheckedM\% of the time after a check versus \BetCheckedS\% & benchmark \\
Large losses & Fable lost 0.94 bb per hand in 4-bet pots. Across all pots, \BigN{} decisions accounted for \BigShare\% of total loss & benchmark \\
Rare actions & \MZero\% of decisions use an action the solver takes less than 0.5\% of the time with that hand & benchmark \\
\midrule
\multicolumn{3}{@{}l}{\textbf{Interpreting solver output}}\\
Differences between matchups & A change of caller can change both the range and who acts first & matched flops and a separate reversal of action order \\
Hand-class averages & Suited hands in the same class can have different flush prospects & exact-card queries \\
Conditional samples & The matched panel requires both bet sizes to be used. The separate check on rank spacing uses only flop ranges & eligibility counts in the supplementary study \\
Choice of denominator & A board average and a frequency weighted by opportunities can differ for the same action & separate estimates in supplementary Tables \ref{data:event0} and \ref{data:event1} \\
Reading an image & Fable misread a suit in one of six reviews. When the hand fell outside the expected range, Fable switched trees and incorrectly flagged the turn check & comparison with the original screenshot \\
Mapping a real hand & Small EV losses varied with the tree and bet sizes. One line was too rare to evaluate in the second tree & reanalysis using the benchmark's bet sizes \\
\midrule
\multicolumn{3}{@{}l}{\textbf{The tool and the setting}}\\
Budget and concurrency & Sequential requests and a daily limit required sampling. Only one matchup covered all flop suit classes & study design \\
Rare lines & The solver could not continue \StSkipped{} requested lines because they occurred too rarely under its strategy & client logs \\
Early stopping & We stopped \MStopped{} benchmark hands early. In \StopNoEv{} hands the holding had zero weight, and in \StopInvalid{} the remaining range had insufficient weight & benchmark \\
Learning outcomes & The study provides examples and worked exercises. Their effect on retention and play is unknown & no learner evaluation \\
Scope of the solver & Two players after the flop with finite bet sizes. The benchmark uses one starting stack and rake schedule. Selected study comparisons vary stack depth or rake & experimental design \\
\bottomrule
\end{tabularx}
\caption{Boundaries and failure cases.}\label{tab:fail}
\end{table}

\paragraph{Direction and magnitude} Fable ranked all eight pairs of flops correctly but often overestimated continuation betting frequencies. The playing benchmark revealed different biases in the two models. Relative to the solver, Fable called and bet too often, while Astra folded too often. Both raised too rarely in the situations they reached.

\paragraph{Aggregation and interpretation} Across seven river histories, high-card hands with two cards of the missed suit bet more often than those with one (Table~\ref{data:miss} of the supplement). The groups also differ in rank and showdown value, so the averages cannot isolate the effect of suit.

\paragraph{Threats to validity} With one sample per decision across \TsN{} hands, the interval for Fable's loss spans about $\pm 9$ bb/100. Agreement on repeated decisions was 85\% (Section~\ref{sec:calib}), so results may vary across runs. Fable helped construct the benchmark. Although we isolated the instances used for evaluation, the input format may favour Fable. Solver EVs are themselves approximate (finite iterations, and network leaf values on flop and turn) and depend on the bet-size menu. The solver-assisted questions share their ground truth with the tool. Section~\ref{sec:study} examines one adaptive study whose sampling decisions may vary across runs.

\section{Discussion}

\paragraph{Where the unaided model fell short} A player studying continuation bets needs a frequency and a size. Fable ranked every pair of flops correctly without tools, yet identified the most common bet size only half the time. The same gap matters in review. Knowing which decision to question gave the player with quads little help when the proposed fix still cost 3.7 bb. Fluency and a good sense of direction were poor guides to how much a decision was worth.

\paragraph{What the MCP connection enabled} The first gain was a checkable answer. Fable could reconstruct a hand, ask GTO Fisher to value each action and report what a player would give up by choosing one over another. The second gain was the ability to test a new idea. To study the value of position, Fable could hold both ranges fixed, reverse the order of play and solve the same 25 boards again. For the button range, acting first reduced EV from 53.8\% to 43.9\% of the starting pot. A closed-book model can propose the experiment. The connection let it run the experiment, inspect the results and choose the next one.

\paragraph{From a solver answer to a rule} The turn example illustrates the extra work involved. A model can suggest that pairing the middle card helps the caller. The stored strategies let us measure how often each range retained that rank, vary the flop bet size while holding the turn fixed and evaluate the prediction on held-out rank triples. This process also exposes a limit. Reading the spacing of three visible cards is easier than rebuilding two ranges, but the measured accuracy of the range comparison cannot be assigned to that shortcut.

\paragraph{What the evidence supports} We compared Fable with and without access to GTO Fisher through MCP on questions and hand reviews. We used a single protocol throughout. Both models played without tools in the simulations. Matching the reference solver on all \QaN{} questions establishes that Fable could query it correctly on those inputs. The misread suit in Section~\ref{sec:review} shows why a review should display the cards, stacks and action history alongside the EVs.

\paragraph{Next steps} Future work could repeat the strategy questions and hand reviews with a second model and test whether learners can apply the study's rules to unseen hands.

\section{Conclusion}

We asked whether what a frontier language model already knows about poker can be relied on. Within the tasks and measures of this study it cannot, and connecting the model to a solver is what changes the answer.

\textbf{Without the solver, the model's poker knowledge is qualitative.} It knows which way effects point and not how large they are. Playing from that knowledge against a solver it gives up \MBbHundred{} bb/100 (a second frontier model: \BBbHundred), and \FreqNeverLoss\% of the loss comes from actions the solver takes less than 0.5\% of the time with the hand in question. Asked for equilibrium frequencies it is off by \QaMae{} percentage points on average and names the most-used bet size half the time. Reviewing real hands it finds the costly decisions and misprices them two- to five-fold.

\textbf{With the solver, the same model reports the solver's numbers, and it does research.} It answers all \QaN{} questions exactly and reports the solver's own figures in its reviews. In the strategy study, it chose, solved and analysed \StTrees{} decision trees and revised its own conclusions when later data contradicted them.

\textbf{Solver access, not stored knowledge, is what makes the model's poker analysis numerically reliable.} A poker assistant should therefore compute and not recall, and the same is plausible for any field in which the truth is computed and not remembered. The connection does not remove errors made around the solver, in posing the query, in reading the input and in summarising many results; that is where the checking of such a system should be aimed. Whether material produced this way teaches people better was not tested.

\begingroup\let\chapter\section\renewcommand{\bibname}{References}
\endgroup

\setcounter{section}{0}\renewcommand{\thesection}{\Alph{section}}
\section{The 18 preflop lines and the bet-size menus}\label{app:lines}

\begin{table}[H]
\centering\small
\begin{tabularx}{\linewidth}{@{}lYrrl@{}}
\toprule
Pot type & Preflop action (two players see the flop) & Pot & Behind & In position \\
\midrule
\TabLines
\bottomrule
\end{tabularx}
\caption{Preflop lines, with the pot and the remaining stacks at the flop in big blinds. Raise sizes are those of the solver's preflop tree.}\label{tab:lines}
\end{table}

The regular bet sizes below are percentages of the current pot. All-in was enabled throughout. The regular raise setting was 50\% for limped, single-raised and three-bet pots. Four-bet requests omitted the regular raise list. Stack limits can merge a listed size with all-in.
\begin{center}\small
\begin{tabular*}{0.95\linewidth}{@{\extracolsep{\fill}}lrrr@{}}
\toprule
Pot type & Flop & Turn & River \\
\midrule
Limped or single-raised & 33, 50, 75, 125 & 33, 75, 125 & 33, 75, 125 \\
Three-bet & 25, 50, 75 & 33, 75, 125 & 33, 75 \\
Four-bet & 25, 50 & 50 & 50 \\
\bottomrule
\end{tabular*}
\end{center}

\clearpage
\section{Closed-book decision format}\label{app:format}

Each example specified a six-handed cash game with blinds of 0.5 and 1 bb, 100 bb starting stacks, and the rake schedule in Section~\ref{sec:system}. The objective was to maximise the expected value of a single decision against an equilibrium opponent. The following table summarises one generated turn decision.

\begin{center}\small
\begin{tabularx}{0.95\linewidth}{@{}lY@{}}
\toprule
Field & Example value \\
\midrule
Preflop & CO opens to 2.5 bb. BB calls. All other players fold. \\
Acting player & BB, out of position with 9\heart{}9\diamo{} \\
Flop & T\diamo{}8\spade{}6\club{}. Both players check. \\
Turn & 3\heart{}. BB acts first. \\
Pot and stacks & 5.5 bb in the pot, 97.5 bb behind for each player \\
Available actions & A. Check \quad B. Bet 1.8 bb \quad C. Bet 4.1 bb \quad D. Bet 6.9 bb \quad E. All-in for 97.5 bb \\
\bottomrule
\end{tabularx}
\end{center}

Each decision had a separate action label. A batch contained up to twenty unrelated decisions, with no information carried between them and no tool access. The scorer read one action label per decision.

\section{Examples from the question set}\label{app:questions}

These examples summarise the five tasks and their reference answers. Each uses the game and bet sizes in Appendix~\ref{app:lines}.
\begin{itemize}
\item \emph{Flop frequency and size.} UTG opens and the big blind calls, then checks A\diamo{}3\heart{}3\club{}. UTG bets 58.1\% of its range. The most frequent size is one third of the pot.
\item \emph{Best action for one hand.} HJ opens and the big blind calls. On 8\diamo{}A\spade{}K\spade{}, the big blind checks and HJ bets 2.8 bb. The highest-EV action for the big blind with 7\club{}5\club{} is to fold.
\item \emph{Flop comparison.} After a big-blind check, UTG bets more frequently on A\diamo{}A\spade{}6\diamo{} (83.8\%) than on T\club{}4\spade{}6\diamo{} (44.5\%).
\item \emph{Turn.} HJ opens and the big blind calls. On 2\spade{}Q\diamo{}T\spade{}, the big blind checks and calls a third-pot bet. After a check on the 5\diamo{} turn, HJ bets 52.2\% of the time, most often for 125\% of the pot.
\item \emph{River.} UTG opens and the big blind calls. The big blind checks and calls a third-pot bet on 2\heart{}4\heart{}3\heart{} and a 125\% bet on the T\heart{} turn. On the 6\club{} river, the big blind checks and faces 125\% again. The reference strategy folds 56.3\% of the range, including 4\spade{}4\diamo{}.
\end{itemize}

\section{Kinds of error in closed-book play}\label{app:errors}

\begin{table}[H]
\centering\small
\begin{tabular}{@{}lrr@{}}
\toprule
Kind of error (model's action against the solver's best) & Decisions & Share of total loss \\
\midrule
\TabErrors
\bottomrule
\end{tabular}
\caption{Where the loss of the model without a solver comes from. Decisions with zero loss are not listed.}\label{tab:errors}
\end{table}

\clearpage
\endgroup

\makeatletter
\def\@ptsize{1}
\input{size11.clo}
\makeatother
\newgeometry{inner=25mm,outer=25mm,top=25mm,bottom=27mm,headheight=15pt}
\setlength{\topskip}{11pt}
\setlength{\maxdepth}{5.5pt}
\makeatletter
\setlength{\@maxdepth}{\maxdepth}
\makeatother
\setlength{\leftmargini}{2.5em}
\setlength{\leftmargin}{\leftmargini}
\makeatletter
\@clubpenalty=10000
\makeatother
\microtypesetup{activate=false}
\let\spade\StudySpade\let\club\StudyClub
\let\heart\StudyHeart\let\diamo\StudyDiamond
\setlength{\parindent}{1.3em}\setlength{\parskip}{2pt}\linespread{1.115}
\setlength{\emergencystretch}{2em}\raggedbottom\clubpenalty=10000\widowpenalty=10000
\makeatletter
\renewcommand*{\l@section}{\@dottedtocline{1}{1.5em}{2.9em}}
\renewcommand*{\@pnumwidth}{2.1em}
\makeatother
\setcounter{tocdepth}{1}\setcounter{secnumdepth}{2}
\titleformat{\chapter}[display]{\bfseries\raggedright}{\large\scshape\chaptertitlename\ \thechapter}{6pt}{\huge}
\titlespacing*{\chapter}{0pt}{0pt}{18pt}
\titleformat{\section}{\Large\bfseries\raggedright}{\thesection}{.7em}{}
\titlespacing*{\section}{0pt}{15pt plus 3pt}{5pt}
\captionsetup{hypcap=false,font=small,labelfont=bf,labelsep=period,justification=raggedright,singlelinecheck=false,position=top,skip=5pt}
\pagestyle{fancy}\fancyhf{}\renewcommand{\headrulewidth}{0.3pt}
\fancyhead[L]{\small\itshape\nouppercase{\leftmark}}\fancyhead[R]{\small\thepage}
\renewcommand{\chaptermark}[1]{\markboth{\thechapter\quad #1}{}}
\fancypagestyle{plain}{\fancyhf{}\renewcommand{\headrulewidth}{0pt}\fancyfoot[C]{\thepage}}
\newcommand{\contextline}[1]{\noindent{\small\itshape #1}\par\nobreak\smallskip}
\newcommand{\topic}[1]{\par\medskip\noindent\textbf{#1}\par\nobreak}
\newcommand{\take}[1]{\par\smallskip\noindent\emph{Implication.} #1\par}
\definecolor{plot0}{HTML}{152338}
\definecolor{plot1}{HTML}{415063}
\definecolor{plot2}{HTML}{126562}
\definecolor{plot3}{HTML}{812f52}
\definecolor{plot4}{HTML}{a75313}
\definecolor{plot5}{HTML}{dce4e8}
\definecolor{plot6}{HTML}{899ba6}
\definecolor{plot7}{HTML}{dcefea}
\definecolor{plot8}{HTML}{f2f6f7}
\definecolor{plot9}{HTML}{ffffff}
\definecolor{plot10}{HTML}{e9c479}
\definecolor{plot11}{HTML}{a7caca}
\definecolor{plot12}{HTML}{f6e7eb}
\definecolor{plot13}{HTML}{7a9aa3}

\normalsize
\setcounter{chapter}{0}
\setcounter{section}{0}
\setcounter{figure}{0}
\setcounter{table}{0}
\setcounter{equation}{0}

\pagenumbering{roman}
\thispagestyle{empty}
\pdfbookmark[-1]{Supplementary study. Postflop Strategy in Six-Handed No-Limit Hold'em}{supplement}
\phantomsection\label{study:start}
\pdfbookmark[0]{Title and abstract}{abstract}
\begin{center}
{\scshape Supplementary Study\par}
\vspace{10mm}
{\huge\bfseries Postflop Strategy in Six-Handed\\[3pt] No-Limit Hold'em\par}
\vspace{5mm}
{\Large A computational study of NL50 cash games\\[2pt] at 100 big blinds\par}
\vspace{5mm}
{\large Alex Lin and Andrew Cooper\par}
{\normalsize GTO Fisher\par}
\vspace{1mm}
{\small Research model for the primary study\enspace Fable 5.2\par}
\vspace{9mm}
\textbf{Abstract}
\end{center}
\begin{quotation}\small
We examine how well postflop strategy patterns generalise to new boards. The primary archive contains 20,204 solved trees across 18 matchups and related experiments. Our analysis of the button against the big blind covers all 1,755 flop suit classes. We also use 469 supplementary responses, a paired validation panel of 840 decisions on 120 starting rank patterns excluded from the original later-street panels, and reference paths through 500 separately dealt benchmark scenarios.

When we hold out all suit layouts of each rank pattern in turn, classifying flops by texture reduces mean absolute error in flop betting frequency from 8.3 to 3.9 percentage points. The betting frequency of the lowest overpair exceeds that of aces by more than five percentage points on 652 of 660 flops. This holds in all four suit layouts for 158 of 165 rank triples. The corresponding comparison between bottom and top set weakens sharply when a straight is already possible.

When the middle flop card pairs, the big blind leads 4.7\% of the time after calling a third-pot flop bet and 33.1\% after calling a three-quarter-pot bet. A screen based on the proportion of each range holding that rank classifies 55 of 60 held-out boards correctly at a 20\% lead threshold. On matched unpaired rivers, the big blind bets 44.9\% of the time after both players check the turn and 6.7\% after calling a second barrel. The results are conditional on the specified histories and menus. They do not measure human learning or real-game win rates.

\end{quotation}
\medskip
\noindent\small\textbf{Keywords}\quad poker, imperfect information, range construction, card removal, bet sizing, expected value.\par\normalsize
\clearpage
\pdfbookmark[0]{Contents}{contents}
{\linespread{1.05}\selectfont\tableofcontents}
\clearpage\pagenumbering{arabic}
\chapter{Introduction and analytical framework}\label{ch:I}
This report asks which features of a solved strategy can be carried from one poker decision to another. The central comparison is between the expected value of an action and the value of the best available alternative. That distinction matters whenever a hand can win at showdown without spending another chip.

We use the GTO Fisher NL50 solution as a computational model. The unit of analysis is a decision conditional on a board, a preflop sequence, previous street actions and, where indicated, exact private cards. Flop estimates describe a distribution over boards. Later streets combine fixed-board contrasts, next-card maps and reference paths on separately dealt boards. Chapter~\ref{ch:IX} gives the sampling and reconstruction details. The matchups in Tables~\ref{data:seats0} and~\ref{data:seats1} also serve as the key to the appendices.

Appendix~\ref{ch:D} gives worked deals. The main chapters use comparisons across boards to decide which rules merit rehearsal.
\section*{Relation to prior work}
Regret minimisation provides a framework for computing strategies in imperfect-information games~\cite{study-cfr}. DeepStack studied continual re-solving in heads-up no-limit poker~\cite{study-deepstack}, while Pluribus addressed six-player play~\cite{study-pluribus}. The distinction matters here. Six seats determine the preflop opportunities, but only two players contest each postflop pot. We analyse conditional strategies and expected values from the Fisher archive~\cite{study-fisher}. We make no assumption that its implementation is identical to those systems.
\Needspace{9\baselineskip}\section{Which reads travel to a different flop?}\label{sec:1}
\contextline{A practical test   /   Begin with the action the player could have taken instead}
You check to the button. Consider two changes to the same unpaired rainbow flop. First, give two board cards a common suit. Then give all three that suit. Would you expect fewer bets in both cases? Would you expect fewer \textbf{large} bets?\par
Across 286 distinct rank triples, the first change lowers total betting by 8.3 percentage points. The share of the range betting at least 60\% pot hardly moves on average. With three cards of one suit, that share is 1.5\%, compared with 17.6\% on rainbow flops. A single dry-to-wet scale would give the player the wrong instruction about size.\par
\topic{Three decisions to rehearse}
\textbf{Flop.} Choose a price and a frequency separately. Two high cards can create strong paying hands, while a third card of the same suit gives even a modest holding a route to a flush. Chapter II measures the adjustments with the ranks fixed. Chapter III tests which hands make them.\par
\textbf{Turn.} Before betting into the player who bet the flop, identify which pair was affordable to call and unattractive to raise. If that rank repeats, count the hands each player actually carried through the last price. Chapter IV tests this reasoning across new starting flops.\par
\textbf{River.} Write down who declined a bet on the turn. Then ask which hands you already beat if the pot checks through. Chapters V and VI show how often the answer changes the value of taking the initiative. Chapter VII repeats the comparison with shorter stacks.\par
\topic{What counts as another test?}
For a first pass, use the same 184 flops to compare seats in Section 1.8. For a stronger test, hold the ranks fixed and ask whether the choice survives all four rainbow and two-tone layouts in Section 3.2. For a prediction, set a threshold before looking at another 60 rank triples in Section 4.4. Dealing every river behind a single flop still tells us little about transfer to new starting ranks.\par
\topic{Reading a matched comparison}
A and B are means on the same units. Differences are B less A in percentage points. P10 and P90 describe the middle 80\% of those differences. Up and Down count units moving by \textbf{more than five points} in either direction. The rest lie inside that band. A board count describes agreement across boards. A betting frequency describes the share of a range taking an action.\par
Chapters I to VIII develop the comparisons. The runout maps show sensitivity within selected starts. Appendix D follows particular combinations through the arithmetic. A deal in that appendix can illustrate a mechanism or disprove an absolute rule. It cannot establish how common the mechanism is.\par
\take{First predict which quantity should change. Bet size, bet frequency and the EV advantage of betting are three separate predictions.}
\Needspace{9\baselineskip}\section{How to use the evidence}\label{sec:2}
\contextline{Six seats dealt in   /   Two players see the flop   /   100 bb effective}
In the main scenario, the button opens to 2.5 bb, the small blind folds and the big blind calls. The pot is 5.5 bb on the flop. The study also covers early opens, cold calls, small-blind limps, and reraised pots. All are off-table simulations under the GTO Fisher NL50 configuration, with 5\% rake capped at 4 bb.\par
\topic{Read the action from left to right}
\textbf{X} denotes a check, \textbf{C} a call and \textbf{B33} a bet of about one third of the current pot. \textbf{XR} means check-raise. A slash separates streets. In the reference tables, xb1.8c means check, bet to 1.8 bb, call. In a raise sequence the second amount is the total invested on that street. The stack-to-pot ratio (\textbf{SPR}) is the remaining effective stack divided by the pot. \textbf{IP} acts last and \textbf{OOP} acts first.\par
A \textbf{range} consists of the remaining hand combinations and their weights. KJs groups all suited king-jack combinations. K\heart{}J\club{} names one holding. A class can mix because its suits act differently, because individual combinations mix, or both. Frequencies in a row use that row’s own denominator. For example, an IP betting frequency of 50\% after a check applies only when OOP checks.\par
\topic{Three ways to read}
Use the first pass to predict actions before looking at the numbers. On a second pass, change one card or price. Finally, use the matchup tables in Appendix A or the interactive atlas to try an unseen board. Start with your most common pot.\par
A frequency describes the returned policy. An action's EV estimates the expected return from taking that action and continuing according to the strategy in the tree. Small differences deserve less confidence than clear separations. No estimate here measures a real player pool.\par
\take{Keep the seats, previous sizes and exact suits attached to a hand whenever you take a study note.}
\Needspace{9\baselineskip}\section{A decision procedure}\label{sec:3}
\contextline{A protocol for reviewing a hand}
\topic{Before the flop arrives}
\textbf{Reconstruct the pot.} Who closed the action? Who could have reraised? Find one premium and one small suited hand that the call retained. Check the stack in pots.\par
\topic{When the board comes}
\textbf{Compare three parts of each range.} Which hands can play for stacks? Which ordinary hands can pay one or two bets? Which misses still have good equity? These answers can point in different directions.\par
\textbf{Price the check.} In position, imagine taking the free card. Out of position, name a hand you want to induce and another you would hate to give a free card. Decide which branch needs protection.\par
\textbf{Test two prices.} Name a worse call and a desirable fold for the smaller price. Raise the price. Which customers leave, and which better hands begin to fold? If you cannot name a change, question the extra risk.\par
\topic{After a call}
\textbf{Update both players.} Which hands would have raised? Which hands barely made the call? Which of your hands preferred a different size? On the next card, update those survivors first.\par
\topic{At the river}
\textbf{Separate three decisions.} For a bet, inspect calls, folds and raises. For a call, inspect the hands betting this price. For a bluff-raise, inspect the hands prepared to call your raise. A useful blocker in one comparison may be costly in another.\par
\topic{Reviewing a hand}
\textbf{Rank the error.} Record the gap to your chosen action, the likelihood of facing the spot again and the simplest reliable correction. Save one counterexample beside each rule.\par
\take{A useful prediction includes the action, the reason and one change that would reverse it.}
\Needspace{21\baselineskip}\section{What survived preflop?}\label{sec:4}
\contextline{A caller can hold A5 offsuit while almost never holding A5 suited}
\par\medskip\noindent\begin{minipage}{\linewidth}\captionof{table}{Preflop action weights for selected classes (\%).}\label{data:rf}\small\setlength{\tabcolsep}{4pt}\renewcommand{\arraystretch}{1.22}\setlength{\parindent}{0pt}
\noindent\begin{tabular*}{\linewidth}{@{\extracolsep{\fill}}lrrrrr@{}}\toprule \textbf{Hand} & \textbf{UTG open} & \textbf{BB vs UTG} & \textbf{BTN open} & \textbf{BB vs BTN} & \textbf{BTN vs BB 3B}\\\midrule 
AA & 100.0 & 0.0 & 100.0 & 0.0 & 0.0\\
QQ & 100.0 & 43.0 & 100.0 & 0.0 & 0.0\\
AKo & 100.0 & 32.0 & 100.0 & 0.0 & 0.0\\
AQs & 100.0 & 70.0 & 100.0 & 0.0 & 64.0\\
A5s & 100.0 & 58.3 & 94.2 & 0.0 & 86.3\\
A4s & 100.0 & 49.3 & 92.0 & 1.0 & 59.5\\
A5o & 0.0 & 0.0 & 100.0 & 82.8 & 0.0\\
77 & 80.0 & 98.0 & 93.0 & 88.7 & 90.3\\
44 & 11.0 & 100.0 & 94.2 & 97.0 & 25.3\\
76s & 24.5 & 82.0 & 94.7 & 60.7 & 50.5\\
64s & 0.0 & 79.5 & 0.0 & 100.0 & 0.0\\
53s & 0.0 & 92.7 & 0.0 & 100.0 & 0.0\\
85s & 0.0 & 8.3 & 0.0 & 81.8 & 0.0\\
\bottomrule\end{tabular*}\par \end{minipage}\par\medskip
Each entry is an action weight for that hand class in the specified line. For example, BB calls a BTN open with A5o at considerable frequency. In this solution A5s is absent from the flat. A suited hand makes a better candidate for aggression in many preflop strategies because it can make the nut flush when called. The call alone does not tell you whether a missing hand raised or folded.\par
Now deal 7\spade{} 6\heart{} 4\diamo{}. The big blind can have 53s against either opener. The button opens a large share of 76s, 66 and 44. UTG has much less 76s and 44. Both openers have overpairs, yet the cost of giving a free card and the threat of a strong reply differ.\par
On A\spade{} 7\spade{} 2\heart{}, a turn five can improve the blind’s A5o and complete 43. Giving the blind a special supply of A5s would get the preflop decision backwards.\par
\take{Name the actual suited and offsuit versions separately. A rank label can hide opposite preflop decisions.}
\Needspace{13\baselineskip}\section{The price of acting first}\label{sec:5}
\contextline{A controlled comparison   /   Board for board, with ranges held fixed}
\par\medskip\noindent\begin{minipage}{\linewidth}\captionof{table}{Matched flops. 25 per row except S6 (17). Featured range (\%).}\label{data:swap}\small\setlength{\tabcolsep}{4pt}\renewcommand{\arraystretch}{1.22}\setlength{\parindent}{0pt}
\noindent
\begin{tabular*}{\linewidth}{@{\extracolsep{\fill}}lrrrrr@{}}\toprule \textbf{ID} & \textbf{Pot} & \textbf{Bet} & \textbf{EV / pot} & \textbf{Swapped bet} & \textbf{Swapped EV / pot}\\\midrule 
S1 & UTG vs BB & 64.2 & 55.1 & 44.3 & 46.5\\
S4 & BTN vs BB & 55.0 & 53.8 & 33.3 & 43.9\\
S5 & SB open vs BB & 39.0 & 45.6 & 59.4 & 55.4\\
S6 & CO vs BTN cold call & 21.5 & 39.4 & 50.0 & 48.2\\
T3 & BTN 3-bet vs CO & 78.2 & 60.0 & 74.7 & 53.3\\
\bottomrule\end{tabular*}\par \end{minipage}\par\medskip
\par\medskip\noindent\begin{minipage}{\linewidth}\setlength{\parskip}{0pt}\captionof{figure}{Acting last adds 6.7 to 9.9 percentage points of the starting pot across five matched tests.}\label{plot:position}\par\noindent\centering%
\end{minipage}\par\medskip
\par\medskip\noindent\begin{minipage}{\linewidth}\captionof{table}{Acting last minus acting first, in points of the starting pot.}\label{data:posgain}\small\setlength{\tabcolsep}{4pt}\renewcommand{\arraystretch}{1.22}\setlength{\parindent}{0pt}
\noindent\begin{tabular*}{\linewidth}{@{\extracolsep{\fill}}lrrrrrr@{}}\toprule \textbf{Range} & \textbf{N} & \textbf{Mean} & \textbf{Min} & \textbf{Median} & \textbf{Max} & \textbf{Positive}\\\midrule 
BTN vs BB & 25 & 9.9 & 7.1 & 9.8 & 12.4 & 25\\
UTG vs BB & 25 & 8.6 & 6.6 & 8.4 & 11.2 & 25\\
BTN 3-bet vs CO & 25 & 6.7 & 4.1 & 6.3 & 9.9 & 25\\
SB open vs BB & 25 & 9.8 & 7.4 & 9.6 & 12.3 & 25\\
CO vs BTN cold call & 17 & 8.9 & 6.5 & 9.1 & 10.6 & 17\\
\bottomrule\end{tabular*}\par \end{minipage}\par\medskip
The original raiser keeps its range, as does the caller. In the second solve their postflop acting order is reversed. Pot, stacks and the available size menu stay fixed. In either seat we measure the highlighted range when it has the first opportunity to bet. IP faces a check. OOP acts immediately.\par
In S4 the button range loses about ten percentage points of the starting pot when it acts first. It can no longer close a street with a medium pair. If it bets and gets called, it must price the next card before seeing whether the other player wants to bet.\par
In T3 the betting rate barely changes, yet the money changes hands. With a strong reraising range, the player can still put in the first quarter-pot bet on many flops. Later, the choice of who closes the action matters in a much larger pot.\par
\topic{Protecting a check can make money}
When a set checks first it sometimes collects a bet from air and can raise. When it checks behind it gives a free card. The same word describes two different deals. A cold caller with position makes the first deal especially attractive.\par
S1 is UTG vs BB, S5 is blind vs blind, S6 is CO vs a BTN cold call. There are 25 paired boards per comparison except S6, where 17 have both solutions. All 117 matched seat comparisons favour acting last. The five rows reuse flops, so 117 counts comparisons, not distinct starting boards.\par
\take{Before diagnosing a low c-bet rate as timidity, ask which player gets to end the street.}
\Needspace{18\baselineskip}\section{How strong is the middle?}\label{sec:6}
\contextline{Single-raised pots, cold calls and limps   /   Reading the matchup tables}
\par\medskip\noindent\begin{minipage}{\linewidth}\captionof{table}{Featured player first. Pot in bb, all other numbers in \%.}\label{data:seats0}\small\setlength{\tabcolsep}{4pt}\renewcommand{\arraystretch}{1.22}\setlength{\parindent}{0pt}
\noindent\begin{tabular*}{\linewidth}{@{\extracolsep{\fill}}lrrrrrrr@{}}\toprule \textbf{ID} & \textbf{Matchup} & \textbf{Seat} & \textbf{Pot} & \textbf{Eq} & \textbf{EV / pot} & \textbf{Bet} & \textbf{Other}\\\midrule 
S1 & UTG vs BB & IP & 5.5 & 55.1 & 53.8 & 58.1 & 12.7\\
S2 & HJ vs BB & IP & 5.5 & 54.8 & 53.8 & 57.4 & 12.0\\
S3 & CO vs BB & IP & 5.5 & 53.7 & 53.6 & 53.5 & 6.8\\
S4 & BTN vs BB & IP & 5.5 & 52.5 & 53.1 & 51.0 & 4.0\\
S5 & SB open vs BB & OOP & 6.0 & 53.4 & 45.0 & 34.5 & 38.6\\
S6 & CO vs BTN cold call & OOP & 6.5 & 46.2 & 38.4 & 20.7 & 51.6\\
S7 & UTG vs BTN cold call & OOP & 6.5 & 48.3 & 40.5 & 26.4 & 49.5\\
S8 & BTN vs SB cold call & IP & 6.0 & 44.4 & 44.4 & 43.8 & 22.2\\
L1 & SB limp, BB check & OOP & 2.0 & 57.9 & 51.5 & 58.8 & 34.3\\
L2 & SB limp, BB raise & IP & 8.0 & 44.8 & 44.9 & 42.2 & 16.4\\
\bottomrule\end{tabular*}\par \end{minipage}\par\medskip
The featured player is the opener, the limper in L1 and the isolation raiser in L2. \textbf{Other} is the opponent’s first bet, either before the featured IP player acts, or after the featured OOP player checks. The two columns are separate opportunities and do not sum to 100\%.\par
S6 and S8 illustrate a selection effect. The button calling behind the cutoff pays the full price with players left to act. The small blind calling the button still faces the big blind. Either caller can have a dense middle of pairs and playable suited hands. A narrow flatting range need not include aces to cause problems for an opener’s weakest hands.\par
In L1 the big blind could have raised but checked. Now its weakest hands see the flop for free. The limper has a profitable target. In L2 both players have made another choice and the big blind is attacking a filtered calling range.\par
\textbf{Eq} is check-down equity. \textbf{EV / pot} divides postflop value by the starting pot. Neither gives the probability of winning the hand. Future bets and rake enter EV.\par
\take{When the caller changes, reconsider the weakest hands that still arrived. They often fund the small bet.}
\Needspace{16\baselineskip}\section{How the reraiser reaches the flop}\label{sec:7}
\contextline{Three-bet and four-bet pots   /   Read the hand that missed}
\par\medskip\noindent\begin{minipage}{\linewidth}\captionof{table}{Featured player first. Pot in bb, all other numbers in \%.}\label{data:seats1}\small\setlength{\tabcolsep}{4pt}\renewcommand{\arraystretch}{1.22}\setlength{\parindent}{0pt}
\noindent\begin{tabular*}{\linewidth}{@{\extracolsep{\fill}}lrrrrrrr@{}}\toprule \textbf{ID} & \textbf{Matchup} & \textbf{Seat} & \textbf{Pot} & \textbf{Eq} & \textbf{EV / pot} & \textbf{Bet} & \textbf{Other}\\\midrule 
T1 & BB 3-bet vs BTN & OOP & 24.5 & 51.2 & 48.4 & 56.7 & 48.5\\
T2 & SB 3-bet vs BTN & OOP & 23.0 & 54.7 & 50.7 & 67.1 & 44.0\\
T3 & BTN 3-bet vs CO & IP & 16.5 & 54.7 & 57.3 & 75.1 & 7.9\\
T4 & BTN 3-bet vs UTG & IP & 16.5 & 53.6 & 57.6 & 74.6 & 5.3\\
T5 & BB 3-bet vs CO & OOP & 24.5 & 50.8 & 48.8 & 58.4 & 46.2\\
T6 & BB 3-bet vs SB & IP & 20.0 & 48.1 & 50.4 & 56.0 & 12.1\\
F1 & BTN 4-bet vs BB & IP & 48.5 & 59.7 & 62.5 & 72.3 & 5.6\\
F2 & CO 4-bet vs BTN & OOP & 41.5 & 54.9 & 50.4 & 71.6 & 41.6\\
\bottomrule\end{tabular*}\par \end{minipage}\par\medskip
Compare T1 with T3. The big blind in T1 must play the next street first. The button in T3 can take its equity for free. The aggression behind a 12 bb reraise from the blind also selects different hands from a 7.5 bb reraise on the button.\par
\topic{A thought experiment with K72 and A72}
On K72, AA still beats every single king. AK has a large pool of weaker kings and lower pairs to charge. Even QQ beats all unpaired aces. On A72, QQ has to worry about a range that was happy to call preflop with suited aces. Those Ax hands also take away some of the easy folds that keep a small continuation bet attractive.\par
The relevant question extends past whether the reraiser has AK. Ask how many hands just below top pair can still bet and get called by worse.\par
\topic{Lower SPR changes the plan}
In F1 a 48.5 bb pot leaves 76 bb behind. A quarter-pot bet and a call take it to roughly 73 bb with 64 bb left. A second decision can put the effective stack in play. The strongest hands can sometimes afford to wait.\par
\take{Run the arithmetic before labelling an all-in aggressive. A shove can be the smaller bet in pot terms.}
\Needspace{17\baselineskip}\section{What changes when the caller changes?}\label{sec:8}
\contextline{184 common flops   /   One vote per suit class in each paired comparison}
\par\medskip\noindent\begin{minipage}{\linewidth}\captionof{table}{Featured bet on identical flops. First matchup A, second B (\%).}\label{data:seatpairs}\small\setlength{\tabcolsep}{4pt}\renewcommand{\arraystretch}{1.22}\setlength{\parindent}{0pt}
\footnotesize\setlength{\tabcolsep}{2pt}\noindent\begin{tabular*}{\linewidth}{@{\extracolsep{\fill}}lrrrrrrrr@{}}\toprule \textbf{Comparison} & \textbf{N} & \textbf{A} & \textbf{B} & \textbf{B - A} & \textbf{P10} & \textbf{P90} & \textbf{Up} & \textbf{Down}\\\midrule 
S1 to S4 & 184 & 58.4 & 51.4 & -7.0 & -28.6 & 11.8 & 42 & 86\\
S3 to S6 & 184 & 53.7 & 21.0 & -32.8 & -53.1 & -7.3 & 10 & 169\\
S4 to S8 & 184 & 51.4 & 43.9 & -7.5 & -20.8 & 4.4 & 16 & 97\\
S4 to S5 & 184 & 51.4 & 34.5 & -16.9 & -32.3 & -1.7 & 6 & 155\\
T1 to T2 & 184 & 56.6 & 67.1 & 10.4 & -9.1 & 30.9 & 118 & 36\\
T3 to T4 & 184 & 75.1 & 74.4 & -0.7 & -29.0 & 24.6 & 66 & 58\\
T1 to T3 & 184 & 56.6 & 75.1 & 18.5 & 0.6 & 35.7 & 149 & 7\\
T3 to F1 & 184 & 75.1 & 72.2 & -3.0 & -29.8 & 21.6 & 48 & 78\\
F1 to F2 & 184 & 72.2 & 71.3 & -0.8 & -24.9 & 16.6 & 66 & 62\\
\bottomrule\end{tabular*}\par \end{minipage}\par\medskip
The cutoff opens and gets one call. Against the big blind it bets 53.7\% after a check. With a button caller behind it bets 21.0\% first to act. On 169 of the 184 boards the reduction exceeds five points. This is a useful default for reviewing a common mistake, copying a continuation range designed to act last into a spot that must act first.\par
The caller on the button paid the full price, faced the risk of a squeeze and still chose to play. Many of the big blind’s least promising defends are missing. Checking can induce a bet, so the cutoff also needs hands that are comfortable continuing. Both the selection of hands and the order of play change. The swap experiment above isolates only the second channel.\par
\topic{When similar averages conceal different bets}
T3 and T4 differ by less than one point in their means. Yet on 66 flops the button bets more than five points more against UTG, and on 58 it bets more than five points less. Moving a familiar overall frequency between the two games is much safer than copying a strategy board by board.\par
\topic{Who makes the small bet?}
\par\medskip\noindent\begin{minipage}{\linewidth}\captionof{table}{First bet on 184 common flops. Size bands as a percentage of the full range.}\label{data:seatmix}\small\setlength{\tabcolsep}{4pt}\renewcommand{\arraystretch}{1.22}\setlength{\parindent}{0pt}
\noindent\begin{tabular*}{\linewidth}{@{\extracolsep{\fill}}lrrrrrr@{}}\toprule \textbf{Code} & \textbf{Line} & \textbf{Action} & \textbf{Any} & \textbf{Below 40} & \textbf{40 to <60} & \textbf{60+}\\\midrule 
S1 & UTG vs BB & After X & 58.4 & 40.3 & 12.5 & 5.6\\
S4 & BTN vs BB & After X & 51.4 & 27.8 & 9.9 & 13.7\\
S8 & BTN vs SB & After X & 43.9 & 11.1 & 12.6 & 20.2\\
S3 & CO vs BB & After X & 53.7 & 28.9 & 12.9 & 11.9\\
S6 & CO vs BTN & First & 21.0 & 7.7 & 4.8 & 8.4\\
L1 & Limp, check & First & 58.8 & 35.4 & 17.1 & 6.3\\
L2 & Limp, raise, call & First & 16.6 & 11.3 & 2.8 & 2.4\\
\bottomrule\end{tabular*}\par \end{minipage}\par\medskip
Each of 184 boards gets one vote here. Appendix A weights the representatives by deal frequency or by sampling stratum. The size columns split the full acting range into bets below 40\% pot, from 40\% up to 60\% exclusive, and 60\% or more. Their sum is the total betting frequency before rounding. S rows follow the opener. L rows follow the small blind.\par
Against the big blind, UTG bets seven points more often than BTN. All of that net increase fits inside the smallest price band. UTG can charge a wide defence with many high cards and overpairs. BTN opens more hands with little showdown value. It checks more yet puts 13.7\% of its range into large bets, against UTG’s 5.6\%. Copying UTG’s frequency to the button would miss both adjustments.\par
Keep BTN in position and move the caller from BB to SB. Total betting falls from 51.4\% to 43.9\%, but the large share rises to 20.2\%. The small blind called with a possible squeeze behind. A useful first check is which weak BB defends would have folded in that seat, taking away easy targets for a small bet.\par
\par\medskip\noindent\begin{minipage}{\linewidth}\captionof{table}{Change in bet frequency, in points. Rank counts require one qualifying layout.}\label{data:seatmoves}\small\setlength{\tabcolsep}{4pt}\renewcommand{\arraystretch}{1.22}\setlength{\parindent}{0pt}
\noindent\begin{tabular*}{\linewidth}{@{\extracolsep{\fill}}lrrrrrr@{}}\toprule \textbf{Line} & \textbf{Mean} & \textbf{Median} & \textbf{Down} & \textbf{Ranks down} & \textbf{Up} & \textbf{Ranks up}\\\midrule 
S1 to S4 & -7.0 & -4.1 & 86 & 78 & 42 & 39\\
S3 to S6 & -32.8 & -34.4 & 169 & 150 & 10 & 10\\
S4 to S8 & -7.5 & -5.9 & 97 & 90 & 16 & 16\\
L1 to L2 & -42.2 & -41.7 & 168 & 148 & 0 & 0\\
\bottomrule\end{tabular*}\par \end{minipage}\par\medskip
The 184 layouts span 162 rank patterns. The median uses within-board differences. A rank counts in a direction if any of its observed layouts moves over five points that way. A single rank can count on both sides. For CO, the 169 large declines span 150 ranks. With BTN still acting last, the smaller decline against SB appears on 97 layouts covering 90 ranks.\par
In the limp lines, SB bets 58.8\% after BB checks and 16.6\% after BB raises to 4 bb and SB calls. The fall exceeds five points on 168 boards spanning 148 ranks. No board moves that far the other way. The player acting first has stayed the same. A raise changes what both players can arrive with and how much is already in the pot.\par
\take{In a new matchup, start by locating the weakest calls it lost. Then check whether the difference survives matching the boards.}
\chapter{Building a flop strategy}\label{ch:II}
A large fraction of the variation in flop strategy occurs within familiar texture labels. Figure~\ref{data:mix} describes a mean policy. Table~\ref{data:dist} measures the dispersion that a player discards by using that mean. In the examples that follow, the blind's fold and raise columns refer to the smallest bet after a check.
\Needspace{18\baselineskip}\section{Ten families, one starting point}\label{sec:9}
\contextline{BTN vs BB   /   Read pairs first, then suits, then ranks}
\par\medskip\noindent\begin{minipage}{\linewidth}
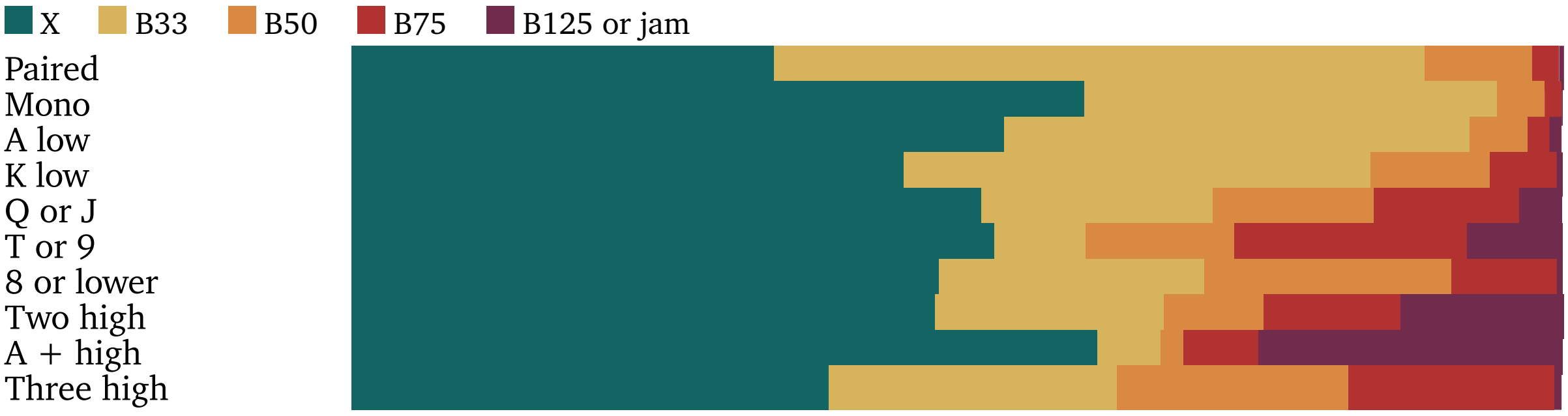
\captionof{figure}{BTN after a BB check. All 1,755 flops.}\label{data:mix}\small\setlength{\tabcolsep}{4pt}\renewcommand{\arraystretch}{1.22}\setlength{\parindent}{0pt}
{\footnotesize \textcolor{sea}{\rule{2.8mm}{2.8mm}} X\hspace{4mm}\textcolor{gold}{\rule{2.8mm}{2.8mm}} B33\hspace{4mm}\textcolor{tang}{\rule{2.8mm}{2.8mm}} B50\hspace{4mm}\textcolor{coral}{\rule{2.8mm}{2.8mm}} B75\hspace{4mm}\textcolor{berry}{\rule{2.8mm}{2.8mm}} B125 or jam}\par\nopagebreak \noindent\makebox[.22\linewidth][l]{Paired}\raisebox{-1mm}{\hbox{{\color{sea}\rule{0.268032\linewidth}{4.5mm}}{\color{gold}\rule{0.412416\linewidth}{4.5mm}}{\color{tang}\rule{0.06835200000000001\linewidth}{4.5mm}}{\color{coral}\rule{0.016896\linewidth}{4.5mm}}{\color{berry}\rule{0.003072\linewidth}{4.5mm}}}}\par\vspace{-1.1mm}
\noindent\makebox[.22\linewidth][l]{Mono}\raisebox{-1mm}{\hbox{{\color{sea}\rule{0.46464\linewidth}{4.5mm}}{\color{gold}\rule{0.261888\linewidth}{4.5mm}}{\color{tang}\rule{0.029952\linewidth}{4.5mm}}{\color{coral}\rule{0.010752\linewidth}{4.5mm}}{\color{berry}\rule{0.000768\linewidth}{4.5mm}}}}\par\vspace{-1.1mm}
\noindent\makebox[.22\linewidth][l]{A low}\raisebox{-1mm}{\hbox{{\color{sea}\rule{0.413952\linewidth}{4.5mm}}{\color{gold}\rule{0.294912\linewidth}{4.5mm}}{\color{tang}\rule{0.036864\linewidth}{4.5mm}}{\color{coral}\rule{0.013824000000000001\linewidth}{4.5mm}}{\color{berry}\rule{0.00768\linewidth}{4.5mm}}}}\par\vspace{-1.1mm}
\noindent\makebox[.22\linewidth][l]{K low}\raisebox{-1mm}{\hbox{{\color{sea}\rule{0.350208\linewidth}{4.5mm}}{\color{gold}\rule{0.29568\linewidth}{4.5mm}}{\color{tang}\rule{0.076032\linewidth}{4.5mm}}{\color{coral}\rule{0.04224\linewidth}{4.5mm}}{\color{berry}\rule{0.00384\linewidth}{4.5mm}}}}\par\vspace{-1.1mm}
\noindent\makebox[.22\linewidth][l]{Q or J}\raisebox{-1mm}{\hbox{{\color{sea}\rule{0.39936\linewidth}{4.5mm}}{\color{gold}\rule{0.146688\linewidth}{4.5mm}}{\color{tang}\rule{0.10214400000000001\linewidth}{4.5mm}}{\color{coral}\rule{0.09216\linewidth}{4.5mm}}{\color{berry}\rule{0.02688\linewidth}{4.5mm}}}}\par\vspace{-1.1mm}
\noindent\makebox[.22\linewidth][l]{T or 9}\raisebox{-1mm}{\hbox{{\color{sea}\rule{0.407808\linewidth}{4.5mm}}{\color{gold}\rule{0.0576\linewidth}{4.5mm}}{\color{tang}\rule{0.094464\linewidth}{4.5mm}}{\color{coral}\rule{0.147456\linewidth}{4.5mm}}{\color{berry}\rule{0.060672000000000004\linewidth}{4.5mm}}}}\par\vspace{-1.1mm}
\noindent\makebox[.22\linewidth][l]{8 or lower}\raisebox{-1mm}{\hbox{{\color{sea}\rule{0.37248000000000003\linewidth}{4.5mm}}{\color{gold}\rule{0.16819199999999998\linewidth}{4.5mm}}{\color{tang}\rule{0.156672\linewidth}{4.5mm}}{\color{coral}\rule{0.066816\linewidth}{4.5mm}}{\color{berry}\rule{0.00384\linewidth}{4.5mm}}}}\par\vspace{-1.1mm}
\noindent\makebox[.22\linewidth][l]{Two high}\raisebox{-1mm}{\hbox{{\color{sea}\rule{0.370176\linewidth}{4.5mm}}{\color{gold}\rule{0.145152\linewidth}{4.5mm}}{\color{tang}\rule{0.06297599999999999\linewidth}{4.5mm}}{\color{coral}\rule{0.08678400000000001\linewidth}{4.5mm}}{\color{berry}\rule{0.10368000000000001\linewidth}{4.5mm}}}}\par\vspace{-1.1mm}
\noindent\makebox[.22\linewidth][l]{A + high}\raisebox{-1mm}{\hbox{{\color{sea}\rule{0.473088\linewidth}{4.5mm}}{\color{gold}\rule{0.039936\linewidth}{4.5mm}}{\color{tang}\rule{0.014591999999999999\linewidth}{4.5mm}}{\color{coral}\rule{0.047616000000000006\linewidth}{4.5mm}}{\color{berry}\rule{0.19276800000000002\linewidth}{4.5mm}}}}\par\vspace{-1.1mm}
\noindent\makebox[.22\linewidth][l]{Three high}\raisebox{-1mm}{\hbox{{\color{sea}\rule{0.30259199999999997\linewidth}{4.5mm}}{\color{gold}\rule{0.182784\linewidth}{4.5mm}}{\color{tang}\rule{0.146688\linewidth}{4.5mm}}{\color{coral}\rule{0.13056\linewidth}{4.5mm}}{\color{berry}\rule{0.004608\linewidth}{4.5mm}}}}\par\vspace{-1.1mm}
\vspace{1mm}\end{minipage}\par\medskip
Group any paired or trips board together first. Then take out unpaired monotone flops. Of the remainder, three high cards means three ranks T or higher. With exactly two, separate an ace plus a high card from the other two-high boards. A low and K low each have two cards below T. Q or J has one high card. T or 9 and 8 or lower split what remains.\par
Read the length of the green segment as the check rate. The yellow segment shows how much of the entire range uses the small bet. Follow the dark end of each bar to find the boards that feature a genuinely large pot.\par
An average size can describe a bet almost nobody makes. A mix of B33 and B125 can average near B75 even when the two groups want different opponents to continue. On those boards start by choosing the customers for each price.\par
The full menu is available here. A separate experiment later asks what happens if you restrict the menu and rebuild both strategies.\par
\take{A board name gives you an initial price to test. Choose the hands only after you have tested that price.}
\Needspace{18\baselineskip}\section{How far can a shortcut travel?}\label{sec:10}
\contextline{Across-flop dispersion   /   BTN after BB checks}
\par\medskip\noindent\begin{minipage}{\linewidth}\captionof{table}{How much variation does a family hide? BTN vs BB (\%).}\label{data:dist}\small\setlength{\tabcolsep}{4pt}\renewcommand{\arraystretch}{1.22}\setlength{\parindent}{0pt}
\noindent
\begin{tabular*}{\linewidth}{@{\extracolsep{\fill}}lrrrrrrr@{}}\toprule \textbf{Family} & \textbf{Flops} & \textbf{Deck} & \textbf{P10} & \textbf{Median} & \textbf{P90} & \textbf{Mean} & \textbf{BB lead}\\\midrule 
Paired & 325 & 17.2 & 52 & 63 & 83 & 65.1 & 3.8\\
Mono & 286 & 5.2 & 30 & 40 & 48 & 39.5 & 5.7\\
A low & 112 & 7.6 & 39 & 45 & 56 & 46.1 & 6.6\\
K low & 112 & 7.6 & 43 & 53 & 66 & 54.4 & 1.4\\
Q or J & 224 & 15.2 & 40 & 48 & 56 & 48.0 & 2.0\\
T or 9 & 196 & 13.3 & 42 & 46 & 56 & 46.9 & 2.6\\
8 or lower & 140 & 9.5 & 48 & 51 & 54 & 51.5 & 18.5\\
Two high & 192 & 13.0 & 42 & 51 & 67 & 51.8 & 0.3\\
A + high & 128 & 8.7 & 31 & 39 & 43 & 38.4 & 0.5\\
Three high & 40 & 2.7 & 49 & 59 & 71 & 60.6 & 0.6\\
\bottomrule\end{tabular*}\par \end{minipage}\par\medskip
\par\medskip\noindent\begin{minipage}{\linewidth}\setlength{\parskip}{0pt}
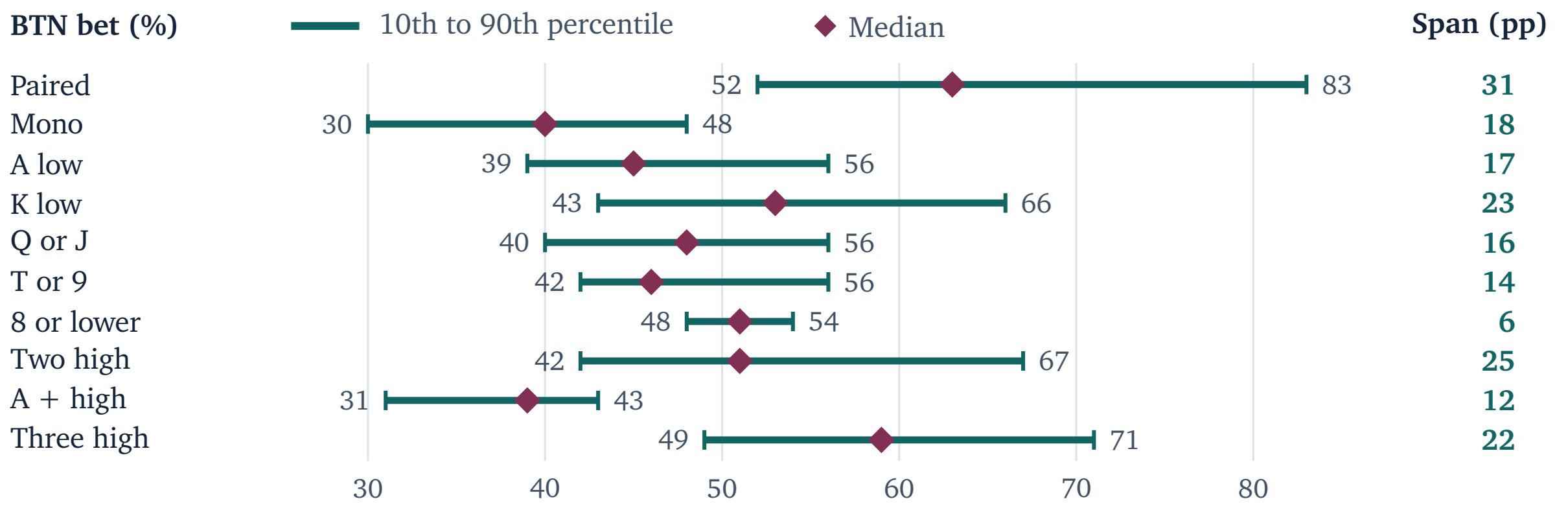
\captionof{figure}{The middle 80\% of flops span 31 points on paired boards and six on low boards.}\label{plot:spread}\par\noindent\centering%
\end{minipage}\par\medskip
P10 and P90 bound the middle four fifths of physical flops in each family, ranked by the button’s betting rate. The paired group spans a wide interval. A simple instruction to bet two thirds of every paired flop would erase much of the information in the cards.\par
The low group looks unusually consistent. That observation needs a second column. BB leads frequently, removing a different part of its range before BTN is asked to act. A consistent response to a check can coexist with very different first actions.\par
The 325 boards in the first row include 13 distinct flops with three of a kind. The 286 monotone flops look numerous after suit reduction but account for only about one deal in twenty. The deck column restores the number of physical deals each representative stands for.\par
Averages here weight boards by deck multiplicity. They describe the policy when the node is inspected on each board. They do not include a further correction for the particular two ranges’ card removal or for BB’s check rate.\par
\take{Use a family average as a prior. A wide P10 to P90 gap tells you where a second board feature is worth learning.}
\Needspace{23\baselineskip}\section{How much detail earns its place?}\label{sec:11}
\contextline{Predict a board without seeing any suit version of its three ranks}
\par\medskip\noindent\begin{minipage}{\linewidth}\captionof{table}{Predicting one unseen rank group at a time. Errors in points, coverage in \%.}\label{data:predict}\small\setlength{\tabcolsep}{4pt}\renewcommand{\arraystretch}{1.22}\setlength{\parindent}{0pt}
\footnotesize\setlength{\tabcolsep}{2pt}\noindent
\begin{tabular*}{\linewidth}{@{\extracolsep{\fill}}lrrrrrr@{}}\toprule \textbf{Target} & \textbf{Information} & \textbf{MAE} & \textbf{Median} & \textbf{P90} & \textbf{Within 10} & \textbf{Wins}\\\midrule 
Bet & Overall & 8.3 & 6.4 & 18.0 & 70.6 & –\\
Bet & Family & 5.8 & 4.3 & 12.8 & 80.9 & 65.2\\
Bet & + suits & 4.7 & 3.5 & 10.6 & 88.9 & 69.2\\
Bet & + straight & 4.6 & 3.2 & 10.5 & 88.9 & 69.4\\
Bet & + height / pair & 3.9 & 2.8 & 8.6 & 92.6 & 72.2\\
60+ & Overall & 12.7 & 13.8 & 20.2 & 27.7 & –\\
60+ & Family & 6.9 & 5.3 & 15.1 & 75.6 & 76.2\\
60+ & + suits & 6.6 & 4.4 & 15.1 & 76.1 & 77.7\\
60+ & + straight & 5.7 & 3.6 & 13.0 & 82.7 & 80.6\\
60+ & + height / pair & 5.5 & 4.0 & 12.8 & 82.4 & 81.3\\
Lead & Overall & 4.7 & 3.6 & 7.5 & 91.8 & –\\
Lead & Family & 3.1 & 1.7 & 8.7 & 91.2 & 77.8\\
Lead & + suits & 3.0 & 1.4 & 8.6 & 91.3 & 74.9\\
Lead & + straight & 2.5 & 1.5 & 6.3 & 94.9 & 75.1\\
Lead & + height / pair & 2.2 & 0.8 & 6.2 & 95.8 & 80.1\\
\bottomrule\end{tabular*}\par \end{minipage}\par\medskip
\par\medskip\noindent\begin{minipage}{\linewidth}\setlength{\parskip}{0pt}
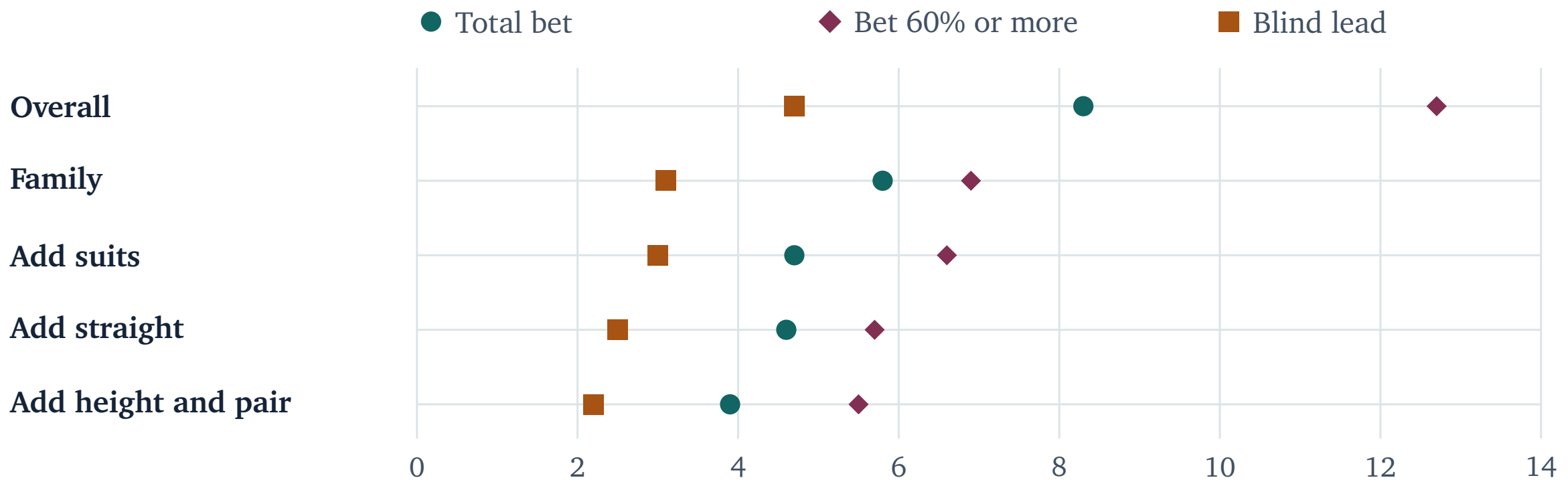
\captionof{figure}{Mean absolute error on withheld rank patterns, in percentage points.}\label{plot:learning}\par\noindent\centering%
\end{minipage}\par\medskip
For each of 455 unordered rank patterns, hide every flop with those ranks. Predict the missing frequencies from the remaining boards sharing the listed features. Each row adds a feature to the previous one within its target. MAE is mean absolute error. Wins counts the percentage of physical deals closer to the answer than the overall estimate. Chapter IX specifies the fallback for an empty group.\par
\textbf{Total bets.} Moving from one global number to ten families removes 2.5 points of error. Adding suits removes another 1.1. Whether a made straight is possible adds very little on this particular target. A learner interested in frequency can stop early.\par
\textbf{Large bets.} The same straight check earns more here. The fraction within ten points climbs from 76.1\% to 82.7\%. The last refinement lowers average error again but actually misses the ten-point target slightly more often. Extra detail has a measurable cost if the goal is a rough answer.\par
\textbf{Leads.} A low average error can be misleading because the blind checks so often. Even one number falls within ten points on 91.8\% of deals. The rare leads warrant a separate test, especially on low cards.\par
\take{Learn families first. Add suits for total bets and straight availability for large bets. Exact frequencies and the EV of a mistake still require the specific tree.}
\Needspace{16\baselineskip}\section{Two suited cards and three suited cards}\label{sec:12}
\contextline{BTN after a check   /   All 286 unpaired rank triples held fixed}
\par\medskip\noindent\begin{minipage}{\linewidth}\captionof{table}{Rainbow A versus three two-tone layouts averaged, or monotone B.}\label{data:suitpair}\small\setlength{\tabcolsep}{4pt}\renewcommand{\arraystretch}{1.22}\setlength{\parindent}{0pt}
\footnotesize\setlength{\tabcolsep}{2pt}\noindent
\begin{tabular*}{\linewidth}{@{\extracolsep{\fill}}lrrrrrrrr@{}}\toprule \textbf{Comparison} & \textbf{N} & \textbf{A} & \textbf{B} & \textbf{B - A} & \textbf{P10} & \textbf{P90} & \textbf{Up} & \textbf{Down}\\\midrule 
Two / BTN bet & 286 & 53.7 & 45.4 & -8.3 & -17.0 & -0.5 & 0 & 190\\
Two / BTN 60+ & 286 & 17.6 & 18.2 & 0.5 & -8.9 & 9.7 & 82 & 45\\
Two / BTN B33 & 286 & 23.6 & 17.3 & -6.3 & -24.2 & 10.6 & 49 & 151\\
Two / BB lead & 286 & 3.0 & 4.7 & 1.7 & 0.1 & 5.0 & 30 & 0\\
Mono / BTN bet & 286 & 53.7 & 39.5 & -14.1 & -26.8 & -2.7 & 1 & 231\\
Mono / BTN 60+ & 286 & 17.6 & 1.5 & -16.1 & -34.1 & 0.3 & 13 & 204\\
Mono / BTN B33 & 286 & 23.6 & 34.1 & 10.5 & -24.2 & 39.8 & 179 & 70\\
Mono / BB lead & 286 & 3.0 & 5.7 & 2.7 & 0.0 & 7.0 & 79 & 16\\
\bottomrule\end{tabular*}\par \end{minipage}\par\medskip
\par\medskip\noindent\begin{minipage}{\linewidth}\setlength{\parskip}{0pt}
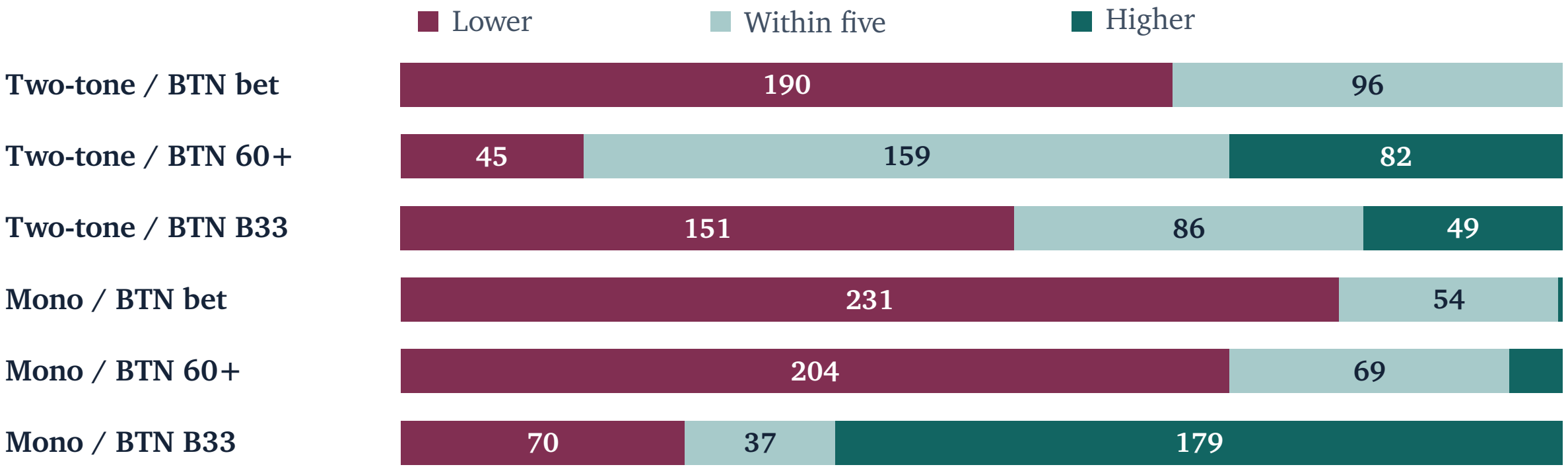
\captionof{figure}{How often does the change exceed five points? Each bar covers 286 rank triples.}\label{plot:suitmoves}\par\noindent\centering%
\end{minipage}\par\medskip
On each rank triple compare rainbow with the average of all three two-tone placements. Total betting falls by over five points on 190 triples and rises that much on none. But for bets of at least 60\% pot the split is 82 up and 45 down. A stable average here conceals real reallocations in both directions.\par
Against a small bet, a hand that picks up a flush draw can continue or raise. Some marginal bets lose the fold they wanted. Strong one-pair hands can still charge that draw. These are plausible reasons to trim the cheap part of a range without trimming its expensive part in equal proportion.\par
A made flush changes the decision again. Ordinary top pair has less incentive to build a large pot. On 204 triples the large-bet share falls by over five points relative to rainbow. Some of the range that still wants a call can reach weaker pairs or single cards of the suit cheaply. Thirteen triples move the other way.\par
\take{On two-tone flops first remove some marginal bets. On monotone flops revisit the large price itself. Check the ranks before applying either adjustment to one hand.}
\Needspace{12\baselineskip}\section{Where is the odd suit?}\label{sec:13}
\contextline{Two-tone boards   /   High card in the shared suit versus high card alone}
\par\medskip\noindent\begin{minipage}{\linewidth}\captionof{table}{Two-tone only. High card in common suit A versus singleton B.}\label{data:twoway}\small\setlength{\tabcolsep}{4pt}\renewcommand{\arraystretch}{1.22}\setlength{\parindent}{0pt}
\footnotesize\setlength{\tabcolsep}{2pt}\noindent\begin{tabular*}{\linewidth}{@{\extracolsep{\fill}}lrrrrrrrr@{}}\toprule \textbf{Comparison} & \textbf{N} & \textbf{A} & \textbf{B} & \textbf{B - A} & \textbf{P10} & \textbf{P90} & \textbf{Up} & \textbf{Down}\\\midrule 
BTN bet & 286 & 44.9 & 46.4 & 1.5 & -0.4 & 3.8 & 15 & 0\\
BTN 60+ & 286 & 18.4 & 17.7 & -0.7 & -3.2 & 1.6 & 1 & 10\\
BB lead & 286 & 4.8 & 4.4 & -0.4 & -1.9 & 0.4 & 0 & 0\\
BB vs B33 fold & 286 & 31.5 & 31.5 & 0.1 & -0.2 & 0.4 & 0 & 0\\
\bottomrule\end{tabular*}\par \end{minipage}\par\medskip
When the high card is the singleton, a player can hold top pair with two hole cards in the common suit. When the high card belongs to the shared suit, that exact combination is impossible. A averages the two placements in which the high card shares a suit. B uses the remaining placement.\par
Despite the change in possible top pairs, total BTN betting moves by only 1.5 points on average. The blind’s fold rate to B33 is nearly unchanged. The placement matters much more to a player deciding which exact top pair can face a raise than to a player choosing a first approximation for the entire range. The latter distinction is a study priority, not an estimate of the EV of ignoring suits.\par
\take{Spend the first few seconds on the number of shared suits. Resolve the exact suit placement before choosing a bluff, bluff-catch or response to a raise.}
\Needspace{14\baselineskip}\section{Which ace-high flops can charge a premium?}\label{sec:14}
\contextline{The same ace and low card   /   One lower side rank replaced by T, J, Q or K}
\par\medskip\noindent\begin{minipage}{\linewidth}\captionof{table}{Same ace and low card. Second card below T (A) or T to K (B).}\label{data:acecost}\small\setlength{\tabcolsep}{4pt}\renewcommand{\arraystretch}{1.22}\setlength{\parindent}{0pt}
\footnotesize\setlength{\tabcolsep}{2pt}\noindent\begin{tabular*}{\linewidth}{@{\extracolsep{\fill}}lrrrrrrrr@{}}\toprule \textbf{Comparison} & \textbf{N} & \textbf{A} & \textbf{B} & \textbf{B - A} & \textbf{P10} & \textbf{P90} & \textbf{Up} & \textbf{Down}\\\midrule 
All / bet & 28 & 44.7 & 35.9 & -8.7 & -14.5 & -2.5 & 0 & 24\\
All / 60+ & 28 & 3.3 & 30.7 & 27.4 & 23.0 & 30.9 & 28 & 0\\
All / B33 & 28 & 36.3 & 4.4 & -32.0 & -40.8 & -26.6 & 0 & 28\\
Wheel / bet & 22 & 44.3 & 34.8 & -9.5 & -15.9 & -2.5 & 0 & 19\\
Wheel / 60+ & 22 & 2.7 & 30.0 & 27.2 & 23.0 & 30.9 & 22 & 0\\
Wheel / B33 & 22 & 37.3 & 4.4 & -32.9 & -41.2 & -26.6 & 0 & 22\\
\bottomrule\end{tabular*}\par \end{minipage}\par\medskip
On each of 28 A-high rank patterns with two cards below T, replace the middle card in turn with all four non-ace broadways. Average these four alternatives, keeping the low rank fixed. Each rank pattern averages its rainbow and three two-tone versions. With the ace fixed, the large-bet share rises by more than five points in all 28 comparisons. The small-bet share falls by that much in all 28.\par
What gets the money in? A second high card gives BTN more combinations of powerful two pair and sets. The blind’s weaker aces can still pay, and many second pairs are now substantial holdings. A hand which wanted to collect one cheap street on a low board may be a poor candidate to play this bigger pot. That helps explain why the \textbf{total} bet rate usually falls.\par
The 28 comparisons reuse some high-card alternatives. The wheel subset simply restricts the low card to 2 through 5. Neither count is a set of independent trials. Three broadways, paired boards and made flushes are outside this comparison.\par
\par\medskip\noindent\begin{minipage}{\linewidth}\captionof{table}{Same side ranks. A-high A versus K-high B, means over four suit layouts.}\label{data:sidecard}\small\setlength{\tabcolsep}{4pt}\renewcommand{\arraystretch}{1.22}\setlength{\parindent}{0pt}
\footnotesize\setlength{\tabcolsep}{2pt}\noindent\begin{tabular*}{\linewidth}{@{\extracolsep{\fill}}lrrrrrrrr@{}}\toprule \textbf{Comparison} & \textbf{N} & \textbf{A} & \textbf{B} & \textbf{B - A} & \textbf{P10} & \textbf{P90} & \textbf{Up} & \textbf{Down}\\\midrule 
Low / bet & 28 & 44.7 & 52.6 & 7.9 & -1.7 & 13.7 & 21 & 0\\
Low / 60+ & 28 & 3.3 & 6.5 & 3.2 & -4.3 & 16.6 & 8 & 1\\
Low / B33 & 28 & 36.3 & 36.4 & 0.1 & -20.9 & 11.6 & 14 & 7\\
High / bet & 27 & 40.2 & 50.3 & 10.1 & 6.9 & 16.4 & 25 & 2\\
High / 60+ & 27 & 29.0 & 23.5 & -5.5 & -22.2 & 5.3 & 4 & 11\\
High / B33 & 27 & 6.8 & 19.3 & 12.5 & 4.0 & 21.0 & 21 & 0\\
\bottomrule\end{tabular*}\par \end{minipage}\par\medskip
The second test replaces the ace itself with a king, keeping both lower ranks. High means the middle rank is T through Q. Low means below T. King-high usually bets more often, but the large-bet difference changes sign between the two groups. Replacing one high card can leave an overpair available while removing a large pool of Ax calls.\par
\take{On an ace-high flop with one other broadway, test an expensive, selective range first. With two low cards, ask what worse hand would still pay that price.}
\Needspace{17\baselineskip}\section{The pair and the singleton do different work}\label{sec:15}
\contextline{78 rank pairs   /   Lower card paired A versus higher card paired B}
\par\medskip\noindent\begin{minipage}{\linewidth}\captionof{table}{Same two ranks. Lower rank paired A versus higher rank paired B.}\label{data:pairrank}\small\setlength{\tabcolsep}{4pt}\renewcommand{\arraystretch}{1.22}\setlength{\parindent}{0pt}
\footnotesize\setlength{\tabcolsep}{2pt}\noindent\begin{tabular*}{\linewidth}{@{\extracolsep{\fill}}lrrrrrrrr@{}}\toprule \textbf{Comparison} & \textbf{N} & \textbf{A} & \textbf{B} & \textbf{B - A} & \textbf{P10} & \textbf{P90} & \textbf{Up} & \textbf{Down}\\\midrule 
All / bet & 78 & 63.6 & 65.8 & 2.2 & -15.3 & 24.4 & 26 & 21\\
All / 60+ & 78 & 3.8 & 0.5 & -3.3 & -9.6 & 0.2 & 0 & 16\\
All / BB lead & 78 & 2.7 & 4.9 & 2.1 & -3.8 & 10.1 & 19 & 5\\
H at least T / bet & 50 & 64.9 & 70.6 & 5.6 & -15.0 & 28.5 & 23 & 13\\
H at least T / 60+ & 50 & 1.3 & 0.4 & -0.8 & -1.5 & 0.2 & 0 & 4\\
H at least T / BB lead & 50 & 1.6 & 1.4 & -0.2 & -2.5 & 1.3 & 2 & 3\\
H < T / bet & 28 & 61.4 & 57.3 & -4.0 & -19.8 & 4.2 & 3 & 8\\
H < T / 60+ & 28 & 8.4 & 0.8 & -7.6 & -23.6 & 0.1 & 0 & 12\\
H < T / BB lead & 28 & 4.8 & 11.1 & 6.3 & -3.8 & 14.5 & 17 & 2\\
\bottomrule\end{tabular*}\par \end{minipage}\par\medskip
For every pair of ranks compare HLL with HHL, averaging the rainbow and two-tone forms. Moving the pair up produces a small increase in total bets, yet the count is 26 substantial increases and 21 substantial declines. A player memorising only the sign would miss almost as many large moves as they caught.\par
Split by the higher rank. Below T, pairing the high rank raises the blind’s mean lead from 4.8\% to 11.1\% while BTN’s large-bet share after a check falls from 8.4\% to 0.8\%. The blind can bring trips and ordinary vulnerable hands to the first decision. After a lead, that part of the range is underrepresented among checks.\par
When a broadway is present the lead difference is tiny. Trips still matter, but now the question is how many high-card hands, underpairs and weaker top pairs are prepared to continue for a small price. Trips on the board belong to neither comparison.\par
\take{On a low paired board check the blind’s lead first. On a high paired board ask which unpaired hands will still call. The instruction to bet all paired boards often is too coarse.}
\Needspace{10\baselineskip}\section{When a straight is already possible}\label{sec:16}
\contextline{Same high rank   /   Non-monotone unpaired flops grouped by connectivity}
\par\medskip\noindent\begin{minipage}{\linewidth}\captionof{table}{All unpaired rainbow and two-tone flops. BTN acts after a check (\%).}\label{data:runpool}\small\setlength{\tabcolsep}{4pt}\renewcommand{\arraystretch}{1.22}\setlength{\parindent}{0pt}
\noindent\begin{tabular*}{\linewidth}{@{\extracolsep{\fill}}lrrrrrr@{}}\toprule \textbf{Straight} & \textbf{Triples} & \textbf{Flops} & \textbf{BB lead} & \textbf{BTN bet} & \textbf{B33} & \textbf{60+}\\\midrule 
Unavailable & 222 & 888 & 2.3 & 46.7 & 17.4 & 20.5\\
Possible & 64 & 256 & 11.2 & 50.1 & 24.0 & 9.5\\
\bottomrule\end{tabular*}\par \end{minipage}\par\medskip
The most useful distinction is between deciding to bet and deciding how much. With a straight available, the button bets \textbf{more} after a check, 50.1\% against 46.7\%. Yet the share betting at least 60\% pot falls from 20.5\% to 9.5\%. The blind also leads more often, so the two checks select different ranges. These figures give one vote to each of the 1,144 layouts, including the lowest flops.\par
\par\medskip\noindent\begin{minipage}{\linewidth}\captionof{table}{By high card and made straight availability. Four non-monotone layouts.}\label{data:runs}\small\setlength{\tabcolsep}{4pt}\renewcommand{\arraystretch}{1.22}\setlength{\parindent}{0pt}
\footnotesize\setlength{\tabcolsep}{2pt}\noindent\begin{tabular*}{\linewidth}{@{\extracolsep{\fill}}lrrrrrr@{}}\toprule \textbf{Top} & \textbf{Straight} & \textbf{Triples} & \textbf{Lead} & \textbf{Bet} & \textbf{B33} & \textbf{60+}\\\midrule 
A & No & 54 & 2.6 & 41.2 & 17.8 & 19.9\\
A & Yes & 12 & 6.1 & 49.0 & 27.1 & 11.4\\
K & No & 49 & 1.0 & 51.3 & 27.0 & 16.1\\
K & Yes & 6 & 1.2 & 53.2 & 36.3 & 4.4\\
Q & No & 39 & 1.8 & 46.9 & 16.9 & 19.2\\
Q & Yes & 6 & 0.5 & 52.7 & 25.1 & 12.8\\
J & No & 30 & 1.9 & 47.8 & 15.7 & 21.2\\
J & Yes & 6 & 0.7 & 50.7 & 17.5 & 14.8\\
T & No & 22 & 0.7 & 46.6 & 7.9 & 30.9\\
T & Yes & 6 & 1.6 & 46.7 & 8.6 & 17.6\\
9 & No & 15 & 4.9 & 44.1 & 5.1 & 28.6\\
9 & Yes & 6 & 7.5 & 46.2 & 9.5 & 15.6\\
8 & No & 9 & 5.1 & 52.1 & 16.9 & 13.1\\
8 & Yes & 6 & 17.7 & 52.0 & 27.1 & 3.7\\
7 & No & 4 & 11.4 & 50.4 & 12.9 & 17.0\\
7 & Yes & 6 & 27.7 & 52.2 & 30.7 & 3.6\\
6 & Yes & 6 & 32.4 & 51.5 & 31.2 & 3.2\\
\bottomrule\end{tabular*}\par \end{minipage}\par\medskip
A straight is possible when two private cards can complete five consecutive ranks, including the wheel. Each row averages rank triples, giving each of the four included suit layouts equal weight. Cells with fewer than three triples are omitted. The side ranks vary here, so this is a classification and not an isolated intervention on connectivity.\par
At each high rank from A through 7 the straight-possible group has a smaller 60+ share. The total betting rate often moves little or even rises. A caller who holds more exceptionally strong hands makes it harder to put stacks behind an ordinary overpair. Charging weaker pairs and draws cheaply may still be attractive.\par
The player who acts first matters especially below nine-high. On eight-high boards the blind’s lead is 17.7\% where a straight is possible and 5.1\% elsewhere. With six high, a three-rank flop cannot be more than four ranks wide. There is no disconnected control.\par
\take{Check whether somebody can already hold a straight before choosing the large size. A connected board may change the price more than the total amount of betting.}
\Needspace{12\baselineskip}\section{When the blind should lead}\label{sec:17}
\contextline{Unpaired nine-high and lower   /   All suits included}
\par\medskip\noindent\begin{minipage}{\linewidth}\captionof{table}{BB first bet on unpaired nine-high or lower flops (\%).}\label{data:lead}\small\setlength{\tabcolsep}{4pt}\renewcommand{\arraystretch}{1.22}\setlength{\parindent}{0pt}
\noindent
\begin{tabular*}{\linewidth}{@{\extracolsep{\fill}}lrrrr@{}}\toprule \textbf{Opener} & \textbf{Flops} & \textbf{All low} & \textbf{Straight possible} & \textbf{Spread out}\\\midrule 
UTG vs BB & 29 & 46.6 & 59.8 & 30.6\\
HJ vs BB & 29 & 44.8 & 59.3 & 27.2\\
CO vs BB & 29 & 26.2 & 37.1 & 13.0\\
BTN vs BB & 280 & 13.1 & 21.1 & 5.1\\
\bottomrule\end{tabular*}\par \end{minipage}\par\medskip
\par\medskip\noindent\begin{minipage}{\linewidth}\setlength{\parskip}{0pt}
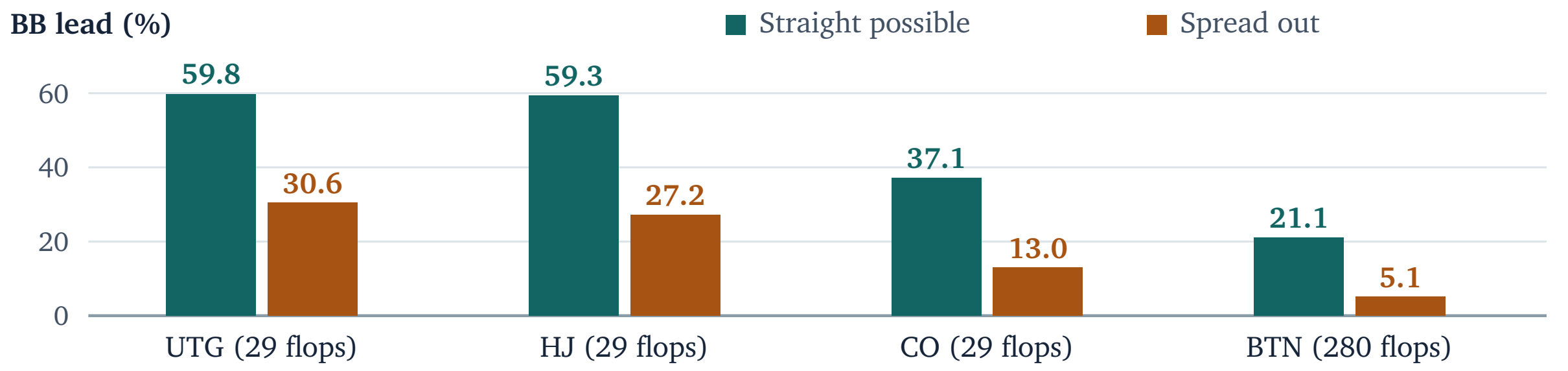
\captionof{figure}{Against every opener, BB leads more often on low flops where a straight is possible.}\label{plot:leads}\par\noindent\centering%
\end{minipage}\par\medskip
This table deliberately includes nine-high and monotone boards. It asks when the blind can take the first bet. The earlier family called 8 or lower asked how BTN plays \textbf{after a check}. Straight possible means that two hole cards can already complete a straight.\par
On 764, UTG brings many overcards, big pairs and relatively few low two-pair combinations. The blind holds straights, pairs with straight draws and numerous hands that benefit when overcards pay or fold. If most of the opener’s misses check back, waiting for a check-raise can give away exactly the free card the blind wants to sell.\par
On 952 the gap between the high cards and the low cards leaves fewer natural semi-bluffs. More overpairs can withstand a turn. The incentive to seize the first bet weakens.\par
Against BTN, the blind still has hands the opener lacks. But the opener now brings many more sets, two pairs and connected hands of its own. A lead exposes a wider slice of the blind’s range to a credible raise.\par
The non-button samples have only 29 relevant boards each. Compare those same boards across openers in the next test.\par
\take{A lead gains value when you have strong hands, vulnerable hands and an opponent likely to take a free card.}
\Needspace{13\baselineskip}\section{Does the opener matter on the same cards?}\label{sec:18}
\contextline{BB leads   /   BTN opens in A and UTG opens in B}
\par\medskip\noindent\begin{minipage}{\linewidth}\captionof{table}{BB lead against BTN A versus UTG B, common sample.}\label{data:lowlead}\small\setlength{\tabcolsep}{4pt}\renewcommand{\arraystretch}{1.22}\setlength{\parindent}{0pt}
\footnotesize\setlength{\tabcolsep}{2pt}\noindent\begin{tabular*}{\linewidth}{@{\extracolsep{\fill}}lrrrrrrrr@{}}\toprule \textbf{Comparison} & \textbf{N} & \textbf{A} & \textbf{B} & \textbf{B - A} & \textbf{P10} & \textbf{P90} & \textbf{Up} & \textbf{Down}\\\midrule 
All & 184 & 4.2 & 12.4 & 8.2 & -0.6 & 30.6 & 60 & 3\\
Paired & 32 & 4.1 & 11.7 & 7.6 & -0.7 & 30.8 & 11 & 1\\
High & 123 & 2.2 & 4.6 & 2.5 & -0.5 & 7.7 & 22 & 1\\
Low, straight & 16 & 20.2 & 58.7 & 38.5 & 19.2 & 69.2 & 14 & 1\\
Low, no straight & 13 & 3.7 & 30.6 & 26.8 & 17.8 & 35.0 & 13 & 0\\
\bottomrule\end{tabular*}\par \end{minipage}\par\medskip
On the 29 unpaired boards of nine high or lower, 27 show a rise larger than five points against the early open. This includes all 13 on which no straight is possible. On the 123 unpaired higher boards only 22 do. Height and the opponent’s opening range contain information beyond the presence of a made straight.\par
If the opener holds many hands that would welcome a free card, a vulnerable pair can gain by leading. The strong hands that can stand a raise give it company. Against BTN, more hands can hit the low cards, and there can also be more to gain by checking and letting BTN bet. This comparison changes both preflop ranges.\par
\take{Study leads first against an early open on low cards. Add the connected cases, then check whether the same plan survives against the button.}
\chapter{Choosing the hand}\label{ch:III}
A bet can make money and still be a mistake. We first compare the hands that benefit from betting, then turn the table around to identify the hands that fund a bet. The paired comparisons use hand classes on eligible boards. Appendix~\ref{ch:B} places selected combinations back into the hand classes from which they were drawn.
\Needspace{15\baselineskip}\section{When is top set the slow play?}\label{sec:19}
\contextline{1,144 matched flops   /   Unpaired rainbow or two-tone, BTN against BB}
\par\medskip\noindent\begin{minipage}{\linewidth}\captionof{table}{BTN on unpaired flops. Top set A versus bottom set B, bet frequency.}\label{data:sets}\small\setlength{\tabcolsep}{4pt}\renewcommand{\arraystretch}{1.22}\setlength{\parindent}{0pt}
\footnotesize\setlength{\tabcolsep}{2pt}\noindent\begin{tabular*}{\linewidth}{@{\extracolsep{\fill}}lrrrrrrrr@{}}\toprule \textbf{Comparison} & \textbf{N} & \textbf{A} & \textbf{B} & \textbf{B - A} & \textbf{P10} & \textbf{P90} & \textbf{Up} & \textbf{Down}\\\midrule 
All & 1144 & 75.8 & 95.4 & 19.6 & -1.8 & 43.1 & 940 & 89\\
Ace & 264 & 55.1 & 97.9 & 42.8 & 15.8 & 77.6 & 263 & 0\\
No ace & 880 & 82.0 & 94.6 & 12.6 & -5.2 & 26.9 & 677 & 89\\
Made straight & 256 & 78.0 & 81.8 & 3.8 & -15.4 & 26.9 & 108 & 88\\
Rainbow & 286 & 77.7 & 95.7 & 18.0 & -2.5 & 36.2 & 234 & 22\\
Two-tone & 858 & 75.1 & 95.2 & 20.1 & -1.6 & 44.6 & 706 & 67\\
B75 or more & 1144 & 23.2 & 55.7 & 32.4 & 0.3 & 77.8 & 844 & 9\\
\bottomrule\end{tabular*}\par \end{minipage}\par\medskip
The difference is most useful when the highest card is an ace. On 263 of 264 such boards bottom set bets more often than top set by over five points. Holding two of the three remaining aces cuts sharply into the blind’s supply of top pair. With bottom set all three are still available. The customer on the other side of the table is a better guide here than the absolute strength of the bettor.\par
Now split by whether two hole cards can make a straight. Across all 256 straight-possible cases, including ace-high cases, the gap shrinks to 3.8 points. In 88 cases top set actually bets more by over five points. Strong draws, made straights and the ability to make a higher full house all change the comparison. A protection story alone would also miss the 108 substantial moves in the original direction.\par
The last row counts bets at least as large as the menu’s three-quarter-pot option, including shoves. Top set takes that price 23.2\% of the time, bottom set 55.7\%. The unrounded gap is 32.4 points, compared with 19.6 for any bet. On 844 boards bottom set takes the large option over five points more often, with nine reversals. A blocked top pair matters most when only a narrow part of the opponent’s range can pay. The other rows count any bet. The suit layouts of one rank triple are related, and the subgroup rows overlap. These are exhaustive descriptive counts under the stated filter.\par
\take{With top set, start by counting remaining top pairs. On boards that already make a straight, discard the automatic slow play and inspect both sets.}
\Needspace{15\baselineskip}\section{The pair that cannot afford to wait}\label{sec:20}
\contextline{Holding the board fixed   /   Each comparison requires both hand groups to be present}
\par\medskip\noindent\begin{minipage}{\linewidth}\captionof{table}{BTN frequency by paired hand classes on the same flop.}\label{data:pairs}\small\setlength{\tabcolsep}{4pt}\renewcommand{\arraystretch}{1.22}\setlength{\parindent}{0pt}
\footnotesize\setlength{\tabcolsep}{2pt}\noindent\begin{tabular*}{\linewidth}{@{\extracolsep{\fill}}lrrrrrrrr@{}}\toprule \textbf{Comparison} & \textbf{N} & \textbf{A} & \textbf{B} & \textbf{B - A} & \textbf{P10} & \textbf{P90} & \textbf{Up} & \textbf{Down}\\\midrule 
Top pair & 1128 & 31.6 & 72.6 & 41.0 & 13.7 & 66.0 & 1048 & 61\\
TP high & 808 & 26.4 & 72.1 & 45.7 & 23.6 & 70.1 & 803 & 2\\
TP low & 320 & 44.7 & 73.8 & 29.1 & -15.4 & 62.5 & 245 & 59\\
AA to next & 660 & 55.5 & 92.5 & 36.9 & 14.8 & 64.3 & 652 & 0\\
AA to next / 60+ & 660 & 25.7 & 48.0 & 22.3 & 2.8 & 48.4 & 555 & 0\\
Under to middle & 336 & 4.4 & 35.4 & 31.0 & 14.4 & 52.8 & 336 & 0\\
Unpaired o to s & 286 & 55.8 & 50.4 & -5.4 & -17.1 & 8.1 & 36 & 176\\
\bottomrule\end{tabular*}\par \end{minipage}\par\medskip
\textbf{Overpairs.} On a Q-high or lower flop compare aces with the smallest overpair. On an eight-high flop that means nines. Across 660 suit classes covering 165 rank triples the smaller overpair bets 92.5\% against 55.5\% for aces. It bets over five points more on 652 boards and over five points less on none. A free turn can make the blind a better pair and can scare away hands that would have paid immediately. Aces are vulnerable to the second problem, but much less to the first.\par
\textbf{Top pair.} A uses the bottom four possible off-board kicker ranks. B uses the top two. Across 282 eligible rank triples, the strong group bets 72.6\% against 31.6\% for the weak group. High here means J-high or above. On those flops only two of 808 boards give the weaker group a betting advantage over five points. On ten-high and below the count is 59 of 320. The low kicker can interact with more straight draws, and strong kickers can themselves benefit from a check. The rank groups do not control draw strength.\par
\textbf{Pocket pairs.} Under to middle compares a pocket pair below every public card with one between the highest and middle ranks. Moving above second pair adds weaker made hands that can continue. It also leaves more useful turns if called. The difference exceeds five points on every eligible board.\par
\textbf{Unpaired hands.} On rainbow flops compare suited and offsuit versions of the same two ranks that miss the board and make no straight. Average the pairs of hand classes equally within a board. On 176 of 286 ranks the offsuit hands bet over five points more often. Their mean bet rate is 55.8\%, against 50.4\% suited. Extra backdoor equity can be realised after a check too. The 36 sizeable reversals make this a weak standalone rule.\par
\topic{Does a change of suits overturn the read?}
\par\medskip\noindent\begin{minipage}{\linewidth}\captionof{table}{Rank triples by number of layouts with an advantage over five points.}\label{data:suitvotes}\small\setlength{\tabcolsep}{4pt}\renewcommand{\arraystretch}{1.22}\setlength{\parindent}{0pt}
\noindent\begin{tabular*}{\linewidth}{@{\extracolsep{\fill}}lrrrrrrr@{}}\toprule \textbf{Favoured hand} & \textbf{Triples} & \textbf{0 of 4} & \textbf{1 of 4} & \textbf{2 of 4} & \textbf{3 of 4} & \textbf{4 of 4} & \textbf{Both ways}\\\midrule 
Bottom set & 286 & 38 & 9 & 8 & 9 & 222 & 4\\
On ace-high & 66 & 0 & 0 & 0 & 1 & 65 & 0\\
Straight possible & 64 & 31 & 5 & 4 & 1 & 23 & 4\\
Set, B75+ & 286 & 54 & 10 & 17 & 20 & 185 & 1\\
Low overpair & 165 & 0 & 0 & 1 & 6 & 158 & 0\\
High kicker & 282 & 12 & 5 & 2 & 13 & 250 & 15\\
J-high or higher & 202 & 0 & 1 & 0 & 2 & 199 & 2\\
T-high or lower & 80 & 12 & 4 & 2 & 11 & 51 & 13\\
\bottomrule\end{tabular*}\par \end{minipage}\par\medskip
Count the rainbow flop and each of the three two-tone layouts once. The first three rows compare bottom set with top set for any bet. The fourth counts only B75 or larger. The other rows compare the lowest overpair with aces and the strongest kickers with the weakest. The five count columns partition the rank triples. “Both ways” counts a subset where one layout favours each hand by over five points. The zero column includes cases where the gap stayed small on every layout.\par
\par\medskip\noindent\begin{minipage}{\linewidth}\setlength{\parskip}{0pt}
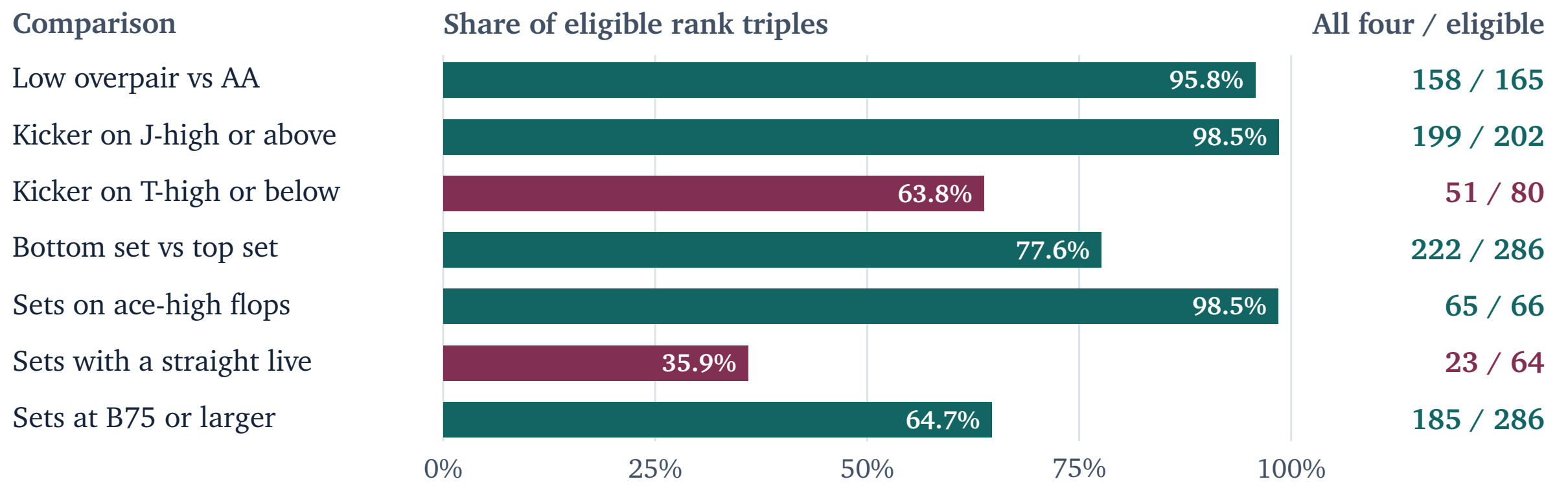
\captionof{figure}{How often does a five-point advantage survive all four suit layouts?}\label{plot:allfour}\par\noindent\centering
\end{minipage}\par\medskip
The low overpair clears the margin in all four layouts on 158 of 165 triples. Bottom set does so on 222 of 286, including 65 of 66 ace-high triples but only 23 of 64 triples that allow a straight. The ace-high and straight groups overlap. For large bets alone, the four-layout count falls to 185. A wide average gap and a rule that survives every suit layout measure different things.\par
Kicker strength travels particularly well on high boards. It clears the margin in all layouts on 199 of 202 J-high or higher triples. On lower boards that falls to 51 of 80, with 13 triples swinging both ways. On those textures, inspect which kicker adds a draw before deciding which top pair should check.\par
\take{Before checking a vulnerable pair, name the hands that can outdraw it for free and the worse pairs that can still call now.}
\Needspace{18\baselineskip}\section{The blind’s first defence}\label{sec:21}
\contextline{All BTN vs BB flops   /   The price and the range behind it}
\par\medskip\noindent\begin{minipage}{\linewidth}\captionof{table}{BB vs BTN, weighted by check and size frequency (\%).}\label{data:defence}\small\setlength{\tabcolsep}{4pt}\renewcommand{\arraystretch}{1.22}\setlength{\parindent}{0pt}
\noindent
\begin{tabular*}{\linewidth}{@{\extracolsep{\fill}}lrrrr@{}}\toprule \textbf{Family} & \textbf{Fold 33} & \textbf{Raise 33} & \textbf{Fold 75} & \textbf{Raise 75}\\\midrule 
Paired & 34.0 & 16.9 & 48.8 & 10.8\\
Mono & 33.7 & 6.4 & 52.5 & 0.3\\
A low & 34.5 & 10.5 & 51.8 & 5.8\\
K low & 31.9 & 14.1 & 49.9 & 8.3\\
Q or J & 29.9 & 15.3 & 48.1 & 9.0\\
T or 9 & 29.5 & 17.2 & 47.6 & 11.0\\
8 or lower & 31.9 & 20.0 & 48.2 & 13.1\\
Two high & 33.3 & 13.0 & 50.1 & 7.5\\
A + high & 34.1 & 11.9 & 51.3 & 7.4\\
Three high & 36.0 & 12.5 & 52.3 & 6.3\\
\bottomrule\end{tabular*}\par \end{minipage}\par\medskip
\par\medskip\noindent\begin{minipage}{\linewidth}\setlength{\parskip}{0pt}
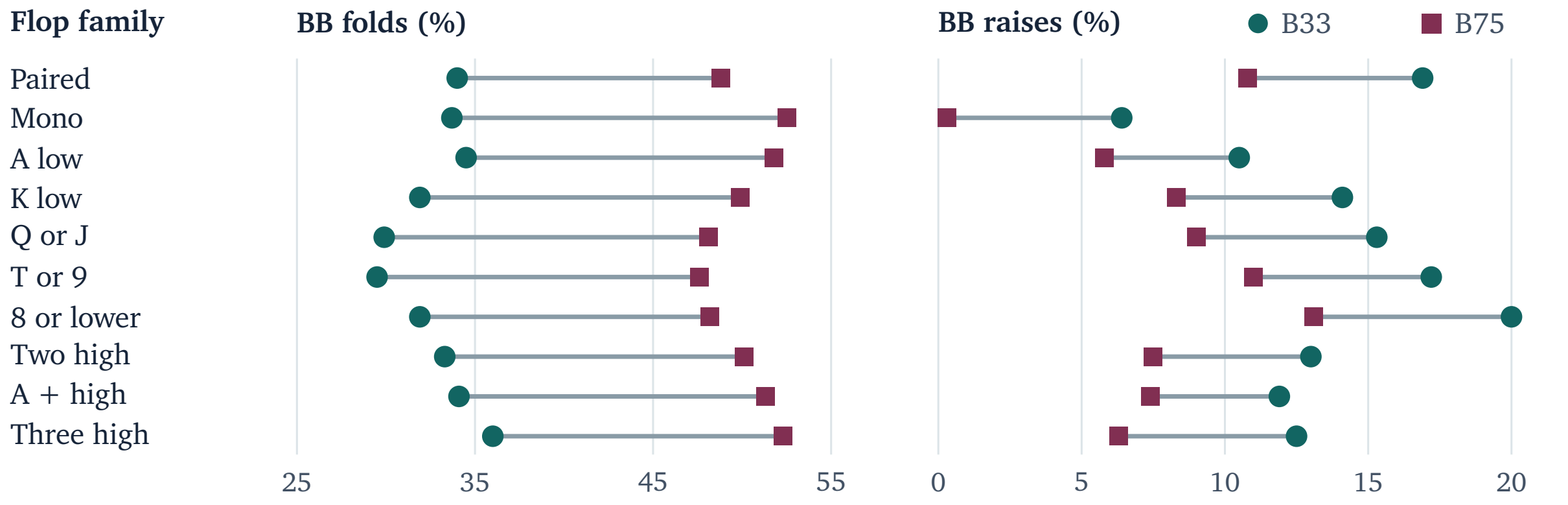
\captionof{figure}{Across all ten flop families, BB folds more and raises less against B75 than against B33.}\label{plot:defence}\par\noindent\centering%
\end{minipage}\par\medskip
The fold columns move less across families than the raise columns. Facing B33 on low boards, BB can raise through made straights, strong pairs and hands with useful redraws. On monotone boards, small flushes and single-suit hands have strong reasons to call.\par
A B75 response on a board where BTN hardly uses B75 may be unstable. The table weights each board by how often BB checks and BTN uses that particular price. This keeps a nearly abandoned size from having the same influence as the main bet.\par
\topic{Why the simple defence formula falls short}
A third-pot pure bluff with zero alternative value breaks even before rake at 25\% folds. A flop bluff can improve, or check and still win. Calling earns only a portion of raw equity if another bet can force a fold later. Rake also changes the net prize.\par
A player trying to hit a preassigned fold quota can find calls that lose money on the next street. Price is the first screen. Position, improving cards and future pressure complete the decision.\par
\take{Start by defending the hands with useful turns. Decide how much to raise separately from how much to continue.}
\Needspace{15\baselineskip}\section{Who leaves when the price rises?}\label{sec:22}
\contextline{762 matched flops   /   Each of B33 and B75 used by at least 2\% of BTN}
\par\medskip\noindent\begin{minipage}{\linewidth}\captionof{table}{BB fold frequency facing B33 (A) or B75 (B) on the same boards.}\label{data:pricefold}\small\setlength{\tabcolsep}{4pt}\renewcommand{\arraystretch}{1.22}\setlength{\parindent}{0pt}
\footnotesize\setlength{\tabcolsep}{2pt}\noindent\begin{tabular*}{\linewidth}{@{\extracolsep{\fill}}lrrrrrrrr@{}}\toprule \textbf{Comparison} & \textbf{N} & \textbf{A} & \textbf{B} & \textbf{B - A} & \textbf{P10} & \textbf{P90} & \textbf{Up} & \textbf{Down}\\\midrule 
Total fold & 762 & 31.1 & 49.1 & 18.0 & 17.0 & 19.0 & 762 & 0\\
Top pair fold & 762 & 0.0 & 1.0 & 1.0 & 0.0 & 2.2 & 61 & 0\\
Middle pair fold & 762 & 0.0 & 9.3 & 9.3 & 0.0 & 31.9 & 325 & 0\\
Bottom pair fold & 762 & 1.2 & 18.9 & 17.6 & 0.0 & 45.6 & 414 & 0\\
Overcards fold & 379 & 20.9 & 47.9 & 27.1 & 0.0 & 41.8 & 334 & 0\\
Underpair fold & 591 & 37.2 & 95.7 & 58.5 & 14.9 & 97.6 & 564 & 0\\
Miss fold & 761 & 51.9 & 68.0 & 16.0 & 9.3 & 23.0 & 738 & 0\\
\bottomrule\end{tabular*}\par \end{minipage}\par\medskip
Imagine setting the price with an overpair. Against a small bet, underpairs still defend a large fraction. Against B75, the same group folds 95.7\% on average. Top pair barely moves. Middle pair is much less dependable than the mean alone suggests. At the upper tenth of the board differences, raising the price adds roughly 32 points of folds from middle pair.\par
This changes the meaning of betting for protection. Folding out an underpair that was drawing to two clean outs may sacrifice an easy call. Folding out two live overcards can remove a much larger share of the pot. On 334 of the 379 boards with two-overcard hands, folds from that group rise by more than five points.\par
The pair rows match exactly one board rank, excluding pocket pairs. Overcards are two different ranks above the flop. Misses use two distinct ranks missing the board, at least one below its highest card, and exclude made straights. Draws remain. The available BTN range changes with the size, so this measures the response to two actual branches of the solution.\par
\take{Ask which folds improve the result. Pricing out two live cards and pricing out a near-dead pair can have opposite value to the bettor.}
\Needspace{15\baselineskip}\section{Fewer raises overall can hide more raises with a pair}\label{sec:23}
\contextline{Same boards and price filter   /   Raises as a share of each starting group}
\par\medskip\noindent\begin{minipage}{\linewidth}\captionof{table}{BB raise frequency facing B33 (A) or B75 (B) on the same boards.}\label{data:priceraise}\small\setlength{\tabcolsep}{4pt}\renewcommand{\arraystretch}{1.22}\setlength{\parindent}{0pt}
\footnotesize\setlength{\tabcolsep}{2pt}\noindent\begin{tabular*}{\linewidth}{@{\extracolsep{\fill}}lrrrrrrrr@{}}\toprule \textbf{Comparison} & \textbf{N} & \textbf{A} & \textbf{B} & \textbf{B - A} & \textbf{P10} & \textbf{P90} & \textbf{Up} & \textbf{Down}\\\midrule 
Total raise & 762 & 15.0 & 9.1 & -5.9 & -7.4 & -4.6 & 0 & 628\\
Top pair raise & 762 & 16.4 & 10.1 & -6.4 & -12.1 & -1.9 & 0 & 476\\
Middle pair raise & 762 & 10.0 & 11.0 & 0.9 & -3.1 & 5.7 & 106 & 48\\
Bottom pair raise & 762 & 15.5 & 13.8 & -1.7 & -10.8 & 7.2 & 127 & 242\\
Overcards raise & 379 & 17.3 & 8.8 & -8.5 & -13.5 & -5.5 & 0 & 353\\
Underpair raise & 591 & 1.9 & 0.3 & -1.6 & -5.0 & 0.0 & 6 & 59\\
Miss raise & 761 & 16.8 & 9.0 & -7.8 & -9.1 & -5.6 & 0 & 715\\
\bottomrule\end{tabular*}\par \end{minipage}\par\medskip
When BTN uses B75, BB raises less often overall on almost every board by the five-point test. But compare middle pair with two overcards. The former raises slightly more in the mean and increases substantially on 106 boards. The latter raises less by over five points on 353 of 379. An across-the-board reduction in raising would move some of the wrong hands.\par
An overcard bluff needs folds and useful turns. Against a stronger betting range it risks more chips to move fewer better hands. A pair with redraws can still get called by worse draws or deny equity to hands with two ways to overtake it. Which explanation fits a particular combination depends on suits and on the range that calls the raise.\par
\take{Reduce the weakest bluff-raises first when reviewing a larger price. Check vulnerable pairs with redraws separately, especially before treating them as routine calls.}
\chapter{Playing the next card}\label{ch:IV}
Two mechanisms change a range between streets. The players select hands by taking actions, and a new public card rules out combinations that contain it. Table~\ref{data:retain} compares the ranks carried into the next decision. Figures~\ref{data:turn33}, \ref{data:turn75} and~\ref{data:turnXX} then compare three histories.
\Needspace{14\baselineskip}\section{Read the call before reading the turn}\label{sec:24}
\contextline{BTN against BB   /   762 flops with both prices active}
\par\medskip\noindent\begin{minipage}{\linewidth}\captionof{table}{Rank in the BTN betting range A and BB calling range B, before the turn.}\label{data:retain}\small\setlength{\tabcolsep}{4pt}\renewcommand{\arraystretch}{1.22}\setlength{\parindent}{0pt}
\footnotesize\setlength{\tabcolsep}{2pt}\noindent\begin{tabular*}{\linewidth}{@{\extracolsep{\fill}}lrrrrrrrr@{}}\toprule \textbf{Comparison} & \textbf{N} & \textbf{A} & \textbf{B} & \textbf{B - A} & \textbf{P10} & \textbf{P90} & \textbf{Up} & \textbf{Down}\\\midrule 
Top b1.8 & 762 & 19.7 & 22.4 & 2.7 & -0.8 & 5.6 & 145 & 0\\
Mid b1.8 & 762 & 12.9 & 18.0 & 5.1 & 2.0 & 8.7 & 322 & 0\\
Low b1.8 & 762 & 5.2 & 9.9 & 4.7 & 1.7 & 8.4 & 272 & 0\\
Top b4.1 & 762 & 19.5 & 31.2 & 11.7 & 5.1 & 17.5 & 690 & 0\\
Mid b4.1 & 762 & 9.3 & 21.3 & 12.0 & 5.1 & 19.3 & 687 & 0\\
Low b4.1 & 762 & 5.4 & 10.6 & 5.3 & 1.9 & 9.6 & 347 & 0\\
\bottomrule\end{tabular*}\par \end{minipage}\par\medskip
Take the middle card and ask which player reaches the turn with it. After B33, 12.9\% of the betting range and 18.0\% of the calling range hold that rank. After B75 the split is 9.3\% against 21.3\%. The price changes both lists. Some BTN middle pairs prefer to check or bet less, while many BB hands without a pair now fold.\par
A larger call also concentrates \textbf{top} pairs. After B75 the caller holds the top rank about 31\% of the time. It would be a mistake to infer a unique advantage on middle-pair turns from the middle row alone. A hand holding the rank might have two pair, a set or just a pair. It may make trips only to lose to better trips.\par
Each entry uses the weighted share containing the specified rank before the next card is removed. A hand can contribute to two rows. The two ranges have separate denominators. The subsequent panel measures how much of this asymmetry actually turns into a bet.\par
\take{Name the pair the caller kept and the bettor omitted. Then ask whether the next card promotes that pair past the hands still willing to pay.}
\Needspace{13\baselineskip}\section{Which change produces the lead?}\label{sec:25}
\contextline{120 new starting rank triples   /   BB acts first, BTN opened to 2.5 bb}
\par\medskip\noindent\begin{minipage}{\linewidth}\captionof{table}{BB first bet on matched deals. A to B, equally weighted across rank triples.}\label{data:stress}\small\setlength{\tabcolsep}{4pt}\renewcommand{\arraystretch}{1.22}\setlength{\parindent}{0pt}
\footnotesize\setlength{\tabcolsep}{2pt}\noindent\begin{tabular*}{\linewidth}{@{\extracolsep{\fill}}lrrrrrrrr@{}}\toprule \textbf{Comparison} & \textbf{N} & \textbf{A} & \textbf{B} & \textbf{B - A} & \textbf{P10} & \textbf{P90} & \textbf{Up} & \textbf{Down}\\\midrule 
Top to mid & 120 & 5.8 & 4.7 & -1.1 & -9.9 & 7.9 & 22 & 23\\
Low to mid & 120 & 4.1 & 4.7 & 0.6 & -7.8 & 7.2 & 22 & 16\\
B33 to B75 & 120 & 4.7 & 33.1 & 28.4 & -0.4 & 66.8 & 93 & 1\\
B33 to XX & 120 & 4.7 & 27.7 & 23.0 & 10.9 & 35.6 & 117 & 0\\
Paid to skipped & 120 & 6.7 & 44.9 & 38.2 & 23.1 & 53.6 & 116 & 2\\
\bottomrule\end{tabular*}\par \end{minipage}\par\medskip
Hold the flop fixed. The first two rows compare two ranks pairing on the turn after B33 and a call. The next two hold the middle-pair turn fixed and change the flop action. In each case the turn suit is absent from the flop. The last row changes the turn history on the same five-card board and is discussed in Chapter V.\par
A probe after two checks and a lead after calling a bet are strategically different even if the cards match. In the former spot the button passed on the chance to charge draws or collect a street of thin value. In the latter it invested chips and can still protect its betting range with strong hands.\par
Moving the pairing card from high to middle gives 22 substantial increases against 23 declines. Changing the earlier price on the same middle-pair card produces 93 increases against one decline. The familiar instruction to lead when the middle card pairs misses the earlier decision that separates these outcomes.\par
\par\medskip\noindent\begin{minipage}{\linewidth}\captionof{table}{Same 120 middle-pair turns. Last three columns compare each path with B33 called.}\label{data:turnhistory}\small\setlength{\tabcolsep}{4pt}\renewcommand{\arraystretch}{1.22}\setlength{\parindent}{0pt}
\noindent
\begin{tabular*}{\linewidth}{@{\extracolsep{\fill}}lrrrrrr@{}}\toprule \textbf{Flop} & \textbf{Mean} & \textbf{Median} & \textbf{20\%+} & \textbf{Median change} & \textbf{Up} & \textbf{Down}\\\midrule 
B33, call & 4.7 & 2.1 & 3 & – & – & –\\
B75, call & 33.1 & 29.5 & 70 & 22.8 & 93 & 1\\
Check through & 27.7 & 27.9 & 98 & 21.8 & 117 & 0\\
\bottomrule\end{tabular*}\par \end{minipage}\par\medskip
The mean lead after calling B75 is 33.1\%, compared with 4.7\% after B33. The median increase is 22.8 points across the paired differences. When the flop checks through, BB probes 27.7\% on average. Relative to calling B33, the probe gains over five points on 117 turns and loses that much on none.\par
\par\medskip\noindent\begin{minipage}{\linewidth}\setlength{\parskip}{0pt}
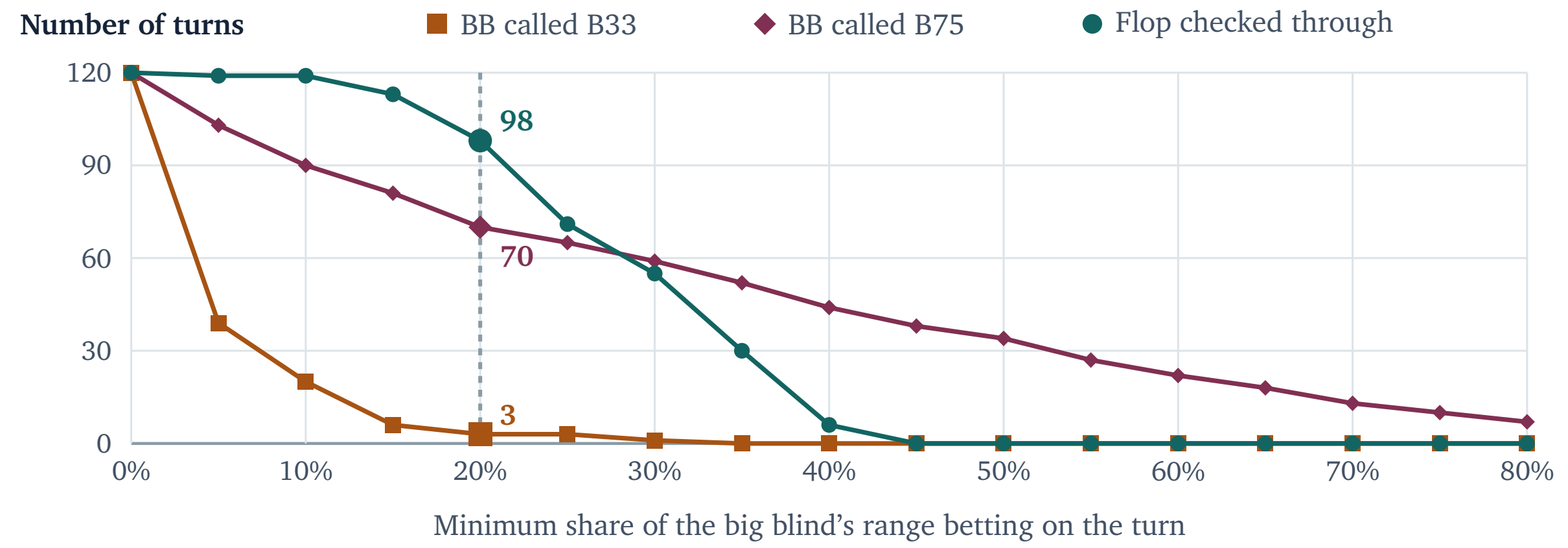
\captionof{figure}{How many of the same 120 turns clear each minimum betting frequency?}\label{plot:threshold}\par\noindent\centering%
\end{minipage}\par\medskip
For study, ask a second question. How often does the range bet at least one time in five? A probe clears that mark on 98 turns, compared with 70 after the large call and just three after the small call. The check-back produces more frequent probes at this threshold. The large call has a higher mean because it produces more very high lead rates. After a check-back, more hands can bet for thin value. After a large call, look for particular ranks that concentrate trips in the caller’s range.\par
\take{Before acting on a paired turn, recover the previous price. The label “middle card paired” discards the strongest information in this comparison.}
\Needspace{16\baselineskip}\section{A predictor you can build from the flop}\label{sec:26}
\contextline{The middle card repeats   /   A turn suit absent from the flop and the same preflop ranges}
\par\medskip\noindent\begin{minipage}{\linewidth}\captionof{table}{Middle rank pairs. BB lead after calling flop B33 (A) or B75 (B).}\label{data:promotion}\small\setlength{\tabcolsep}{4pt}\renewcommand{\arraystretch}{1.22}\setlength{\parindent}{0pt}
\footnotesize\setlength{\tabcolsep}{2pt}\noindent
\begin{tabular*}{\linewidth}{@{\extracolsep{\fill}}lrrrrrrrr@{}}\toprule \textbf{Comparison} & \textbf{N} & \textbf{A} & \textbf{B} & \textbf{B - A} & \textbf{P10} & \textbf{P90} & \textbf{Up} & \textbf{Down}\\\midrule 
All & 120 & 4.7 & 33.1 & 28.4 & -0.4 & 66.8 & 93 & 1\\
Rainbow & 31 & 5.2 & 37.3 & 32.1 & 0.1 & 71.6 & 23 & 0\\
Two-tone & 89 & 4.6 & 31.7 & 27.1 & -0.4 & 60.0 & 70 & 1\\
Straight & 21 & 7.6 & 18.6 & 11.0 & -1.7 & 22.7 & 14 & 1\\
No straight & 99 & 4.1 & 36.2 & 32.1 & 0.2 & 67.8 & 79 & 0\\
Gap < 10 & 43 & 2.9 & 9.6 & 6.7 & -1.7 & 17.2 & 20 & 0\\
Gap 10 to 15 & 36 & 5.0 & 34.4 & 29.4 & 6.6 & 60.3 & 33 & 1\\
Gap 15+ & 41 & 6.5 & 56.7 & 50.3 & 20.5 & 75.7 & 40 & 0\\
\bottomrule\end{tabular*}\par \end{minipage}\par\medskip
\par\medskip\noindent\begin{minipage}{\linewidth}\setlength{\parskip}{0pt}
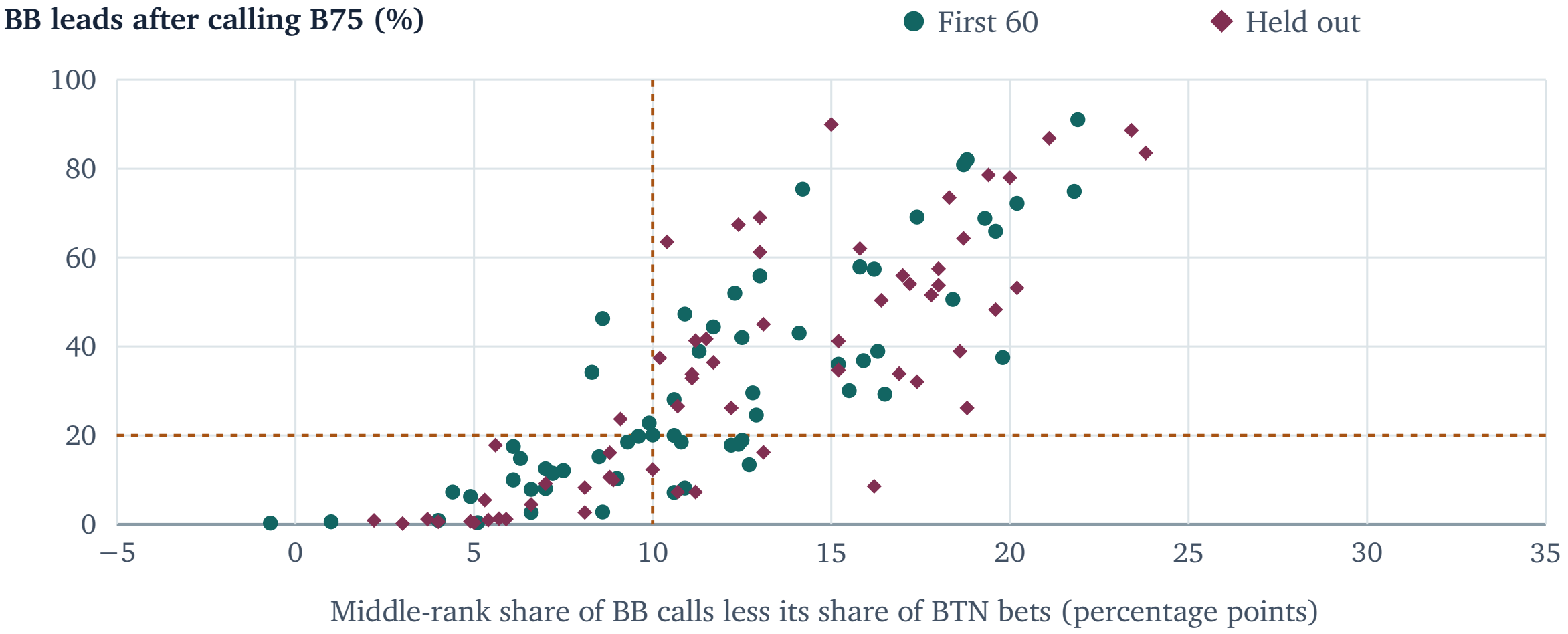
\captionof{figure}{Does the caller hold the middle rank more often? One dot per starting rank triple.}\label{plot:promote}\par\noindent\centering%
\end{minipage}\par\medskip
Gap is the share of BB’s B75 calls containing the middle rank less the share of BTN’s B75 bets containing it. It is measured in percentage points before the turn. The table asks whether large gaps on the flop identify the turns where the blind is willing to lead. The three gap bands are disjoint. The texture splits overlap those bands.\par
For the 43 boards with gaps below ten points, BB leads just 9.6\% after B75. Above or at 15 points the mean is 56.7\%. On 40 of those 41 boards, moving from the smaller price to the larger one adds over five points. A different texture test is less decisive. Where a straight is already possible, the gain averages 11 points. Elsewhere it is 32.1.\par
The clearest reversal is T\spade{} 9\heart{} 8\heart{} with the 9\club{} turn. The lead falls from 28.5\% to 13.4\% despite a 12.7-point gap. Even before the turn both ranges can contain straights. Counting nines does not count full houses or the strong hands that can continue versus trips. This exception is a reason to inspect the top of each range before acting.\par
A playable approximation is to look for a middle pair that can pay a large bet without raising, while the aggressor has a good reason to check that same pair behind. Start by discounting boards where many calls can be strong draws or straights. If the new card completes a flush, this particular experiment no longer matches.\par
\take{Calculate the gap in study. At the table, reconstruct it with the natural calls and the checks. A large gap is a reason to inspect the lead, not a command to bet every trip.}
\Needspace{13\baselineskip}\section{Can the rule find a large lead on new boards?}\label{sec:27}
\contextline{Second half of the matched sample   /   60 unseen rank triples}
\par\medskip\noindent\begin{minipage}{\linewidth}\captionof{table}{Predicting a BB betting frequency of at least 20\% on the final 60 deals.}\label{data:test60}\small\setlength{\tabcolsep}{4pt}\renewcommand{\arraystretch}{1.22}\setlength{\parindent}{0pt}
\noindent\begin{tabular*}{\linewidth}{@{\extracolsep{\fill}}lrrrrrrr@{}}\toprule \textbf{Rule} & \textbf{N} & \textbf{Hit} & \textbf{False +} & \textbf{Miss} & \textbf{True -} & \textbf{Correct} & \textbf{Majority}\\\midrule 
B75 mid, gap 15+ & 60 & 23 & 1 & 14 & 22 & 75.0 & 61.7\\
B75 mid, gap 10+ & 60 & 36 & 4 & 1 & 19 & 91.7 & 61.7\\
B75, no straight & 60 & 32 & 20 & 5 & 3 & 58.3 & 61.7\\
River, turn XX & 60 & 60 & 0 & 0 & 0 & 100.0 & 100.0\\
River, turn paid & 60 & 0 & 0 & 6 & 54 & 90.0 & 90.0\\
\bottomrule\end{tabular*}\par \end{minipage}\par\medskip
The target is a \textbf{range} betting at least 20\% of the time. A hit flags a board above that threshold, a false positive flags a board below it, and a miss overlooks a board above it. True negatives reject boards below it. Majority is the accuracy of always predicting the more common outcome, even granting that shortcut knowledge of the test mix.\par
The first two screens use the middle-rank gap after B75. The third flags any flop without a made straight available. The last two use only whether BTN checked back the turn or BB called a second barrel. All thresholds were fixed before inspecting outcomes for these 60 deals. The results are a small internal transfer test. A lead frequency of 19.9\% is effectively indistinguishable from 20.1\%.\par
The ten-point screen gets 55 of 60 boards right. It catches 36 of 37 frequent leads and correctly rejects 19 of 23 others. The four false alarms and one miss are board classifications, with no estimate of the EV cost of playing a particular holding. Raising the threshold to 15 leaves one false alarm but misses 14 opportunities. Screening only for a flop without a possible straight is worse than predicting a large lead every time. A texture label cannot substitute for reconstructing the ranges.\par
The two river screens are constant predictions within each history. Matching their own majority benchmark is automatic when they pick that majority. They test how common a lead is in each line. They do not discriminate among boards in the same line.\par
\take{Check the false alarms and missed leads before choosing a study shortcut. Accuracy alone rewards a player who predicts the common action every time.}
\Needspace{9\baselineskip}\section{A shortcut you can use without counting combinations}\label{sec:28}
\contextline{After a flop B75 and call   /   The turn repeats the middle rank in a new suit}
Look at the space on either side of the middle card. On Q T 4 the ten sits two ranks below the queen and six above the four. On Q 6 4 the six sits six below the queen and two above the four. Both are queen-high boards. Try the lead first when the repeated rank was nearer the top. Treat equal spacing as an open question. Count an ace as high throughout this test.\par
\par\medskip\noindent\begin{minipage}{\linewidth}\captionof{table}{After B75. Rank spacing, range difference and turn betting.}\label{data:visible}\small\setlength{\tabcolsep}{4pt}\renewcommand{\arraystretch}{1.22}\setlength{\parindent}{0pt}
\noindent\begin{tabular*}{\linewidth}{@{\extracolsep{\fill}}lrrrrrr@{}}\toprule \textbf{Sample} & \textbf{Middle} & \textbf{N} & \textbf{Gap} & \textbf{Gap 10+} & \textbf{Lead} & \textbf{Lead 20+}\\\midrule 
Initial & Near top & 52 & 16.0 & 50 & 51.0 & 47\\
Initial & Equal & 13 & 12.0 & 10 & 31.9 & 9\\
Initial & Near bottom & 55 & 8.4 & 17 & 16.4 & 14\\
Separate & Near top & 49 & 14.9 & 42 & – & –\\
Separate & Equal & 16 & 11.3 & 9 & – & –\\
Separate & Near bottom & 37 & 7.6 & 9 & – & –\\
\bottomrule\end{tabular*}\par \end{minipage}\par\medskip
\textbf{Initial sample.} When the middle card was nearer the top, the blind led 51.0\% on average and reached at least 20\% on 47 of 52 boards. Near the bottom, the corresponding numbers were 16.4\% and 14 of 55. Closer spacing at the top is one way to recognise a second pair that could pay a large bet, especially when the opener can use a check to protect the same pair. A low second pair may have less reason to call and more reason to raise or fold. The table measures the net selection, without claiming any single cause.\par
\textbf{Separate check.} The 55 of 60 result belongs solely to the range-gap test. The spacing rule emerged after inspecting the 120 deals. Its turn rates are descriptive. On 102 different rank triples we can check the proposed mechanism using only the stored flop strategies. The middle-rank gap reaches ten points on 42 of 49 top-near flops and nine of 37 bottom-near flops. This is evidence about which hands reach the turn. The missing lead columns have no new turn observations. They must not be filled with the averages from the first group.\par
\topic{Where to stop}
Both groups require B33 and B75 to be active on the flop. Do not carry the shortcut to a flop that almost always checks or bets small, to a turn completing a flush, or to a different opener without testing it. Even inside the study group five of the 52 top-near boards failed to reach 20\%. The position of the rank helps choose a branch to review. It does not choose a holding or a size.\par
\take{After a large flop call, ask whether the second pair sat closer to the top or the bottom. If the answer is close, reconstruct the range instead of forcing a prediction.}
\Needspace{22\baselineskip}\section{Who kept the initiative across other games?}\label{sec:29}
\contextline{338 turn decisions from a separate set of 500 simulated deals}
\par\medskip\noindent\begin{minipage}{\linewidth}\captionof{table}{Benchmark deals reaching the turn. OOP first bet by preceding street.}\label{data:path1}\small\setlength{\tabcolsep}{4pt}\renewcommand{\arraystretch}{1.22}\setlength{\parindent}{0pt}
\footnotesize\setlength{\tabcolsep}{2pt}\noindent\begin{tabular*}{\linewidth}{@{\extracolsep{\fill}}lrrrrrrrr@{}}\toprule \textbf{Pot} & \textbf{Last} & \textbf{N} & \textbf{Flops} & \textbf{Ranks} & \textbf{Mean} & \textbf{Median} & \textbf{P90} & \textbf{20\%+}\\\midrule 
All & XX & 159 & 149 & 129 & 34.9 & 32.0 & 55.6 & 132\\
All & IP & 97 & 94 & 85 & 9.5 & 0.9 & 32.5 & 19\\
All & OOP & 61 & 60 & 59 & 45.0 & 44.1 & 62.4 & 59\\
All & Raise & 21 & 21 & 19 & 35.6 & 35.0 & 57.9 & 15\\
SRP & XX & 104 & 99 & 91 & 35.6 & 32.3 & 55.6 & 90\\
SRP & IP & 47 & 46 & 44 & 10.9 & 1.0 & 32.5 & 10\\
SRP & OOP & 22 & 22 & 22 & 45.9 & 43.6 & 64.6 & 21\\
SRP & Raise & 12 & 12 & 11 & 30.2 & 31.1 & 51.5 & 8\\
3BP & XX & 35 & 35 & 35 & 32.8 & 27.1 & 61.9 & 26\\
3BP & IP & 33 & 32 & 32 & 7.7 & 0.5 & 38.1 & 6\\
3BP & OOP & 27 & 27 & 27 & 43.8 & 44.1 & 57.1 & 27\\
4BP & XX & 10 & 10 & 10 & 32.9 & 31.6 & 54.5 & 6\\
4BP & IP & 13 & 13 & 13 & 8.8 & 5.5 & 23.3 & 2\\
LIMP & XX & 10 & 10 & 10 & 37.9 & 37.3 & 48.9 & 10\\
\bottomrule\end{tabular*}\par \end{minipage}\par\medskip
Last records who bet the previous street and got called. XX means both checked. Raise includes all raised lines. Each deal contributes at most once. The mean describes the OOP range at the start of that street, even when the two players happened to hold particular hands. The final column counts deals with at least 20\% betting.\par
After calling an IP bet, the median first bet is just 0.9\%. Yet 19 of 97 cases reach 20\%. After a check-through, 132 of 159 do. The direction holds in the single-raised and three-bet subsamples. An OOP player who bet and was called is a third case, often continuing a value line rather than trying to seize an opportunity.\par
These deals change boards, ranges and pot sizes together. They tell us where the issue arises across games. The paired test above answers the narrower question of what changes on identical cards.\par
\take{Start a review by separating probes, leads after a call and second barrels. Pooling them produces a number with little use in a specific hand.}
\Needspace{18\baselineskip}\section{Runout map. Second barrels after B33}\label{sec:30}
\contextline{BTN vs BB   /   Flop B33 called, BB checks the turn}
\par\medskip\noindent\begin{minipage}{\linewidth}\captionof{figure}{BTN bet after BB checks, all suits included (\%).}\label{data:turn33}\small\setlength{\tabcolsep}{4pt}\renewcommand{\arraystretch}{1.22}\setlength{\parindent}{0pt}
\footnotesize\setlength{\tabcolsep}{2pt}\setlength{\fboxsep}{2pt}\setlength{\tabcolsep}{1.3pt}\noindent
\begin{tabular*}{\linewidth}{@{\extracolsep{\fill}}lrrrrrrrrrrrrr@{}}\toprule \textbf{Flop} & \textbf{A} & \textbf{K} & \textbf{Q} & \textbf{J} & \textbf{T} & \textbf{9} & \textbf{8} & \textbf{7} & \textbf{6} & \textbf{5} & \textbf{4} & \textbf{3} & \textbf{2}\\\midrule 
8\spade{} 6\heart{} 4\diamo{} & \colorbox{sea!40}{\makebox[7.65mm]{41}} & \colorbox{sea!61}{\makebox[7.65mm]{\color{white}65}} & \colorbox{sea!56}{\makebox[7.65mm]{59}} & \colorbox{sea!54}{\makebox[7.65mm]{57}} & \colorbox{sea!63}{\makebox[7.65mm]{\color{white}67}} & \colorbox{sea!57}{\makebox[7.65mm]{61}} & \colorbox{sea!56}{\makebox[7.65mm]{59}} & \colorbox{sea!47}{\makebox[7.65mm]{49}} & \colorbox{sea!51}{\makebox[7.65mm]{53}} & \colorbox{sea!46}{\makebox[7.65mm]{48}} & \colorbox{sea!47}{\makebox[7.65mm]{49}} & \colorbox{sea!47}{\makebox[7.65mm]{49}} & \colorbox{sea!48}{\makebox[7.65mm]{50}}\\
A\spade{} 7\spade{} 2\heart{} & \colorbox{sea!43}{\makebox[7.65mm]{44}} & \colorbox{sea!42}{\makebox[7.65mm]{43}} & \colorbox{sea!39}{\makebox[7.65mm]{39}} & \colorbox{sea!39}{\makebox[7.65mm]{40}} & \colorbox{sea!39}{\makebox[7.65mm]{39}} & \colorbox{sea!37}{\makebox[7.65mm]{37}} & \colorbox{sea!36}{\makebox[7.65mm]{36}} & \colorbox{sea!30}{\makebox[7.65mm]{29}} & \colorbox{sea!35}{\makebox[7.65mm]{35}} & \colorbox{sea!32}{\makebox[7.65mm]{31}} & \colorbox{sea!33}{\makebox[7.65mm]{32}} & \colorbox{sea!37}{\makebox[7.65mm]{37}} & \colorbox{sea!34}{\makebox[7.65mm]{34}}\\
\bottomrule\end{tabular*}\par \end{minipage}\par\medskip
Read a row across. Each cell averages BTN’s betting frequency over the remaining suits of that rank. A card completing a flush remains in its rank cell. Darker cells indicate more betting. An individual suit or physical deal may differ considerably.\par
On K92, the nine stands out as the brake. On 864, a ten works far better than an ace. The blind peels many unpaired aces and hands like A5 that have straight potential. It also continues with some king-high and queen-high. The turn ace improves enough of the blind’s range to change how easily the button can continue.\par
On KK3, the blind can peel the small bet with ace-high and pocket pairs. The ace makes a material difference to that middle. Meanwhile a queen can improve some natural button bluffs without upgrading those ace-highs.\par
\topic{Choose a future card for the bluff}
With QJ on K92, the ten makes a straight. A queen makes a pair with showdown value. A low card may leave a gutshot and little else. A useful flop plan allows these three turns to lead to different actions.\par
\take{Predict a high, middle and low cell in a single row. Explain each using the ranges that survived the flop.}
\Needspace{16\baselineskip}\section{Runout map. Raise the first price}\label{sec:31}
\contextline{BTN vs BB   /   Flop B75 called, BB checks the turn}
\par\medskip\noindent\begin{minipage}{\linewidth}\captionof{figure}{BTN bet after BB checks, all suits included (\%).}\label{data:turn75}\small\setlength{\tabcolsep}{4pt}\renewcommand{\arraystretch}{1.22}\setlength{\parindent}{0pt}
\footnotesize\setlength{\tabcolsep}{2pt}\setlength{\fboxsep}{2pt}\setlength{\tabcolsep}{1.3pt}\noindent
\begin{tabular*}{\linewidth}{@{\extracolsep{\fill}}lrrrrrrrrrrrrr@{}}\toprule \textbf{Flop} & \textbf{A} & \textbf{K} & \textbf{Q} & \textbf{J} & \textbf{T} & \textbf{9} & \textbf{8} & \textbf{7} & \textbf{6} & \textbf{5} & \textbf{4} & \textbf{3} & \textbf{2}\\\midrule 
8\spade{} 6\heart{} 4\diamo{} & \colorbox{sea!38}{\makebox[7.65mm]{38}} & \colorbox{sea!55}{\makebox[7.65mm]{58}} & \colorbox{sea!54}{\makebox[7.65mm]{57}} & \colorbox{sea!63}{\makebox[7.65mm]{\color{white}67}} & \colorbox{sea!66}{\makebox[7.65mm]{\color{white}71}} & \colorbox{sea!61}{\makebox[7.65mm]{\color{white}65}} & \colorbox{sea!45}{\makebox[7.65mm]{46}} & \colorbox{sea!52}{\makebox[7.65mm]{55}} & \colorbox{sea!40}{\makebox[7.65mm]{41}} & \colorbox{sea!48}{\makebox[7.65mm]{50}} & \colorbox{sea!43}{\makebox[7.65mm]{44}} & \colorbox{sea!47}{\makebox[7.65mm]{49}} & \colorbox{sea!49}{\makebox[7.65mm]{51}}\\
A\spade{} 7\spade{} 2\heart{} & \colorbox{sea!33}{\makebox[7.65mm]{32}} & \colorbox{sea!53}{\makebox[7.65mm]{56}} & \colorbox{sea!47}{\makebox[7.65mm]{49}} & \colorbox{sea!44}{\makebox[7.65mm]{45}} & \colorbox{sea!40}{\makebox[7.65mm]{41}} & \colorbox{sea!39}{\makebox[7.65mm]{39}} & \colorbox{sea!41}{\makebox[7.65mm]{42}} & \colorbox{sea!37}{\makebox[7.65mm]{37}} & \colorbox{sea!45}{\makebox[7.65mm]{47}} & \colorbox{sea!40}{\makebox[7.65mm]{41}} & \colorbox{sea!43}{\makebox[7.65mm]{44}} & \colorbox{sea!50}{\makebox[7.65mm]{52}} & \colorbox{sea!44}{\makebox[7.65mm]{45}}\\
\bottomrule\end{tabular*}\par \end{minipage}\par\medskip
\par\medskip\noindent\begin{minipage}{\linewidth}\setlength{\parskip}{0pt}\noindent{\small\textbf{How the flop price changes the second barrel}}\par\noindent\centering%
\end{minipage}\par\medskip
The same turn ace that encouraged a second bet on AJ2 after B33 now slows the button. It was the best rank in the small-bet row. After the larger bet, a ten is a much more frequent barrel. Price changed both ranges before the turn arrived.\par
On J97 a ten puts four ranks within a five-card straight. Any eight makes a straight, and KQ also makes one. A previously comfortable overpair faces a range with many pair-plus-draw holdings. On 864, a five or seven creates a similar problem.\par
On Q T 3 an ace can improve the bettor and complete KJ. A ten upgrades a common flop call. A queen upgrades a different slice of both ranges. The category “board pairs” loses crucial information about which player actually holds the rank.\par
Some of these large flop bets are occasional actions. Use the comparison to study the two histories. Choosing B75 also requires that the bet earn its price on the flop.\par
\take{A turn card has no fixed owner. State the earlier price whenever you describe it as good or bad.}
\Needspace{18\baselineskip}\section{Runout map. Who gets to bet after two checks?}\label{sec:32}
\contextline{BTN vs BB   /   Flop checked through}
\par\medskip\noindent\begin{minipage}{\linewidth}\captionof{table}{Turn after a check-through, averaging over cards (\%).}\label{data:probe}\small\setlength{\tabcolsep}{4pt}\renewcommand{\arraystretch}{1.22}\setlength{\parindent}{0pt}
\noindent\begin{tabular*}{\linewidth}{@{\extracolsep{\fill}}lrrrr@{}}\toprule \textbf{Flop} & \textbf{BB probe} & \textbf{BB 60+} & \textbf{BTN delayed} & \textbf{BTN 60+}\\\midrule 
8\spade{} 6\heart{} 4\diamo{} & 40.0 & 20.9 & 44.2 & 17.1\\
A\spade{} 7\spade{} 2\heart{} & 24.9 & 12.4 & 35.0 & 12.4\\
A\spade{} J\heart{} 2\diamo{} & 22.7 & 18.5 & 33.0 & 19.6\\
J\spade{} 9\spade{} 7\heart{} & 35.6 & 22.5 & 38.6 & 22.3\\
K\spade{} 5\spade{} 2\spade{} & 23.1 & 11.3 & 34.9 & 9.9\\
K\spade{} 9\heart{} 2\diamo{} & 28.4 & 18.6 & 36.2 & 23.4\\
K\spade{} K\heart{} 3\diamo{} & 40.5 & 16.5 & 41.6 & 14.2\\
K\spade{} Q\heart{} 4\heart{} & 28.0 & 19.0 & 36.6 & 20.1\\
Q\spade{} T\heart{} 3\diamo{} & 31.5 & 19.3 & 39.2 & 21.5\\
T\spade{} 5\heart{} 3\diamo{} & 37.9 & 21.0 & 40.3 & 20.7\\
\bottomrule\end{tabular*}\par \end{minipage}\par\medskip
The first check came from BB before the button announced anything. On many flops it was routine. The second check came from a player who could have bet and instead closed the street. That choice removes some hands with a strong incentive to build a pot.\par
On the turn, BB can probe with value that fears another check behind and bluffs that benefit from folding out high cards. A small probe and an overbet ask different things. The former may receive calls from worse pairs. The latter can force bluff-catchers to defend a large fraction of their stack.\par
BTN still reaches this turn with slow plays, middling pairs and ace-high. A probe into a checked-back range can run straight into a hand that improved. On a turn ace, ask how often the other player checked a weak ace for showdown.\par
The delayed-bet column is conditional on a second BB check. It is a separate opportunity. Adding the two betting columns would count impossible sequences.\par
\take{Separate a check made before anyone acts from a check that declines the last chance to bet.}
\Needspace{18\baselineskip}\section{Runout map. Delayed bets}\label{sec:33}
\contextline{BTN vs BB   /   Flop checked through, BB checks the turn}
\par\medskip\noindent\begin{minipage}{\linewidth}\captionof{figure}{BTN bet after BB checks, all suits included (\%).}\label{data:turnXX}\small\setlength{\tabcolsep}{4pt}\renewcommand{\arraystretch}{1.22}\setlength{\parindent}{0pt}
\footnotesize\setlength{\tabcolsep}{2pt}\setlength{\fboxsep}{2pt}\setlength{\tabcolsep}{1.3pt}\noindent
\begin{tabular*}{\linewidth}{@{\extracolsep{\fill}}lrrrrrrrrrrrrr@{}}\toprule \textbf{Flop} & \textbf{A} & \textbf{K} & \textbf{Q} & \textbf{J} & \textbf{T} & \textbf{9} & \textbf{8} & \textbf{7} & \textbf{6} & \textbf{5} & \textbf{4} & \textbf{3} & \textbf{2}\\\midrule 
8\spade{} 6\heart{} 4\diamo{} & \colorbox{sea!39}{\makebox[7.65mm]{40}} & \colorbox{sea!39}{\makebox[7.65mm]{40}} & \colorbox{sea!42}{\makebox[7.65mm]{43}} & \colorbox{sea!40}{\makebox[7.65mm]{41}} & \colorbox{sea!40}{\makebox[7.65mm]{41}} & \colorbox{sea!39}{\makebox[7.65mm]{40}} & \colorbox{sea!49}{\makebox[7.65mm]{51}} & \colorbox{sea!42}{\makebox[7.65mm]{43}} & \colorbox{sea!49}{\makebox[7.65mm]{51}} & \colorbox{sea!41}{\makebox[7.65mm]{42}} & \colorbox{sea!48}{\makebox[7.65mm]{50}} & \colorbox{sea!47}{\makebox[7.65mm]{49}} & \colorbox{sea!48}{\makebox[7.65mm]{50}}\\
A\spade{} 7\spade{} 2\heart{} & \colorbox{sea!44}{\makebox[7.65mm]{45}} & \colorbox{sea!30}{\makebox[7.65mm]{29}} & \colorbox{sea!28}{\makebox[7.65mm]{27}} & \colorbox{sea!33}{\makebox[7.65mm]{33}} & \colorbox{sea!35}{\makebox[7.65mm]{35}} & \colorbox{sea!36}{\makebox[7.65mm]{36}} & \colorbox{sea!38}{\makebox[7.65mm]{38}} & \colorbox{sea!39}{\makebox[7.65mm]{40}} & \colorbox{sea!35}{\makebox[7.65mm]{35}} & \colorbox{sea!34}{\makebox[7.65mm]{34}} & \colorbox{sea!35}{\makebox[7.65mm]{35}} & \colorbox{sea!35}{\makebox[7.65mm]{35}} & \colorbox{sea!36}{\makebox[7.65mm]{36}}\\
A\spade{} J\heart{} 2\diamo{} & \colorbox{sea!41}{\makebox[7.65mm]{42}} & \colorbox{sea!37}{\makebox[7.65mm]{37}} & \colorbox{sea!39}{\makebox[7.65mm]{39}} & \colorbox{sea!34}{\makebox[7.65mm]{34}} & \colorbox{sea!49}{\makebox[7.65mm]{51}} & \colorbox{sea!34}{\makebox[7.65mm]{34}} & \colorbox{sea!33}{\makebox[7.65mm]{32}} & \colorbox{sea!33}{\makebox[7.65mm]{33}} & \colorbox{sea!27}{\makebox[7.65mm]{26}} & \colorbox{sea!24}{\makebox[7.65mm]{22}} & \colorbox{sea!25}{\makebox[7.65mm]{23}} & \colorbox{sea!26}{\makebox[7.65mm]{25}} & \colorbox{sea!33}{\makebox[7.65mm]{33}}\\
\bottomrule\end{tabular*}\par \end{minipage}\par\medskip
Compare this table with the second-barrel map. The same rank can no longer be explained by what the blind called on the flop. Nobody called anything. The first filter is the button’s willingness to check behind, followed by the blind’s decision to decline a turn probe.\par
On a paired turn, a hand that would have paid a small flop bet may simply have missed again. A delayed bet can target overcards or charge weak pairs. An overcard that gives a checked-back ace-high top pair changes the value region in a different way.\par
\par\medskip\noindent\begin{minipage}{\linewidth}\captionof{table}{Two flop histories at each table (\%).}\label{data:change}\small\setlength{\tabcolsep}{4pt}\renewcommand{\arraystretch}{1.22}\setlength{\parindent}{0pt}
\noindent\begin{tabular*}{\linewidth}{@{\extracolsep{\fill}}lrrrrrr@{}}\toprule \textbf{ID} & \textbf{Flop} & \textbf{Starts} & \textbf{OOP} & \textbf{OOP 60+} & \textbf{IP} & \textbf{IP 60+}\\\midrule 
S4 & xx & 8 & 31.1 & 19.0 & 37.9 & 19.6\\
S4 & xb1.8c & 8 & 3.2 & 0.2 & 44.8 & 37.0\\
S1 & xx & 8 & 24.8 & 17.3 & 45.2 & 16.5\\
S1 & xb1.8c & 8 & 2.1 & 0.3 & 51.4 & 39.1\\
T1 & xx & 8 & 33.1 & 13.9 & 34.1 & 23.5\\
T1 & b6.1c & 8 & 41.7 & 18.4 & 39.1 & 24.8\\
\bottomrule\end{tabular*}\par \end{minipage}\par\medskip
The second table uses eight shared flops. S4 is BTN vs BB, S1 UTG vs BB, T1 BB 3-betting BTN. Read the action in bb. T1’s first player is the reraiser. Its turn bet after betting the flop is a second barrel.\par
\take{Before applying a turn rule, identify whether you are probing, delaying or barreling. Each starts from a different range.}
\chapter{River value and the cost of reopening}\label{ch:V}
There are no future cards to price on the river. There may still be a future bet. We hold the public cards fixed, change the betting history, and finally hold the history fixed while changing the kicker. Tables~\ref{data:call} and~\ref{data:ledger} in Appendix~\ref{ch:D} reconstruct a single hand in chips.
\Needspace{14\baselineskip}\section{Who bets the river after a skipped turn?}\label{sec:34}
\contextline{Same 120 river deals   /   Flop B33 called, then turn B75 called or checked through}
\par\medskip\noindent\begin{minipage}{\linewidth}\captionof{table}{Same river. BB first bet after calling turn B75 (A) or two checks (B).}\label{data:skipwide}\small\setlength{\tabcolsep}{4pt}\renewcommand{\arraystretch}{1.22}\setlength{\parindent}{0pt}
\footnotesize\setlength{\tabcolsep}{2pt}\noindent
\begin{tabular*}{\linewidth}{@{\extracolsep{\fill}}lrrrrrrrr@{}}\toprule \textbf{Comparison} & \textbf{N} & \textbf{A} & \textbf{B} & \textbf{B - A} & \textbf{P10} & \textbf{P90} & \textbf{Up} & \textbf{Down}\\\midrule 
All & 120 & 6.7 & 44.9 & 38.2 & 23.1 & 53.6 & 116 & 2\\
Flush live & 23 & 6.6 & 47.3 & 40.7 & 27.1 & 55.0 & 23 & 0\\
No flush & 97 & 6.8 & 44.3 & 37.6 & 23.1 & 52.5 & 93 & 2\\
Four to straight & 29 & 15.3 & 45.5 & 30.2 & 11.5 & 52.5 & 26 & 2\\
Neither & 73 & 3.7 & 44.2 & 40.4 & 29.6 & 53.6 & 72 & 0\\
Overcard & 32 & 12.0 & 41.9 & 29.9 & 16.8 & 53.6 & 29 & 2\\
\bottomrule\end{tabular*}\par \end{minipage}\par\medskip
\par\medskip\noindent\begin{minipage}{\linewidth}\setlength{\parskip}{0pt}
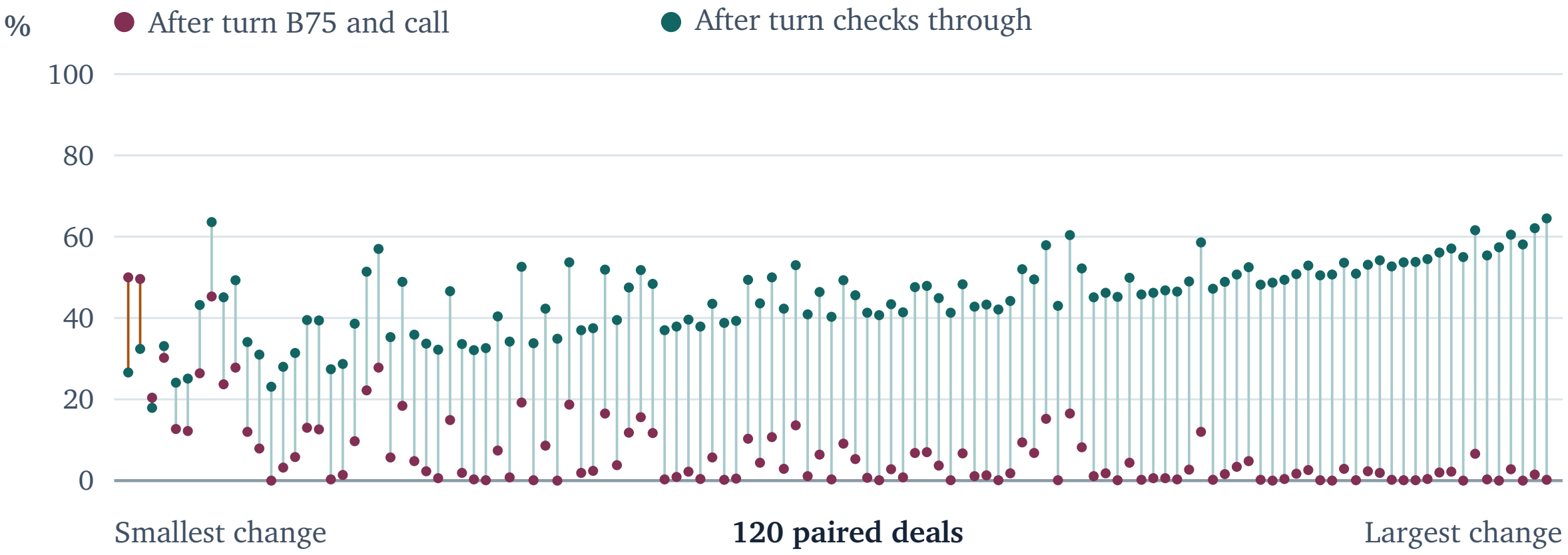
\captionof{figure}{BB river bets on the same cards, ordered by the shift after a skipped turn.}\label{plot:rivershift}\par\noindent\centering%
\end{minipage}\par\medskip
The turn and river each add a new rank. Neither pairs an earlier card. The board and preflop action are identical within each comparison. After a turn call the pot is 22.7 bb. After two checks it is 9.1 bb. A difference in leading can arise from both the changed ranges and the new price of building a pot.\par
BB’s mean first bet rises from 6.7\% to 44.9\% after the skipped street. On 116 of 120 boards it rises by over five points. Both material reversals are river aces completing four ranks in a straight window. One is 8\spade{} 4\heart{} 2\diamo{} 5\club{} A\spade{}, where a three makes a wheel and the lead after paying is 50.0\%, compared with 26.6\% after two checks. A river that creates new nut hands deserves its own range check.\par
When a player checks back the turn, one more check from the blind may let medium-strength hands close the action for free. A small lead can still collect from them. After the second call, by contrast, the button retained enough hands willing to put in a third bet that checking can be valuable with a much stronger range.\par
Flush live requires three board cards in one suit. Four to straight counts at least four ranks in a five-rank window. Overcard means higher than all four earlier cards. These cuts overlap. The row labelled Neither omits both the flush and four-rank cases.\par
\take{When the turn checks through, build a river leading range around hands that may call but rarely bet. After two calls, first ask how often the opponent will bet for you.}
\Needspace{16\baselineskip}\section{Does the effect survive all 48 rivers?}\label{sec:35}
\contextline{Paired turn starts in the primary archive   /   Each turn counts once}
\par\medskip\noindent\begin{minipage}{\linewidth}\captionof{table}{Same turn and all 48 rivers in each history. Counts by turn start.}\label{data:riverpairs}\small\setlength{\tabcolsep}{4pt}\renewcommand{\arraystretch}{1.22}\setlength{\parindent}{0pt}
\footnotesize\setlength{\tabcolsep}{2pt}\noindent\begin{tabular*}{\linewidth}{@{\extracolsep{\fill}}lrrrrrrrrr@{}}\toprule \textbf{A} & \textbf{B} & \textbf{Seat} & \textbf{Flops} & \textbf{Turns} & \textbf{Cards} & \textbf{A \%} & \textbf{B \%} & \textbf{Up} & \textbf{Down}\\\midrule 
2 & 3 & BB & 5 & 12 & 576 & 45.4 & 7.8 & 0 & 12\\
2 & 3 & BTN & 5 & 12 & 576 & 40.0 & 42.6 & 3 & 0\\
1 & 2 & BB & 5 & 21 & 1008 & 40.3 & 45.3 & 8 & 0\\
1 & 2 & BTN & 5 & 21 & 1008 & 47.5 & 40.3 & 0 & 15\\
2 & 4 & BB & 4 & 6 & 288 & 47.1 & 3.2 & 0 & 6\\
2 & 4 & BTN & 4 & 6 & 288 & 39.0 & 43.3 & 3 & 0\\
3 & 5 & BB & 4 & 9 & 432 & 7.8 & 8.1 & 0 & 0\\
3 & 5 & BTN & 4 & 9 & 432 & 42.1 & 41.6 & 0 & 0\\
\bottomrule\end{tabular*}\par \end{minipage}\par\medskip
The five lines are (1) both streets checked, (2) flop B33 called then turn checked through, (3) B33 and B75 called, (4) B33 and B125 called, and (5) B75 and B75 called. Cards counts 48 possible rivers per shared turn. Up and Down count differences in the \textbf{turn-level averages}. BB acts first. BTN sees a check.\par
Compare lines 2 and 3. Across 12 turn boards from five flops, BB betting falls from 45.4\% to 7.8\%. The fall exceeds five points on all 12. The button after a check moves just 2.6 points on average. Transferring the entire decline to both players would miss where the change occurred.\par
Now compare 3 and 5. The blind called two streets either way. Moving the first price produces little difference in the average over rivers. None of the nine matched turn boards shifts more than five points. That constrains the claim about earlier prices. Their effect can be enormous on a particular pairing turn and small when averaged over the final card.\par
\take{When you predict less betting, name the player and the decision. A dramatic change to the first action can coexist with a stable response after a check.}
\Needspace{18\baselineskip}\section{Is the skipped street visible outside the panel?}\label{sec:36}
\contextline{252 river starts from the separate benchmark   /   Multiple pot types}
\par\medskip\noindent\begin{minipage}{\linewidth}\captionof{table}{Benchmark deals reaching the river. OOP first bet by preceding street.}\label{data:path2}\small\setlength{\tabcolsep}{4pt}\renewcommand{\arraystretch}{1.22}\setlength{\parindent}{0pt}
\footnotesize\setlength{\tabcolsep}{2pt}\noindent\begin{tabular*}{\linewidth}{@{\extracolsep{\fill}}lrrrrrrrr@{}}\toprule \textbf{Pot} & \textbf{Last} & \textbf{N} & \textbf{Flops} & \textbf{Ranks} & \textbf{Mean} & \textbf{Median} & \textbf{P90} & \textbf{20\%+}\\\midrule 
All & XX & 151 & 136 & 117 & 39.7 & 39.7 & 57.5 & 140\\
All & IP & 50 & 49 & 48 & 8.9 & 2.5 & 22.6 & 6\\
All & OOP & 47 & 47 & 45 & 52.2 & 55.8 & 71.4 & 46\\
SRP & XX & 92 & 86 & 79 & 40.8 & 40.2 & 57.0 & 89\\
SRP & IP & 27 & 27 & 26 & 8.9 & 2.8 & 19.2 & 3\\
SRP & OOP & 30 & 30 & 30 & 50.6 & 49.9 & 71.2 & 30\\
3BP & XX & 38 & 36 & 35 & 35.8 & 34.6 & 51.3 & 34\\
3BP & IP & 18 & 18 & 18 & 3.7 & 0.4 & 10.8 & 0\\
3BP & OOP & 11 & 11 & 11 & 56.1 & 59.7 & 71.4 & 11\\
4BP & XX & 13 & 13 & 13 & 33.1 & 31.0 & 69.5 & 9\\
\bottomrule\end{tabular*}\par \end{minipage}\par\medskip
The blind in the paired test is always the caller. Here the OOP player can also be the last aggressor. On 140 of 151 rivers after two turn checks the first player bets at least 20\% of the range. After calling an IP bet the count falls to six of 50. After betting and being called it rises to 46 of 47.\par
The cards and stacks were dealt before the benchmark hand was played. Reaching a river still depends on who bet and who folded. The figures describe the observed paths, with no claim that changing only the last action would reproduce the entire gap. The same directional contrast in Chapter IV makes the previous street a useful first question on both streets.\par
\take{A quiet turn is a signal to look for a lead. A paid turn must be split by which player put in the bet.}
\Needspace{16\baselineskip}\section{How much does the kicker buy?}\label{sec:37}
\contextline{Unpaired boards without a possible flush   /   Compare two top-pair groups on identical rivers}
\par\medskip\noindent\begin{minipage}{\linewidth}\captionof{table}{One pair of the highest rank. Other kickers A versus top two B.}\label{data:riverKicker}\small\setlength{\tabcolsep}{4pt}\renewcommand{\arraystretch}{1.22}\setlength{\parindent}{0pt}
\footnotesize\setlength{\tabcolsep}{2pt}\noindent\begin{tabular*}{\linewidth}{@{\extracolsep{\fill}}lrrrrrrrr@{}}\toprule \textbf{Seat} & \textbf{Pot} & \textbf{Rivers} & \textbf{Flops} & \textbf{A} & \textbf{B} & \textbf{Up} & \textbf{Down} & \textbf{Boards up}\\\midrule 
IP & All & 615 & 11 & 41.8 & 60.8 & 11 & 0 & 397\\
IP & SRP & 615 & 11 & 38.7 & 56.2 & 11 & 0 & 366\\
IP & 3BP & 264 & 6 & 57.6 & 82.3 & 6 & 0 & 212\\
IP & S4 & 614 & 11 & 37.1 & 52.9 & 9 & 0 & 319\\
OOP & All & 622 & 11 & 31.8 & 32.8 & 2 & 1 & 182\\
OOP & SRP & 595 & 11 & 30.7 & 32.1 & 3 & 1 & 170\\
OOP & 3BP & 253 & 6 & 42.1 & 48.5 & 3 & 1 & 84\\
OOP & S4 & 593 & 11 & 22.3 & 23.2 & 1 & 1 & 120\\
\bottomrule\end{tabular*}\par \end{minipage}\par\medskip
Keep one pair of the highest board rank. Exclude straights. Compare the two highest possible off-board kickers with all other kickers in the same node. Average repeated lines within each river, then rivers within each starting flop. The means give each flop one vote. Up and Down count starting flops. Boards up counts the individual river boards with an increase over five points.\par
When facing a check, the stronger kickers bet more by over five points on all 11 starting flops. The difference averages 19 points. Acting first, it is only one point in the pooled comparison and the ordering breaks down. A stronger kicker has extra ways to win when called. Out of position it may also prefer to catch a bet that a weaker hand could not call.\par
The IP comparison still has only 397 sizeable increases in 615 distinct rivers. The groups mix suit blockers, private ranks and histories. The result supports moving the value boundary with the kicker. It cannot set that boundary at jack or ten across different boards.\par
\take{In position, identify the strongest weaker kicker that can call. Out of position, identify the hands that will bet if you check before deciding whether to lead.}
\Needspace{14\baselineskip}\section{The value of doing nothing}\label{sec:38}
\contextline{Best available bet compared with checking   /   Exact hands in the independent deal set}
\par\medskip\noindent\begin{minipage}{\linewidth}\captionof{table}{Best bet EV versus check EV. Counts at a margin of 1\% of the pot.}\label{data:alternative}\small\setlength{\tabcolsep}{4pt}\renewcommand{\arraystretch}{1.22}\setlength{\parindent}{0pt}
\noindent\begin{tabular*}{\linewidth}{@{\extracolsep{\fill}}lrrrrrrr@{}}\toprule \textbf{Street} & \textbf{Seat} & \textbf{N} & \textbf{Bet > 0} & \textbf{Still worse} & \textbf{Bet wins} & \textbf{X wins} & \textbf{Close}\\\midrule 
Flop & OOP & 500 & 469 & 106 & 17 & 137 & 346\\
Flop & IP & 384 & 384 & 7 & 22 & 7 & 355\\
Turn & OOP & 338 & 326 & 91 & 6 & 103 & 229\\
Turn & IP & 247 & 246 & 27 & 27 & 28 & 192\\
River & OOP & 252 & 231 & 86 & 43 & 97 & 112\\
River & IP & 163 & 147 & 57 & 54 & 62 & 47\\
\bottomrule\end{tabular*}\par \end{minipage}\par\medskip
A positive bet EV includes money already in the pot. A check may earn more. Among the 163 IP river decisions after a check, 147 have at least one bet with positive EV. In 57 of those 147 cases the best bet still trails checking by more than 1\% of the current pot. Acting first on the river gives 86 such cases among 231.\par
Bet wins and X wins compare the two options on all hands. Close counts differences of at most 1\% pot in either direction. Still worse is a subset of X wins, conditional on a positive best bet. IP and OOP rows can refer to the same deal. The threshold is a review convention, not a guarantee about numerical accuracy.\par
The appendix prices a thin value bet by separating folds, losing calls, winning calls and raises. A majority against the calling range alone omits what happens to the hands that would have checked and lost. The table here tests the broader opportunity-cost mistake. It does not count how many hands beat half of the calling range.\par
\take{In position the comparison is against a free showdown. Acting first, the alternative includes the right to call, fold or raise after checking.}
\chapter{Card removal and bluff selection}\label{ch:VI}
Which hands are worth removing from the opponent's range? The answer depends on the proposed action. The betting range matters for a call. The range that continues against a raise matters for a bluff-raise. A bet with a missed draw must also beat the option of going to showdown.
\Needspace{16\baselineskip}\section{Start with what wins for free}\label{sec:39}
\contextline{Compare high-card hands on the same river, before selecting suit blockers}
\par\medskip\noindent\begin{minipage}{\linewidth}\captionof{table}{Unpaired misses. A or K high A versus J high or lower B.}\label{data:riverMiss}\small\setlength{\tabcolsep}{4pt}\renewcommand{\arraystretch}{1.22}\setlength{\parindent}{0pt}
\footnotesize\setlength{\tabcolsep}{2pt}\noindent\begin{tabular*}{\linewidth}{@{\extracolsep{\fill}}lrrrrrrrr@{}}\toprule \textbf{Seat} & \textbf{Pot} & \textbf{Rivers} & \textbf{Flops} & \textbf{A} & \textbf{B} & \textbf{Up} & \textbf{Down} & \textbf{Boards up}\\\midrule 
IP & All & 484 & 11 & 33.4 & 64.5 & 10 & 0 & 452\\
IP & SRP & 484 & 11 & 31.8 & 62.1 & 10 & 0 & 446\\
IP & 3BP & 196 & 6 & 40.1 & 86.6 & 6 & 0 & 189\\
IP & S4 & 484 & 11 & 30.3 & 56.0 & 9 & 1 & 424\\
OOP & All & 506 & 11 & 18.2 & 56.5 & 11 & 0 & 434\\
OOP & SRP & 506 & 11 & 16.0 & 55.2 & 11 & 0 & 429\\
OOP & 3BP & 199 & 6 & 27.3 & 63.2 & 6 & 0 & 167\\
OOP & S4 & 466 & 10 & 11.5 & 51.6 & 10 & 0 & 393\\
\bottomrule\end{tabular*}\par \end{minipage}\par\medskip
Keep only five different public ranks, at most two cards in any suit, and high-card holdings that make neither a pair nor a straight. Compare ace-high or king-high with jack-high or lower in the same node. Set queen-high aside as a buffer. Both groups must be available. As in Chapter V, each starting flop has equal weight.\par
After a check, the lower group bets more by over five points on 452 of 484 rivers. That difference also exceeds five points on ten of the 11 starting flops. The change is especially visible in the three-bet pot subset. It remains in the single-raised pots, where the high group bets 31.8\% versus 62.1\% for the low group.\par
Suppose a shove folds out a missed queen-high draw. A player with ace-high wins against that hand by checking behind. A player with jack-high loses to it without a bet. Both players record the same fold, but only the second changed the winner. When acting first, even a check can lead to a bluff-catching decision. The OOP row measures actions without assuming a free showdown.\par
The ranks also remove different value hands and bluffs. These comparisons establish a useful ordering of candidates. They do not identify the separate effect of any one blocker.\par
\take{Sort missed draws by their ability to beat other misses. Look for useful suit blockers within a similar showdown band.}
\Needspace{20\baselineskip}\section{How much folding is enough?}\label{sec:40}
\contextline{BTN against BB   /   Active river prices on multiple runouts}
\par\medskip\noindent\begin{minipage}{\linewidth}\captionof{table}{Folds facing an active river price. Reference is the zero-equity bluff threshold.}\label{data:mdfwide}\small\setlength{\tabcolsep}{4pt}\renewcommand{\arraystretch}{1.22}\setlength{\parindent}{0pt}
\noindent\begin{tabular*}{\linewidth}{@{\extracolsep{\fill}}lrrrrrrr@{}}\toprule \textbf{Line} & \textbf{Size} & \textbf{Rivers} & \textbf{Flops} & \textbf{Ref.} & \textbf{Fold} & \textbf{Above} & \textbf{Below}\\\midrule 
xb1.8c/xx & 33 & 709 & 5 & 24.8 & 29.5 & 169 & 0\\
xb1.8c/xx & 75 & 928 & 5 & 42.8 & 47.7 & 243 & 0\\
xb1.8c/xx & 125 & 359 & 5 & 55.6 & 60.5 & 110 & 0\\
xb1.8c/xb6.8c & 33 & 182 & 6 & 24.8 & 28.4 & 21 & 0\\
xb1.8c/xb6.8c & 75 & 547 & 6 & 42.8 & 46.0 & 39 & 0\\
xb1.8c/xb6.8c & 125 & 436 & 6 & 55.6 & 58.3 & 22 & 0\\
xx/xx & 33 & 896 & 5 & 24.7 & 45.4 & 896 & 0\\
xx/xx & 75 & 918 & 5 & 42.7 & 59.8 & 910 & 0\\
xx/xx & 125 & 469 & 5 & 55.6 & 69.6 & 469 & 0\\
xb4.1c/xb10.3c & 33 & 55 & 4 & 24.8 & 27.6 & 5 & 0\\
xb4.1c/xb10.3c & 75 & 313 & 4 & 42.8 & 45.6 & 24 & 0\\
xb4.1c/xb10.3c & 125 & 352 & 4 & 55.6 & 57.8 & 8 & 0\\
\bottomrule\end{tabular*}\par \end{minipage}\par\medskip
Ref. is the fraction of folds that lets a zero-equity bluff break even before rake, bet divided by pot plus bet. Above and Below count river representatives more than five points from it. Each regular size must have at least 5\% use by BTN after a check. Each row uses its own eligible boards. These are conditional comparisons of available lines and can include rare prior histories.\par
Take B75 after both streets check through. On 910 of 918 eligible rivers the blind folds over five points more than the simple threshold. After B33 and B75 are both called the count is only 39 of 547. The apparent overfold is heavily dependent on the hands that reached the river and the value of checking them.\par
The toy bluff calculation gives a free showdown a value of zero. After no bets, even an unimpressive high card can often beat hands in a checking range. A fold from one of those hands adds no showdown win. Rake, card removal, price selection and the blind’s earlier leads also separate the comparison from a literal defence target.\par
\take{When an opponent appears to fold too much, list the hands you lose to that actually fold. A high fold percentage alone gives no estimate of the profit from adding bluffs.}
\Needspace{15\baselineskip}\section{How far does the suit effect travel?}\label{sec:41}
\contextline{Six flops, seven histories   /   BTN river betting frequencies}
\par\medskip\noindent\begin{minipage}{\linewidth}\captionof{table}{No-pair high cards only. Grouped by cards of the missed suit.}\label{data:miss}\small\setlength{\tabcolsep}{4pt}\renewcommand{\arraystretch}{1.22}\setlength{\parindent}{0pt}
\noindent
\begin{tabular*}{\linewidth}{@{\extracolsep{\fill}}lrrrrr@{}}\toprule \textbf{Board} & \textbf{Turn} & \textbf{Rivers} & \textbf{None} & \textbf{One} & \textbf{Two}\\\midrule 
J\spade{} 9\spade{} 7\heart{} 2\diamo{} & 125 & 27 & 50.0 & 29.9 & 45.6\\
J\spade{} 9\spade{} 7\heart{} 2\diamo{} & 75 & 27 & 53.5 & 26.1 & 37.2\\
A\spade{} 7\spade{} 2\heart{} 9\diamo{} & 125 & 27 & 78.5 & 11.4 & 26.7\\
K\spade{} Q\heart{} 4\heart{} 7\diamo{} & 125 & 27 & 53.1 & 20.1 & 37.2\\
T\spade{} 8\spade{} 4\heart{} 2\diamo{} & 125 & 27 & 59.8 & 27.9 & 40.5\\
Q\spade{} 7\spade{} 3\heart{} 2\diamo{} & 125 & 27 & 52.8 & 23.3 & 23.8\\
9\spade{} 6\spade{} 2\heart{} K\diamo{} & 75 & 27 & 50.3 & 27.9 & 37.8\\
\bottomrule\end{tabular*}\par \end{minipage}\par\medskip
\par\medskip\noindent\begin{minipage}{\linewidth}\setlength{\parskip}{0pt}
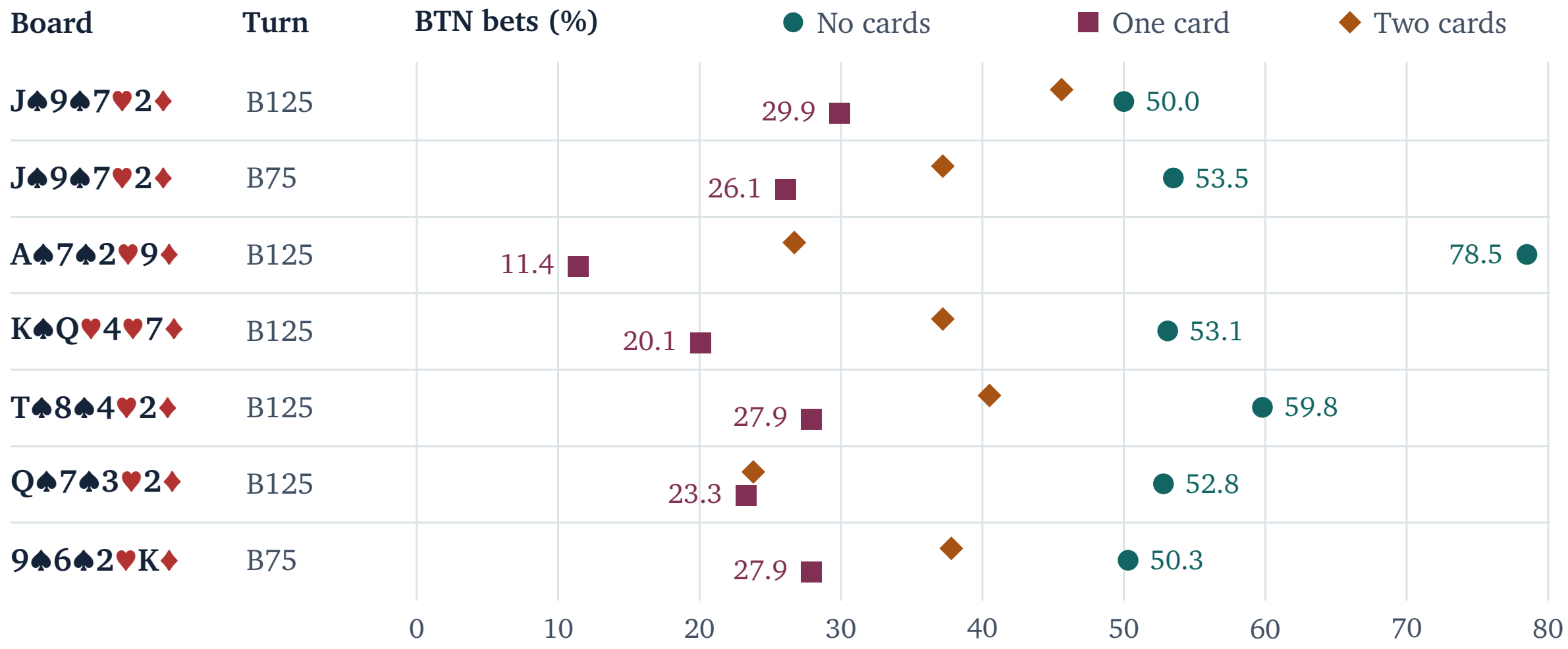
\captionof{figure}{With no pair on the river, BTN bets least with one card of the missed suit in all seven lines.}\label{plot:missed}\par\noindent\centering%
\end{minipage}\par\medskip
After a B33 flop bet and the indicated turn size, each called, we retain unpaired river boards where the original flush misses and no other flush is possible. The button faces a check. The sample includes only high-card hands with no pair and no straight. A four-straight on the board is allowed. Each entry pools hand weights within the group over the included rivers.\par
In all seven rows, hands without a card of the missed suit bet most. Two such cards come next, then one. A simple rule that each extra card of the suit makes a bluff worse fails even as a description of the averages.\par
Two cards of the suit can carry low connected hands through a large turn bet as strong draws. One card alone on these turns gives no flush draw. A hand that still bets large needs some other reason to be there. The groups differ in rank, straight potential and showdown value. The comparison cannot isolate a causal suit effect.\par
\take{When a draw misses, compare hands with similar ranks before generalising from a suit average. The earlier price selected the candidates.}
\chapter{The last bet in three-bet pots}\label{ch:VII}
A short stack collapses several sizes into a single all-in. We first compare the frequency of shoves across pot types. The runout map then relates a shove to the price of the preceding bet.
\Needspace{16\baselineskip}\section{When the all-in becomes an ordinary price}\label{sec:42}
\contextline{Street roots across the benchmark   /   OOP acts first}
\par\medskip\noindent\begin{minipage}{\linewidth}\captionof{table}{Random benchmark. OOP first decision at the street root.}\label{data:stackpaths}\small\setlength{\tabcolsep}{4pt}\renewcommand{\arraystretch}{1.22}\setlength{\parindent}{0pt}
\noindent\begin{tabular*}{\linewidth}{@{\extracolsep{\fill}}lrrrrrr@{}}\toprule \textbf{Street} & \textbf{Pot} & \textbf{N} & \textbf{Median SPR} & \textbf{Bet} & \textbf{All-in} & \textbf{Jam > 10\%}\\\midrule 
Turn & All & 338 & 8.53 & 29.5 & 1.8 & 18\\
Turn & SRP & 185 & 12.00 & 30.2 & 0.0 & 0\\
Turn & 3BP & 100 & 2.54 & 28.2 & 2.5 & 9\\
Turn & 4BP & 32 & 0.88 & 27.0 & 11.3 & 9\\
River & All & 252 & 5.52 & 35.9 & 5.0 & 33\\
River & SRP & 151 & 9.50 & 36.7 & 1.6 & 6\\
River & 3BP & 67 & 1.96 & 30.5 & 9.3 & 15\\
River & 4BP & 17 & 0.88 & 37.1 & 23.3 & 12\\
\bottomrule\end{tabular*}\par \end{minipage}\par\medskip
Among 151 single-raised river deals the median remaining stack is 9.50 pots. Among 67 three-bet deals it is 1.96 pots. Betting falls from 36.7\% to 30.5\%, yet all-ins rise from 1.6\% to 9.3\%. Nearly one in four three-bet river deals has the first player shoving more than a tenth of the range.\par
The right first question is how much the shove asks a call to pay. The stack in a four-bet pot can already be less than one pot at the start of the turn. A player who retains the same value threshold for a 60\% shove as for a three-pot shove will overlook hands willing to pay the former. The 17 four-bet river deals are a small cross-check.\par
\par\medskip\noindent\begin{minipage}{\linewidth}\captionof{table}{First action on the river. Bet frequencies use the entire OOP range (\%).}\label{data:riverprices}\small\setlength{\tabcolsep}{4pt}\renewcommand{\arraystretch}{1.22}\setlength{\parindent}{0pt}
\noindent\begin{tabular*}{\linewidth}{@{\extracolsep{\fill}}lrrrrrr@{}}\toprule \textbf{Pot} & \textbf{Deals} & \textbf{Lines} & \textbf{Ranks} & \textbf{Any bet} & \textbf{Non-all-in} & \textbf{All-in}\\\midrule 
SRP & 151 & 9 & 129 & 36.7 & 35.1 & 1.6\\
3BP & 67 & 6 & 61 & 30.5 & 21.1 & 9.3\\
SRP and 3BP & 218 & 15 & 171 & 34.8 & 30.8 & 4.0\\
Other paths & 34 & 3 & 34 & 42.6 & 31.0 & 11.7\\
\bottomrule\end{tabular*}\par \end{minipage}\par\medskip
Across the 218 single-raised and three-bet rivers, 15 matchups contribute 171 distinct starting rank patterns. Nineteen patterns occur in both pot types. The single-raised group includes 18 rivers after SB limps and calls a raise. The other 34 rivers consist of 17 four-bet pots and 17 unraised pots. Only the first two rows enter the comparison. Each deal contributes its first player’s range frequencies, so 9.3\% is a mean strategy frequency. It does not count the actual shoves in 67 hands.\par
The missing bets are ordinary sizes. Their share falls from 35.1\% to 21.1\%, more than offsetting the rise in all-ins. Work from a value hand that seeks a call. At a low SPR, the shove may already charge the price it wants. The same hand in a deep pot may need a smaller bet to keep the caller’s weaker pairs involved. Frequencies are rounded separately.\par
The different games also select different hands and offer different menus. The experiment in Chapter VIII adjusts stacks with the hands fixed. The two views are useful together because a difference between pot types can have more than one explanation.\par
\take{Write the river stack in pots before calling a shove polar. Then ask whether there is room to bet small and fold to a raise.}
\Needspace{21\baselineskip}\section{Runout map. Stack depth changes the meaning of a shove}\label{sec:43}
\contextline{T1 is BB vs BTN   /   T3 is BTN vs CO}
\par\medskip\noindent\begin{minipage}{\linewidth}\captionof{table}{River after two calls, 3-bettor decision (\%).}\label{data:spr}\small\setlength{\tabcolsep}{4pt}\renewcommand{\arraystretch}{1.22}\setlength{\parindent}{0pt}
\noindent\begin{tabular*}{\linewidth}{@{\extracolsep{\fill}}lrrrrrr@{}}\toprule \textbf{ID} & \textbf{Board} & \textbf{SPR} & \textbf{Bet} & \textbf{B33} & \textbf{Jam} & \textbf{Other}\\\midrule 
T1 & 8\spade{} 6\heart{} 4\diamo{} K\club{} & 0.59 & 60.2 & 11.6 & 48.6 & 58.3\\
T1 & A\spade{} 7\spade{} 2\heart{} 9\diamo{} & 0.59 & 59.0 & 4.4 & 54.5 & 55.0\\
T1 & A\spade{} 7\spade{} 2\heart{} K\diamo{} & 0.59 & 65.3 & 4.1 & 61.1 & 55.5\\
T1 & K\spade{} 9\heart{} 2\diamo{} A\club{} & 0.59 & 63.3 & 10.1 & 53.2 & 54.5\\
T1 & 8\spade{} 6\heart{} 4\diamo{} 2\club{} & 1.15 & 37.9 & 10.3 & 18.4 & 46.8\\
T1 & J\spade{} 9\spade{} 7\heart{} 2\diamo{} & 1.15 & 52.9 & 24.3 & 12.7 & 42.9\\
T1 & K\spade{} 9\heart{} 2\diamo{} 5\club{} & 1.15 & 48.2 & 28.5 & 4.1 & 45.8\\
T1 & K\spade{} Q\heart{} 4\heart{} 7\diamo{} & 1.15 & 46.5 & 20.5 & 19.0 & 42.9\\
T1 & Q\spade{} T\heart{} 3\diamo{} 6\club{} & 1.15 & 50.3 & 24.1 & 10.5 & 43.6\\
T3 & A\spade{} 7\spade{} 2\heart{} 9\diamo{} & 0.66 & 57.1 & 0.3 & 56.9 & 10.4\\
T3 & A\spade{} 7\spade{} 2\heart{} K\diamo{} & 0.66 & 64.8 & 0.2 & 64.5 & 1.0\\
T3 & K\spade{} Q\heart{} 4\heart{} 7\diamo{} & 0.66 & 59.7 & 1.9 & 57.7 & 9.9\\
T3 & K\spade{} Q\heart{} 4\heart{} A\diamo{} & 0.66 & 61.1 & 0.8 & 60.3 & 10.3\\
\bottomrule\end{tabular*}\par \end{minipage}\par\medskip
In T1 the flop pot is 24.5. A 6.1 bet and call make it 36.7. A turn bet of 27.5 and call make it 91.7, leaving 54.4. The largest river bet is now just under 60\% of the pot. With a turn bet of 12.1 the pot reaches only 60.9 and 69.8 remains. A shove is an overbet.\par
The first four rows describe the former line, the next five the latter. In T3 the line is 4.1 followed by 30.9. Each row averages over all remaining rivers. Other reports the opponent’s betting frequency at its own first opportunity. Some initial boards differ between groups.\par
K\spade{} 9\heart{} 2\diamo{} 5\club{} in T1 illustrates why a pocket overpair can have another decision after two calls. At 1.15 pots left the blind has room to use a third and still fold to a raise. With 0.59 pots left a third commits more than half the remaining chips.\par
\take{Calculate the next SPR before betting the turn. It determines whether the last street offers a meaningful intermediate price.}
\chapter{Controlled comparisons and simpler strategies}\label{ch:VIII}
A narrow menu of bets can be a useful simplification if the player can also reconstruct the hands assigned to it. We estimate the first part of that problem. The second part remains a learning task. The experiments distinguish changes in the game from changes in access to bet sizes.
\Needspace{9\baselineskip}\section{What changes when the blind keeps its reraises?}\label{sec:44}
\contextline{Range composition, stack depth and rake   /   25 common flops}
The first row is BTN vs BB. In the uncap experiment the blind adds its preflop three-betting weights back into its calling range, limiting each hand to a weight of one. This also brings back hands used as light reraises. It tests a particular wider flatting range. Removing a cap by adding only aces would be a different experiment.\par
\par\medskip\noindent\begin{minipage}{\linewidth}\captionof{table}{One change per experiment, 25 boards each (\%).}\label{data:lab}\small\setlength{\tabcolsep}{4pt}\renewcommand{\arraystretch}{1.22}\setlength{\parindent}{0pt}
\noindent\begin{tabular*}{\linewidth}{@{\extracolsep{\fill}}lrrrrrr@{}}\toprule \textbf{Experiment} & \textbf{SPR} & \textbf{Lead} & \textbf{IP bet} & \textbf{Small} & \textbf{60+} & \textbf{EV / pot}\\\midrule 
S4 & 17.73 & 4.2 & 55.0 & 27.9 & 16.3 & 53.8\\
X4\_uncap & 17.73 & 15.5 & 40.7 & 20.4 & 12.5 & 48.2\\
X4\_norake & 17.73 & 3.8 & 56.0 & 28.0 & 15.8 & 60.1\\
X4\_spr5 & 5.60 & 4.1 & 55.7 & 34.0 & 9.2 & 53.4\\
X4\_spr2 & 1.60 & 24.7 & 52.7 & 50.0 & 1.5 & 52.3\\
T3 & 5.61 & 8.8 & 78.2 & 33.6 & 19.9 & 60.0\\
X3\_deep & 17.70 & 12.7 & 74.1 & 37.3 & 21.0 & 59.1\\
\bottomrule\end{tabular*}\par \end{minipage}\par\medskip
With the expanded blind range the lead frequency rises from 4.2\% to 15.5\%. Even after a check the button bets less often. It is harder to attack a range that has kept strong overpairs and more premium high cards. The estimated button value falls by 5.6 points of the starting pot.\par
The no-rake comparison holds the preflop ranges fixed. The button’s share rises from 53.8\% to 60.1\%, while its betting frequency changes by only one point. A strategically similar policy can have a very different financial result. In a real game a change in rake could also change which hands see the flop.\par
\take{When a player rarely three-bets, consider where the missing hands went. A caller who kept premiums may require a different postflop plan.}
\Needspace{9\baselineskip}\section{Separating stack depth from hand selection}\label{sec:45}
\contextline{Comparing a short single-raised pot with a deeper three-bet pot}
The two stack reductions in the preceding table leave 30.8 and 8.8 bb behind in a 5.5 bb pot. In the shortest game the button bets about as often as in the original game but almost all of its bets are small. A third and a call would leave about 7 bb to play for a pot of 9.1. That hand can already finish on the turn.\par
At SPR 5.6 the shortened single-raised game still bets just 56\% after a check. T3 at nearly identical SPR bets 78\%. The gap survives after matching depth. The T3 experiment with 292 bb behind still bets about 74\%. A three-bet pot brings a particular collection of hands, a different bet menu, a larger nominal pot and different exposure to the rake cap.\par
This matters when constructing a strategy for a shorter game. If the only change is a shorter effective stack, begin by asking which current value hands can now get the money in with a cheaper first bet. Importing the preflop reraiser’s full strategy would also import its high-card distribution.\par
\take{Stack depth determines the prices that can build a stack-sized pot. The hands present determine who can demand those prices.}
\Needspace{9\baselineskip}\section{The frequency must move with the price}\label{sec:46}
\contextline{An initial experiment with shared flop menus}
Restrict the regular sizes offered on the flop, retain the all-in option, and allow play to adjust. The figures below compare the featured player’s value with the original menu on the same 25 boards. Negative values are retained. Both players can lose options in this design.\par
\par\medskip\noindent\begin{minipage}{\linewidth}\captionof{table}{Shared menu experiment. Betting rates in \%, signed cost in \% pot.}\label{data:menus0}\small\setlength{\tabcolsep}{4pt}\renewcommand{\arraystretch}{1.22}\setlength{\parindent}{0pt}
\footnotesize\setlength{\tabcolsep}{2pt}\noindent\begin{tabular*}{\linewidth}{@{\extracolsep{\fill}}lrrrrrrrr@{}}\toprule \textbf{ID} & \textbf{Sizes} & \textbf{N} & \textbf{Full bet} & \textbf{New bet} & \textbf{Mean} & \textbf{Neg.} & \textbf{Max} & \textbf{Board}\\\midrule 
S4 & Family & 25 & 55.0 & 51.5 & 0.032 & 13 & 0.780 & 8\spade{} 2\heart{} 2\diamo{}\\
S1 & 33 & 25 & 64.2 & 66.1 & 0.026 & 9 & 1.255 & 8\spade{} 2\heart{} 2\diamo{}\\
S1 & 33+75 & 25 & 64.2 & 64.4 & 0.027 & 9 & 0.324 & 8\spade{} 2\heart{} 2\diamo{}\\
S1 & 33+125 & 25 & 64.2 & 65.8 & 0.046 & 9 & 0.344 & J\spade{} 7\heart{} 6\diamo{}\\
S1 & 75 & 25 & 64.2 & 46.6 & 0.104 & 7 & 1.502 & K\spade{} K\heart{} 3\diamo{}\\
S1 & 125 & 25 & 64.2 & 31.2 & 0.325 & 6 & 2.725 & K\spade{} K\heart{} 3\diamo{}\\
S4 & 33 & 25 & 55.0 & 63.9 & 0.281 & 3 & 0.844 & A\spade{} K\heart{} 2\diamo{}\\
S4 & 33+75 & 25 & 55.0 & 56.2 & 0.067 & 4 & 0.473 & A\spade{} K\heart{} 2\diamo{}\\
S4 & 33+125 & 25 & 55.0 & 55.8 & 0.064 & 4 & 0.558 & 8\spade{} 2\heart{} 2\diamo{}\\
S4 & 75 & 25 & 55.0 & 43.3 & 0.103 & 8 & 0.607 & K\spade{} K\heart{} 3\diamo{}\\
S4 & 125 & 25 & 55.0 & 31.1 & 0.202 & 11 & 1.385 & K\spade{} K\heart{} 3\diamo{}\\
S5 & 33 & 25 & 39.0 & 43.3 & 0.041 & 8 & 0.742 & A\spade{} K\heart{} 2\diamo{}\\
S5 & 33+75 & 25 & 39.0 & 41.0 & 0.032 & 10 & 0.437 & A\spade{} K\heart{} 2\diamo{}\\
S5 & 33+125 & 25 & 39.0 & 39.5 & -0.039 & 11 & 0.038 & Q\spade{} 6\heart{} 2\diamo{}\\
S5 & 75 & 25 & 39.0 & 25.7 & -0.080 & 14 & 0.417 & A\spade{} K\heart{} 2\diamo{}\\
S5 & 125 & 25 & 39.0 & 17.9 & -0.404 & 23 & 0.183 & Q\spade{} J\spade{} T\heart{}\\
\bottomrule\end{tabular*}\par \end{minipage}\par\medskip
In S4 the button bets 64\% with the third as its only regular size, 43\% with three quarters and 31\% with an overbet. Replacing each existing small bet with an overbet while leaving the range alone would be a different, much more demanding strategy.\par
A board like K\spade{} K\heart{} 3\diamo{} is a useful diagnostic. Many hands can risk a third to take the pot from two live cards. Against an overbet the weakest hands can leave, and the king is unlikely to go anywhere. The button needs fewer hands in the betting range.\par
\take{Every simplified size needs its own checking range. Copying one frequency across three prices discards the main adjustment.}
\Needspace{16\baselineskip}\section{Why a universal quarter fails}\label{sec:47}
\contextline{Three-bet pots   /   Shared flop menus}
\par\medskip\noindent\begin{minipage}{\linewidth}\captionof{table}{Shared menu experiment. Betting rates in \%, signed cost in \% pot.}\label{data:menus1}\small\setlength{\tabcolsep}{4pt}\renewcommand{\arraystretch}{1.22}\setlength{\parindent}{0pt}
\footnotesize\setlength{\tabcolsep}{2pt}\noindent\begin{tabular*}{\linewidth}{@{\extracolsep{\fill}}lrrrrrrrr@{}}\toprule \textbf{ID} & \textbf{Sizes} & \textbf{N} & \textbf{Full bet} & \textbf{New bet} & \textbf{Mean} & \textbf{Neg.} & \textbf{Max} & \textbf{Board}\\\midrule 
T1 & 25 & 25 & 60.3 & 65.3 & 0.802 & 3 & 2.660 & T\spade{} 5\heart{} 3\diamo{}\\
T1 & 25+75 & 25 & 60.3 & 58.4 & -0.004 & 18 & 0.182 & K\spade{} 8\heart{} 3\diamo{}\\
T1 & 50 & 25 & 60.3 & 57.4 & -0.034 & 15 & 0.698 & T\spade{} 5\heart{} 3\diamo{}\\
T1 & 75 & 25 & 60.3 & 46.3 & -0.265 & 22 & 0.326 & K\spade{} 9\heart{} 2\diamo{}\\
T3 & 25 & 25 & 78.2 & 83.1 & 1.038 & 6 & 3.381 & T\spade{} 5\heart{} 3\diamo{}\\
T3 & 25+75 & 25 & 78.2 & 77.8 & 0.072 & 10 & 0.433 & T\spade{} 9\heart{} 5\diamo{}\\
T3 & 50 & 25 & 78.2 & 71.2 & 0.130 & 11 & 1.180 & T\spade{} 5\heart{} 3\diamo{}\\
T3 & 75 & 25 & 78.2 & 59.6 & 0.230 & 9 & 1.270 & K\spade{} 9\heart{} 2\diamo{}\\
\bottomrule\end{tabular*}\par \end{minipage}\par\medskip
On T\spade{} 5\heart{} 3\diamo{} the quarter-only menu costs T3 about 3.38\% of a 16.5 bb pot, roughly 0.56 bb. T1 also pays its highest quarter-only cost here. An overpair can often ask Tx for more while the ten is still top pair. A large number of overcards can change the customer on the next street.\par
Keeping both a quarter and three quarters reduces the largest observed cost in T3 to 0.43\% of the initial pot. These are optimised policies. The experiment says little about how often someone will put the wrong combinations in each group.\par
In T1 the shared B75 menu has a negative mean cost. If the blind checks, BTN has lost its small stab too. That change in the other seat is enough to complicate any reading of negative costs as a gain from tying one’s own hands.\par
\take{Test a proposed simplification on the board where its missing size has the clearest customer. A good mean can hide an expensive exception.}
\Needspace{9\baselineskip}\section{A rule that can be tested}\label{sec:48}
\contextline{BTN vs BB   /   Changing the button’s regular opening bet}
The rule under test allows a third on paired, monotone, A low and K low flops. It allows 125\% on exactly two high ranks, whether or not one is an ace. The remaining families use 75\%, including three high ranks. Apply the paired and monotone tests first.\par
The family row in the shared experiment has a mean cost of 0.032\% of the pot, with negative signs on 13 of 25 boards. To reduce the ambiguity about the blind’s options, the next comparisons explicitly retain the blind’s 33, 50, 75 and 125\% leads. The button can check, use its assigned size or go all-in. A half-pot alternative has the same treatment. The raise parameter remains 50. Both players adjust.\par
\begin{equation}\label{eq:loss}
 d_i(m)=100\,\frac{V_i(\mathrm{full})-V_i(m)}{5.5},\qquad
 \bar d(m)=\frac{1}{n}\sum_{i=1}^n d_i(m).
\end{equation}
Here V is the button’s flop-start EV in bb. A difference of 0.1 in the tables corresponds to 0.0055 bb. We compare each restricted menu with its own full-menu control under the same settings.\par
\par\medskip\noindent\begin{minipage}{\linewidth}\captionof{table}{Signed changes in BTN EV, percentage points of initial pot.}\label{data:testall}\small\setlength{\tabcolsep}{4pt}\renewcommand{\arraystretch}{1.22}\setlength{\parindent}{0pt}
\noindent\begin{tabular*}{\linewidth}{@{\extracolsep{\fill}}lrrrrr@{}}\toprule \textbf{Menu} & \textbf{Mean} & \textbf{Median} & \textbf{Smallest} & \textbf{Largest} & \textbf{Under 0}\\\midrule 
By family & 0.029 & 0.004 & -0.065 & 0.287 & 10\\
Half pot & 0.096 & 0.049 & -0.131 & 0.724 & 9\\
\bottomrule\end{tabular*}\par \end{minipage}\par\medskip
The 25 selected cases are different from the earlier panel. Small negative estimates are possible with numerical variation and a game in which rake depends on play. They are included in the mean. Treat near-zero differences as unresolved.\par
\take{The test measures the value of having a price available after reoptimisation. It gives no guarantee about the cost of misplaying the remaining hands.}
\Needspace{21\baselineskip}\section{When two high ranks mislead}\label{sec:49}
\contextline{Selected boards   /   First thirteen cases}
\par\medskip\noindent\begin{minipage}{\linewidth}\captionof{table}{BTN EV change. Positive values are costs in \% of the initial pot.}\label{data:test0}\small\setlength{\tabcolsep}{4pt}\renewcommand{\arraystretch}{1.22}\setlength{\parindent}{0pt}
\noindent\begin{tabular*}{\linewidth}{@{\extracolsep{\fill}}lrrrr@{}}\toprule \textbf{Board} & \textbf{Family} & \textbf{Plan size} & \textbf{Plan cost} & \textbf{B50 cost}\\\midrule 
A\spade{} K\diamo{} 7\heart{} & A + high & 125 & -0.056 & 0.724\\
A\spade{} Q\heart{} 6\heart{} & A + high & 125 & -0.053 & 0.685\\
A\spade{} T\spade{} 3\diamo{} & A + high & 125 & -0.015 & 0.451\\
K\spade{} J\diamo{} 5\heart{} & Two high & 125 & 0.085 & 0.062\\
Q\spade{} T\heart{} 8\diamo{} & Two high & 125 & 0.287 & 0.044\\
K\spade{} Q\heart{} 6\heart{} & Two high & 125 & -0.065 & 0.089\\
A\spade{} Q\spade{} J\heart{} & Three high & 75 & -0.024 & -0.013\\
J\spade{} T\heart{} 9\diamo{} & Two high & 125 & 0.193 & -0.055\\
A\spade{} 8\heart{} 3\diamo{} & A low & 33 & 0.004 & 0.08\\
A\spade{} 6\spade{} 2\heart{} & A low & 33 & 0.013 & 0.0\\
K\spade{} 7\heart{} 2\diamo{} & K low & 33 & 0.0 & 0.005\\
K\spade{} 8\spade{} 4\heart{} & K low & 33 & 0.024 & -0.04\\
Q\spade{} 7\heart{} 3\diamo{} & Q or J & 75 & -0.042 & -0.044\\
\bottomrule\end{tabular*}\par \end{minipage}\par\medskip
On A\spade{} K\diamo{} 7\heart{} the half-pot alternative gives up 0.724\% of the pot. The larger size can charge weak aces with a range that still has AA, KK and AK. The button can also decline to bet with the many weaker hands that have little need to invest.\par
Q\spade{} T\heart{} 8\diamo{} lands in the same pricing family. Here J9 is already a straight. The blind can hold two pair and several pair-plus-draw hands. A large price has considerably less appeal for ordinary one-pair hands. In this test the family rule costs 0.287\%, compared with 0.044\% for half pot.\par
J\spade{} T\heart{} 9\diamo{} illustrates a naming trap. Nine does not meet the high-card cutoff of ten. The flop qualifies for 125\% in this rule despite all three ranks being connected. KQ and Q8 already have straights, as does 87. The count of high cards has lost the feature that makes this board dangerous.\par
\take{When a two-high flop already permits several straights, test an intermediate price before relying on the broadway shortcut.}
\Needspace{20\baselineskip}\section{Low cards that fight back}\label{sec:50}
\contextline{Selected boards   /   Remaining twelve cases}
\par\medskip\noindent\begin{minipage}{\linewidth}\captionof{table}{BTN EV change. Positive values are costs in \% of the initial pot.}\label{data:test1}\small\setlength{\tabcolsep}{4pt}\renewcommand{\arraystretch}{1.22}\setlength{\parindent}{0pt}
\noindent\begin{tabular*}{\linewidth}{@{\extracolsep{\fill}}lrrrr@{}}\toprule \textbf{Board} & \textbf{Family} & \textbf{Plan size} & \textbf{Plan cost} & \textbf{B50 cost}\\\midrule 
J\spade{} 8\heart{} 4\heart{} & Q or J & 75 & -0.044 & 0.158\\
T\spade{} 6\heart{} 2\diamo{} & T or 9 & 75 & -0.042 & 0.071\\
9\spade{} 7\spade{} 4\heart{} & T or 9 & 75 & 0.002 & 0.049\\
8\spade{} 5\heart{} 2\diamo{} & 8 or lower & 75 & -0.064 & 0.093\\
7\spade{} 5\heart{} 3\diamo{} & 8 or lower & 75 & 0.073 & -0.031\\
6\spade{} 5\spade{} 3\heart{} & 8 or lower & 75 & 0.209 & -0.002\\
K\spade{} K\heart{} 5\diamo{} & Paired & 33 & 0.007 & 0.1\\
7\spade{} 7\heart{} 2\diamo{} & Paired & 33 & 0.069 & -0.075\\
9\spade{} 3\heart{} 3\diamo{} & Paired & 33 & 0.107 & -0.131\\
Q\spade{} 9\spade{} 5\spade{} & Mono & 33 & 0.027 & -0.029\\
A\spade{} 8\spade{} 3\spade{} & Mono & 33 & 0.049 & 0.058\\
7\spade{} 5\spade{} 2\spade{} & Mono & 33 & -0.031 & 0.16\\
\bottomrule\end{tabular*}\par \end{minipage}\par\medskip
The comparison between 8\spade{} 5\heart{} 2\diamo{} and 6\spade{} 5\spade{} 3\heart{} helps explain why the low group needs a second look. On 852 no starting hand has a straight. On 653 the blind can have 74 or 42, and the two spades create more strong replies. A bet that collects from one pair on the first board faces a different set of raises on the second.\par
The penalty for the prescribed B75 on 653 is about 0.21\% of the pot. The B50 estimate is close to zero. On 852 the small negative estimate for B75 cannot establish that removing sizes helps. It does suggest that this board gives little reason to retain a complicated menu for its own sake.\par
The paired flops vary too. In the earlier sample, 8\spade{} 2\heart{} 2\diamo{} was the most expensive case for the family rule. A third captures the idea of betting often, but the full strategy uses half pot heavily there.\par
\take{Classify connectivity after rank height. Make room for exceptions where the blind’s strongest hands are easy to name.}
\Needspace{9\baselineskip}\section{A separate sample of physical deals}\label{sec:51}
\contextline{75 sampled flops   /   73 distinct suit classes}
We drew without replacement from physical deals after excluding the suit classes in the two 25-board panels. Two different deals can have the same canonical representation. The family assignment stayed fixed. No three-high flop appeared. The family means below therefore describe an uneven set of observations.\par
\par\medskip\noindent\begin{minipage}{\linewidth}\captionof{table}{Independent board selection, signed EV costs (\% pot).}\label{data:random}\small\setlength{\tabcolsep}{4pt}\renewcommand{\arraystretch}{1.22}\setlength{\parindent}{0pt}
\noindent\begin{tabular*}{\linewidth}{@{\extracolsep{\fill}}lrrrrrr@{}}\toprule \textbf{Family} & \textbf{N} & \textbf{Plan} & \textbf{Plan mean} & \textbf{B50 mean} & \textbf{Plan max} & \textbf{B50 max}\\\midrule 
All 75 & 75 & - & 0.019 & 0.077 & 0.396 & 0.845\\
Paired & 16 & 33 & 0.030 & 0.015 & 0.125 & 0.169\\
Mono & 3 & 33 & -0.008 & 0.101 & 0.000 & 0.180\\
A low & 7 & 33 & 0.015 & 0.018 & 0.027 & 0.107\\
K low & 6 & 33 & 0.110 & 0.052 & 0.396 & 0.131\\
Q or J & 10 & 75 & 0.010 & 0.038 & 0.160 & 0.142\\
T or 9 & 9 & 75 & -0.003 & 0.062 & 0.062 & 0.325\\
8 or lower & 11 & 75 & 0.023 & 0.009 & 0.222 & 0.118\\
Two high & 8 & 125 & 0.007 & 0.157 & 0.156 & 0.249\\
A + high & 5 & 125 & -0.031 & 0.508 & -0.011 & 0.845\\
\bottomrule\end{tabular*}\par \end{minipage}\par\medskip
The average cost is 0.019\% of the starting pot, about 0.0010 bb, against 0.077\% for B50. The largest family-rule cost is 0.396\% on K\spade{} 9\spade{} 6\heart{}. Both the nine and the six can continue with draws. For example, 87 has eight immediate straight outs before accounting for spades and stronger hands. This is a different situation from a dry K72.\par
\par\medskip\noindent\begin{minipage}{\linewidth}\captionof{table}{Deal-level dispersion and standard errors, \% pot.}\label{data:sampleStats}\small\setlength{\tabcolsep}{4pt}\renewcommand{\arraystretch}{1.22}\setlength{\parindent}{0pt}
\noindent\begin{tabular*}{\linewidth}{@{\extracolsep{\fill}}lrrrrrr@{}}\toprule \textbf{Cost} & \textbf{Mean} & \textbf{SE} & \textbf{Median} & \textbf{Min} & \textbf{Max} & \textbf{Positive}\\\midrule 
Family & 0.019 & 0.009 & 0.011 & -0.127 & 0.396 & 47\\
B50 & 0.077 & 0.017 & 0.033 & -0.091 & 0.845 & 54\\
B50 less family & 0.058 & 0.021 & 0.045 & -0.265 & 0.856 & 46\\
\bottomrule\end{tabular*}\par \end{minipage}\par\medskip
SE is the sample standard deviation divided by the square root of 75. The difference uses paired observations. A rough two-standard-error interval for the mean advantage over B50 is 0.016 to 0.100 percentage points of the pot. It describes deal variation in the remaining frame. It excludes solver error and selection of the rule itself.\par
\take{The menu choice is a small average effect under competent continuation. Study the exceptional boards and expensive hand errors first.}
\Needspace{14\baselineskip}\section{Which boards pay for learning a second price?}\label{sec:52}
\contextline{Paired differences on the 75 sampled deals   /   Family menu compared with B50}
\par\medskip\noindent\begin{minipage}{\linewidth}\captionof{table}{Family EV minus B50 in \% pot. Counts outside ±0.01\% pot.}\label{data:concentration}\small\setlength{\tabcolsep}{4pt}\renewcommand{\arraystretch}{1.22}\setlength{\parindent}{0pt}
\noindent\begin{tabular*}{\linewidth}{@{\extracolsep{\fill}}lrrrrrrr@{}}\toprule \textbf{Deals} & \textbf{N} & \textbf{Mean} & \textbf{Median} & \textbf{Worst} & \textbf{Best} & \textbf{Wins} & \textbf{Losses}\\\midrule 
All & 75 & 0.058 & 0.045 & -0.265 & 0.856 & 43 & 28\\
B33 & 32 & -0.007 & 0.010 & -0.265 & 0.180 & 16 & 13\\
B75 & 30 & 0.024 & 0.024 & -0.231 & 0.382 & 15 & 14\\
B125 & 13 & 0.299 & 0.242 & -0.062 & 0.856 & 12 & 1\\
No A + high & 70 & 0.024 & 0.031 & -0.265 & 0.382 & 38 & 28\\
No B125 & 62 & 0.008 & 0.010 & -0.265 & 0.382 & 31 & 27\\
\bottomrule\end{tabular*}\par \end{minipage}\par\medskip
The family plan beats B50 by 0.058\% pot on average. Remove the 13 deals assigned B125 and the margin falls to 0.008\%. The mean on those 13 alone is 0.299\%. Twelve of them favour B125 by more than 0.01\% pot. One favours half pot by the same test.\par
The other groups tell a different story. On the 32 deals assigned B33 the mean slightly favours B50, although the median slightly favours B33. On the 30 deals assigned B75, there are 15 clear gains and 14 losses under the stated tolerance. Small solver discrepancies could change close counts. The tolerance is descriptive.\par
\topic{What to learn first}
For a player who already knows a half-pot strategy, the best candidate for further study here is the expensive bet on exactly two broadways. First test which top pairs can still pay and which blocking hands would prefer a smaller bet. The experiment permits one regular size on each board plus all-in. It does not measure the benefit of adding B125 alongside B50, or how well a human will select the hands.\par
\take{Allocate the next drill to the places where the simplified strategy is most costly. Check whether the apparent advantage survives removing a small high-impact group.}
\Needspace{9\baselineskip}\section{Which errors deserve study time?}\label{sec:53}
\contextline{From conditional EV to a training priority}
\par\medskip\noindent\begin{minipage}{\linewidth}\setlength{\parskip}{0pt}
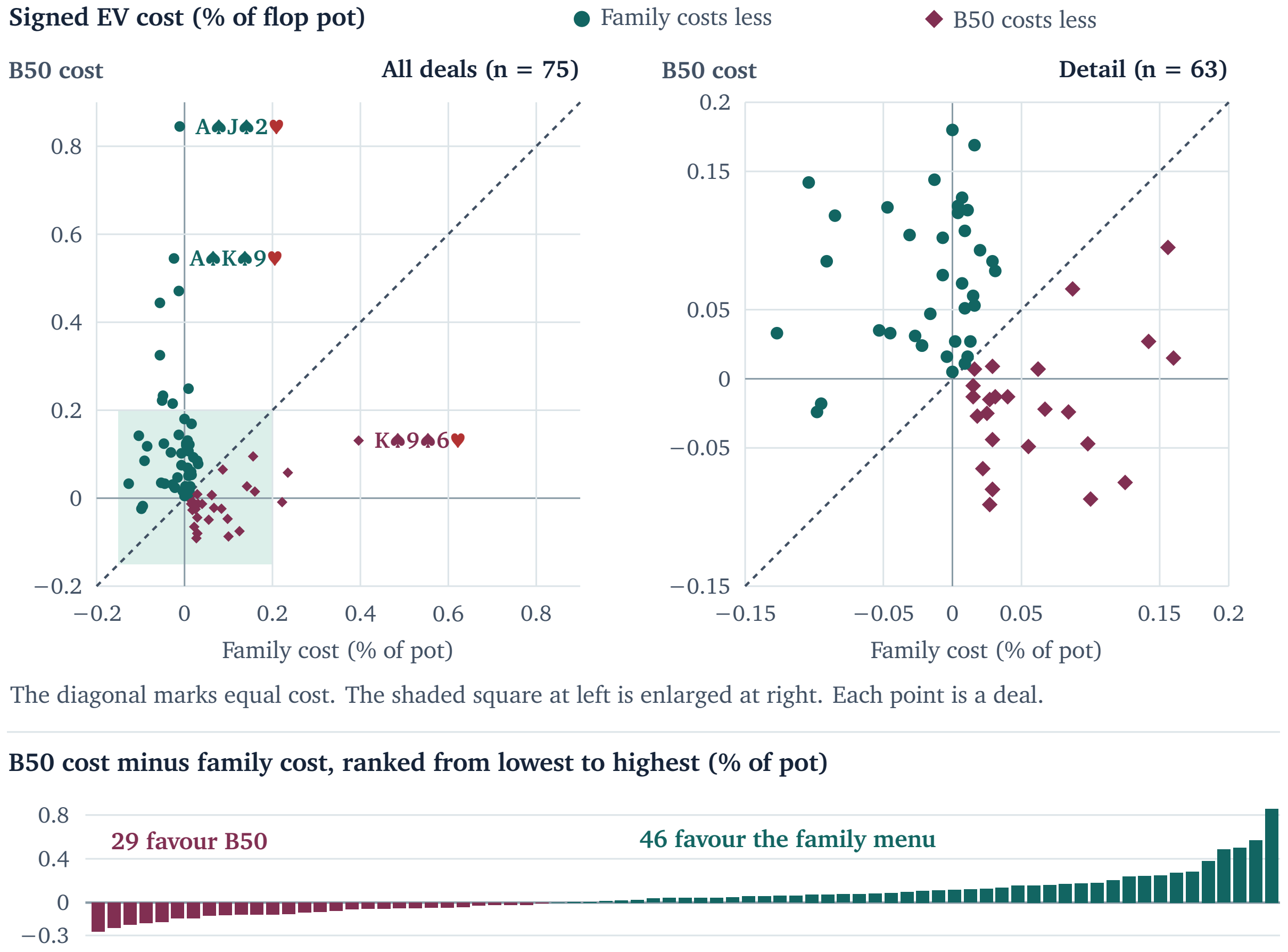
\captionof{figure}{The family menu costs less than B50 on 46 of 75 deals. It saves the most on A\spade{}J\spade{}2\heart{}.}\label{plot:audit}\par\noindent\centering
\end{minipage}\par\medskip
An EV loss of 0.81 bb with K\heart{}T\heart{} in Appendix D is conditional on reaching a particular river. A menu loss of 0.0010 bb is averaged at the flop. These quantities measure different things. Ranking them directly would give a rare river too much weight.\par
A useful review log records the opportunity count, the error rate at that opportunity and the mean cost when wrong. For example, suppose an error worth 0.4 bb is made in 6 of 30 relevant decisions over 10,000 hands. Its observed cost is 2.4 bb, or 0.024 bb per hundred hands. This is an illustration with hypothetical counts.\par
The log should also record what caused the error. Missing a value bet because the customer disappeared is a transferable diagnosis. Failing to reproduce a 56\% mix in a single trial is not measurable from that trial. For repeated close choices, compare distributions across a family of similar hands.\par
\take{Estimate recurrence from your own hands. Use the solver to price the error and the surrounding examples to find a correction you can repeat.}
\chapter{Data, estimands and reproducibility}\label{ch:IX}
Tables~\ref{data:scope} and~\ref{data:sampleStats} address different levels of aggregation. A decision tree can supply thousands of hand observations. The sampling unit in the sizing comparison is a single flop deal, paired across menus. Equations~\eqref{eq:bet} and~\eqref{eq:call} instead hold one public deal fixed and enumerate the opponent's possible private cards.
\Needspace{9\baselineskip}\section{The game and its coverage}\label{sec:54}
\contextline{GTO Fisher   /   Six seats, 100 bb, NL50, cold calls and small-blind limps enabled}
The preflop order is UTG, HJ, CO, BTN, SB and BB. In the sequences f means fold, c call, x check and b an investment to the stated total in blinds. Players who have folded are skipped when the action returns. The final three columns count archived primary trees. Zero means the later street was outside the sample.\par
\par\medskip\noindent\begin{minipage}{\linewidth}\captionof{table}{Preflop sequence, remaining effective stack and archived primary trees.}\label{data:scope}\small\setlength{\tabcolsep}{4pt}\renewcommand{\arraystretch}{1.22}\setlength{\parindent}{0pt}
\footnotesize\setlength{\tabcolsep}{2pt}\noindent\begin{tabular*}{\linewidth}{@{\extracolsep{\fill}}lrrrrrrr@{}}\toprule \textbf{ID} & \textbf{Sequence} & \textbf{OOP} & \textbf{IP} & \textbf{Stack} & \textbf{Flop} & \textbf{Turn} & \textbf{River}\\\midrule 
S1 & b2.5ffffc & BB & UTG & 97.5 & 274 & 974 & 576\\
S2 & fb2.5fffc & BB & HJ & 97.5 & 184 & 0 & 0\\
S3 & ffb2.5ffc & BB & CO & 97.5 & 184 & 0 & 0\\
S4 & fffb2.5fc & BB & BTN & 97.5 & 1755 & 1182 & 3989\\
S5 & ffffb3c & SB & BB & 97.0 & 192 & 1291 & 672\\
S6 & ffb2.5cff & CO & BTN & 97.5 & 184 & 765 & 430\\
S7 & b2.5ffcff & UTG & BTN & 97.5 & 184 & 0 & 0\\
S8 & fffb2.5cf & SB & BTN & 97.5 & 184 & 0 & 0\\
L1 & ffffcx & SB & BB & 99.0 & 184 & 765 & 0\\
L2 & ffffcb4c & SB & BB & 96.0 & 184 & 0 & 0\\
T1 & fffb2.5fb12c & BB & BTN & 88.0 & 192 & 1412 & 720\\
T2 & fffb2.5b11fc & SB & BTN & 89.0 & 184 & 0 & 0\\
T3 & ffb2.5b7.5ffc & CO & BTN & 92.5 & 212 & 582 & 528\\
T4 & b2.5ffb7.5ffc & UTG & BTN & 92.5 & 184 & 0 & 0\\
T5 & ffb2.5ffb12c & BB & CO & 88.0 & 184 & 0 & 0\\
T6 & ffffb3b10c & SB & BB & 90.0 & 184 & 0 & 0\\
F1 & fffb2.5fb12b24c & BB & BTN & 76.0 & 184 & 461 & 0\\
F2 & ffb2.5b7.5ffb20c & CO & BTN & 80.0 & 184 & 0 & 0\\
\bottomrule\end{tabular*}\par \end{minipage}\par\medskip
The archive contains 5,017 primary flop trees, 575 alternate flop menus, 265 experimental flop trees, 7,432 turn trees and 6,915 river trees. The 265 include fifteen baseline checks and ten sets of 25 changes. These categories sum to 20,204. They are related computations, far from independent observations.\par
The 469 supplementary solver responses cover 357 distinct configurations when we group requests across hands and actions on the current street. Several queries revisit a tree or examine different nodes within it. We count responses separately from trees to avoid double counting. All results in this study come from solver output.\par
\take{Read an absent street as missing evidence. Only the button against the big blind has full flop coverage.}
\Needspace{9\baselineskip}\section{Three sources of evidence beyond the flop}\label{sec:55}
\contextline{Starting boards, next cards and the role of an action history}
\textbf{Primary archive.} The 7,432 turn trees start from 13 unique flop strings and contain 416 distinct four-card strings. The 6,915 river trees start from 11 flops and 28 four-card prefixes, with 1,282 distinct five-card strings. A complete panel expands a shared turn into 48 river cards using suit multiplicities. We use these panels to measure sensitivity within a history. We never treat the individual cards as independent starting flops.\par
\textbf{Matched validation.} The additional 120 rank triples are disjoint from the primary later-street flops by rank. Seven single-node queries per triple give 600 turn and 240 river decisions. These 840 responses are counted separately from the 20,204 primary trees and the 469 supplementary responses. They measure the BB strategy before any money goes in on the new street. A later response or an exact-hand query would answer a different question.\par
\textbf{Benchmark replay.} A separate set of 500 deals draws a matchup uniformly from 18, a side uniformly from two and a flop from the deck. It draws each private hand from the flop-root range, removing conflicts, and deals turn and river without replacement. The designated side takes the solver’s most frequent action with its actual hand. The opponent samples the solver policy. We use only the resulting reference path for each deal. No additional paths through the same deal enter the transfer tables.\par
The 338 deals reaching a turn and 252 reaching a river supply one root each. For exact action values we also use IP decisions following a check. In each row, \emph{Flops} and \emph{Ranks} count suit-isomorphism classes and unordered rank patterns, respectively. Categories with fewer than ten observations are omitted. Those deals still contribute to the totals. Benchmark comparisons include only hands that reached the relevant street. They cannot isolate the effect of bet size or recover the natural frequency of each preflop line.\par
\take{Use the primary archive for next-card maps, the new sample for changes on identical cards and the replay for a check across preflop games.}
\Needspace{9\baselineskip}\section{Repeating the matched tests}\label{sec:56}
\contextline{One rank triple, one suit layout and predetermined changes to the action}
Start with the 1,755 BTN versus BB representatives. Keep unpaired rainbow or two-tone boards where both B33 and B75 have at least 2\% use after a check. This leaves 762 layouts and 230 distinct rank triples. Eight of those triples also appear among the 13 starting ranks of the primary later-street panels. Removing the overlap leaves 222 eligible triples. Group the lexicographically sorted boards by their ordered ranks. With Python’s random generator seeded at 734131, sample 120 sorted keys without replacement. In draw order choose one eligible layout uniformly for that key. The comparison gives each selected triple equal weight and is conditional on two active flop prices.\par
For a pairing turn choose the first suit absent from the flop in the order clubs, diamonds, hearts, spades. After B33 called query the top, middle and bottom cards pairing. Repeat the middle turn after B75 called and after two checks. In the same loop sample two unused ranks without replacement from ace down to deuce for the other runout. Use the absent suit for its turn and choose its river suit from spades, hearts, diamonds, clubs uniformly. After B33 called, compare two turn checks with B75 called on this second runout. The same river card appears in both queries.\par
The remaining 102 eligible rank triples form a disjoint check of the flop range gap. In sorted key order we draw one eligible layout per triple with seed 731240. We compare the distance from the top to the middle rank with the distance from the middle to the bottom, taking the ace as 14. This secondary comparison uses the original flop data only.\par
The last 60 deals were held out for the binary screens in Chapter IV. We chose the thresholds after inspecting the initial portion of the first half. The remaining paired comparisons use all 120. The companion lists the runouts in draw order. These comparisons give each path equal weight regardless of how often it occurs. Some forced lines have low reach probabilities.\par
\topic{Hand groups and board counts}
For hand comparisons we use strategy and combination mass at the selected node. Group rates weight classes by their mass within a board. Unless specified, comparing two groups requires both and retains classes with at least 0.10 weighted combinations. The rank-content calculation instead includes all reported mass. Each eligible flop layout gets one vote in matched hand tables. The suit and paired-rank tests average layouts within ranks first. These are descriptive denominators. Repeating a rank pattern in different suits adds no independent evidence about the rank.\par
On five-card boards without pairs or a possible flush, starting-hand ranks identify the made hands used in the river group tests. A board must also allow the relevant comparison at the named node. We average eligible lines and matchups at a board, then boards within each starting flop. These tests give each distinct recorded river string equal weight within a flop. The full next-card maps use physical multiplicities instead. A row in the river fold table requires at least 30 representatives and three starting flops.\par
\take{A matched board holds public cards fixed. Altering a price still changes the ranges, the pot and the stack together.}
\Needspace{9\baselineskip}\section{Testing a texture shortcut}\label{sec:57}
\contextline{Prediction error after withholding all suit layouts of one rank pattern}
For the prediction exercise, group every flop by its unordered triple of ranks with repeated ranks retained. Hold out one group at a time. Predict each target with the physical-deal weighted mean from the remaining members of its cell. Drop the latest feature if the cell is empty and repeat until it has support. Every rank pattern is held out once. Multiply the absolute error of each prediction by its deck multiplicity before computing the summaries.\par
The refinements are cumulative. Start with the ten families, add the suit count, then whether two private cards can already make a straight. Finally, group boards by their highest card (A, K, Q, J/T or 9 and below). For paired boards also distinguish whether the first two ranks in descending order match. The target is a board-conditional frequency. The exercise measures how well one can reconstruct a strategy statistic, with no inference about learning outcomes.\par
The features were motivated by the full archive. Removing suits of the same ranks from the fitted means prevents direct lookup, but it does not remove all selection bias from choosing those features. A fresh game at a different stack or rake remains untested.\par
\take{Report prediction error against a simple starting point. A lower mean error need not improve the hit rate at every tolerance.}
\Needspace{9\baselineskip}\section{Betting abstraction and notation}\label{sec:58}
\contextline{A finite action set at each street}
In a limped or single-raised pot the regular sizes are 33, 50, 75 and 125\% on the flop, then 33, 75 and 125\%. In three-bet pots they are 25, 50 and 75\%, then 33, 75 and 125\%, then 33 and 75\%. In four-bet pots the flop offers 25 and 50\%, followed by 50\% on later streets. The all-in flag is enabled. Regular raises use a 50\% parameter except in the four-bet requests, where no regular raise list is specified.\par
Amounts in a history are in blinds, rounded to the available chip increment. A stack limit can merge a proposed bet with a shove. Small denotes the first available bet. The 60+ column adds bets and shoves that reach at least 60\% of the current pot using actual amounts. It can be zero in a game with frequent all-ins.\par
A strategy at the start of a street is conditional on the earlier specified menus and actions. Solving a later street from a previous history does not establish one globally consistent equilibrium of the entire unrestricted game. We use action EV within the same decision to price local alternatives.\par
\take{An omitted size has no measured EV in that tree. A zero frequency is different from an unavailable action.}
\Needspace{9\baselineskip}\section{Board weighting}\label{sec:59}
\contextline{What a typical flop means in this report}
A 52-card deck yields 22,100 distinct three-card flops before accounting for suit symmetry. Relabelling suits gives 1,755 representative boards. Let m be the physical multiplicity, D the full set of representatives, S the analysis sample and s the stratum. We estimate a board average of a quantity q as follows.\par
\begin{equation}\label{eq:boards}
 \widehat q=\frac{\sum_{i\in S} w_i q_i}{\sum_{i\in S} w_i},
 \qquad w_i=m_i\frac{\sum_{j\in D_{s(i)}}m_j}{\sum_{j\in S_{s(i)}}m_j}.
\end{equation}
The button against the big blind uses the full set. Each other matchup uses the same 184 representatives, with post-stratification by paired status, suit count and top rank grouped as ace, king, queen, jack or ten, and nine or lower. All strata with positive deck mass appear. Extra targeted solves are retained for individual examples but excluded from these averages.\par
This corrects the mass of broad strata. It cannot guarantee that the few three-high or connected boards inside each stratum represent all of their neighbours. The ten strategic families are a separate classification. Sample sizes within them are printed in the seat tables.\par
These weights describe board deals from a fresh deck. Conditional preflop ranges can change the probability of a particular board through card removal. The tables answer what a strategy looks like on the specified boards, without modelling the frequency of those preflop encounters.\par
\take{Use cross-seat differences of a few points cautiously, especially in a family represented by only four boards.}
\Needspace{9\baselineskip}\section{Three ways to average the same decision}\label{sec:60}
\contextline{The chance to act matters}
Let x be the OOP check probability on a board and q the IP bet frequency after that check. IP mean is the board average of q. IP given X divides the average of x times q by the average of x. X then bet is the average of x times q itself. Only OOP bets, X then bet and Both X are mutually exclusive events that exhaust the flop.\par
\par\medskip\noindent\begin{minipage}{\linewidth}\captionof{table}{Distribution of the first bet per board deal, with local action weights (\%).}\label{data:event0}\small\setlength{\tabcolsep}{4pt}\renewcommand{\arraystretch}{1.22}\setlength{\parindent}{0pt}
\noindent\begin{tabular*}{\linewidth}{@{\extracolsep{\fill}}lrrrrr@{}}\toprule \textbf{ID} & \textbf{OOP bets} & \textbf{IP mean} & \textbf{IP given X} & \textbf{X then bet} & \textbf{Both X}\\\midrule 
S1 & 12.7 & 58.1 & 60.3 & 52.6 & 34.7\\
S2 & 12.0 & 57.4 & 59.0 & 52.0 & 36.1\\
S3 & 6.8 & 53.5 & 54.0 & 50.3 & 42.9\\
S4 & 4.0 & 51.0 & 51.1 & 49.0 & 46.9\\
S5 & 34.5 & 38.6 & 38.5 & 25.2 & 40.3\\
S6 & 20.7 & 51.6 & 52.9 & 42.0 & 37.3\\
S7 & 26.4 & 49.5 & 52.2 & 38.4 & 35.2\\
S8 & 22.2 & 43.8 & 44.7 & 34.8 & 43.0\\
L1 & 58.8 & 34.3 & 42.0 & 17.3 & 23.9\\
L2 & 16.4 & 42.2 & 43.0 & 36.0 & 47.6\\
\bottomrule\end{tabular*}\par \end{minipage}\par\medskip
In L1 the big blind bets 34.3\% on an average board inspected after a check. Giving more weight to the boards on which the small blind actually checks increases that figure to 42.0\%. In just 17.3\% of the modelled deals does the sequence check then bet occur. All three results describe the same strategy.\par
\par\medskip\noindent\begin{minipage}{\linewidth}\captionof{table}{Distribution of the first bet per board deal, with local action weights (\%).}\label{data:event1}\small\setlength{\tabcolsep}{4pt}\renewcommand{\arraystretch}{1.22}\setlength{\parindent}{0pt}
\noindent\begin{tabular*}{\linewidth}{@{\extracolsep{\fill}}lrrrrr@{}}\toprule \textbf{ID} & \textbf{OOP bets} & \textbf{IP mean} & \textbf{IP given X} & \textbf{X then bet} & \textbf{Both X}\\\midrule 
T1 & 56.7 & 48.5 & 49.0 & 21.2 & 22.1\\
T2 & 67.1 & 44.0 & 51.0 & 16.8 & 16.1\\
T3 & 7.9 & 75.1 & 77.5 & 71.4 & 20.7\\
T4 & 5.3 & 74.6 & 76.1 & 72.1 & 22.7\\
T5 & 58.4 & 46.2 & 50.6 & 21.1 & 20.6\\
T6 & 12.1 & 56.0 & 57.6 & 50.7 & 37.3\\
F1 & 5.6 & 72.3 & 73.8 & 69.7 & 24.7\\
F2 & 71.6 & 41.6 & 46.6 & 13.2 & 15.2\\
\bottomrule\end{tabular*}\par \end{minipage}\par\medskip
T2 is an important case for review. The button sees fewer checks on the high flops that the small blind attacks most freely. The subset where a check actually occurs contains more opportunities to bet.\par
\take{When comparing a tracker statistic with a board report, match the denominator. A board average and the rate across observed opportunities answer different questions.}
\Needspace{9\baselineskip}\section{Next cards, hands and action paths}\label{sec:61}
\contextline{What the complete next-card panels include}
For each chosen flop history the complete turn panels cover the 49 unseen public-card candidates. On the river the corresponding number is 48. These are board-level experiments before fixing either player’s private cards. Once a player knows two hole cards, the analogous counts are 47 and 46. We preserve multiplicities when equivalent public cards are combined.\par
The tables of later actions average over cards within a start and over eligible starts. They do not weight a start by how often both players reach it. When a response node is unavailable it is omitted from its conditional summary. The turn draw table groups available exact-suit responses under the main recorded size. The missed-draw analysis pools positive hand weights across its specified river set.\par
For the flop defence table the board weight is multiplied by the OOP check rate and the frequency of the specified IP size. These are aggregate node frequencies. All-in raises are included with other raises. A hand-class chart pools suits using the supplied combination weights. A requested exact hand has a separate reach weight, which need not be a probability normalised over the range.\par
\take{A complete set of next cards after one line is still a conditional result. Another line can select entirely different hands.}
\Needspace{9\baselineskip}\section{Reconstructing a decision}\label{sec:62}
\contextline{A reproducible river specification}
Use the preflop sequence fffb2.5fc. Deal K\spade{} 9\heart{} 2\diamo{}, then 5\club{}, then 3\spade{}. Select xb1.8c on the flop, xb6.8c on the turn and x on the river. The button has 88.9 bb left. Enumerate the 1,081 pairs of private cards from the 47 remaining cards. Record the reach and strategy of each button hand. Query the blind’s response at xb17 in the same tree.\par
For a specified defender delete incompatible button hands, leaving 990 legal pairs before range restrictions. Classify each surviving holding by the best five-card showdown hand. Weight it by its presence and the probability of b17. The call calculation uses these unnormalised masses. For a specified bettor, reverse the removal and use the blind’s response weights at xb17. The bet calculation normalises over the remaining blind hands and assumes a fold to each raise.\par
The original flop equity calculation enumerates remaining runouts with card removal. The exact-river comparison here does not require a runout model. Tiny deviations can arise from rounded strategy records, card weights and differences between folding to all raises and optimal continuation.\par
\take{To audit a blocker claim, reproduce one betting range and one response. Verify the chip calculation before explaining the strategy.}
\Needspace{9\baselineskip}\section{Experimental limits}\label{sec:63}
\contextline{What can be inferred from a change in the game}
Seat changes and stack experiments use explicit preflop hand weights. The export rounds to three decimals and drops weights below 0.01. The baseline uses the stored preflop game. Small discrepancies can therefore reflect export precision as well as the intervention. The tests use up to 25 deliberately selected boards with equal weights. For the CO open against the BTN cold call, eight swapped boards lack a matching original and are excluded from both means. No result is a population estimate of the monetary value of position.\par
The separate sizing sample uses Python’s random sampler with seed 79034 over the multiplicity-expanded deck, excluding the two earlier board panels up to suit equivalence. The supplementary tables retain the sampled deals in draw order. Standard errors describe that sampling step alone. They omit numerical approximation, possible correlation in solver errors and uncertainty about any future player’s behaviour.\par
No solver convergence certificate is assumed. Frequencies near indifference can move sharply under a small payoff change. Rake is action dependent. The results should be read as properties of the queried model and configuration. They do not establish a ranking of solvers, a win rate or an exploit against an observed opponent.\par
\par\medskip\noindent\begin{minipage}{\linewidth}\setlength{\parskip}{0pt}
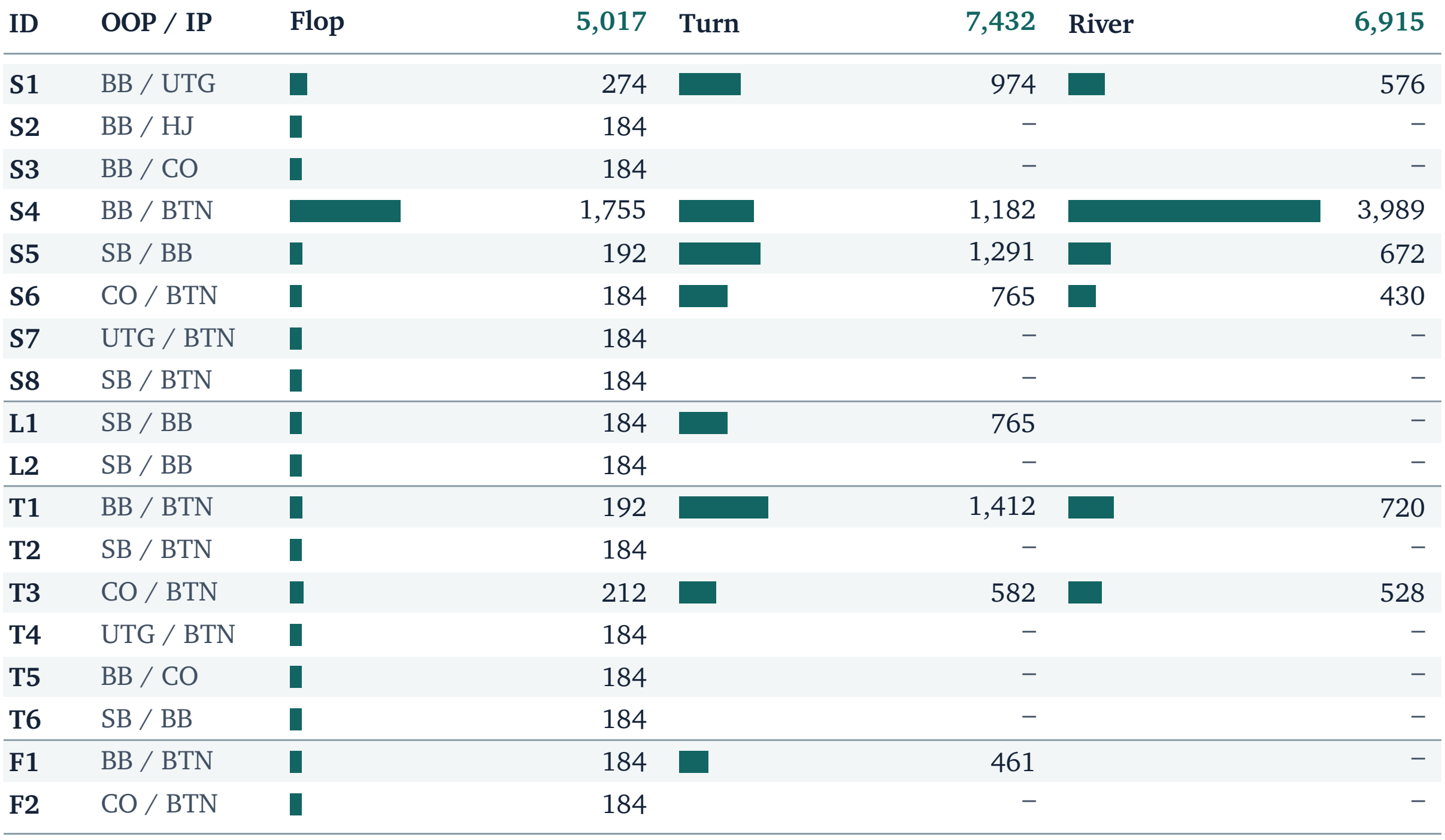
\captionof{figure}{Primary tree counts by matchup. Only six matchups reach the river sample.}\label{plot:coverage}\par\noindent\centering
\end{minipage}\par\medskip
\take{Check a result for sensitivity to plausible changes in range, size and rake before treating a small edge as actionable.}
\chapter{Discussion and conclusions}\label{ch:X}
Board-level frequencies, the cost of a restricted menu and the value of one hand answer different questions. The practical test of a shortcut is what it predicts when the cards change.
\Needspace{9\baselineskip}\section{A study plan organised by what transfers}\label{sec:64}
\contextline{Three passes through the same database}
\textbf{Choose bet sizes for the range.} Start with unpaired rainbow flops and vary only the suits. Across 286 rank triples, adding a flush draw reduces overall betting but barely changes the mean large-bet frequency. Large bets become much rarer when a flush is possible. Next, vary the middle rank on ace-high flops. The group with two high cards uses large bets more often in all 28 matched comparisons.\par
\textbf{Choose the hands.} On 652 of 660 boards, the lowest overpair's betting frequency exceeds that of aces by more than five percentage points. Compare bottom set with top set, then check where the analogy breaks down on boards that allow a straight.\par
\textbf{Update the ranges.} When the turn pairs the board, ask how often each player retained that rank at the flop price. After a large bet and call, start with the middle rank close to the top rank. On the river, identify who last declined to bet. For high and low missed draws, name better hands that might fold. Low misses bet more often on 452 of 484 comparable IP river boards from 11 starting flops.\par
\topic{Three checks before using a rule}
\textbf{Across suits.} The lowest overpair's advantage over aces exceeds five percentage points in every suit layout on 158 of 165 triples. Compare this with kicker effects on low flops, where suits can reverse the decision.\par
\textbf{Across histories.} When the turn pairs the middle card, the big blind's betting frequency reaches 20\% on 98 of 120 turns after a flop check-back and only 70 after a large bet and call. Yet the latter line has the higher mean. A threshold and a mean can rank the lines differently.\par
\textbf{Across pot types.} On 218 simulated rivers, the first player shoves more often but bets less often overall in three-bet pots than in single-raised pots. Consider the effective stack before interpreting a shove.\par
\topic{What is still unresolved}
The comparison with a half-pot plan concentrates much of its value in 13 overbet cases. Rates alone cannot tell us which simplifications cost money. Other stack depths, rake structures, low-reach branches and precise suit effects need their own tests. None of these strategies has been evaluated as a training intervention.\par
\take{For each new hand, record a prediction, the reference group supporting it and one observation that would change your decision. Use the individual deals in Appendix D to audit the reasoning.}
\appendix
\chapter{Matchup tables and strategic comparisons}\label{ch:A}
The seat definitions follow Tables~\ref{data:seats0} and~\ref{data:seats1}. All eighteen matchups use the same classification. Later-street panels follow the sampling convention in Chapter~\ref{ch:IX}.
\Needspace{18\baselineskip}\section{Reading the eighteen matchups}\label{sec:65}
\contextline{First action on the flop   /   Percent of range that bets}
\par\medskip\noindent\begin{minipage}{\linewidth}\captionof{figure}{Featured range betting frequency by flop family (\%).}\label{data:cmap0}\small\setlength{\tabcolsep}{4pt}\renewcommand{\arraystretch}{1.22}\setlength{\parindent}{0pt}
\footnotesize\setlength{\tabcolsep}{2pt}\setlength{\fboxsep}{2pt}\setlength{\tabcolsep}{1.3pt}\noindent
\begin{tabular*}{\linewidth}{@{\extracolsep{\fill}}lrrrrrrrrrr@{}}\toprule \textbf{Family} & \textbf{S1} & \textbf{S2} & \textbf{S3} & \textbf{S4} & \textbf{S5} & \textbf{S6} & \textbf{S7} & \textbf{S8} & \textbf{L1} & \textbf{L2}\\\midrule 
Paired & \colorbox{sea!62}{\makebox[7.65mm]{\color{white}66}} & \colorbox{sea!63}{\makebox[7.65mm]{\color{white}68}} & \colorbox{sea!62}{\makebox[7.65mm]{\color{white}66}} & \colorbox{sea!61}{\makebox[7.65mm]{\color{white}65}} & \colorbox{sea!42}{\makebox[7.65mm]{43}} & \colorbox{sea!33}{\makebox[7.65mm]{33}} & \colorbox{sea!39}{\makebox[7.65mm]{39}} & \colorbox{sea!48}{\makebox[7.65mm]{50}} & \colorbox{sea!49}{\makebox[7.65mm]{51}} & \colorbox{sea!53}{\makebox[7.65mm]{56}}\\
Mono & \colorbox{sea!49}{\makebox[7.65mm]{51}} & \colorbox{sea!45}{\makebox[7.65mm]{47}} & \colorbox{sea!44}{\makebox[7.65mm]{45}} & \colorbox{sea!39}{\makebox[7.65mm]{40}} & \colorbox{sea!19}{\makebox[7.65mm]{16}} & \colorbox{sea!26}{\makebox[7.65mm]{25}} & \colorbox{sea!31}{\makebox[7.65mm]{30}} & \colorbox{sea!39}{\makebox[7.65mm]{39}} & \colorbox{sea!55}{\makebox[7.65mm]{58}} & \colorbox{sea!33}{\makebox[7.65mm]{33}}\\
A low & \colorbox{sea!44}{\makebox[7.65mm]{45}} & \colorbox{sea!44}{\makebox[7.65mm]{45}} & \colorbox{sea!43}{\makebox[7.65mm]{44}} & \colorbox{sea!45}{\makebox[7.65mm]{46}} & \colorbox{sea!33}{\makebox[7.65mm]{33}} & \colorbox{sea!18}{\makebox[7.65mm]{15}} & \colorbox{sea!29}{\makebox[7.65mm]{28}} & \colorbox{sea!31}{\makebox[7.65mm]{30}} & \colorbox{sea!51}{\makebox[7.65mm]{54}} & \colorbox{sea!45}{\makebox[7.65mm]{46}}\\
\bottomrule\end{tabular*}\par \end{minipage}\par\medskip
\par\medskip\noindent\begin{minipage}{\linewidth}\captionof{figure}{Featured range betting frequency by flop family (\%).}\label{data:cmap1}\small\setlength{\tabcolsep}{4pt}\renewcommand{\arraystretch}{1.22}\setlength{\parindent}{0pt}
\footnotesize\setlength{\tabcolsep}{2pt}\setlength{\fboxsep}{2pt}\setlength{\tabcolsep}{1.3pt}\noindent\begin{tabular*}{\linewidth}{@{\extracolsep{\fill}}lrrrrrrrr@{}}\toprule \textbf{Family} & \textbf{T1} & \textbf{T2} & \textbf{T3} & \textbf{T4} & \textbf{T5} & \textbf{T6} & \textbf{F1} & \textbf{F2}\\\midrule 
Paired & \colorbox{sea!62}{\makebox[7.65mm]{\color{white}66}} & \colorbox{sea!67}{\makebox[7.65mm]{\color{white}72}} & \colorbox{sea!75}{\makebox[7.65mm]{\color{white}81}} & \colorbox{sea!76}{\makebox[7.65mm]{\color{white}82}} & \colorbox{sea!59}{\makebox[7.65mm]{\color{white}63}} & \colorbox{sea!66}{\makebox[7.65mm]{\color{white}71}} & \colorbox{sea!71}{\makebox[7.65mm]{\color{white}77}} & \colorbox{sea!71}{\makebox[7.65mm]{\color{white}77}}\\
Mono & \colorbox{sea!36}{\makebox[7.65mm]{36}} & \colorbox{sea!46}{\makebox[7.65mm]{48}} & \colorbox{sea!70}{\makebox[7.65mm]{\color{white}75}} & \colorbox{sea!64}{\makebox[7.65mm]{\color{white}69}} & \colorbox{sea!45}{\makebox[7.65mm]{47}} & \colorbox{sea!45}{\makebox[7.65mm]{47}} & \colorbox{sea!60}{\makebox[7.65mm]{\color{white}64}} & \colorbox{sea!50}{\makebox[7.65mm]{52}}\\
A low & \colorbox{sea!39}{\makebox[7.65mm]{40}} & \colorbox{sea!53}{\makebox[7.65mm]{56}} & \colorbox{sea!57}{\makebox[7.65mm]{60}} & \colorbox{sea!77}{\makebox[7.65mm]{\color{white}84}} & \colorbox{sea!40}{\makebox[7.65mm]{41}} & \colorbox{sea!61}{\makebox[7.65mm]{\color{white}65}} & \colorbox{sea!58}{\makebox[7.65mm]{62}} & \colorbox{sea!63}{\makebox[7.65mm]{\color{white}68}}\\
K low & \colorbox{sea!71}{\makebox[7.65mm]{\color{white}77}} & \colorbox{sea!88}{\makebox[7.65mm]{\color{white}97}} & \colorbox{sea!88}{\makebox[7.65mm]{\color{white}97}} & \colorbox{sea!91}{\makebox[7.65mm]{\color{white}100}} & \colorbox{sea!89}{\makebox[7.65mm]{\color{white}98}} & \colorbox{sea!49}{\makebox[7.65mm]{51}} & \colorbox{sea!91}{\makebox[7.65mm]{\color{white}100}} & \colorbox{sea!88}{\makebox[7.65mm]{\color{white}97}}\\
\bottomrule\end{tabular*}\par \end{minipage}\par\medskip
The featured range is the opener in S1 to S8, SB in L1, BB in L2 and the last preflop raiser in T and F. The heatmaps show its betting rate on each family, acting first when OOP or facing a check when IP. Equal colour need not mean equal size. The two columns labelled Small and 60+ in the following tables identify the first available size and the fraction betting at least 60\% pot for that player.\par
N counts representative boards. Equity and EV refer to the featured range at the start of the flop. The next panel lists individual cases with the other player’s fold and raise responses to the featured player’s small bet. OOP and IP always refer to first opportunities. A dash marks an unavailable observation.\par
In the turn and river panels, each row begins with completed actions in bb. Starts counts distinct four-card boards for the stated line. A different number of starts can mean a different board selection.\par
\take{Compare the same row across seats, then inspect an actual deal. The same total can conceal a different price and an entirely different opponent.}
\Needspace{18\baselineskip}\section{S1. Under the gun against the big blind}\label{sec:66}
\contextline{UTG opens to 2.5   /   BB calls   /   Pot 5.5}
\par\medskip\noindent\begin{minipage}{\linewidth}\captionof{table}{By family (\%)   /   UTG vs BB.}\label{data:potS1}\small\setlength{\tabcolsep}{4pt}\renewcommand{\arraystretch}{1.22}\setlength{\parindent}{0pt}
\noindent
\begin{tabular*}{\linewidth}{@{\extracolsep{\fill}}lrrrrrrr@{}}\toprule \textbf{Family} & \textbf{N} & \textbf{OOP} & \textbf{IP} & \textbf{Small} & \textbf{60+} & \textbf{Eq} & \textbf{EV / pot}\\\midrule 
Paired & 32 & 12.0 & 65.9 & 52.5 & 6.5 & 55.7 & 54.8\\
Mono & 12 & 5.9 & 50.8 & 47.7 & 0.5 & 54.1 & 53.7\\
A low & 17 & 12.8 & 45.3 & 30.1 & 6.9 & 55.3 & 51.7\\
K low & 14 & 1.5 & 70.0 & 56.7 & 0.9 & 56.3 & 58.0\\
Q or J & 25 & 3.8 & 50.8 & 29.7 & 2.2 & 53.6 & 52.3\\
T or 9 & 23 & 21.3 & 46.5 & 16.6 & 8.5 & 50.5 & 47.1\\
8 or lower & 17 & 58.2 & 39.7 & 12.7 & 14.4 & 48.4 & 39.0\\
Two high & 27 & 0.7 & 74.4 & 58.5 & 1.2 & 59.0 & 61.9\\
A + high & 13 & 0.9 & 67.2 & 48.6 & 9.9 & 62.0 & 63.8\\
Three high & 4 & 0.7 & 79.4 & 66.9 & 1.0 & 64.1 & 66.2\\
\bottomrule\end{tabular*}\par \end{minipage}\par\medskip
\par\medskip\noindent\begin{minipage}{\linewidth}\captionof{table}{S1 on selected boards. Fold and raise face the smallest bet (\%).}\label{data:boardsS1}\small\setlength{\tabcolsep}{4pt}\renewcommand{\arraystretch}{1.22}\setlength{\parindent}{0pt}
\noindent\begin{tabular*}{\linewidth}{@{\extracolsep{\fill}}lrrrrrr@{}}\toprule \textbf{Flop} & \textbf{OOP bet} & \textbf{IP bet} & \textbf{Small} & \textbf{60+} & \textbf{Fold} & \textbf{Raise}\\\midrule 
K\spade{} K\heart{} 3\diamo{} & 0.1 & 100.0 & 88.8 & 0.3 & 43.7 & 11.3\\
K\spade{} 9\heart{} 2\diamo{} & 0.5 & 99.1 & 89.2 & 0.8 & 43.2 & 16.8\\
A\spade{} 7\spade{} 2\heart{} & 7.4 & 38.5 & 18.8 & 11.5 & 36.6 & 12.2\\
A\spade{} J\heart{} 2\diamo{} & 5.1 & 55.4 & 54.5 & 0.2 & 50.3 & 16.0\\
A\spade{} K\heart{} 2\diamo{} & 0.0 & 61.5 & 23.5 & 37.7 & – & –\\
Q\spade{} T\heart{} 3\diamo{} & 0.2 & 83.1 & 73.9 & 1.0 & 42.2 & 19.7\\
T\spade{} 5\heart{} 3\diamo{} & 13.1 & 48.7 & 13.8 & 1.1 & 29.5 & 22.1\\
K\spade{} Q\heart{} 4\heart{} & 0.2 & 79.7 & 71.3 & 0.4 & 45.6 & 18.2\\
J\spade{} 9\spade{} 7\heart{} & 13.5 & 51.0 & 50.5 & 0.1 & 34.3 & 21.1\\
8\spade{} 6\heart{} 4\diamo{} & 95.4 & 37.7 & 11.1 & 10.0 & 25.4 & 14.8\\
7\spade{} 6\heart{} 4\diamo{} & 98.8 & 35.8 & 12.3 & 8.2 & – & –\\
K\spade{} 5\spade{} 2\spade{} & 5.3 & 40.3 & 39.9 & 0.1 & 38.6 & 4.8\\
\bottomrule\end{tabular*}\par \end{minipage}\par\medskip
K92 and 764 put pressure on opposite ends of the opening range. UTG’s many high cards make K92 easy to attack cheaply. On 764 two unpaired overcards may have little interest in betting into straights and pairs with redraws. BB leads nearly the entire range on this specific rainbow flop. The UTG response after a check is correspondingly rare.\par
\par\medskip\noindent\begin{minipage}{\linewidth}\captionof{table}{Turn branches with all 49 cards represented (\%).}\label{data:laterS1}\small\setlength{\tabcolsep}{4pt}\renewcommand{\arraystretch}{1.22}\setlength{\parindent}{0pt}
\noindent\begin{tabular*}{\linewidth}{@{\extracolsep{\fill}}lrrrrr@{}}\toprule \textbf{Flop action} & \textbf{Flops} & \textbf{OOP bet} & \textbf{OOP 60+} & \textbf{IP bet} & \textbf{IP 60+}\\\midrule 
xb1.8c & 8 & 2.1 & 0.3 & 51.4 & 39.1\\
xb4.1c & 6 & 7.7 & 0.4 & 47.7 & 39.7\\
xx & 8 & 24.8 & 17.3 & 45.2 & 16.5\\
\bottomrule\end{tabular*}\par \end{minipage}\par\medskip
\par\medskip\noindent\begin{minipage}{\linewidth}\captionof{table}{All river cards in each included start (\%).}\label{data:riverS1}\small\setlength{\tabcolsep}{4pt}\renewcommand{\arraystretch}{1.22}\setlength{\parindent}{0pt}
\noindent\begin{tabular*}{\linewidth}{@{\extracolsep{\fill}}lrrrrrr@{}}\toprule \textbf{Line} & \textbf{Starts} & \textbf{SPR} & \textbf{OOP} & \textbf{OOP 60+} & \textbf{IP} & \textbf{IP 60+}\\\midrule 
xb1.8c/xb11.4c & 3 & 2.64 & 5.6 & 0.6 & 42.8 & 41.3\\
xb1.8c/xb3c & 2 & 6.14 & 10.9 & 1.3 & 42.7 & 35.8\\
xb1.8c/xb6.8c & 1 & 3.92 & 2.6 & 1.1 & 44.6 & 34.1\\
xb1.8c/xx & 6 & 10.52 & 40.0 & 20.3 & 42.2 & 29.5\\
\bottomrule\end{tabular*}\par \end{minipage}\par\medskip
When BB calls the small flop bet, it seldom leads the turn on these eight starts. If UTG declines to bet that turn, BB recovers a substantial river opportunity. Plan the response to a river lead before checking a medium-strength hand behind.\par
\take{Against an early open, study the blind’s first decision on low connected cards before studying the opener’s continuation bet.}
\Needspace{18\baselineskip}\section{S2. Hijack against the big blind}\label{sec:67}
\contextline{HJ opens to 2.5   /   BB calls   /   Pot 5.5}
\par\medskip\noindent\begin{minipage}{\linewidth}\captionof{table}{By family (\%)   /   HJ vs BB.}\label{data:potS2}\small\setlength{\tabcolsep}{4pt}\renewcommand{\arraystretch}{1.22}\setlength{\parindent}{0pt}
\noindent
\begin{tabular*}{\linewidth}{@{\extracolsep{\fill}}lrrrrrrr@{}}\toprule \textbf{Family} & \textbf{N} & \textbf{OOP} & \textbf{IP} & \textbf{Small} & \textbf{60+} & \textbf{Eq} & \textbf{EV / pot}\\\midrule 
Paired & 32 & 12.0 & 67.8 & 55.0 & 5.8 & 55.4 & 54.8\\
Mono & 12 & 7.7 & 47.3 & 43.9 & 0.2 & 53.8 & 53.1\\
A low & 17 & 10.5 & 44.8 & 31.2 & 6.4 & 54.2 & 51.2\\
K low & 14 & 1.7 & 60.6 & 42.5 & 2.4 & 55.2 & 56.2\\
Q or J & 25 & 3.4 & 49.8 & 20.9 & 5.6 & 53.1 & 52.5\\
T or 9 & 23 & 16.1 & 49.7 & 26.0 & 5.4 & 51.8 & 49.0\\
8 or lower & 17 & 59.7 & 41.9 & 14.8 & 13.0 & 48.1 & 39.1\\
Two high & 27 & 0.4 & 72.3 & 43.9 & 8.1 & 58.5 & 61.5\\
A + high & 13 & 1.1 & 63.2 & 36.5 & 16.4 & 60.8 & 63.2\\
Three high & 4 & 0.6 & 78.8 & 51.6 & 10.7 & 63.4 & 66.7\\
\bottomrule\end{tabular*}\par \end{minipage}\par\medskip
\par\medskip\noindent\begin{minipage}{\linewidth}\captionof{table}{S2 on selected boards. Fold and raise face the smallest bet (\%).}\label{data:boardsS2}\small\setlength{\tabcolsep}{4pt}\renewcommand{\arraystretch}{1.22}\setlength{\parindent}{0pt}
\noindent\begin{tabular*}{\linewidth}{@{\extracolsep{\fill}}lrrrrrr@{}}\toprule \textbf{Flop} & \textbf{OOP bet} & \textbf{IP bet} & \textbf{Small} & \textbf{60+} & \textbf{Fold} & \textbf{Raise}\\\midrule 
K\spade{} K\heart{} 3\diamo{} & 0.8 & 99.9 & 93.5 & 0.6 & 39.6 & 14.1\\
K\spade{} 9\heart{} 2\diamo{} & 0.3 & 91.1 & 84.5 & 0.6 & 44.4 & 18.7\\
A\spade{} 7\spade{} 2\heart{} & 5.7 & 40.6 & 26.4 & 8.8 & 35.6 & 11.5\\
A\spade{} J\heart{} 2\diamo{} & 3.6 & 59.7 & 58.4 & 0.5 & 47.6 & 16.3\\
Q\spade{} T\heart{} 3\diamo{} & 0.1 & 84.0 & 52.0 & 13.6 & 40.6 & 17.1\\
T\spade{} 5\heart{} 3\diamo{} & 6.6 & 53.4 & 31.7 & 1.2 & 30.5 & 22.1\\
K\spade{} Q\heart{} 4\heart{} & 0.2 & 73.6 & 47.5 & 6.0 & 41.0 & 16.4\\
J\spade{} 9\spade{} 7\heart{} & 8.4 & 51.9 & 44.8 & 0.1 & 33.9 & 19.6\\
8\spade{} 6\heart{} 4\diamo{} & 92.8 & 42.4 & 15.3 & 7.8 & 29.6 & 17.2\\
K\spade{} 5\spade{} 2\spade{} & 5.0 & 39.4 & 38.8 & 0.1 & 37.0 & 5.5\\
\bottomrule\end{tabular*}\par \end{minipage}\par\medskip
The hijack still encounters a blind willing to lead into low cards. On 864, a player who automatically checks the blind would give the hijack a choice it rarely receives in this solution. A pair of eights can collect immediately from worse pairs and overcards while it is still ahead. A straight such as 75 can build a pot.\par
Compare K92 with A72. On the former QQ remains ahead of unpaired ace-high and can collect protection. On the latter it must already contend with many aces. The K92 small bet alone covers more of the range than all bets on A72 combined.\par
\take{Widening the opener by one seat can leave the blind’s low-card advantage intact. Find where the opener’s new hands actually connect.}
\Needspace{18\baselineskip}\section{S3. Cutoff against the big blind}\label{sec:68}
\contextline{CO opens to 2.5   /   BB calls   /   Pot 5.5}
\par\medskip\noindent\begin{minipage}{\linewidth}\captionof{table}{By family (\%)   /   CO vs BB.}\label{data:potS3}\small\setlength{\tabcolsep}{4pt}\renewcommand{\arraystretch}{1.22}\setlength{\parindent}{0pt}
\noindent
\begin{tabular*}{\linewidth}{@{\extracolsep{\fill}}lrrrrrrr@{}}\toprule \textbf{Family} & \textbf{N} & \textbf{OOP} & \textbf{IP} & \textbf{Small} & \textbf{60+} & \textbf{Eq} & \textbf{EV / pot}\\\midrule 
Paired & 32 & 6.0 & 65.7 & 53.5 & 3.1 & 54.2 & 54.3\\
Mono & 12 & 5.8 & 45.2 & 42.7 & 0.3 & 52.9 & 52.4\\
A low & 17 & 6.7 & 44.2 & 33.7 & 5.8 & 53.7 & 52.3\\
K low & 14 & 1.0 & 53.4 & 28.8 & 10.5 & 53.6 & 54.6\\
Q or J & 25 & 0.8 & 49.9 & 17.4 & 16.2 & 52.8 & 53.2\\
T or 9 & 23 & 8.4 & 46.9 & 12.1 & 15.9 & 51.7 & 50.2\\
8 or lower & 17 & 37.2 & 47.8 & 24.6 & 7.4 & 49.8 & 44.3\\
Two high & 27 & 0.4 & 56.9 & 22.6 & 17.8 & 55.6 & 57.6\\
A + high & 13 & 0.4 & 56.4 & 14.3 & 30.1 & 57.9 & 61.0\\
Three high & 4 & 0.3 & 73.1 & 45.6 & 11.2 & 59.4 & 62.2\\
\bottomrule\end{tabular*}\par \end{minipage}\par\medskip
\par\medskip\noindent\begin{minipage}{\linewidth}\captionof{table}{S3 on selected boards. Fold and raise face the smallest bet (\%).}\label{data:boardsS3}\small\setlength{\tabcolsep}{4pt}\renewcommand{\arraystretch}{1.22}\setlength{\parindent}{0pt}
\noindent\begin{tabular*}{\linewidth}{@{\extracolsep{\fill}}lrrrrrr@{}}\toprule \textbf{Flop} & \textbf{OOP bet} & \textbf{IP bet} & \textbf{Small} & \textbf{60+} & \textbf{Fold} & \textbf{Raise}\\\midrule 
K\spade{} K\heart{} 3\diamo{} & 0.5 & 86.1 & 82.5 & 0.2 & 35.4 & 20.2\\
K\spade{} 9\heart{} 2\diamo{} & 0.2 & 70.8 & 44.8 & 13.7 & 34.3 & 15.0\\
A\spade{} 7\spade{} 2\heart{} & 6.5 & 42.8 & 33.6 & 6.3 & 35.8 & 10.3\\
A\spade{} J\heart{} 2\diamo{} & 0.1 & 49.0 & 26.9 & 21.2 & 39.9 & 14.5\\
Q\spade{} T\heart{} 3\diamo{} & 0.2 & 61.5 & 25.6 & 11.3 & 34.3 & 15.2\\
T\spade{} 5\heart{} 3\diamo{} & 5.6 & 45.1 & 9.0 & 18.2 & 29.4 & 19.2\\
K\spade{} Q\heart{} 4\heart{} & 0.2 & 50.1 & 3.3 & 33.5 & 34.1 & 13.6\\
J\spade{} 9\spade{} 7\heart{} & 0.9 & 43.6 & 6.5 & 15.3 & 29.8 & 17.2\\
8\spade{} 6\heart{} 4\diamo{} & 50.6 & 49.9 & 32.7 & 0.2 & 32.5 & 21.1\\
K\spade{} 5\spade{} 2\spade{} & 5.5 & 36.7 & 35.8 & 0.3 & 35.5 & 4.3\\
\bottomrule\end{tabular*}\par \end{minipage}\par\medskip
The cutoff is a useful intermediate case. On 864 the lead has fallen to about half the blind range. More of the opener’s hands can now stand up to a lead or bet after a check. In the other direction, on K92 the opener uses a wider distribution of sizes than the hijack.\par
K\spade{} Q\heart{} 4\heart{} illustrates the price change. A hand such as AK can collect from a king, a queen or a strong draw. A marginal queen is less comfortable with a big pot. The cheapest size accounts for just over three points here while bets of 60\% or more exceed thirty. A continuation-bet drill should separate the strong king from the second pair even though both profit from some folds.\par
\take{For the cutoff, practise the transition between a frequent cheap bet and a smaller group asking for a large payment.}
\Needspace{18\baselineskip}\section{S4. Button against the big blind}\label{sec:69}
\contextline{BTN opens to 2.5   /   BB calls   /   Pot 5.5}
\par\medskip\noindent\begin{minipage}{\linewidth}\captionof{table}{By family (\%)   /   BTN vs BB.}\label{data:potS4}\small\setlength{\tabcolsep}{4pt}\renewcommand{\arraystretch}{1.22}\setlength{\parindent}{0pt}
\noindent
\begin{tabular*}{\linewidth}{@{\extracolsep{\fill}}lrrrrrrr@{}}\toprule \textbf{Family} & \textbf{N} & \textbf{OOP} & \textbf{IP} & \textbf{Small} & \textbf{60+} & \textbf{Eq} & \textbf{EV / pot}\\\midrule 
Paired & 325 & 3.8 & 65.1 & 53.7 & 2.5 & 52.9 & 53.9\\
Mono & 286 & 5.7 & 39.5 & 34.1 & 1.5 & 52.0 & 51.3\\
A low & 112 & 6.6 & 46.1 & 38.4 & 2.9 & 52.6 & 52.0\\
K low & 112 & 1.4 & 54.4 & 38.5 & 6.0 & 52.5 & 53.5\\
Q or J & 224 & 2.0 & 48.0 & 19.1 & 15.5 & 51.7 & 52.3\\
T or 9 & 196 & 2.6 & 46.9 & 7.5 & 27.1 & 51.6 & 52.0\\
8 or lower & 140 & 18.5 & 51.5 & 21.9 & 9.2 & 50.7 & 48.7\\
Two high & 192 & 0.3 & 51.8 & 18.9 & 24.8 & 53.6 & 55.8\\
A + high & 128 & 0.5 & 38.4 & 5.2 & 31.3 & 54.1 & 56.2\\
Three high & 40 & 0.6 & 60.6 & 23.8 & 17.7 & 55.6 & 58.1\\
\bottomrule\end{tabular*}\par \end{minipage}\par\medskip
\par\medskip\noindent\begin{minipage}{\linewidth}\captionof{table}{S4 on selected boards. Fold and raise face the smallest bet (\%).}\label{data:boardsS4}\small\setlength{\tabcolsep}{4pt}\renewcommand{\arraystretch}{1.22}\setlength{\parindent}{0pt}
\noindent\begin{tabular*}{\linewidth}{@{\extracolsep{\fill}}lrrrrrr@{}}\toprule \textbf{Flop} & \textbf{OOP bet} & \textbf{IP bet} & \textbf{Small} & \textbf{60+} & \textbf{Fold} & \textbf{Raise}\\\midrule 
K\spade{} K\heart{} 3\diamo{} & 0.3 & 88.4 & 86.0 & 0.2 & 33.3 & 20.6\\
K\spade{} 9\heart{} 2\diamo{} & 0.3 & 58.6 & 53.6 & 1.4 & 33.5 & 14.3\\
A\spade{} 7\spade{} 2\heart{} & 10.2 & 45.3 & 41.2 & 0.7 & 34.5 & 9.4\\
A\spade{} J\heart{} 2\diamo{} & 1.4 & 33.8 & 10.4 & 22.7 & 34.1 & 10.6\\
A\spade{} K\heart{} 2\diamo{} & 0.9 & 30.9 & 2.2 & 28.5 & 32.7 & 8.4\\
Q\spade{} T\heart{} 3\diamo{} & 0.1 & 59.0 & 29.4 & 23.8 & 32.8 & 14.8\\
T\spade{} 5\heart{} 3\diamo{} & 0.3 & 52.5 & 13.9 & 25.3 & 29.3 & 18.8\\
K\spade{} Q\heart{} 4\heart{} & 0.3 & 45.0 & 12.0 & 27.2 & 31.0 & 12.1\\
J\spade{} 9\spade{} 7\heart{} & 0.3 & 48.3 & 3.1 & 27.5 & 29.8 & 13.4\\
8\spade{} 6\heart{} 4\diamo{} & 13.8 & 54.1 & 27.8 & 1.3 & 31.0 & 21.1\\
7\spade{} 6\heart{} 4\diamo{} & 42.5 & 53.5 & 50.8 & 0.1 & 35.1 & 24.4\\
K\spade{} 5\spade{} 2\spade{} & 9.5 & 36.7 & 36.2 & 0.1 & 34.3 & 5.1\\
\bottomrule\end{tabular*}\par \end{minipage}\par\medskip
The complete board census makes this the best place to test a new shortcut. Start with 764. The blind often leads. After a check the button bets about half the time and the small bet accounts for almost all of it. On T53 the total betting frequency after a check is quite similar. The large fraction and BB’s first action differ dramatically.\par
\par\medskip\noindent\begin{minipage}{\linewidth}\captionof{table}{All river cards in each included start (\%).}\label{data:riverS4}\small\setlength{\tabcolsep}{4pt}\renewcommand{\arraystretch}{1.22}\setlength{\parindent}{0pt}
\noindent\begin{tabular*}{\linewidth}{@{\extracolsep{\fill}}lrrrrrr@{}}\toprule \textbf{Line} & \textbf{Starts} & \textbf{SPR} & \textbf{OOP} & \textbf{OOP 60+} & \textbf{IP} & \textbf{IP 60+}\\\midrule 
xb1.8c/xb11.4c & 11 & 2.64 & 3.5 & 1.0 & 43.0 & 41.3\\
xb1.8c/xb3c & 4 & 6.14 & 10.2 & 2.3 & 46.0 & 40.5\\
xb1.8c/xb6.8c & 13 & 3.92 & 7.6 & 2.0 & 42.7 & 38.7\\
xb1.8c/xx & 21 & 10.52 & 45.3 & 21.6 & 40.3 & 31.7\\
xb4.1c/xb10.3c & 11 & 2.42 & 8.5 & 1.9 & 40.9 & 38.7\\
xb4.1c/xb17.1c & 4 & 1.59 & 3.7 & 1.1 & 49.1 & 48.6\\
xb4.1c/xb4.5c & 3 & 3.92 & 6.8 & 2.4 & 45.4 & 42.7\\
xx/xx & 21 & 17.73 & 40.3 & 17.0 & 47.5 & 35.0\\
\bottomrule\end{tabular*}\par \end{minipage}\par\medskip
After a turn check-through the blind often leads the river. After two calls the first decision much more often passes back to the button. Compare the equal-card example in the main text before interpreting a difference between any two of these groups as the effect of price alone.\par
\take{Match 764 with T53 in a drill. Predict first who bets, then how much. The total IP betting rate alone hides both lessons.}
\Needspace{18\baselineskip}\section{S5. Small blind against the big blind}\label{sec:70}
\contextline{SB opens to 3   /   BB calls   /   Pot 6}
\par\medskip\noindent\begin{minipage}{\linewidth}\captionof{table}{By family (\%)   /   SB open vs BB.}\label{data:potS5}\small\setlength{\tabcolsep}{4pt}\renewcommand{\arraystretch}{1.22}\setlength{\parindent}{0pt}
\noindent
\begin{tabular*}{\linewidth}{@{\extracolsep{\fill}}lrrrrrrr@{}}\toprule \textbf{Family} & \textbf{N} & \textbf{OOP} & \textbf{IP} & \textbf{Small} & \textbf{60+} & \textbf{Eq} & \textbf{EV / pot}\\\midrule 
Paired & 32 & 42.6 & 46.9 & 35.9 & 0.9 & 53.9 & 45.7\\
Mono & 12 & 15.6 & 29.2 & 13.3 & 1.2 & 52.6 & 44.6\\
A low & 17 & 33.5 & 30.5 & 29.0 & 0.2 & 53.8 & 45.9\\
K low & 14 & 33.9 & 39.4 & 26.1 & 1.5 & 53.3 & 44.5\\
Q or J & 25 & 38.2 & 42.7 & 23.3 & 4.4 & 53.0 & 44.2\\
T or 9 & 23 & 27.0 & 44.9 & 11.1 & 9.9 & 52.2 & 41.8\\
8 or lower & 17 & 24.4 & 49.8 & 13.7 & 2.7 & 51.8 & 40.1\\
Two high & 27 & 36.9 & 28.9 & 21.9 & 7.9 & 54.0 & 47.1\\
A + high & 13 & 39.8 & 23.5 & 15.7 & 21.8 & 55.7 & 50.1\\
Three high & 4 & 51.8 & 31.5 & 25.8 & 6.6 & 55.9 & 51.0\\
\bottomrule\end{tabular*}\par \end{minipage}\par\medskip
\par\medskip\noindent\begin{minipage}{\linewidth}\captionof{table}{S5 on selected boards. Fold and raise face the smallest bet (\%).}\label{data:boardsS5}\small\setlength{\tabcolsep}{4pt}\renewcommand{\arraystretch}{1.22}\setlength{\parindent}{0pt}
\noindent\begin{tabular*}{\linewidth}{@{\extracolsep{\fill}}lrrrrrr@{}}\toprule \textbf{Flop} & \textbf{OOP bet} & \textbf{IP bet} & \textbf{Small} & \textbf{60+} & \textbf{Fold} & \textbf{Raise}\\\midrule 
K\spade{} K\heart{} 3\diamo{} & 60.6 & 51.9 & 45.4 & 0.1 & 21.2 & 12.7\\
K\spade{} 9\heart{} 2\diamo{} & 47.5 & 39.7 & 40.0 & 2.0 & 24.3 & 10.5\\
A\spade{} 7\spade{} 2\heart{} & 37.8 & 30.6 & 33.0 & 0.1 & 27.2 & 6.7\\
A\spade{} J\heart{} 2\diamo{} & 45.0 & 21.7 & 25.2 & 18.6 & 29.6 & 9.8\\
A\spade{} K\heart{} 2\diamo{} & 37.5 & 17.4 & 11.9 & 25.1 & – & –\\
Q\spade{} T\heart{} 3\diamo{} & 55.6 & 34.3 & 35.8 & 9.1 & 26.3 & 10.2\\
T\spade{} 5\heart{} 3\diamo{} & 27.6 & 49.1 & 8.4 & 14.8 & 18.3 & 16.9\\
K\spade{} Q\heart{} 4\heart{} & 33.4 & 25.5 & 19.4 & 11.2 & 28.2 & 9.4\\
J\spade{} 9\spade{} 7\heart{} & 20.4 & 33.4 & 12.4 & 0.1 & 26.3 & 16.4\\
8\spade{} 6\heart{} 4\diamo{} & 22.3 & 52.5 & 7.3 & 6.2 & 16.6 & 18.2\\
7\spade{} 6\heart{} 4\diamo{} & 1.0 & 56.8 & 0.9 & 0.0 & – & –\\
K\spade{} 5\spade{} 2\spade{} & 14.1 & 26.8 & 12.1 & 1.5 & 28.4 & 0.6\\
\bottomrule\end{tabular*}\par \end{minipage}\par\medskip
The small blind checks almost everything on 764. The big blind can bet many ordinary pairs when checked to, and SB can choose strong hands for a check-raise. Betting out with every overpair would reduce the strength available for that response.\par
\par\medskip\noindent\begin{minipage}{\linewidth}\captionof{table}{Turn branches with all 49 cards represented (\%).}\label{data:laterS5}\small\setlength{\tabcolsep}{4pt}\renewcommand{\arraystretch}{1.22}\setlength{\parindent}{0pt}
\noindent\begin{tabular*}{\linewidth}{@{\extracolsep{\fill}}lrrrrr@{}}\toprule \textbf{Flop action} & \textbf{Flops} & \textbf{OOP bet} & \textbf{OOP 60+} & \textbf{IP bet} & \textbf{IP 60+}\\\midrule 
b2c & 8 & 43.8 & 21.0 & 36.9 & 24.3\\
b4.5c & 5 & 45.3 & 26.4 & 46.1 & 20.5\\
xb2c & 4 & 4.7 & 0.2 & 42.5 & 37.7\\
xb3c & 1 & 2.8 & 0.1 & 52.6 & 45.3\\
xb4.5c & 1 & 8.2 & 0.2 & 46.9 & 41.2\\
xb7.5c & 2 & 6.5 & 0.4 & 51.5 & 46.3\\
xx & 8 & 34.3 & 15.8 & 33.7 & 19.1\\
\bottomrule\end{tabular*}\par \end{minipage}\par\medskip
\par\medskip\noindent\begin{minipage}{\linewidth}\captionof{table}{All river cards in each included start (\%).}\label{data:riverS5}\small\setlength{\tabcolsep}{4pt}\renewcommand{\arraystretch}{1.22}\setlength{\parindent}{0pt}
\noindent\begin{tabular*}{\linewidth}{@{\extracolsep{\fill}}lrrrrrr@{}}\toprule \textbf{Line} & \textbf{Starts} & \textbf{SPR} & \textbf{OOP} & \textbf{OOP 60+} & \textbf{IP} & \textbf{IP 60+}\\\midrule 
b2c/b12.5c & 2 & 2.36 & 62.8 & 41.7 & 39.6 & 33.3\\
b2c/b3.3c & 6 & 5.52 & 61.0 & 20.3 & 43.3 & 33.7\\
b2c/xx & 6 & 9.50 & 41.8 & 18.8 & 45.0 & 36.7\\
\bottomrule\end{tabular*}\par \end{minipage}\par\medskip
The first two columns of turn actions tell very different stories after b2c and xb2c. In the first, SB bet and BB paid. In the second, SB checked and paid the same amount. In both cases the pot is 10 bb. Only the former leaves the small blind barreling naturally. A player who sorted by pot size alone would mix these tasks together.\par
\take{In blind battles record who put in the last bet. Equal pots can contain opposite incentives to lead.}
\Needspace{18\baselineskip}\section{S6. Cutoff against a button cold call}\label{sec:71}
\contextline{CO opens to 2.5   /   BTN calls   /   Pot 6.5}
\par\medskip\noindent\begin{minipage}{\linewidth}\captionof{table}{By family (\%)   /   CO vs BTN cold call.}\label{data:potS6}\small\setlength{\tabcolsep}{4pt}\renewcommand{\arraystretch}{1.22}\setlength{\parindent}{0pt}
\noindent
\begin{tabular*}{\linewidth}{@{\extracolsep{\fill}}lrrrrrrr@{}}\toprule \textbf{Family} & \textbf{N} & \textbf{OOP} & \textbf{IP} & \textbf{Small} & \textbf{60+} & \textbf{Eq} & \textbf{EV / pot}\\\midrule 
Paired & 32 & 33.0 & 54.3 & 9.6 & 16.4 & 45.4 & 40.4\\
Mono & 12 & 24.8 & 40.3 & 14.6 & 5.4 & 47.5 & 42.1\\
A low & 17 & 15.3 & 44.8 & 2.7 & 11.9 & 45.1 & 39.3\\
K low & 14 & 34.6 & 47.1 & 12.4 & 11.7 & 47.1 & 42.2\\
Q or J & 25 & 18.2 & 55.1 & 5.5 & 7.9 & 45.2 & 37.1\\
T or 9 & 23 & 5.2 & 71.2 & 1.6 & 1.1 & 45.3 & 31.6\\
8 or lower & 17 & 10.0 & 64.7 & 0.6 & 8.9 & 43.8 & 33.4\\
Two high & 27 & 26.8 & 37.0 & 14.7 & 4.1 & 47.8 & 40.8\\
A + high & 13 & 12.7 & 42.6 & 5.8 & 5.3 & 48.6 & 40.0\\
Three high & 4 & 25.6 & 39.9 & 13.8 & 7.0 & 51.8 & 46.2\\
\bottomrule\end{tabular*}\par \end{minipage}\par\medskip
\par\medskip\noindent\begin{minipage}{\linewidth}\captionof{table}{S6 on selected boards. Fold and raise face the smallest bet (\%).}\label{data:boardsS6}\small\setlength{\tabcolsep}{4pt}\renewcommand{\arraystretch}{1.22}\setlength{\parindent}{0pt}
\noindent\begin{tabular*}{\linewidth}{@{\extracolsep{\fill}}lrrrrrr@{}}\toprule \textbf{Flop} & \textbf{OOP bet} & \textbf{IP bet} & \textbf{Small} & \textbf{60+} & \textbf{Fold} & \textbf{Raise}\\\midrule 
K\spade{} K\heart{} 3\diamo{} & 54.3 & 49.8 & 0.8 & 35.3 & 15.0 & 1.4\\
K\spade{} 9\heart{} 2\diamo{} & 27.3 & 43.0 & 25.8 & 0.0 & 21.9 & 22.5\\
A\spade{} 7\spade{} 2\heart{} & 14.4 & 35.4 & 2.8 & 11.3 & 21.8 & 9.5\\
A\spade{} J\heart{} 2\diamo{} & 19.1 & 31.3 & 8.3 & 8.8 & 22.7 & 19.7\\
Q\spade{} T\heart{} 3\diamo{} & 19.4 & 43.4 & 1.5 & 16.3 & 19.4 & 17.1\\
T\spade{} 5\heart{} 3\diamo{} & 23.6 & 60.5 & 0.6 & 13.6 & 9.8 & 11.6\\
K\spade{} Q\heart{} 4\heart{} & 57.8 & 29.9 & 28.4 & 7.6 & 25.3 & 16.9\\
J\spade{} 9\spade{} 7\heart{} & 0.4 & 48.3 & 0.4 & 0.0 & 18.7 & 26.6\\
8\spade{} 6\heart{} 4\diamo{} & 0.4 & 66.2 & 0.3 & 0.0 & 13.2 & 21.6\\
K\spade{} 5\spade{} 2\spade{} & 32.3 & 30.5 & 23.1 & 4.0 & 26.3 & 1.2\\
\bottomrule\end{tabular*}\par \end{minipage}\par\medskip
The cutoff seldom bets first on T-high and nine-high boards. Its opponent paid a full open with the blinds still to act. Medium pairs and suited hands have a much larger role than in a blind that closed the action for a discount. Hands like two overcards can be poor candidates to build a pot against that middle.\par
\par\medskip\noindent\begin{minipage}{\linewidth}\captionof{table}{Turn branches with all 49 cards represented (\%).}\label{data:laterS6}\small\setlength{\tabcolsep}{4pt}\renewcommand{\arraystretch}{1.22}\setlength{\parindent}{0pt}
\noindent\begin{tabular*}{\linewidth}{@{\extracolsep{\fill}}lrrrrr@{}}\toprule \textbf{Flop action} & \textbf{Flops} & \textbf{OOP bet} & \textbf{OOP 60+} & \textbf{IP bet} & \textbf{IP 60+}\\\midrule 
b2.1c & 6 & 51.3 & 19.7 & 39.4 & 23.3\\
xb2.1c & 4 & 10.5 & 0.5 & 45.5 & 39.6\\
xb4.9c & 2 & 17.1 & 1.3 & 50.9 & 42.8\\
xx & 6 & 37.7 & 17.8 & 39.6 & 19.3\\
\bottomrule\end{tabular*}\par \end{minipage}\par\medskip
\par\medskip\noindent\begin{minipage}{\linewidth}\captionof{table}{All river cards in each included start (\%).}\label{data:riverS6}\small\setlength{\tabcolsep}{4pt}\renewcommand{\arraystretch}{1.22}\setlength{\parindent}{0pt}
\noindent\begin{tabular*}{\linewidth}{@{\extracolsep{\fill}}lrrrrrr@{}}\toprule \textbf{Line} & \textbf{Starts} & \textbf{SPR} & \textbf{OOP} & \textbf{OOP 60+} & \textbf{IP} & \textbf{IP 60+}\\\midrule 
b2.1c/b13.4c & 2 & 2.19 & 59.3 & 51.7 & 35.2 & 27.6\\
b2.1c/b3.5c & 2 & 5.19 & 67.5 & 28.3 & 39.8 & 27.0\\
b2.1c/xx & 4 & 8.92 & 46.9 & 19.2 & 44.2 & 31.3\\
\bottomrule\end{tabular*}\par \end{minipage}\par\medskip
A rare initial bet can still be followed by frequent second bets. CO has already selected hands willing to build a pot. Reusing the low unconditional flop frequency on later streets would overlook this selection.\par
\take{Treat the button’s flat as a distinct preflop range. Prepare a check-call and a check-raise before searching for a continuation bet.}
\Needspace{18\baselineskip}\section{S7. Under the gun against a button cold call}\label{sec:72}
\contextline{UTG opens to 2.5   /   BTN calls   /   Pot 6.5}
\par\medskip\noindent\begin{minipage}{\linewidth}\captionof{table}{By family (\%)   /   UTG vs BTN cold call.}\label{data:potS7}\small\setlength{\tabcolsep}{4pt}\renewcommand{\arraystretch}{1.22}\setlength{\parindent}{0pt}
\noindent
\begin{tabular*}{\linewidth}{@{\extracolsep{\fill}}lrrrrrrr@{}}\toprule \textbf{Family} & \textbf{N} & \textbf{OOP} & \textbf{IP} & \textbf{Small} & \textbf{60+} & \textbf{Eq} & \textbf{EV / pot}\\\midrule 
Paired & 32 & 38.5 & 51.3 & 14.5 & 16.5 & 47.6 & 42.4\\
Mono & 12 & 30.0 & 34.2 & 21.9 & 3.8 & 48.9 & 44.0\\
A low & 17 & 28.5 & 32.0 & 16.3 & 9.4 & 49.1 & 43.6\\
K low & 14 & 71.4 & 41.9 & 30.5 & 17.7 & 50.9 & 50.1\\
Q or J & 25 & 18.2 & 61.5 & 5.9 & 5.4 & 46.9 & 36.9\\
T or 9 & 23 & 2.5 & 69.5 & 1.2 & 0.6 & 45.2 & 31.9\\
8 or lower & 17 & 17.5 & 60.4 & 0.4 & 16.3 & 44.5 & 35.1\\
Two high & 27 & 23.9 & 41.0 & 19.3 & 0.5 & 50.2 & 41.0\\
A + high & 13 & 19.1 & 37.6 & 15.3 & 3.1 & 53.3 & 45.6\\
Three high & 4 & 24.8 & 34.9 & 16.0 & 6.9 & 54.2 & 48.3\\
\bottomrule\end{tabular*}\par \end{minipage}\par\medskip
\par\medskip\noindent\begin{minipage}{\linewidth}\captionof{table}{S7 on selected boards. Fold and raise face the smallest bet (\%).}\label{data:boardsS7}\small\setlength{\tabcolsep}{4pt}\renewcommand{\arraystretch}{1.22}\setlength{\parindent}{0pt}
\noindent\begin{tabular*}{\linewidth}{@{\extracolsep{\fill}}lrrrrrr@{}}\toprule \textbf{Flop} & \textbf{OOP bet} & \textbf{IP bet} & \textbf{Small} & \textbf{60+} & \textbf{Fold} & \textbf{Raise}\\\midrule 
K\spade{} K\heart{} 3\diamo{} & 79.4 & 47.9 & 5.9 & 40.3 & 18.4 & 2.3\\
K\spade{} 9\heart{} 2\diamo{} & 74.7 & 50.6 & 39.0 & 0.4 & 20.1 & 12.8\\
A\spade{} 7\spade{} 2\heart{} & 33.2 & 22.8 & 14.3 & 18.3 & 26.7 & 12.0\\
A\spade{} J\heart{} 2\diamo{} & 2.3 & 32.9 & 2.2 & 0.0 & 25.5 & 23.5\\
Q\spade{} T\heart{} 3\diamo{} & 22.1 & 39.6 & 14.4 & 0.0 & 20.9 & 23.0\\
T\spade{} 5\heart{} 3\diamo{} & 0.9 & 62.2 & 0.2 & 0.0 & 12.0 & 14.7\\
K\spade{} Q\heart{} 4\heart{} & 85.5 & 27.2 & 54.6 & 2.2 & 27.3 & 12.6\\
J\spade{} 9\spade{} 7\heart{} & 0.2 & 61.7 & 0.1 & 0.0 & 20.4 & 47.9\\
8\spade{} 6\heart{} 4\diamo{} & 8.5 & 58.7 & 0.1 & 8.2 & 9.7 & 11.5\\
K\spade{} 5\spade{} 2\spade{} & 52.9 & 22.8 & 44.6 & 4.5 & 28.5 & 3.1\\
\bottomrule\end{tabular*}\par \end{minipage}\par\medskip
A stronger opener does recover opportunities, especially on king-high boards. On K92 UTG bets about three quarters of its range. It has strong kings, AA and pocket pairs that can collect or deny equity. The same player checks almost always on T53. A strong preflop range still contains many overcards that would prefer a free card.\par
A\spade{} J\heart{} 2\diamo{} provides a useful counterexample to automatic betting on ace-high boards. UTG checks almost the entire range here. With the button cold-calling, the set of worse hands that can pay a premium ace is different from the one available in BB. A check can keep the button’s bluffs available and protect UTG’s underpairs.\par
\take{Recheck the caller before borrowing the UTG strategy against BB. The button’s position and selective entry change which high boards are profitable to attack.}
\Needspace{18\baselineskip}\section{S8. Button against a small-blind cold call}\label{sec:73}
\contextline{BTN opens to 2.5   /   SB calls and BB folds   /   Pot 6}
\par\medskip\noindent\begin{minipage}{\linewidth}\captionof{table}{By family (\%)   /   BTN vs SB cold call.}\label{data:potS8}\small\setlength{\tabcolsep}{4pt}\renewcommand{\arraystretch}{1.22}\setlength{\parindent}{0pt}
\noindent
\begin{tabular*}{\linewidth}{@{\extracolsep{\fill}}lrrrrrrr@{}}\toprule \textbf{Family} & \textbf{N} & \textbf{OOP} & \textbf{IP} & \textbf{Small} & \textbf{60+} & \textbf{Eq} & \textbf{EV / pot}\\\midrule 
Paired & 32 & 14.7 & 49.7 & 5.3 & 34.8 & 43.4 & 45.6\\
Mono & 12 & 18.4 & 38.7 & 25.1 & 7.1 & 46.2 & 45.7\\
A low & 17 & 25.6 & 30.2 & 5.5 & 16.4 & 42.0 & 41.1\\
K low & 14 & 12.5 & 48.1 & 10.2 & 18.8 & 44.7 & 46.2\\
Q or J & 25 & 24.9 & 41.0 & 4.6 & 21.5 & 43.8 & 43.5\\
T or 9 & 23 & 37.2 & 44.8 & 12.5 & 16.2 & 44.4 & 41.4\\
8 or lower & 17 & 49.5 & 46.1 & 8.8 & 25.5 & 43.4 & 39.9\\
Two high & 27 & 3.9 & 50.9 & 18.5 & 14.3 & 46.5 & 49.4\\
A + high & 13 & 23.1 & 31.1 & 8.3 & 18.5 & 45.0 & 43.6\\
Three high & 4 & 10.3 & 49.6 & 38.8 & 4.5 & 50.0 & 51.9\\
\bottomrule\end{tabular*}\par \end{minipage}\par\medskip
\par\medskip\noindent\begin{minipage}{\linewidth}\captionof{table}{S8 on selected boards. Fold and raise face the smallest bet (\%).}\label{data:boardsS8}\small\setlength{\tabcolsep}{4pt}\renewcommand{\arraystretch}{1.22}\setlength{\parindent}{0pt}
\noindent\begin{tabular*}{\linewidth}{@{\extracolsep{\fill}}lrrrrrr@{}}\toprule \textbf{Flop} & \textbf{OOP bet} & \textbf{IP bet} & \textbf{Small} & \textbf{60+} & \textbf{Fold} & \textbf{Raise}\\\midrule 
K\spade{} K\heart{} 3\diamo{} & 0.3 & 53.8 & 0.1 & 53.5 & 17.2 & 2.4\\
K\spade{} 9\heart{} 2\diamo{} & 4.7 & 46.4 & 10.1 & 3.9 & 23.5 & 14.0\\
A\spade{} 7\spade{} 2\heart{} & 51.1 & 24.9 & 1.1 & 14.9 & 24.8 & 6.3\\
A\spade{} J\heart{} 2\diamo{} & 2.4 & 25.6 & 5.5 & 20.0 & 25.2 & 12.3\\
Q\spade{} T\heart{} 3\diamo{} & 0.1 & 58.1 & 6.1 & 15.9 & 24.3 & 15.0\\
T\spade{} 5\heart{} 3\diamo{} & 0.2 & 52.0 & 0.0 & 51.6 & 18.5 & 11.2\\
K\spade{} Q\heart{} 4\heart{} & 0.2 & 56.6 & 16.9 & 23.3 & 27.8 & 14.3\\
J\spade{} 9\spade{} 7\heart{} & 20.4 & 36.3 & 0.9 & 24.1 & 24.6 & 13.6\\
8\spade{} 6\heart{} 4\diamo{} & 57.7 & 50.1 & 14.2 & 9.7 & 26.7 & 19.6\\
K\spade{} 5\spade{} 2\spade{} & 7.6 & 33.9 & 30.2 & 0.1 & 26.9 & 3.7\\
\bottomrule\end{tabular*}\par \end{minipage}\par\medskip
SB paid more than a closing blind would and could still face a squeeze. The resulting flatting range can bet first with a substantial share on A72 and 864. Its overall check-down equity exceeds that of the button in this model. The button retains the right to close the action after a check.\par
On KK3 the button bets only around half the time, heavily favouring substantial sizes. Contrast the frequent small bet against BB. The big blind’s range contains more hands that can release to a cheap bet. With a selective small-blind caller, the value hands that can charge a pair have a better reason to put in a larger amount.\par
\take{The two blinds did not buy the same flop. Separate a discounted closing call from a flat with a player behind.}
\Needspace{18\baselineskip}\section{L1. A limped blind battle}\label{sec:74}
\contextline{SB completes   /   BB checks   /   Pot 2}
\par\medskip\noindent\begin{minipage}{\linewidth}\captionof{table}{By family (\%)   /   SB limp, BB check.}\label{data:potL1}\small\setlength{\tabcolsep}{4pt}\renewcommand{\arraystretch}{1.22}\setlength{\parindent}{0pt}
\noindent
\begin{tabular*}{\linewidth}{@{\extracolsep{\fill}}lrrrrrrr@{}}\toprule \textbf{Family} & \textbf{N} & \textbf{OOP} & \textbf{IP} & \textbf{Small} & \textbf{60+} & \textbf{Eq} & \textbf{EV / pot}\\\midrule 
Paired & 32 & 51.4 & 38.8 & 35.9 & 1.1 & 58.5 & 50.6\\
Mono & 12 & 57.5 & 30.1 & 31.9 & 6.3 & 56.3 & 51.5\\
A low & 17 & 53.7 & 39.7 & 35.4 & 2.0 & 56.3 & 48.5\\
K low & 14 & 66.0 & 30.0 & 42.9 & 5.1 & 58.5 & 52.9\\
Q or J & 25 & 58.9 & 37.2 & 33.5 & 7.7 & 57.2 & 50.5\\
T or 9 & 23 & 57.6 & 39.4 & 30.4 & 10.0 & 56.5 & 49.6\\
8 or lower & 17 & 30.7 & 52.7 & 11.0 & 9.4 & 51.3 & 40.5\\
Two high & 27 & 74.1 & 21.5 & 45.8 & 7.5 & 60.8 & 57.4\\
A + high & 13 & 78.9 & 16.0 & 55.2 & 4.1 & 63.3 & 60.3\\
Three high & 4 & 72.7 & 21.0 & 26.0 & 25.0 & 63.7 & 61.9\\
\bottomrule\end{tabular*}\par \end{minipage}\par\medskip
\par\medskip\noindent\begin{minipage}{\linewidth}\captionof{table}{L1 on selected boards. Fold and raise face the smallest bet (\%).}\label{data:boardsL1}\small\setlength{\tabcolsep}{4pt}\renewcommand{\arraystretch}{1.22}\setlength{\parindent}{0pt}
\noindent\begin{tabular*}{\linewidth}{@{\extracolsep{\fill}}lrrrrrr@{}}\toprule \textbf{Flop} & \textbf{OOP bet} & \textbf{IP bet} & \textbf{Small} & \textbf{60+} & \textbf{Fold} & \textbf{Raise}\\\midrule 
K\spade{} K\heart{} 3\diamo{} & 98.1 & 36.6 & 58.5 & 5.1 & 34.4 & 16.5\\
K\spade{} 9\heart{} 2\diamo{} & 58.6 & 27.8 & 46.1 & 0.3 & 36.5 & 19.7\\
A\spade{} 7\spade{} 2\heart{} & 73.0 & 35.1 & 48.0 & 1.7 & 30.2 & 13.3\\
A\spade{} J\heart{} 2\diamo{} & 68.7 & 29.2 & 51.3 & 0.4 & 33.7 & 9.1\\
Q\spade{} T\heart{} 3\diamo{} & 59.4 & 24.4 & 49.3 & 0.3 & 35.6 & 18.2\\
T\spade{} 5\heart{} 3\diamo{} & 27.7 & 45.5 & 17.6 & 2.9 & 21.9 & 16.4\\
K\spade{} Q\heart{} 4\heart{} & 71.3 & 18.8 & 52.0 & 0.7 & 37.9 & 10.9\\
J\spade{} 9\spade{} 7\heart{} & 92.8 & 26.2 & 33.8 & 31.0 & 35.3 & 8.4\\
8\spade{} 6\heart{} 4\diamo{} & 46.6 & 42.5 & 24.3 & 3.9 & 24.4 & 27.6\\
K\spade{} 5\spade{} 2\spade{} & 49.1 & 31.6 & 26.0 & 4.9 & 28.1 & 3.1\\
\bottomrule\end{tabular*}\par \end{minipage}\par\medskip
The big blind saw the flop without paying another chip and declined to isolate. On high boards the small blind can attack hands that would seldom have called a raise. On KK3 the small blind bets nearly always. A little denial is worth pursuing when the required investment is only 0.7 bb.\par
\par\medskip\noindent\begin{minipage}{\linewidth}\captionof{table}{Turn branches with all 49 cards represented (\%).}\label{data:laterL1}\small\setlength{\tabcolsep}{4pt}\renewcommand{\arraystretch}{1.22}\setlength{\parindent}{0pt}
\noindent\begin{tabular*}{\linewidth}{@{\extracolsep{\fill}}lrrrrr@{}}\toprule \textbf{Flop action} & \textbf{Flops} & \textbf{OOP bet} & \textbf{OOP 60+} & \textbf{IP bet} & \textbf{IP 60+}\\\midrule 
b0.7c & 6 & 48.7 & 21.2 & 39.5 & 19.3\\
xb0.7c & 3 & 13.7 & 0.7 & 43.6 & 31.6\\
xb1c & 1 & 14.6 & 0.9 & 45.5 & 38.7\\
xb2.5c & 2 & 16.1 & 1.0 & 52.0 & 44.1\\
xx & 6 & 44.6 & 16.6 & 36.4 & 15.4\\
\bottomrule\end{tabular*}\par \end{minipage}\par\medskip
After a small flop bet and call, both players are still almost 29 pots deep. A single call has done little to constrain future bet sizes. The player with a vulnerable pair should already have a plan for overcards and for a raise. The player with a monster needs several chances to build the pot.\par
\take{A limped pot can support a frequent first bet and still require great care about later commitments.}
\Needspace{18\baselineskip}\section{L2. The big blind isolates a limp}\label{sec:75}
\contextline{SB completes, BB raises to 4, SB calls   /   Pot 8}
\par\medskip\noindent\begin{minipage}{\linewidth}\captionof{table}{By family (\%)   /   SB limp, BB raise.}\label{data:potL2}\small\setlength{\tabcolsep}{4pt}\renewcommand{\arraystretch}{1.22}\setlength{\parindent}{0pt}
\noindent
\begin{tabular*}{\linewidth}{@{\extracolsep{\fill}}lrrrrrrr@{}}\toprule \textbf{Family} & \textbf{N} & \textbf{OOP} & \textbf{IP} & \textbf{Small} & \textbf{60+} & \textbf{Eq} & \textbf{EV / pot}\\\midrule 
Paired & 32 & 16.7 & 56.1 & 9.5 & 23.2 & 44.4 & 47.0\\
Mono & 12 & 30.8 & 33.5 & 26.3 & 2.0 & 46.3 & 43.1\\
A low & 17 & 19.8 & 45.6 & 28.7 & 3.3 & 45.6 & 45.6\\
K low & 14 & 20.1 & 36.0 & 6.6 & 14.6 & 44.2 & 42.9\\
Q or J & 25 & 14.4 & 40.6 & 5.9 & 20.3 & 45.0 & 44.9\\
T or 9 & 23 & 19.4 & 40.8 & 5.4 & 23.9 & 45.4 & 44.5\\
8 or lower & 17 & 12.8 & 53.7 & 31.5 & 7.5 & 49.7 & 49.7\\
Two high & 27 & 15.4 & 35.9 & 8.6 & 18.2 & 43.4 & 42.9\\
A + high & 13 & 5.6 & 24.6 & 0.2 & 24.2 & 40.3 & 40.8\\
Three high & 4 & 7.6 & 30.7 & 0.9 & 21.6 & 42.8 & 43.3\\
\bottomrule\end{tabular*}\par \end{minipage}\par\medskip
\par\medskip\noindent\begin{minipage}{\linewidth}\captionof{table}{L2 on selected boards. Fold and raise face the smallest bet (\%).}\label{data:boardsL2}\small\setlength{\tabcolsep}{4pt}\renewcommand{\arraystretch}{1.22}\setlength{\parindent}{0pt}
\noindent\begin{tabular*}{\linewidth}{@{\extracolsep{\fill}}lrrrrrr@{}}\toprule \textbf{Flop} & \textbf{OOP bet} & \textbf{IP bet} & \textbf{Small} & \textbf{60+} & \textbf{Fold} & \textbf{Raise}\\\midrule 
K\spade{} K\heart{} 3\diamo{} & 37.9 & 40.6 & 2.9 & 19.7 & 20.1 & 8.9\\
K\spade{} 9\heart{} 2\diamo{} & 0.6 & 39.1 & 0.1 & 19.3 & 20.5 & 9.5\\
A\spade{} 7\spade{} 2\heart{} & 26.2 & 43.9 & 31.5 & 0.4 & 25.0 & 9.8\\
A\spade{} J\heart{} 2\diamo{} & 0.8 & 36.2 & 1.8 & 32.4 & 22.1 & 7.6\\
Q\spade{} T\heart{} 3\diamo{} & 0.7 & 51.3 & 0.7 & 31.7 & 21.9 & 11.0\\
T\spade{} 5\heart{} 3\diamo{} & 0.3 & 45.6 & 0.3 & 42.4 & 19.9 & 12.9\\
K\spade{} Q\heart{} 4\heart{} & 2.4 & 24.5 & 0.1 & 22.7 & 22.2 & 8.9\\
J\spade{} 9\spade{} 7\heart{} & 51.5 & 30.1 & 5.1 & 18.7 & 25.5 & 9.4\\
8\spade{} 6\heart{} 4\diamo{} & 5.3 & 48.0 & 21.5 & 5.2 & 28.0 & 15.8\\
K\spade{} 5\spade{} 2\spade{} & 35.3 & 30.7 & 26.5 & 1.7 & 27.8 & 4.3\\
\bottomrule\end{tabular*}\par \end{minipage}\par\medskip
The big blind is now the preflop aggressor in position. The small blind has declined to fold to the isolation raise. A large share of the weakest hands that made the previous game so inviting has disappeared. On K92 the blind in position bets just under 40\%, with almost no use of a third.\par
On J97 the small blind leads about half the time. Both the potential straight and the spades matter. After a check a hand such as one pair with a straight draw can take a card in position, while a made straight may want to charge weaker draws at once.\par
\take{The limp is only the first decision. Distinguish an unraised pot from a limp-call before assigning either blind a weak range.}
\Needspace{18\baselineskip}\section{T1. Big blind three-bets the button}\label{sec:76}
\contextline{BTN opens to 2.5, BB makes it 12   /   Pot 24.5}
\par\medskip\noindent\begin{minipage}{\linewidth}\captionof{table}{By family (\%)   /   BB 3-bet vs BTN.}\label{data:potT1}\small\setlength{\tabcolsep}{4pt}\renewcommand{\arraystretch}{1.22}\setlength{\parindent}{0pt}
\noindent
\begin{tabular*}{\linewidth}{@{\extracolsep{\fill}}lrrrrrrr@{}}\toprule \textbf{Family} & \textbf{N} & \textbf{OOP} & \textbf{IP} & \textbf{Small} & \textbf{60+} & \textbf{Eq} & \textbf{EV / pot}\\\midrule 
Paired & 32 & 66.3 & 52.4 & 16.5 & 24.5 & 51.1 & 50.8\\
Mono & 12 & 35.9 & 43.4 & 22.4 & 3.0 & 51.2 & 44.8\\
A low & 17 & 40.2 & 47.4 & 14.9 & 11.3 & 50.2 & 46.0\\
K low & 14 & 76.5 & 50.7 & 18.0 & 21.7 & 51.3 & 50.9\\
Q or J & 25 & 58.6 & 54.0 & 9.0 & 24.9 & 50.4 & 47.3\\
T or 9 & 23 & 55.6 & 54.9 & 6.1 & 33.5 & 50.4 & 46.1\\
8 or lower & 17 & 38.2 & 55.4 & 8.6 & 21.9 & 49.8 & 45.4\\
Two high & 27 & 70.7 & 37.7 & 30.4 & 20.6 & 52.9 & 51.3\\
A + high & 13 & 46.0 & 37.2 & 17.1 & 17.9 & 52.5 & 49.0\\
Three high & 4 & 49.4 & 38.1 & 21.5 & 14.1 & 56.1 & 52.7\\
\bottomrule\end{tabular*}\par \end{minipage}\par\medskip
\par\medskip\noindent\begin{minipage}{\linewidth}\captionof{table}{T1 on selected boards. Fold and raise face the smallest bet (\%).}\label{data:boardsT1}\small\setlength{\tabcolsep}{4pt}\renewcommand{\arraystretch}{1.22}\setlength{\parindent}{0pt}
\noindent\begin{tabular*}{\linewidth}{@{\extracolsep{\fill}}lrrrrrr@{}}\toprule \textbf{Flop} & \textbf{OOP bet} & \textbf{IP bet} & \textbf{Small} & \textbf{60+} & \textbf{Fold} & \textbf{Raise}\\\midrule 
K\spade{} K\heart{} 3\diamo{} & 82.6 & 53.2 & 1.0 & 43.0 & 11.9 & 2.3\\
K\spade{} 9\heart{} 2\diamo{} & 89.4 & 48.4 & 20.7 & 14.5 & 17.2 & 10.8\\
A\spade{} 7\spade{} 2\heart{} & 36.2 & 47.9 & 13.6 & 10.7 & 18.2 & 4.0\\
A\spade{} J\heart{} 2\diamo{} & 79.0 & 30.6 & 57.3 & 12.0 & 22.3 & 12.5\\
A\spade{} K\heart{} 2\diamo{} & 41.7 & 34.8 & 7.4 & 20.5 & – & –\\
Q\spade{} T\heart{} 3\diamo{} & 81.4 & 49.5 & 35.1 & 14.7 & 16.8 & 5.5\\
T\spade{} 5\heart{} 3\diamo{} & 71.1 & 53.8 & 1.0 & 62.3 & 10.7 & 18.0\\
K\spade{} Q\heart{} 4\heart{} & 78.8 & 31.7 & 33.7 & 32.5 & 22.4 & 9.0\\
J\spade{} 9\spade{} 7\heart{} & 37.2 & 53.3 & 1.8 & 21.8 & 13.7 & 10.2\\
8\spade{} 6\heart{} 4\diamo{} & 29.9 & 56.4 & 6.4 & 21.0 & 10.2 & 16.0\\
7\spade{} 6\heart{} 4\diamo{} & 38.4 & 58.0 & 14.1 & 17.2 & – & –\\
K\spade{} 5\spade{} 2\spade{} & 50.7 & 38.5 & 34.4 & 0.3 & 21.7 & 0.1\\
\bottomrule\end{tabular*}\par \end{minipage}\par\medskip
K92 and T53 both attract substantial betting. The larger fraction on T53 reflects an opportunity to collect before a high turn changes the willingness of Tx to pay. On 864 the reraiser has a different problem, with many broadway misses and a caller able to withstand pressure.\par
\par\medskip\noindent\begin{minipage}{\linewidth}\captionof{table}{Turn branches with all 49 cards represented (\%).}\label{data:laterT1}\small\setlength{\tabcolsep}{4pt}\renewcommand{\arraystretch}{1.22}\setlength{\parindent}{0pt}
\noindent\begin{tabular*}{\linewidth}{@{\extracolsep{\fill}}lrrrrr@{}}\toprule \textbf{Flop action} & \textbf{Flops} & \textbf{OOP bet} & \textbf{OOP 60+} & \textbf{IP bet} & \textbf{IP 60+}\\\midrule 
b18.4c & 8 & 51.6 & 24.5 & 49.8 & 2.3\\
b6.1c & 8 & 41.7 & 18.4 & 39.1 & 24.8\\
xb12.3c & 3 & 13.5 & 5.7 & 60.8 & 24.6\\
xb6.1c & 5 & 8.3 & 3.0 & 51.7 & 34.1\\
xx & 8 & 33.1 & 13.9 & 34.1 & 23.5\\
\bottomrule\end{tabular*}\par \end{minipage}\par\medskip
\par\medskip\noindent\begin{minipage}{\linewidth}\captionof{table}{All river cards in each included start (\%).}\label{data:riverT1}\small\setlength{\tabcolsep}{4pt}\renewcommand{\arraystretch}{1.22}\setlength{\parindent}{0pt}
\noindent\begin{tabular*}{\linewidth}{@{\extracolsep{\fill}}lrrrrrr@{}}\toprule \textbf{Line} & \textbf{Starts} & \textbf{SPR} & \textbf{OOP} & \textbf{OOP 60+} & \textbf{IP} & \textbf{IP 60+}\\\midrule 
b6.1c/b12.1c & 5 & 1.15 & 47.1 & 25.6 & 44.4 & 43.3\\
b6.1c/b27.5c & 4 & 0.59 & 61.9 & 0.0 & 55.8 & 0.0\\
b6.1c/xx & 6 & 2.23 & 38.1 & 18.0 & 39.4 & 36.5\\
\bottomrule\end{tabular*}\par \end{minipage}\par\medskip
Notice the two zeroes in the 60+ columns at SPR 0.59. The stack cannot reach that threshold. A jam can dominate the betting strategy and still contribute nothing to either column. Inspect stack depth whenever a size group appears to vanish.\par
\take{In a three-bet pot, the turn size can remove an entire river option. Calculate it before choosing the second barrel.}
\Needspace{18\baselineskip}\section{T2. Small blind three-bets the button}\label{sec:77}
\contextline{BTN opens to 2.5, SB makes it 11   /   Pot 23}
\par\medskip\noindent\begin{minipage}{\linewidth}\captionof{table}{By family (\%)   /   SB 3-bet vs BTN.}\label{data:potT2}\small\setlength{\tabcolsep}{4pt}\renewcommand{\arraystretch}{1.22}\setlength{\parindent}{0pt}
\noindent
\begin{tabular*}{\linewidth}{@{\extracolsep{\fill}}lrrrrrrr@{}}\toprule \textbf{Family} & \textbf{N} & \textbf{OOP} & \textbf{IP} & \textbf{Small} & \textbf{60+} & \textbf{Eq} & \textbf{EV / pot}\\\midrule 
Paired & 32 & 71.6 & 44.5 & 23.4 & 25.4 & 54.9 & 52.5\\
Mono & 12 & 47.7 & 40.3 & 34.0 & 2.2 & 53.6 & 47.5\\
A low & 17 & 56.3 & 35.6 & 37.7 & 9.6 & 55.3 & 48.7\\
K low & 14 & 97.0 & 31.0 & 24.2 & 29.5 & 56.0 & 56.9\\
Q or J & 25 & 65.2 & 53.5 & 8.1 & 33.9 & 52.7 & 48.2\\
T or 9 & 23 & 56.0 & 57.7 & 2.7 & 40.9 & 51.2 & 45.5\\
8 or lower & 17 & 29.2 & 59.9 & 3.5 & 23.5 & 50.1 & 41.6\\
Two high & 27 & 86.0 & 33.0 & 30.9 & 23.4 & 57.5 & 56.4\\
A + high & 13 & 83.7 & 34.3 & 55.1 & 10.0 & 60.2 & 56.6\\
Three high & 4 & 76.4 & 30.7 & 50.5 & 12.8 & 62.4 & 59.1\\
\bottomrule\end{tabular*}\par \end{minipage}\par\medskip
\par\medskip\noindent\begin{minipage}{\linewidth}\captionof{table}{T2 on selected boards. Fold and raise face the smallest bet (\%).}\label{data:boardsT2}\small\setlength{\tabcolsep}{4pt}\renewcommand{\arraystretch}{1.22}\setlength{\parindent}{0pt}
\noindent\begin{tabular*}{\linewidth}{@{\extracolsep{\fill}}lrrrrrr@{}}\toprule \textbf{Flop} & \textbf{OOP bet} & \textbf{IP bet} & \textbf{Small} & \textbf{60+} & \textbf{Fold} & \textbf{Raise}\\\midrule 
K\spade{} K\heart{} 3\diamo{} & 100.0 & 11.5 & 6.8 & 34.3 & 33.6 & 3.3\\
K\spade{} 9\heart{} 2\diamo{} & 100.0 & 23.2 & 32.8 & 20.2 & 29.7 & 11.0\\
A\spade{} 7\spade{} 2\heart{} & 58.6 & 29.2 & 37.7 & 12.0 & 24.8 & 8.3\\
A\spade{} J\heart{} 2\diamo{} & 99.7 & 28.3 & 87.4 & 1.2 & 34.8 & 16.8\\
Q\spade{} T\heart{} 3\diamo{} & 96.4 & 38.8 & 51.6 & 3.8 & 21.1 & 13.5\\
T\spade{} 5\heart{} 3\diamo{} & 77.6 & 57.6 & 0.1 & 70.2 & 8.3 & 21.4\\
K\spade{} Q\heart{} 4\heart{} & 93.1 & 30.8 & 33.5 & 35.5 & 26.0 & 10.5\\
J\spade{} 9\spade{} 7\heart{} & 59.1 & 53.4 & 4.4 & 31.6 & 14.8 & 11.2\\
8\spade{} 6\heart{} 4\diamo{} & 22.6 & 62.1 & 2.3 & 19.7 & 8.3 & 12.6\\
K\spade{} 5\spade{} 2\spade{} & 75.3 & 28.6 & 63.3 & 0.4 & 25.1 & 0.1\\
\bottomrule\end{tabular*}\par \end{minipage}\par\medskip
In this setup the small blind’s three-betting range has higher starting equity against the button than the big blind’s. The button is still in position. A king on a low disconnected flop is especially attractive to the small blind, while 864 remains a common check.\par
The same very high bet total need not imply a standard price. Compare A\spade{} J\heart{} 2\diamo{} with K\spade{} 9\heart{} 2\diamo{}. The quarter accounts for nearly nine tenths of the range on the former, barely a third on the latter. The half-pot option absorbs much of the difference. An automatic quarter on every high board would keep the frequency while missing the charge.\par
\take{First choose whether the strong preflop range can bet widely. Decide separately whether its ordinary value hands can ask for more.}
\Needspace{18\baselineskip}\section{T3. Button three-bets the cutoff}\label{sec:78}
\contextline{CO opens to 2.5, BTN makes it 7.5   /   Pot 16.5}
\par\medskip\noindent\begin{minipage}{\linewidth}\captionof{table}{By family (\%)   /   BTN 3-bet vs CO.}\label{data:potT3}\small\setlength{\tabcolsep}{4pt}\renewcommand{\arraystretch}{1.22}\setlength{\parindent}{0pt}
\noindent
\begin{tabular*}{\linewidth}{@{\extracolsep{\fill}}lrrrrrrr@{}}\toprule \textbf{Family} & \textbf{N} & \textbf{OOP} & \textbf{IP} & \textbf{Small} & \textbf{60+} & \textbf{Eq} & \textbf{EV / pot}\\\midrule 
Paired & 32 & 0.4 & 80.6 & 24.5 & 25.4 & 54.7 & 60.2\\
Mono & 12 & 14.7 & 74.6 & 66.9 & 0.3 & 54.1 & 56.4\\
A low & 17 & 4.6 & 59.6 & 33.9 & 1.1 & 57.4 & 56.4\\
K low & 14 & 0.1 & 97.4 & 52.7 & 4.0 & 56.1 & 63.6\\
Q or J & 25 & 2.1 & 79.0 & 20.9 & 8.4 & 52.5 & 56.2\\
T or 9 & 23 & 23.0 & 59.6 & 10.9 & 20.9 & 47.7 & 45.0\\
8 or lower & 17 & 34.6 & 49.3 & 1.3 & 33.4 & 47.1 & 41.6\\
Two high & 27 & 0.5 & 87.1 & 66.2 & 5.8 & 58.6 & 65.7\\
A + high & 13 & 0.6 & 82.7 & 70.8 & 3.9 & 64.9 & 67.9\\
Three high & 4 & 0.1 & 91.9 & 69.0 & 6.9 & 67.9 & 73.0\\
\bottomrule\end{tabular*}\par \end{minipage}\par\medskip
\par\medskip\noindent\begin{minipage}{\linewidth}\captionof{table}{T3 on selected boards. Fold and raise face the smallest bet (\%).}\label{data:boardsT3}\small\setlength{\tabcolsep}{4pt}\renewcommand{\arraystretch}{1.22}\setlength{\parindent}{0pt}
\noindent\begin{tabular*}{\linewidth}{@{\extracolsep{\fill}}lrrrrrr@{}}\toprule \textbf{Flop} & \textbf{OOP bet} & \textbf{IP bet} & \textbf{Small} & \textbf{60+} & \textbf{Fold} & \textbf{Raise}\\\midrule 
K\spade{} K\heart{} 3\diamo{} & 0.0 & 100.0 & 3.6 & 43.7 & 58.7 & 3.9\\
K\spade{} 9\heart{} 2\diamo{} & 0.1 & 100.0 & 60.5 & 6.4 & 48.8 & 13.8\\
A\spade{} 7\spade{} 2\heart{} & 0.3 & 68.8 & 38.2 & 2.2 & 38.4 & 17.8\\
A\spade{} J\heart{} 2\diamo{} & 0.0 & 99.8 & 75.5 & 5.3 & 57.8 & 16.8\\
A\spade{} K\heart{} 2\diamo{} & 0.2 & 99.7 & 78.8 & 2.3 & – & –\\
Q\spade{} T\heart{} 3\diamo{} & 0.1 & 97.8 & 96.1 & 0.4 & 46.0 & 28.7\\
T\spade{} 5\heart{} 3\diamo{} & 0.3 & 74.3 & 0.1 & 68.8 & 8.7 & 14.1\\
K\spade{} Q\heart{} 4\heart{} & 0.0 & 100.0 & 65.0 & 6.1 & 52.0 & 14.2\\
J\spade{} 9\spade{} 7\heart{} & 5.0 & 53.8 & 44.4 & 0.4 & 25.6 & 20.8\\
8\spade{} 6\heart{} 4\diamo{} & 75.2 & 48.3 & 0.0 & 47.8 & 8.9 & 9.4\\
7\spade{} 6\heart{} 4\diamo{} & 98.7 & 42.6 & 0.4 & 34.1 & – & –\\
K\spade{} 5\spade{} 2\spade{} & 0.3 & 82.9 & 80.5 & 0.4 & 36.5 & 14.0\\
\bottomrule\end{tabular*}\par \end{minipage}\par\medskip
On QT3 a quarter is nearly the whole strategy after a check. On T53 the button still bets often but uses a much higher price. A hand like JJ can charge a ten on T53. On QT3 it has a pair below the queen and must be much more careful about the hands that call a large bet.\par
\par\medskip\noindent\begin{minipage}{\linewidth}\captionof{table}{Turn branches with all 49 cards represented (\%).}\label{data:laterT3}\small\setlength{\tabcolsep}{4pt}\renewcommand{\arraystretch}{1.22}\setlength{\parindent}{0pt}
\noindent\begin{tabular*}{\linewidth}{@{\extracolsep{\fill}}lrrrrr@{}}\toprule \textbf{Flop action} & \textbf{Flops} & \textbf{OOP bet} & \textbf{OOP 60+} & \textbf{IP bet} & \textbf{IP 60+}\\\midrule 
xb12.4c & 6 & 21.4 & 8.0 & 49.5 & 34.0\\
xb4.1c & 4 & 5.1 & 1.7 & 52.3 & 38.2\\
xx & 4 & 47.8 & 18.9 & 42.5 & 17.1\\
\bottomrule\end{tabular*}\par \end{minipage}\par\medskip
\par\medskip\noindent\begin{minipage}{\linewidth}\captionof{table}{All river cards in each included start (\%).}\label{data:riverT3}\small\setlength{\tabcolsep}{4pt}\renewcommand{\arraystretch}{1.22}\setlength{\parindent}{0pt}
\noindent\begin{tabular*}{\linewidth}{@{\extracolsep{\fill}}lrrrrrr@{}}\toprule \textbf{Line} & \textbf{Starts} & \textbf{SPR} & \textbf{OOP} & \textbf{OOP 60+} & \textbf{IP} & \textbf{IP 60+}\\\midrule 
xb4.1c/xb18.5c & 2 & 1.13 & 7.0 & 4.4 & 51.8 & 51.4\\
xb4.1c/xb30.9c & 4 & 0.66 & 7.9 & 6.6 & 60.7 & 59.9\\
xb4.1c/xb8.2c & 1 & 1.95 & 3.2 & 0.4 & 42.3 & 41.6\\
xb4.1c/xx & 4 & 3.58 & 41.4 & 19.9 & 40.9 & 30.3\\
\bottomrule\end{tabular*}\par \end{minipage}\par\medskip
A river after xb4.1c then xb30.9c is already a short game. The same flop followed by a turn check-through gives CO space to choose a river lead. The choice to check the turn can be profitable while still creating a demanding river decision.\par
\take{Study the caller’s low-board leads alongside the reraiser’s high-board bets. On 764 the lead can almost remove the button’s usual opportunity.}
\Needspace{18\baselineskip}\section{T4. Button three-bets under the gun}\label{sec:79}
\contextline{UTG opens to 2.5, BTN makes it 7.5   /   Pot 16.5}
\par\medskip\noindent\begin{minipage}{\linewidth}\captionof{table}{By family (\%)   /   BTN 3-bet vs UTG.}\label{data:potT4}\small\setlength{\tabcolsep}{4pt}\renewcommand{\arraystretch}{1.22}\setlength{\parindent}{0pt}
\noindent
\begin{tabular*}{\linewidth}{@{\extracolsep{\fill}}lrrrrrrr@{}}\toprule \textbf{Family} & \textbf{N} & \textbf{OOP} & \textbf{IP} & \textbf{Small} & \textbf{60+} & \textbf{Eq} & \textbf{EV / pot}\\\midrule 
Paired & 32 & 0.2 & 81.8 & 24.4 & 35.8 & 53.5 & 61.4\\
Mono & 12 & 4.7 & 68.7 & 57.6 & 0.7 & 53.1 & 55.8\\
A low & 17 & 0.3 & 83.6 & 69.6 & 1.3 & 57.1 & 61.5\\
K low & 14 & 0.1 & 99.8 & 56.4 & 9.4 & 57.6 & 71.4\\
Q or J & 25 & 4.3 & 78.0 & 25.9 & 11.6 & 50.9 & 54.1\\
T or 9 & 23 & 19.2 & 53.7 & 5.2 & 25.8 & 46.6 & 44.7\\
8 or lower & 17 & 8.8 & 59.2 & 0.2 & 42.1 & 46.9 & 48.6\\
Two high & 27 & 4.5 & 73.3 & 62.6 & 1.8 & 56.1 & 58.4\\
A + high & 13 & 5.6 & 75.3 & 68.1 & 2.0 & 62.9 & 66.0\\
Three high & 4 & 0.4 & 77.4 & 70.9 & 0.8 & 63.9 & 67.6\\
\bottomrule\end{tabular*}\par \end{minipage}\par\medskip
\par\medskip\noindent\begin{minipage}{\linewidth}\captionof{table}{T4 on selected boards. Fold and raise face the smallest bet (\%).}\label{data:boardsT4}\small\setlength{\tabcolsep}{4pt}\renewcommand{\arraystretch}{1.22}\setlength{\parindent}{0pt}
\noindent\begin{tabular*}{\linewidth}{@{\extracolsep{\fill}}lrrrrrr@{}}\toprule \textbf{Flop} & \textbf{OOP bet} & \textbf{IP bet} & \textbf{Small} & \textbf{60+} & \textbf{Fold} & \textbf{Raise}\\\midrule 
K\spade{} K\heart{} 3\diamo{} & 0.0 & 100.0 & 10.2 & 40.7 & 61.2 & 3.8\\
K\spade{} 9\heart{} 2\diamo{} & 0.1 & 100.0 & 66.3 & 2.5 & 57.6 & 9.5\\
A\spade{} 7\spade{} 2\heart{} & 0.2 & 91.8 & 74.6 & 1.5 & 39.9 & 16.4\\
A\spade{} J\heart{} 2\diamo{} & 1.2 & 58.5 & 57.8 & 0.2 & 49.0 & 21.6\\
Q\spade{} T\heart{} 3\diamo{} & 0.2 & 98.8 & 94.3 & 0.7 & 38.7 & 20.3\\
T\spade{} 5\heart{} 3\diamo{} & 0.7 & 62.8 & 0.1 & 53.9 & 9.0 & 17.2\\
K\spade{} Q\heart{} 4\heart{} & 0.0 & 100.0 & 27.7 & 10.5 & 59.1 & 10.4\\
J\spade{} 9\spade{} 7\heart{} & 31.9 & 44.4 & 38.3 & 0.2 & 22.5 & 16.6\\
8\spade{} 6\heart{} 4\diamo{} & 6.9 & 55.5 & 0.0 & 55.3 & 6.2 & 12.2\\
K\spade{} 5\spade{} 2\spade{} & 0.1 & 99.4 & 91.4 & 0.4 & 40.2 & 10.9\\
\bottomrule\end{tabular*}\par \end{minipage}\par\medskip
The T3 and T4 averages are close. The largest instructional differences are in the individual deals. On 864 the cutoff led frequently, whereas UTG leads less than one time in ten. On J97 the direction changes and UTG leads far more often. The ranks that complete two pair and the ranks that supply sets are different in these two calling ranges.\par
Against UTG a quarter dominates on QT3. On 864 the button bets a little over half the time after a check, almost entirely for a larger size. The same QQ that had top set on QT3 becomes an overpair that may want to charge a pair and a draw before the next card.\par
\take{A similar average does not license the same defence. Change the opening seat and ask which suited combinations still called the reraise.}
\Needspace{18\baselineskip}\section{T5. Big blind three-bets the cutoff}\label{sec:80}
\contextline{CO opens to 2.5, BB makes it 12   /   Pot 24.5}
\par\medskip\noindent\begin{minipage}{\linewidth}\captionof{table}{By family (\%)   /   BB 3-bet vs CO.}\label{data:potT5}\small\setlength{\tabcolsep}{4pt}\renewcommand{\arraystretch}{1.22}\setlength{\parindent}{0pt}
\noindent
\begin{tabular*}{\linewidth}{@{\extracolsep{\fill}}lrrrrrrr@{}}\toprule \textbf{Family} & \textbf{N} & \textbf{OOP} & \textbf{IP} & \textbf{Small} & \textbf{60+} & \textbf{Eq} & \textbf{EV / pot}\\\midrule 
Paired & 32 & 62.7 & 48.2 & 13.4 & 27.5 & 50.6 & 51.4\\
Mono & 12 & 47.2 & 40.7 & 33.0 & 1.9 & 50.9 & 46.4\\
A low & 17 & 40.6 & 44.6 & 11.4 & 13.3 & 49.5 & 46.7\\
K low & 14 & 97.9 & 25.3 & 25.6 & 34.2 & 53.9 & 59.7\\
Q or J & 25 & 69.8 & 54.5 & 8.1 & 29.6 & 50.0 & 48.5\\
T or 9 & 23 & 40.9 & 58.9 & 1.6 & 23.3 & 48.0 & 42.1\\
8 or lower & 17 & 38.5 & 58.5 & 2.5 & 26.2 & 48.5 & 46.3\\
Two high & 27 & 70.8 & 37.0 & 31.1 & 14.5 & 52.8 & 49.8\\
A + high & 13 & 47.9 & 36.7 & 27.4 & 8.1 & 52.8 & 48.8\\
Three high & 4 & 52.9 & 39.4 & 30.1 & 9.4 & 56.0 & 52.0\\
\bottomrule\end{tabular*}\par \end{minipage}\par\medskip
\par\medskip\noindent\begin{minipage}{\linewidth}\captionof{table}{T5 on selected boards. Fold and raise face the smallest bet (\%).}\label{data:boardsT5}\small\setlength{\tabcolsep}{4pt}\renewcommand{\arraystretch}{1.22}\setlength{\parindent}{0pt}
\noindent\begin{tabular*}{\linewidth}{@{\extracolsep{\fill}}lrrrrrr@{}}\toprule \textbf{Flop} & \textbf{OOP bet} & \textbf{IP bet} & \textbf{Small} & \textbf{60+} & \textbf{Fold} & \textbf{Raise}\\\midrule 
K\spade{} K\heart{} 3\diamo{} & 100.0 & 23.2 & 2.1 & 45.5 & 19.3 & 2.0\\
K\spade{} 9\heart{} 2\diamo{} & 100.0 & 21.7 & 25.0 & 26.9 & 25.6 & 8.6\\
A\spade{} 7\spade{} 2\heart{} & 39.3 & 40.1 & 9.7 & 16.5 & 18.6 & 7.2\\
A\spade{} J\heart{} 2\diamo{} & 58.1 & 30.8 & 33.9 & 12.8 & 20.7 & 12.3\\
Q\spade{} T\heart{} 3\diamo{} & 74.9 & 51.1 & 35.2 & 0.6 & 16.4 & 7.4\\
T\spade{} 5\heart{} 3\diamo{} & 53.0 & 60.9 & 0.2 & 37.2 & 7.1 & 17.5\\
K\spade{} Q\heart{} 4\heart{} & 99.7 & 19.4 & 46.3 & 36.5 & 34.5 & 6.6\\
J\spade{} 9\spade{} 7\heart{} & 43.1 & 56.8 & 0.6 & 25.6 & 14.9 & 8.6\\
8\spade{} 6\heart{} 4\diamo{} & 29.8 & 61.1 & 1.0 & 28.4 & 7.9 & 13.6\\
K\spade{} 5\spade{} 2\spade{} & 81.2 & 29.0 & 55.3 & 9.4 & 23.3 & 0.4\\
\bottomrule\end{tabular*}\par \end{minipage}\par\medskip
The big blind can attack K92 and KQ4 almost universally. A72 produces much more checking. AK makes top pair on either K92 or A72, but the lower pocket pairs meet different opposition. On the ace-high board many of the caller’s natural suited aces have just passed them.\par
On T53 the cutoff can still have pairs and hands that connect with a ten. The blind bets less frequently than against the button in T1. When it does bet, the smallest size plays almost no part. Inspect the opportunity to charge Tx before deciding how much protection an overpair needs.\par
\take{Use the caller’s high-card distribution to separate ace-high and king-high strategies even when the aggressor has AK in both.}
\Needspace{18\baselineskip}\section{T6. Big blind three-bets the small blind}\label{sec:81}
\contextline{SB opens to 3, BB makes it 10   /   Pot 20}
\par\medskip\noindent\begin{minipage}{\linewidth}\captionof{table}{By family (\%)   /   BB 3-bet vs SB.}\label{data:potT6}\small\setlength{\tabcolsep}{4pt}\renewcommand{\arraystretch}{1.22}\setlength{\parindent}{0pt}
\noindent
\begin{tabular*}{\linewidth}{@{\extracolsep{\fill}}lrrrrrrr@{}}\toprule \textbf{Family} & \textbf{N} & \textbf{OOP} & \textbf{IP} & \textbf{Small} & \textbf{60+} & \textbf{Eq} & \textbf{EV / pot}\\\midrule 
Paired & 32 & 8.0 & 70.9 & 23.4 & 10.4 & 48.6 & 53.9\\
Mono & 12 & 26.7 & 47.3 & 33.6 & 1.3 & 48.7 & 47.5\\
A low & 17 & 6.5 & 65.1 & 47.0 & 2.8 & 49.7 & 51.3\\
K low & 14 & 7.5 & 51.5 & 16.0 & 5.3 & 48.0 & 50.4\\
Q or J & 25 & 15.9 & 50.0 & 9.9 & 15.1 & 46.5 & 48.6\\
T or 9 & 23 & 26.9 & 46.0 & 5.3 & 18.5 & 46.3 & 46.1\\
8 or lower & 17 & 12.9 & 64.1 & 40.9 & 4.7 & 50.5 & 52.3\\
Two high & 27 & 5.3 & 54.7 & 17.8 & 7.4 & 47.1 & 50.4\\
A + high & 13 & 2.0 & 41.0 & 4.3 & 30.8 & 48.9 & 51.0\\
Three high & 4 & 16.0 & 55.7 & 34.1 & 4.3 & 51.7 & 52.8\\
\bottomrule\end{tabular*}\par \end{minipage}\par\medskip
\par\medskip\noindent\begin{minipage}{\linewidth}\captionof{table}{T6 on selected boards. Fold and raise face the smallest bet (\%).}\label{data:boardsT6}\small\setlength{\tabcolsep}{4pt}\renewcommand{\arraystretch}{1.22}\setlength{\parindent}{0pt}
\noindent\begin{tabular*}{\linewidth}{@{\extracolsep{\fill}}lrrrrrr@{}}\toprule \textbf{Flop} & \textbf{OOP bet} & \textbf{IP bet} & \textbf{Small} & \textbf{60+} & \textbf{Fold} & \textbf{Raise}\\\midrule 
K\spade{} K\heart{} 3\diamo{} & 0.1 & 79.6 & 7.6 & 24.4 & 15.5 & 8.5\\
K\spade{} 9\heart{} 2\diamo{} & 1.0 & 50.6 & 6.0 & 13.0 & 20.4 & 18.8\\
A\spade{} 7\spade{} 2\heart{} & 0.4 & 68.1 & 59.7 & 0.3 & 25.0 & 9.3\\
A\spade{} J\heart{} 2\diamo{} & 0.1 & 75.8 & 32.0 & 35.8 & 20.6 & 9.8\\
Q\spade{} T\heart{} 3\diamo{} & 0.1 & 81.8 & 7.7 & 14.5 & 18.2 & 12.9\\
T\spade{} 5\heart{} 3\diamo{} & 13.8 & 46.9 & 2.8 & 40.8 & 17.8 & 20.2\\
K\spade{} Q\heart{} 4\heart{} & 0.3 & 57.5 & 28.1 & 2.3 & 21.7 & 15.0\\
J\spade{} 9\spade{} 7\heart{} & 42.8 & 35.7 & 0.2 & 19.6 & 15.7 & 11.3\\
8\spade{} 6\heart{} 4\diamo{} & 9.4 & 51.8 & 5.5 & 9.3 & 17.0 & 20.0\\
K\spade{} 5\spade{} 2\spade{} & 16.3 & 41.8 & 39.7 & 0.1 & 29.1 & 9.1\\
\bottomrule\end{tabular*}\par \end{minipage}\par\medskip
The big blind is in position here. Unlike the button three-betting the cutoff, it starts with less than half of the check-down equity. Its estimated EV share nevertheless reaches about half the starting pot. The ability to close a street is especially useful to hands that want a single payment.\par
A72 after a check attracts frequent cheap betting. AJ2 also attracts substantial betting but includes many larger bets. A jack supplies second pairs with enough strength to consider continuing, and hands such as KQ can turn broadway. A high second card changes the opponent’s middle as well as the aggressor’s strongest hands.\par
\take{A blind three-bet can have position and a relatively weak middle. Keep the option of checking back with hands that can win a small pot.}
\Needspace{18\baselineskip}\section{F1. Button four-bets the big blind}\label{sec:82}
\contextline{BTN opens, BB makes it 12, BTN makes it 24   /   Pot 48.5}
\par\medskip\noindent\begin{minipage}{\linewidth}\captionof{table}{By family (\%)   /   BTN 4-bet vs BB.}\label{data:potF1}\small\setlength{\tabcolsep}{4pt}\renewcommand{\arraystretch}{1.22}\setlength{\parindent}{0pt}
\noindent
\begin{tabular*}{\linewidth}{@{\extracolsep{\fill}}lrrrrrrr@{}}\toprule \textbf{Family} & \textbf{N} & \textbf{OOP} & \textbf{IP} & \textbf{Small} & \textbf{60+} & \textbf{Eq} & \textbf{EV / pot}\\\midrule 
Paired & 32 & 2.8 & 77.5 & 75.8 & 0.9 & 61.3 & 64.3\\
Mono & 12 & 5.7 & 64.2 & 62.2 & 0.0 & 57.6 & 57.7\\
A low & 17 & 1.9 & 62.4 & 54.5 & 6.8 & 66.2 & 67.0\\
K low & 14 & 0.0 & 100.0 & 92.8 & 0.1 & 62.1 & 72.4\\
Q or J & 25 & 7.3 & 59.8 & 45.7 & 4.4 & 55.9 & 58.6\\
T or 9 & 23 & 13.6 & 57.0 & 47.3 & 4.5 & 53.8 & 53.2\\
8 or lower & 17 & 6.5 & 65.7 & 56.7 & 8.4 & 56.7 & 58.3\\
Two high & 27 & 8.5 & 79.3 & 43.4 & 18.3 & 58.8 & 63.3\\
A + high & 13 & 0.1 & 91.1 & 88.8 & 1.7 & 68.2 & 70.9\\
Three high & 4 & 0.2 & 84.3 & 66.8 & 11.6 & 66.2 & 69.8\\
\bottomrule\end{tabular*}\par \end{minipage}\par\medskip
\par\medskip\noindent\begin{minipage}{\linewidth}\captionof{table}{F1 on selected boards. Fold and raise face the smallest bet (\%).}\label{data:boardsF1}\small\setlength{\tabcolsep}{4pt}\renewcommand{\arraystretch}{1.22}\setlength{\parindent}{0pt}
\noindent\begin{tabular*}{\linewidth}{@{\extracolsep{\fill}}lrrrrrr@{}}\toprule \textbf{Flop} & \textbf{OOP bet} & \textbf{IP bet} & \textbf{Small} & \textbf{60+} & \textbf{Fold} & \textbf{Raise}\\\midrule 
K\spade{} K\heart{} 3\diamo{} & 0.1 & 99.9 & 80.4 & 0.0 & 58.9 & 3.5\\
K\spade{} 9\heart{} 2\diamo{} & 0.0 & 100.0 & 91.3 & 0.0 & 51.9 & 17.4\\
A\spade{} 7\spade{} 2\heart{} & 0.3 & 67.4 & 65.3 & 1.6 & 49.5 & 17.5\\
A\spade{} J\heart{} 2\diamo{} & 0.3 & 94.5 & 94.2 & 0.0 & 53.3 & 22.3\\
Q\spade{} T\heart{} 3\diamo{} & 0.8 & 62.1 & 62.0 & 0.0 & 27.1 & 26.4\\
T\spade{} 5\heart{} 3\diamo{} & 0.2 & 78.3 & 78.2 & 0.0 & 34.8 & 35.8\\
K\spade{} Q\heart{} 4\heart{} & 0.0 & 99.6 & 74.8 & 10.9 & 42.4 & 16.1\\
J\spade{} 9\spade{} 7\heart{} & 15.7 & 38.1 & 12.8 & 7.6 & 23.4 & 17.6\\
8\spade{} 6\heart{} 4\diamo{} & 6.7 & 62.4 & 62.3 & 0.0 & 31.3 & 31.2\\
K\spade{} 5\spade{} 2\spade{} & 0.0 & 74.6 & 74.4 & 0.0 & 47.6 & 11.9\\
\bottomrule\end{tabular*}\par \end{minipage}\par\medskip
On K92 the button can bet virtually the entire range. On J97 the button bets under 40\% after a check. The blind’s pocket pairs and suited holdings have more ways to resist on the connected board, while unpaired high cards must weigh the price of facing a shove.\par
\par\medskip\noindent\begin{minipage}{\linewidth}\captionof{table}{Turn branches with all 49 cards represented (\%).}\label{data:laterF1}\small\setlength{\tabcolsep}{4pt}\renewcommand{\arraystretch}{1.22}\setlength{\parindent}{0pt}
\noindent\begin{tabular*}{\linewidth}{@{\extracolsep{\fill}}lrrrrr@{}}\toprule \textbf{Flop action} & \textbf{Flops} & \textbf{OOP bet} & \textbf{OOP 60+} & \textbf{IP bet} & \textbf{IP 60+}\\\midrule 
xb12.1c & 6 & 10.0 & 5.2 & 47.9 & 8.8\\
xx & 5 & 36.4 & 1.8 & 42.5 & 1.2\\
\bottomrule\end{tabular*}\par \end{minipage}\par\medskip
After a quarter and a call there is 72.7 bb in the pot and 63.9 behind. Even a small flop bet can set up the rest. A turn check by the blind often permits a free river. The value of taking it depends on the pair or draw that a shove could force out.\par
\take{Small amounts in pot terms can commit a large share of the effective stack. Compute the price of facing a raise before betting.}
\Needspace{18\baselineskip}\section{F2. Cutoff four-bets the button}\label{sec:83}
\contextline{CO opens, BTN makes it 7.5, CO makes it 20   /   Pot 41.5}
\par\medskip\noindent\begin{minipage}{\linewidth}\captionof{table}{By family (\%)   /   CO 4-bet vs BTN.}\label{data:potF2}\small\setlength{\tabcolsep}{4pt}\renewcommand{\arraystretch}{1.22}\setlength{\parindent}{0pt}
\noindent
\begin{tabular*}{\linewidth}{@{\extracolsep{\fill}}lrrrrrrr@{}}\toprule \textbf{Family} & \textbf{N} & \textbf{OOP} & \textbf{IP} & \textbf{Small} & \textbf{60+} & \textbf{Eq} & \textbf{EV / pot}\\\midrule 
Paired & 32 & 77.2 & 40.1 & 47.3 & 0.4 & 55.2 & 51.7\\
Mono & 12 & 52.0 & 35.8 & 37.1 & 0.0 & 53.8 & 47.8\\
A low & 17 & 68.2 & 34.2 & 60.9 & 0.0 & 57.8 & 53.7\\
K low & 14 & 97.2 & 28.8 & 75.9 & 0.0 & 56.3 & 56.9\\
Q or J & 25 & 68.8 & 51.6 & 25.4 & 0.2 & 52.7 & 48.4\\
T or 9 & 23 & 58.2 & 52.8 & 22.6 & 0.2 & 51.2 & 41.1\\
8 or lower & 17 & 53.1 & 52.6 & 23.5 & 4.3 & 51.3 & 44.6\\
Two high & 27 & 79.9 & 36.3 & 50.9 & 6.3 & 56.2 & 53.0\\
A + high & 13 & 81.9 & 35.9 & 61.5 & 0.0 & 60.2 & 56.3\\
Three high & 4 & 84.9 & 24.0 & 43.1 & 8.3 & 62.5 & 62.3\\
\bottomrule\end{tabular*}\par \end{minipage}\par\medskip
\par\medskip\noindent\begin{minipage}{\linewidth}\captionof{table}{F2 on selected boards. Fold and raise face the smallest bet (\%).}\label{data:boardsF2}\small\setlength{\tabcolsep}{4pt}\renewcommand{\arraystretch}{1.22}\setlength{\parindent}{0pt}
\noindent\begin{tabular*}{\linewidth}{@{\extracolsep{\fill}}lrrrrrr@{}}\toprule \textbf{Flop} & \textbf{OOP bet} & \textbf{IP bet} & \textbf{Small} & \textbf{60+} & \textbf{Fold} & \textbf{Raise}\\\midrule 
K\spade{} K\heart{} 3\diamo{} & 100.0 & 14.7 & 50.0 & 0.0 & 31.1 & 0.6\\
K\spade{} 9\heart{} 2\diamo{} & 99.3 & 28.5 & 93.6 & 0.0 & 30.5 & 16.2\\
A\spade{} 7\spade{} 2\heart{} & 68.4 & 31.7 & 58.2 & 0.0 & 32.9 & 11.0\\
A\spade{} J\heart{} 2\diamo{} & 79.6 & 29.9 & 55.0 & 0.0 & 34.5 & 13.2\\
Q\spade{} T\heart{} 3\diamo{} & 74.4 & 43.7 & 67.1 & 0.1 & 20.4 & 19.9\\
T\spade{} 5\heart{} 3\diamo{} & 73.2 & 55.3 & 8.3 & 0.0 & 12.8 & 15.6\\
K\spade{} Q\heart{} 4\heart{} & 99.6 & 24.3 & 53.2 & 0.1 & 33.2 & 11.1\\
J\spade{} 9\spade{} 7\heart{} & 38.8 & 54.0 & 1.2 & 0.1 & 16.0 & 14.1\\
8\spade{} 6\heart{} 4\diamo{} & 50.6 & 57.6 & 24.9 & 0.0 & 11.4 & 16.2\\
K\spade{} 5\spade{} 2\spade{} & 76.0 & 28.3 & 49.9 & 0.0 & 25.7 & 0.2\\
\bottomrule\end{tabular*}\par \end{minipage}\par\medskip
The cutoff has to act first with 80 bb behind. On K92 it invests a quarter with nearly its entire range. On T53 the total first bet falls and the half-pot size does much more work. A hand such as QQ can charge a ten on the latter board while its role on K92 is closer to a modest showdown hand.\par
A half-pot bet and a call would leave about 59 bb into 83. After a quarter and a call it would have about 70 into 62. An opening size can therefore decide which side of one pot remains on the turn. Both lines allow a check, and both can contain strong hands.\par
\take{Four-bet pots still require a price decision. Work backwards from whether you want a turn shove to be smaller or larger than the pot.}
\chapter{Starting-hand matrices}\label{ch:B}
\Needspace{9\baselineskip}\section{K92 and the pairs beneath the nine}\label{sec:84}
\contextline{Reading the matrices   /   BTN vs BB after a check}
Each cell is the percentage of a starting-hand class that bets at any price. The row is the first rank and the column is the second. Above the diagonal are suited hands, below it offsuit hands. The diagonal shows pocket pairs. A dash means at most 0.02 weighted combinations were recorded. A zero is a rounded frequency. Darker cells bet more.\par
\par\medskip\noindent\begin{minipage}{\linewidth}\captionof{figure}{BTN bets after BB checks (\%)   /   K\spade{} 9\heart{} 2\diamo{}.}\label{data:gridKs9h2d}\small\setlength{\tabcolsep}{4pt}\renewcommand{\arraystretch}{1.22}\setlength{\parindent}{0pt}
\footnotesize\setlength{\tabcolsep}{2pt}\setlength{\fboxsep}{2pt}\setlength{\tabcolsep}{1.3pt}\noindent
\par \end{minipage}\par\medskip
Trace the diagonal from TT down to 88. Nines have become a set. Tens can still charge every ordinary nine. Eights have lost that customer and now face another entire rank of better pairs. The gap between 74\% betting with TT and 21\% with 88 has a simple explanation in the hands available to call.\par
Look next at QJs above the diagonal and QJo below it. Both have a gutshot. The suited hands can pick up additional draws in three of the four suits. The matrix tells you where to inspect the exact combinations.\par
\take{The most informative step on a diagonal is often the one where a pocket pair passes a common calling hand.}
\Needspace{21\baselineskip}\section{K72 and the cost of moving the middle card}\label{sec:85}
\contextline{K\spade{} 7\heart{} 2\diamo{}   /   Same king, same deuce}
\par\medskip\noindent\begin{minipage}{\linewidth}\captionof{figure}{BTN bets after BB checks (\%)   /   K\spade{} 7\heart{} 2\diamo{}.}\label{data:gridKs7h2d}\small\setlength{\tabcolsep}{4pt}\renewcommand{\arraystretch}{1.22}\setlength{\parindent}{0pt}
\footnotesize\setlength{\tabcolsep}{2pt}\setlength{\fboxsep}{2pt}\setlength{\tabcolsep}{1.3pt}\noindent
\par \end{minipage}\par\medskip
Moving the nine to a seven turns 88 into a hand that can charge middle pair. Its betting rate rises from 21\% to 85\%. Nines fall from a set to a pair yet still bet frequently. The king did not move. If the only feature recorded were king-high rainbow, the change in these pockets would be difficult to explain.\par
The QJ comparison changes too. On K92, a ten immediately makes a straight. On K72 it creates a draw. A hand that was a natural barrel candidate has lost one of its best direct improvements. The betting rate of QJo falls from 63\% to 44\%.\par
A class average can be quite useful even if every suit needs separate work later. It tells the reader where to begin looking for a strategic break.\par
\take{Change the middle card while holding the top and bottom fixed. Predict which pocket pair changes customers and which bluff loses a direct out.}
\Needspace{21\baselineskip}\section{T62 and the location of the overpairs}\label{sec:86}
\contextline{T\spade{} 6\heart{} 2\diamo{}   /   BTN after BB checks}
\par\medskip\noindent\begin{minipage}{\linewidth}\captionof{figure}{BTN bets after BB checks (\%)   /   T\spade{} 6\heart{} 2\diamo{}.}\label{data:gridTs6h2d}\small\setlength{\tabcolsep}{4pt}\renewcommand{\arraystretch}{1.22}\setlength{\parindent}{0pt}
\footnotesize\setlength{\tabcolsep}{2pt}\setlength{\fboxsep}{2pt}\setlength{\tabcolsep}{1.3pt}\noindent
\par \end{minipage}\par\medskip
Even the weakest overpair bets virtually every time. The strongest overpair checks more often. JJ can lose the lead to a single overcard on numerous turns. AA cannot be passed by a single higher pair. The extra urgency of JJ gives a reason to collect now. AA still has an incentive to charge a ten before an overcard dampens its willingness to pay.\par
Compare the TT and 22 cells. Both are sets. The most useful question is how often the opponent still has a ten. The matrix combines three legal top-set combinations. That is why a 46.6\% check for one particular top set can coexist with an 82\% class betting rate.\par
Look at AKs and AKo. Both have overcards. The suited class has more ways to improve on the turn and bets far more often. Check the actual suit before carrying the class tendency to a specific deal.\par
\take{After spotting a high-frequency class, look at one suited or blocked exception before making a pure rule.}
\Needspace{21\baselineskip}\section{AK4 and the missing middle}\label{sec:87}
\contextline{A\spade{} K\heart{} 4\diamo{}   /   BTN after BB checks}
\par\medskip\noindent\begin{minipage}{\linewidth}\captionof{figure}{BTN bets after BB checks (\%)   /   A\spade{} K\heart{} 4\diamo{}.}\label{data:gridAsKh4d}\small\setlength{\tabcolsep}{4pt}\renewcommand{\arraystretch}{1.22}\setlength{\parindent}{0pt}
\footnotesize\setlength{\tabcolsep}{2pt}\setlength{\fboxsep}{2pt}\setlength{\tabcolsep}{1.3pt}\noindent
\par \end{minipage}\par\medskip
The pocket pairs just below the king form a long pale diagonal. A hand such as QQ blocks some QJ bluffs and is ahead of much of the blind’s air. Folding out that air is a limited benefit. Against an ace or king the pair has few ways to catch up. A check can preserve a cheap route to showdown.\par
At the top of the diagonal, AA bets only about 15\%. KK and 44 bet almost always. The pocket aces have reduced three available aces to one. The kings leave all three aces available as potential paying hands. This is one of the clearest instances in the study where counting customers is more useful than ranking the bettor’s own holdings.\par
QJ can still complete broadway on a ten. It can earn folds from superior high cards and some pairs. Its route into the betting range differs entirely from the one available to KK.\par
\take{An unusually quiet band of middle pairs can sit beside aggressive sets and draws. An average bet frequency conceals the division of labour.}
\Needspace{21\baselineskip}\section{764 and the selected check}\label{sec:88}
\contextline{7\spade{} 6\heart{} 4\diamo{}   /   The blind has declined a frequent lead}
\par\medskip\noindent\begin{minipage}{\linewidth}\captionof{figure}{BTN bets after BB checks (\%)   /   7\spade{} 6\heart{} 4\diamo{}.}\label{data:grid7s6h4d}\small\setlength{\tabcolsep}{4pt}\renewcommand{\arraystretch}{1.22}\setlength{\parindent}{0pt}
\footnotesize\setlength{\tabcolsep}{2pt}\setlength{\fboxsep}{2pt}\setlength{\tabcolsep}{1.3pt}\noindent
\par \end{minipage}\par\medskip
The button’s pocket eights and nines bet almost always, while aces bet just over a third of the time. A five makes an eight-high straight for 88. A five with AA leaves an overpair on a board where any eight or three makes a straight. The lower overpair has both more urgency on high cards and a valuable escape on a dangerous low card.\par
Nines are exposed to more overcards than AA and remove some 98 draws. They lack the five redraw of 88. Identical frequencies can arise from different incentives.\par
The starting point matters. BB has already chosen to check on a board where it also leads frequently. This is the button strategy against that residual range. Analysing the button as if it faced every preflop call would distort the meaning of the matrix.\par
\take{Count redraws and threats separately for each overpair. On a low connected flop AA can have fewer useful turns than 88.}
\Needspace{21\baselineskip}\section{J97 and the pair with a draw}\label{sec:89}
\contextline{J\spade{} 9\spade{} 7\heart{}   /   BTN after BB checks}
\par\medskip\noindent\begin{minipage}{\linewidth}\captionof{figure}{BTN bets after BB checks (\%)   /   J\spade{} 9\spade{} 7\heart{}.}\label{data:gridJs9s7h}\small\setlength{\tabcolsep}{4pt}\renewcommand{\arraystretch}{1.22}\setlength{\parindent}{0pt}
\footnotesize\setlength{\tabcolsep}{2pt}\setlength{\fboxsep}{2pt}\setlength{\tabcolsep}{1.3pt}\noindent
\par \end{minipage}\par\medskip
TT has an inside straight draw to an eight and already beats second pair. With 88, a ten makes a straight. A six leaves only four consecutive ranks. The eights bet far less often. Its existing showdown hand loses to the nine, and a raise can put the chance to improve at risk. A free card can be valuable even when a bet has several ways to win.\par
The board also illustrates the limits of class averages for spades. A suited combination can be a flush draw, a backdoor draw or have no possible flush. A spade in a pocket pair is only one spade in hand. It cannot make a flush with a single additional spade on this flop.\par
Return to the missed-draw chapter after choosing three bluffs here. Give each hand a turn plan. If it barrels the deuce and gets called, decide which better hands it can still fold on the river three.\par
\par\medskip\noindent\begin{minipage}{\linewidth}\captionof{figure}{Pocket pairs across six flops. BTN bet frequency after a check (\%).}\label{data:pockets}\small\setlength{\tabcolsep}{4pt}\renewcommand{\arraystretch}{1.22}\setlength{\parindent}{0pt}
\footnotesize\setlength{\tabcolsep}{2pt}\setlength{\fboxsep}{2pt}\setlength{\tabcolsep}{1.3pt}\noindent
\par \end{minipage}\par\medskip
\take{Two gutshots with different showdown value can play very differently. Ask what a raise would cost and what a free card is already worth.}
\chapter{Practice problems with worked solutions}\label{ch:C}
\Needspace{17\baselineskip}\section{Problem 1. A pair facing a small bet}\label{sec:90}
\contextline{BB against BTN   /   7\spade{} 5\heart{} 3\diamo{}}
The button bets 1.8 into 5.5. Rank three mistakes with Q\diamo{}7\diamo{} by likely cost. You call instead of raising, fold instead of continuing, or jam instead of using a smaller raise. How does the first comparison change with clubs?\par
\par\medskip\noindent\begin{minipage}{\linewidth}\captionof{table}{BB facing B33 on 7\spade{} 5\heart{} 3\diamo{}, EV in bb.}\label{data:q7ev}\small\setlength{\tabcolsep}{4pt}\renewcommand{\arraystretch}{1.22}\setlength{\parindent}{0pt}
\noindent\begin{tabular*}{\linewidth}{@{\extracolsep{\fill}}lrrrr@{}}\toprule \textbf{Hand} & \textbf{Fold} & \textbf{Call} & \textbf{Raise} & \textbf{Jam}\\\midrule 
Q\heart{} 7\heart{} & 0.00 & 3.59 & 3.60 & -0.42\\
Q\diamo{} 7\diamo{} & 0.00 & 3.55 & 3.56 & -0.06\\
Q\club{} 7\club{} & 0.00 & 2.92 & 2.90 & -0.59\\
A\club{} 7\heart{} & 0.00 & 3.42 & 3.42 & -0.17\\
K\club{} 7\club{} & 0.00 & 3.03 & 2.99 & -0.62\\
8\spade{} 8\heart{} & 0.00 & 3.50 & 3.49 & -0.39\\
6\spade{} 4\spade{} & 0.00 & 18.18 & 18.27 & 15.60\\
6\club{} 5\club{} & 0.00 & 3.25 & 3.23 & 1.45\\
\bottomrule\end{tabular*}\par \end{minipage}\par\medskip
The smaller raise earns about 3.56 and the call 3.55. Folding gives up nearly the entire 3.56. Shoving is slightly worse still. The apparent precision of the small difference between raising and calling exceeds what is useful for a decision. The diamond backdoor gives the hand extra ways to improve and continue.\par
With clubs the ordering of call and raise reverses by about 0.02 bb. A player who always called these two particular hands would be much closer in value than in frequency. That observation cannot justify removing all the other check-raises. Opponents can respond to a systematic range change.\par
\take{Give full credit for recognising the profitable continuation. Give separate credit for identifying which suits prefer to raise.}
\Needspace{17\baselineskip}\section{Problem 2. A turn that pairs the board}\label{sec:91}
\contextline{BTN vs BB   /   K\spade{} 9\heart{} 2\diamo{}}
The blind has called a three-quarter-pot flop bet. Rank an ace, a nine and a deuce by how often BTN bets after a turn check. Which card is most likely to lead to a bet from the blind before the button acts?\par
The order is ace, deuce, nine, at about 76\%, 49\% and 26\%. The nine also produces the most blind leads, about 52\%. The large flop bet had retained a nine in about one third of the blind calls and roughly one ninth of the button bets.\par
Now reduce the flop bet to a third. The nine still slows the button, but the blind leads about 25\% on those turns. The change in both ranges matters. A smaller price allows more high cards and weaker pairs to arrive. The same rank is a less concentrated promotion.\par
\take{Award one point for the ordering and one for predicting the lead. Require a reason tied to the preceding price.}
\Needspace{17\baselineskip}\section{Problem 3. The last value bet}\label{sec:92}
\contextline{BTN vs BB   /   K\spade{} 9\heart{} 2\diamo{} 5\club{} 3\spade{}}
After B33 and B75 are called, BB checks. A teammate wants to bet 17 into 22.7 with K\heart{}T\heart{} because it wins two thirds against calls. Which quantity is missing? What changes with K\heart{}J\club{}?\par
The claim describes only the call branch. Checking wins 17.22 bb. Against the proposed bet the contributions from folds, calls and raises are about 11.12, 7.15 and -1.84. Their sum falls short of the check. A third is closer but still trails slightly.\par
The jack does not need many more folds. It needs a better set of calls. Better hands call less than six percent of the available blind range against KJ, compared with about eleven percent against KT. The B75 gain over checking rises to 0.58 bb.\par
\par\medskip\noindent\begin{minipage}{\linewidth}\setlength{\parskip}{0pt}
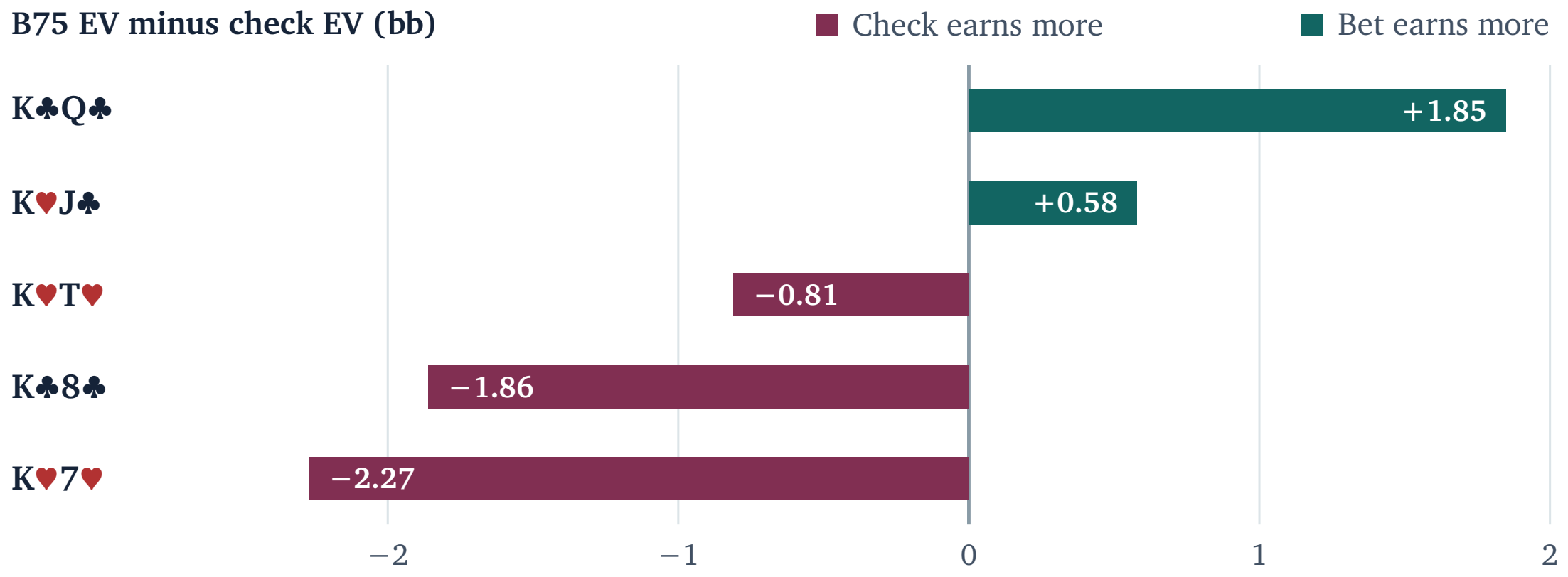
\captionof{figure}{Betting B75 gains 0.58 bb with K\heart{}J\club{} but costs 0.81 bb with K\heart{}T\heart{}.}\label{plot:ledger}\par\noindent\centering
\end{minipage}\par\medskip
\take{Give credit for naming the check value before asking about the raise frequency. Both belong in the comparison.}
\Needspace{17\baselineskip}\section{Problem 4. A bluff-catcher at the margin}\label{sec:93}
\contextline{BB faces BTN   /   Same board and bet}
Your choice of bluff-catcher is Q\club{}9\club{} or T\club{}9\club{}. Which is better? Estimate whether a 10\% proportional increase in the inferior bets, holding better bets fixed, makes each call profitable.\par
The queen removes substantial KQ value. It also removes some bluffs, leaving a call almost exactly at the boundary. The ten removes T8 and other bluffs while scarcely affecting the value region. Its baseline call gives up over three blinds.\par
Under the proposed reweighting Q\club{}9\club{} earns about 1.10 bb and T\club{}9\club{} still loses 2.10. The test changes the weights uniformly within the inferior group. Adding only a particular missed hand could give a different result.\par
\par\medskip\noindent\begin{minipage}{\linewidth}\setlength{\parskip}{0pt}
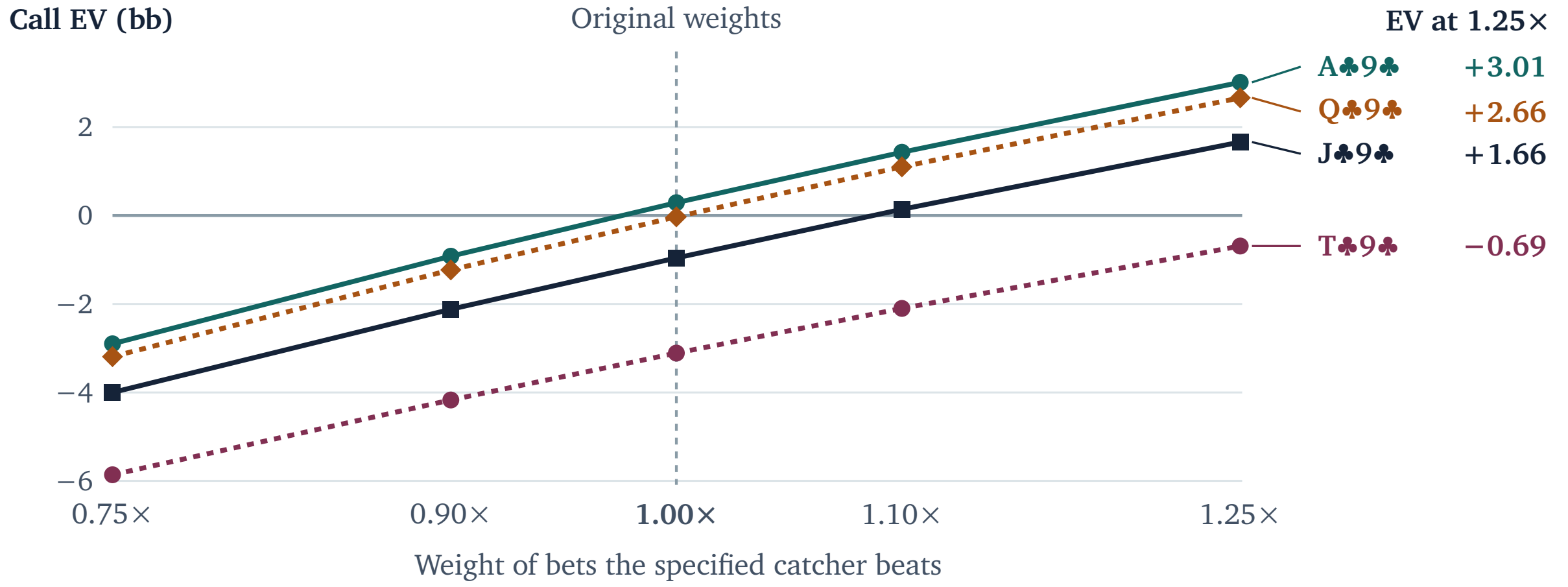
\captionof{figure}{With 10\% more weight on losing bets, Q\club{}9\club{} can call. T\club{}9\club{} still loses 2.10 bb.}\label{plot:sensitivity}\par\noindent\centering
\end{minipage}\par\medskip
\take{A good answer names a removed bluff, a removed value hand and the size at which both were counted.}
\Needspace{17\baselineskip}\section{Problem 5. When king-high wins}\label{sec:94}
\contextline{BTN after BB three-bets   /   A\spade{} 7\spade{} 2\heart{} 9\diamo{} 3\club{}}
You have called a quarter and three quarters. BB checks, leaving 54.4 behind in a 91.7 pot. Which missed spade draw gains more from shoving, K\spade{}Q\spade{} or J\spade{}T\spade{}? Name a target for the weaker hand and check whether it could also face the stronger hand.\par
K\spade{}Q\spade{} appears in the blind’s checking range and folds to a jam. It is a clean target for J\spade{}T\spade{}. A tempting second answer is K\spade{}J\spade{}, but the jack in our hand makes that exact holding unavailable. The king-high bettor also rules out both of these particular opposing hands.\par
K\spade{}Q\spade{} starts with a valuable free showdown against lower missed draws. Shoving with jack-high adds roughly 25 bb over checking. With king-high it gives up more than ten. A single aggregate fold rate cannot resolve the difference.\par
\take{Check suit legality before listing examples. Then compare the folds that change the winner with the hands that would lose at showdown anyway.}
\Needspace{17\baselineskip}\section{Problem 6. The price of a cheap flop}\label{sec:95}
\contextline{Blind against blind   /   The same pot can hide a different game}
SB opens to 3 and BB calls. The turn pot is 10 bb. In one hand SB bet 2 and BB called. In the other SB checked, BB bet 2 and SB called. Which turn decision would you expect to contain more first bets by SB? How should you use the observed difference?\par
The first line is a second barrel. The second is a lead into a player who chose to bet after a check. In the selected starts SB bets about 44\% in the first line and 5\% in the second. In the latter case BB has already volunteered to build a pot. A check can allow that player to continue with bluffs, while a vulnerable one-pair hand avoids leading into the strongest bets.\par
The exact samples contain eight and four starting flops respectively. They support a distinction between the two decisions. They cannot identify the causal effect of changing only the player who bet on a fixed board.\par
\take{Reconstruct the last voluntary bet and call before comparing the size of two pots. Check the board sets before trusting the size of a difference.}
\Needspace{17\baselineskip}\section{Problem 7. A low board in a reraised pot}\label{sec:96}
\contextline{BTN three-bets CO   /   The caller checks}
You want to use only a quarter-pot bet on both Q\spade{} T\heart{} 3\diamo{} and T\spade{} 5\heart{} 3\diamo{}. On which board is this more likely to be expensive? Name one hand that changes its job and one caveat about the experiment.\par
QT3 sees a quarter-pot bet with about 96\% of the button range. On T53 the same size receives roughly one tenth of one percent, while bets of at least 60\% receive nearly 69\%. JJ is a pair below a queen on one board and an overpair on the other. The ten can pay the overpair while it is still top pair.\par
In the shared-menu experiment the T53 loss is 3.38\% of the 16.5 bb pot, around 0.56 bb. Both players faced the new menu. The full range was allowed to adjust. The loss does not tell us the penalty for betting a quarter with one particular combination of JJ.\par
\take{Distinguish an experiment on the entire game from an EV comparison between two actions with a specified hand.}
\chapter{Worked hands and chip calculations}\label{ch:D}
The deals below are worked examples. Each explains a mechanism, audits the arithmetic or illustrates a boundary of a group result. The exact frequencies belong to the stated cards and histories. For evidence across boards, see Chapters~\ref{ch:II}--\ref{ch:VII}. The lessons on sets and overpairs apply Chapter~\ref{ch:III}. The repeated K92 line illustrates the selection and value tests in Chapters~\ref{ch:IV} and~\ref{ch:V}. The missed draws apply Chapters~\ref{ch:VI} and~\ref{ch:VII}.
\Needspace{16\baselineskip}\section{The second card changes the price}\label{sec:97}
\contextline{BTN vs BB   /   Unpaired rainbow flops}
\par\medskip\noindent\begin{minipage}{\linewidth}\captionof{table}{BB first, then BTN if checked to. Small = B33 (\%).}\label{data:dry}\small\setlength{\tabcolsep}{4pt}\renewcommand{\arraystretch}{1.22}\setlength{\parindent}{0pt}
\noindent\begin{tabular*}{\linewidth}{@{\extracolsep{\fill}}lrrrrrr@{}}\toprule \textbf{Flop} & \textbf{OOP bet} & \textbf{IP bet} & \textbf{Small} & \textbf{60+} & \textbf{Fold} & \textbf{Raise}\\\midrule 
K\spade{} 7\heart{} 2\diamo{} & 0.4 & 70.6 & 64.3 & 0.3 & 31.1 & 14.5\\
K\spade{} 9\heart{} 4\diamo{} & 0.1 & 58.2 & 33.3 & 6.2 & 32.3 & 14.6\\
Q\spade{} 7\heart{} 2\diamo{} & 0.4 & 60.1 & 42.7 & 2.5 & 29.5 & 15.4\\
Q\spade{} 9\heart{} 4\diamo{} & 0.1 & 49.6 & 15.6 & 22.0 & 30.4 & 14.3\\
J\spade{} 7\heart{} 2\diamo{} & 0.2 & 60.9 & 36.0 & 14.7 & 30.5 & 16.9\\
J\spade{} 9\heart{} 4\diamo{} & 0.2 & 50.9 & 11.7 & 22.0 & 30.1 & 14.4\\
T\spade{} 7\heart{} 2\diamo{} & 0.2 & 59.6 & 23.0 & 29.5 & 31.3 & 18.2\\
9\spade{} 7\heart{} 2\diamo{} & 0.3 & 50.4 & 8.6 & 34.9 & 30.2 & 18.7\\
\bottomrule\end{tabular*}\par \end{minipage}\par\medskip
\textbf{OOP bet} is BB’s lead. \textbf{IP bet} is BTN’s bet after a check. Small and 60+ are shares of the BTN range using B33 and at least 60\% pot. Fold and raise are BB’s responses to B33. These definitions apply to the next board comparisons.\par
K72 is generous to the small bet. A king with a good kicker can charge weaker pairs. Many unpaired hands face two more decisions if they peel. On K94, QT, QJ and JT can each turn a straight. The blind has more ways to keep playing and the bettor has more hands that benefit from making those draws pay.\par
Move the top card down. On T72 the button owns overpairs the caller generally reraised before the flop. A jack, queen, king or ace on the turn can change what Tx is willing to pay, even if it leaves an overpair ahead.\par
\textbf{Vulnerability has two meanings.} A hand can lose its lead, or it can lose a customer. JJ worries about a queen improving QJ. AA worries about a queen frightening a ten. Both can benefit from collecting chips now.\par
\par\smallskip\noindent\emph{For this deal.} When deciding whether to wait, count bad cards for your hand and bad cards for your customer.\par
\Needspace{16\baselineskip}\section{Two aces, different customers}\label{sec:98}
\contextline{BTN vs BB   /   The leverage of AK4 and the limits of A72}
\par\medskip\noindent\begin{minipage}{\linewidth}\captionof{table}{BB first, then BTN if checked to. Small = B33 (\%).}\label{data:ace}\small\setlength{\tabcolsep}{4pt}\renewcommand{\arraystretch}{1.22}\setlength{\parindent}{0pt}
\noindent
\par \end{minipage}\par\medskip
\par\medskip\noindent\begin{minipage}{\linewidth}\setlength{\parskip}{0pt}
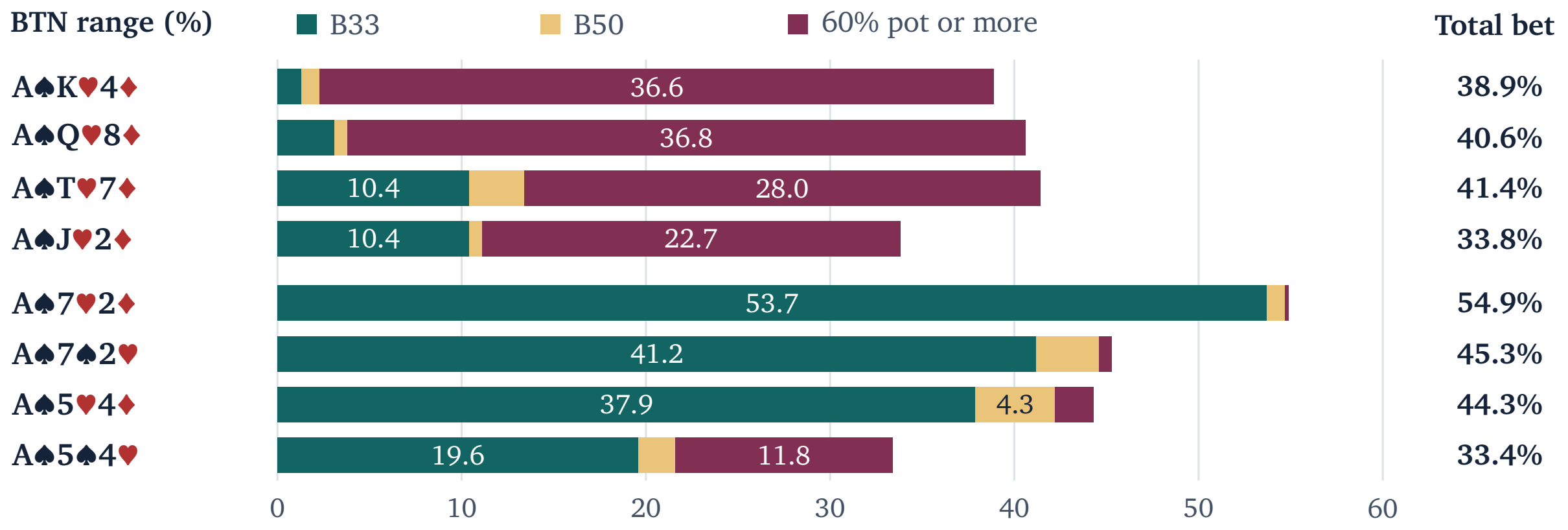
\captionof{figure}{After a check, BTN bets mostly large on AK4 rainbow and mostly small on A72 rainbow.}\label{plot:aces}\par\noindent\centering%
\end{minipage}\par\medskip
A king under the ace does two jobs. It gives the button AK and KK, holdings the big blind rarely flats against this open. It also makes the blind’s weaker aces a substantial second-best hand. Those hands beat the bluffs and are expensive to abandon. The button has a reason to offer a high price.\par
On A72, BB can hold A7, A2, 77 and 22. The button still has premium aces. A wide, small bet can collect from 7x, lower pairs and high cards that a large bet would lose. Look at the large-bet column to see how abruptly the preferred strategy changes.\par
A54 adds a different danger. A hand like 76 is a straight draw here, and 32 already has the wheel. On a two-tone version, some holdings combine multiple ways to improve. An ace with a strong kicker remains a good hand, but betting it three times is a more sensitive proposition.\par
A comparison across flops changes several things at once. The paying hands above are a way to reason about the observed mix. The river calculations in this appendix count them directly.\par
\par\smallskip\noindent\emph{For this deal.} Distinguish an ace that can extract three streets from an ace that mainly wants a small call today.\par
\Needspace{17\baselineskip}\section{Why top set waits}\label{sec:99}
\contextline{A\spade{} K\heart{} 4\diamo{}   /   BTN after a check}
\par\medskip\noindent\begin{minipage}{\linewidth}\captionof{table}{Exact combinations, action frequencies (\%).}\label{data:fl5}\small\setlength{\tabcolsep}{4pt}\renewcommand{\arraystretch}{1.22}\setlength{\parindent}{0pt}
\noindent\begin{tabular*}{\linewidth}{@{\extracolsep{\fill}}lrrrrrrr@{}}\toprule \textbf{Hand} & \textbf{Weight} & \textbf{Check} & \textbf{B33} & \textbf{B50} & \textbf{B75} & \textbf{B125} & \textbf{Jam}\\\midrule 
A\diamo{} A\club{} & 1.000 & 84.8 & 6.7 & 3.9 & 1.5 & 3.2 & 0.0\\
K\diamo{} K\club{} & 1.000 & 0.1 & 1.5 & 1.5 & 0.3 & 96.7 & 0.0\\
4\spade{} 4\club{} & 0.941 & 0.0 & 0.0 & 0.1 & 0.5 & 99.3 & 0.0\\
A\heart{} K\club{} & 1.000 & 0.0 & 0.0 & 0.2 & 0.7 & 99.1 & 0.0\\
A\club{} Q\diamo{} & 1.000 & 0.7 & 1.7 & 1.2 & 1.5 & 94.9 & 0.0\\
Q\spade{} J\spade{} & 0.961 & 43.7 & 1.7 & 2.5 & 2.4 & 49.8 & 0.0\\
Q\club{} J\club{} & 0.961 & 33.2 & 0.6 & 0.9 & 0.5 & 64.8 & 0.0\\
8\diamo{} 8\club{} & 0.945 & 98.9 & 0.9 & 0.2 & 0.0 & 0.0 & 0.0\\
5\spade{} 5\heart{} & 0.938 & 38.9 & 0.8 & 0.4 & 0.9 & 59.0 & 0.0\\
\bottomrule\end{tabular*}\par \end{minipage}\par\medskip
With A\diamo{}A\club{}, one ace remains available. A substantial part of BB’s natural calling range has just disappeared. KK leaves the weaker aces available but removes kings. Bottom set keeps both ranks available. A hand’s absolute strength and its ability to find customers can move in opposite directions.\par
\topic{Which hands pay a large bet?}
Look first for weaker aces, then for kings and draws with enough equity to resist. Contrast AQ with a pocket pair below the king. AQ wins when a worse ace pays. A pair such as 88 already beats much of the unpaired hands and has few useful turns when called by Ax or Kx.\par
QJ can turn broadway on a ten. Its high cards can also interfere with AQ, AJ, KQ and KJ. That removal is useful only to the extent that those hands would continue against the chosen price. A blocker to an automatic fold works against a bluff.\par
Weights in exact-hand tables are raw solver reach weights. They need not add to one. Rounded zeroes in action columns include small mixes.\par
\par\smallskip\noindent\emph{For this deal.} To choose between two monsters, count which top-pair combinations each one leaves in the other hand.\par
\Needspace{16\baselineskip}\section{Paired boards have three jobs}\label{sec:100}
\contextline{BTN vs BB   /   Trips, overpairs and the singleton}
\par\medskip\noindent\begin{minipage}{\linewidth}\captionof{table}{BB first, then BTN if checked to. Small = B33 (\%).}\label{data:pair}\small\setlength{\tabcolsep}{4pt}\renewcommand{\arraystretch}{1.22}\setlength{\parindent}{0pt}
\noindent\begin{tabular*}{\linewidth}{@{\extracolsep{\fill}}lrrrrrr@{}}\toprule \textbf{Flop} & \textbf{OOP bet} & \textbf{IP bet} & \textbf{Small} & \textbf{60+} & \textbf{Fold} & \textbf{Raise}\\\midrule 
A\spade{} A\heart{} 7\diamo{} & 1.0 & 87.8 & 86.9 & 0.1 & 37.2 & 19.8\\
K\spade{} K\heart{} 5\diamo{} & 0.5 & 90.0 & 86.5 & 0.4 & 32.9 & 19.7\\
Q\spade{} Q\heart{} 4\diamo{} & 0.5 & 72.7 & 71.5 & 0.1 & 30.9 & 20.7\\
T\spade{} T\heart{} 4\diamo{} & 0.7 & 68.1 & 66.8 & 0.1 & 34.1 & 24.8\\
7\spade{} 7\heart{} 2\diamo{} & 11.0 & 55.7 & 42.8 & 0.1 & 33.1 & 22.2\\
K\spade{} 5\heart{} 5\diamo{} & 0.8 & 57.3 & 56.8 & 0.1 & 33.4 & 13.0\\
8\spade{} 2\heart{} 2\diamo{} & 0.1 & 98.6 & 29.1 & 8.9 & 31.7 & 21.6\\
2\spade{} 2\heart{} 2\diamo{} & 0.0 & 94.9 & 1.1 & 68.2 & 30.6 & 25.6\\
\bottomrule\end{tabular*}\par \end{minipage}\par\medskip
On KK5, two kings remain. Missing the board is common. The button’s higher unpaired hands can sometimes get a tiny amount of value or prevent two live cards from seeing the turn for free. The exact rainbow board bets about 90\%. That number belongs to this deal.\par
On 772, the blind has a supply of 7x and can also attack with vulnerable pairs. Some button hands that would bet for protection struggle to continue against a raise. A low pair on board says little on its own. Compare 772 with 822. In the latter, the button almost always bets and frequently uses the half-pot size omitted from the small and 60+ columns.\par
On K55, the five determines trips but the king determines who can value bet a single pair. With 222 everyone starts with trips, pocket pairs make full houses and the last deuce makes quads. Treat that last row as a separate game.\par
The practical distinction is whether an opponent can fight back through ordinary pairs as well as through monsters.\par
\par\smallskip\noindent\emph{For this deal.} Read the unpaired card aloud before deciding what a paired board means.\par
\Needspace{16\baselineskip}\section{Suits change the whole range}\label{sec:101}
\contextline{K72 and J97   /   Same ranks, four suit patterns}
\par\medskip\noindent\begin{minipage}{\linewidth}\captionof{table}{BB first, then BTN if checked to. Small = B33 (\%).}\label{data:wet}\small\setlength{\tabcolsep}{4pt}\renewcommand{\arraystretch}{1.22}\setlength{\parindent}{0pt}
\noindent\begin{tabular*}{\linewidth}{@{\extracolsep{\fill}}lrrrrrr@{}}\toprule \textbf{Flop} & \textbf{OOP bet} & \textbf{IP bet} & \textbf{Small} & \textbf{60+} & \textbf{Fold} & \textbf{Raise}\\\midrule 
K\spade{} 7\heart{} 2\diamo{} & 0.4 & 70.6 & 64.3 & 0.3 & 31.1 & 14.5\\
K\spade{} 7\spade{} 2\heart{} & 1.4 & 51.8 & 42.5 & 0.4 & 32.1 & 12.9\\
K\spade{} 7\heart{} 2\heart{} & 0.8 & 57.1 & 52.1 & 0.4 & 32.0 & 13.2\\
K\spade{} 7\spade{} 2\spade{} & 4.6 & 38.1 & 37.0 & 0.4 & 34.4 & 4.2\\
J\spade{} 9\heart{} 7\diamo{} & 0.1 & 56.4 & 11.5 & 34.6 & 30.4 & 13.6\\
J\spade{} 9\spade{} 7\heart{} & 0.3 & 48.3 & 3.1 & 27.5 & 29.8 & 13.4\\
J\spade{} 9\heart{} 7\heart{} & 0.2 & 49.9 & 4.2 & 29.7 & 30.0 & 13.4\\
J\spade{} 9\spade{} 7\spade{} & 2.9 & 47.4 & 43.3 & 0.2 & 32.7 & 6.6\\
\bottomrule\end{tabular*}\par \end{minipage}\par\medskip
Changing the suit of the king changes which top pairs can carry the flush draw. On K\spade{}7\spade{}2\heart{} a king in the hand cannot be the K\spade{}. On K\spade{}7\heart{}2\heart{} a player can hold K\heart{}Q\heart{}, with top pair and a flush draw. Count the available combinations before treating both boards as simply wet.\par
On J97, the third spade changes the size distribution far more than the total betting rate. Compare the two-tone version with the monotone version. The button still bets a substantial share, yet the large segment nearly disappears.\par
\topic{What a small bet buys}
It can reach the part of BB’s range that has missed both the ranks and the suit. It can also get called by a pair that has poor prospects against a large bet. The risk of reopening the action matters. A vulnerable pair without the suit has few exciting continuations against a raise.\par
The final two columns describe a response to one fixed size. A result on a rarely used branch deserves less weight in a study plan.\par
\par\smallskip\noindent\emph{For this deal.} When a suit changes, find the top pairs that gain a draw and the strong draws that can no longer exist.\par
\Needspace{18\baselineskip}\section{The fourth spade}\label{sec:102}
\contextline{Q\spade{} 9\spade{} 5\spade{}   /   UTG opens, BB calls and checks}
\par\medskip\noindent\begin{minipage}{\linewidth}\captionof{table}{Exact combinations, action frequencies (\%).}\label{data:fl4}\small\setlength{\tabcolsep}{4pt}\renewcommand{\arraystretch}{1.22}\setlength{\parindent}{0pt}
\noindent\begin{tabular*}{\linewidth}{@{\extracolsep{\fill}}lrrrrrrr@{}}\toprule \textbf{Hand} & \textbf{Weight} & \textbf{Check} & \textbf{B33} & \textbf{B50} & \textbf{B75} & \textbf{B125} & \textbf{Jam}\\\midrule 
A\spade{} K\heart{} & 1.000 & 0.1 & 94.9 & 4.5 & 0.4 & 0.1 & 0.0\\
A\heart{} K\diamo{} & 1.000 & 58.8 & 40.1 & 0.9 & 0.2 & 0.0 & 0.0\\
A\spade{} A\club{} & 1.000 & 2.0 & 96.0 & 1.9 & 0.2 & 0.0 & 0.0\\
A\heart{} A\diamo{} & 1.000 & 55.2 & 44.2 & 0.7 & 0.0 & 0.0 & 0.0\\
8\spade{} 8\diamo{} & 1.000 & 37.6 & 61.3 & 1.0 & 0.1 & 0.0 & 0.0\\
8\heart{} 8\diamo{} & 1.000 & 99.8 & 0.1 & 0.0 & 0.0 & 0.0 & 0.0\\
A\spade{} K\spade{} & 1.000 & 30.6 & 66.6 & 2.5 & 0.2 & 0.0 & 0.0\\
A\heart{} Q\heart{} & 1.000 & 37.3 & 61.2 & 1.4 & 0.1 & 0.0 & 0.0\\
K\club{} Q\diamo{} & 1.000 & 17.7 & 80.9 & 1.4 & 0.0 & 0.0 & 0.0\\
K\spade{} Q\heart{} & 1.000 & 42.5 & 56.9 & 0.5 & 0.1 & 0.0 & 0.0\\
\bottomrule\end{tabular*}\par \end{minipage}\par\medskip
Compare the two versions of AA. The overpair with the ace of spades can value bet against worse pairs and improve on a fourth spade. The red aces are already drawing thin against a made flush, and another spade threatens to make even a weak single spade a winner.\par
The same effect reaches the bottom of the pair region. With 8\spade{}8\diamo{} you have additional outs against some hands, though a fourth spade is far from clean against higher spades. Two red eights lack this route entirely.\par
\topic{What happens to the nuts?}
A\spade{}K\spade{} already has the nut flush. It removes two cards that would help an opponent continue. A\spade{}K\heart{} has a different job. Removing the nut flush while retaining a draw gives it useful options after resistance. Betting frequency need not increase with made-hand strength.\par
The large bet is unusual here. Yet sets and two pair can continue against it. Sets can fill up, and strong pairs sometimes have a flush redraw. Explaining the small size requires looking at the entire range of medium-strength hands that can afford it.\par
\par\smallskip\noindent\emph{For this deal.} Separate the flush you have, the flush you could make and the flush you prevent the opponent from holding.\par
\Needspace{15\baselineskip}\section{Same big blind, different opener}\label{sec:103}
\contextline{7\spade{} 6\heart{} 4\diamo{}   /   BB first to act}
\par\medskip\noindent\begin{minipage}{\linewidth}\captionof{table}{Exact combinations, action frequencies (\%).}\label{data:fl7}\small\setlength{\tabcolsep}{4pt}\renewcommand{\arraystretch}{1.22}\setlength{\parindent}{0pt}
\noindent\begin{tabular*}{\linewidth}{@{\extracolsep{\fill}}lrrrrrrr@{}}\toprule \textbf{Hand} & \textbf{Weight} & \textbf{Check} & \textbf{B33} & \textbf{B50} & \textbf{B75} & \textbf{B125} & \textbf{Jam}\\\midrule 
A\diamo{} 7\diamo{} & 0.816 & 0.7 & 40.4 & 40.4 & 18.4 & 0.0 & 0.0\\
8\spade{} 5\spade{} & 0.083 & 0.0 & 55.3 & 34.3 & 10.3 & 0.0 & 0.0\\
5\heart{} 3\heart{} & 0.926 & 1.0 & 50.6 & 31.4 & 16.6 & 0.4 & 0.0\\
6\spade{} 5\spade{} & 0.699 & 0.1 & 37.8 & 37.0 & 25.1 & 0.0 & 0.0\\
5\diamo{} 5\club{} & 0.981 & 0.3 & 62.1 & 36.0 & 1.7 & 0.0 & 0.0\\
K\diamo{} Q\club{} & 0.769 & 1.5 & 36.6 & 38.7 & 23.2 & 0.0 & 0.0\\
A\club{} 9\club{} & 1.000 & 0.2 & 61.0 & 37.6 & 1.2 & 0.0 & 0.0\\
\bottomrule\end{tabular*}\par \end{minipage}\par\medskip
The first table faces UTG. The second faces BTN. Watch K\diamo{}Q\club{} as well as the straights. UTG encounters an almost range-wide lead on this board. Against BTN the same king-high hand usually checks.\par
\par\medskip\noindent\begin{minipage}{\linewidth}\captionof{table}{Exact combinations, action frequencies (\%).}\label{data:fl8}\small\setlength{\tabcolsep}{4pt}\renewcommand{\arraystretch}{1.22}\setlength{\parindent}{0pt}
\noindent\begin{tabular*}{\linewidth}{@{\extracolsep{\fill}}lrrrrrrr@{}}\toprule \textbf{Hand} & \textbf{Weight} & \textbf{Check} & \textbf{B33} & \textbf{B50} & \textbf{B75} & \textbf{B125} & \textbf{Jam}\\\midrule 
A\club{} 7\heart{} & 0.660 & 44.1 & 27.3 & 25.5 & 3.1 & 0.0 & 0.0\\
A\diamo{} 7\diamo{} & 1.000 & 37.2 & 20.4 & 26.0 & 14.3 & 2.1 & 0.0\\
8\spade{} 5\spade{} & 0.816 & 33.8 & 30.2 & 25.1 & 7.9 & 3.0 & 0.0\\
5\heart{} 3\heart{} & 1.000 & 42.4 & 21.2 & 26.3 & 8.8 & 1.4 & 0.0\\
6\spade{} 5\spade{} & 0.486 & 39.8 & 27.4 & 22.3 & 9.8 & 0.9 & 0.0\\
5\diamo{} 5\club{} & 0.930 & 30.1 & 36.7 & 30.5 & 2.7 & 0.0 & 0.0\\
K\diamo{} Q\club{} & 0.656 & 91.7 & 5.4 & 0.2 & 2.6 & 0.0 & 0.0\\
A\club{} 9\club{} & 1.000 & 66.4 & 25.2 & 7.1 & 1.2 & 0.0 & 0.0\\
\bottomrule\end{tabular*}\par \end{minipage}\par\medskip
A\diamo{}7\diamo{} can improve to a backdoor flush because the four is a diamond. It can charge overcards now. The made straight 8\spade{}5\spade{} has more freedom to wait against a button that will still bet. The contrast shows up even with the hole cards held fixed.\par
Remember to check preflop availability. The blind calls 85s far less often against UTG. A dramatic strategy for a hand that rarely arrives may matter less than a modest shift for KQ.\par
\par\smallskip\noindent\emph{For this deal.} Ask who will bet if you pass. The answer changes the value of leading both your best hands and your misses.\par
\Needspace{9\baselineskip}\section{A profitable bet can still wait}\label{sec:104}
\contextline{T\spade{} 6\heart{} 2\diamo{}   /   BTN vs BB   /   A check costs nothing today}
You have two nines. A six can call, a weaker pocket pair can call, and two overcards might give up. Those are three reasons to bet. What makes checking competitive?\par
\par\medskip\noindent\begin{minipage}{\linewidth}\captionof{table}{Action EV in bb on T\spade{} 6\heart{} 2\diamo{}.}\label{data:fe}\small\setlength{\tabcolsep}{4pt}\renewcommand{\arraystretch}{1.22}\setlength{\parindent}{0pt}
\noindent\begin{tabular*}{\linewidth}{@{\extracolsep{\fill}}lrrrrr@{}}\toprule \textbf{Hand} & \textbf{X} & \textbf{B33} & \textbf{B50} & \textbf{B75} & \textbf{B125}\\\midrule 
9\diamo{} 9\club{} & 3.76 & 3.76 & 3.76 & 3.76 & 3.55\\
9\spade{} 9\heart{} & 3.80 & 3.81 & 3.81 & 3.80 & 3.59\\
A\spade{} 6\spade{} & 4.05 & 4.07 & 4.07 & 4.08 & 4.07\\
Q\spade{} J\spade{} & 2.34 & 2.36 & 2.37 & 2.38 & 2.38\\
Q\club{} J\club{} & 1.79 & 1.79 & 1.80 & 1.80 & 1.79\\
A\club{} K\club{} & 2.15 & 2.17 & 2.17 & 2.16 & 2.12\\
J\spade{} J\heart{} & 7.01 & 7.11 & 7.11 & 7.13 & 7.12\\
T\diamo{} T\club{} & 15.19 & 15.16 & 15.18 & 15.16 & 15.00\\
2\heart{} 2\club{} & 13.46 & 14.41 & 14.48 & 14.70 & 14.78\\
8\diamo{} 8\club{} & 3.44 & 3.46 & 3.45 & 3.46 & 3.27\\
9\club{} 8\club{} & 2.91 & 2.93 & 2.93 & 2.93 & 2.95\\
\bottomrule\end{tabular*}\par \end{minipage}\par\medskip
Check behind and you still beat the sixes. You let the blind bluff a hand that would fold now. If the turn is a low blank you can call a probe or bet after a second check. A ten is difficult to dislodge, and the hands that pay you once rarely want to pay three times.\par
Look at the line for 9\diamo{}9\club{}. A small bet and a check each return about 3.76 bb from here. A large overbet starts to give something up. For bottom set, checking gives up more than a blind against the best listed bet.\par
\topic{Do the comparison in the right direction}
The value of keeping a free showdown route is already in check EV. To judge a bet you must beat that alternative. An action worth 3.5 bb can be a mistake in a 5.5 bb pot if the alternative returns 3.8 bb.\par
These are conditional values from the decision forward. Money invested before this decision is sunk. A hand can earn more than the pot because the other player can put in more chips on later streets.\par
\par\smallskip\noindent\emph{For this deal.} Write the check EV first. What does betting buy above that amount?\par
\Needspace{16\baselineskip}\section{Who actually folds?}\label{sec:105}
\contextline{T\spade{} 6\heart{} 2\diamo{}   /   BB faces a three-quarter-pot continuation bet}
\par\medskip\noindent\begin{minipage}{\linewidth}\captionof{table}{BB response by exact suit (\%).}\label{data:fl9}\small\setlength{\tabcolsep}{4pt}\renewcommand{\arraystretch}{1.22}\setlength{\parindent}{0pt}
\noindent\begin{tabular*}{\linewidth}{@{\extracolsep{\fill}}lrrrrr@{}}\toprule \textbf{Hand} & \textbf{Weight} & \textbf{Fold} & \textbf{Call} & \textbf{Raise} & \textbf{Jam}\\\midrule 
A\heart{} J\club{} & 0.799 & 0.5 & 98.2 & 1.4 & 0.0\\
K\heart{} Q\club{} & 0.654 & 0.3 & 77.7 & 21.9 & 0.0\\
7\spade{} 7\diamo{} & 0.884 & 0.0 & 99.9 & 0.1 & 0.0\\
8\diamo{} 8\club{} & 0.845 & 0.0 & 98.5 & 1.5 & 0.0\\
6\spade{} 5\spade{} & 0.484 & 0.0 & 79.0 & 20.9 & 0.0\\
Q\club{} J\club{} & 0.943 & 74.3 & 6.8 & 18.9 & 0.0\\
7\club{} 6\club{} & 0.604 & 0.0 & 99.9 & 0.1 & 0.0\\
K\heart{} 9\club{} & 0.718 & 100.0 & 0.0 & 0.0 & 0.0\\
\bottomrule\end{tabular*}\par \end{minipage}\par\medskip
Look at A\heart{}J\club{} and K\heart{}Q\club{}. Both have six nominal overcard outs against nines. Both continue almost every time. A large bet is doing very little immediate equity denial against those two examples.\par
Now look at K\heart{}9\club{}. It folds, but it has only one overcard against 99. Holding two nines also removes many K9 combinations before the hand begins. Counting every unpaired holding as a six-out hand would exaggerate the benefit of protection.\par
\topic{Getting called can be a good result}
The smaller pairs in this table are paying. Even an unpaired hand that calls with a chance to improve is contributing chips while behind. How much 99 gains depends on how often it survives the next decisions and whether the caller can profitably attack later.\par
Back on the button, compare a bluff with QJ. It can win immediately against some king-high and ace-high hands that beat it. A nine or king brings a straight draw and a queen or jack may take the lead. Checking still has value. A bluff has to improve on it.\par
\par\smallskip\noindent\emph{For this deal.} Name the overcards that fold. If you only identify hands that continue, revise the protection story.\par
\Needspace{19\baselineskip}\section{Top set and bottom set}\label{sec:106}
\contextline{T\spade{} 6\heart{} 2\diamo{}   /   The hand that wants the largest pot}
\par\medskip\noindent\begin{minipage}{\linewidth}\captionof{table}{Exact combinations, action frequencies (\%).}\label{data:fl0}\small\setlength{\tabcolsep}{4pt}\renewcommand{\arraystretch}{1.22}\setlength{\parindent}{0pt}
\noindent\begin{tabular*}{\linewidth}{@{\extracolsep{\fill}}lrrrrrrr@{}}\toprule \textbf{Hand} & \textbf{Weight} & \textbf{Check} & \textbf{B33} & \textbf{B50} & \textbf{B75} & \textbf{B125} & \textbf{Jam}\\\midrule 
9\diamo{} 9\club{} & 0.957 & 79.9 & 14.2 & 4.4 & 1.4 & 0.0 & 0.0\\
9\spade{} 9\heart{} & 0.957 & 59.0 & 23.9 & 11.9 & 5.2 & 0.0 & 0.0\\
A\spade{} 6\spade{} & 0.945 & 0.1 & 57.5 & 28.1 & 13.9 & 0.5 & 0.0\\
Q\spade{} J\spade{} & 0.961 & 0.0 & 3.3 & 5.8 & 19.9 & 71.0 & 0.0\\
Q\club{} J\club{} & 0.961 & 6.7 & 28.5 & 22.8 & 18.3 & 23.6 & 0.0\\
A\club{} K\club{} & 1.000 & 20.3 & 50.5 & 20.4 & 8.8 & 0.0 & 0.0\\
J\spade{} J\heart{} & 1.000 & 0.0 & 10.3 & 11.2 & 22.1 & 56.3 & 0.0\\
T\diamo{} T\club{} & 1.000 & 46.6 & 42.1 & 8.9 & 2.4 & 0.0 & 0.0\\
2\heart{} 2\club{} & 0.197 & 0.0 & 0.4 & 0.3 & 2.8 & 96.5 & 0.0\\
8\diamo{} 8\club{} & 0.945 & 39.1 & 18.4 & 19.3 & 23.2 & 0.0 & 0.0\\
9\club{} 8\club{} & 0.914 & 5.9 & 1.7 & 1.6 & 27.2 & 63.6 & 0.0\\
\bottomrule\end{tabular*}\par \end{minipage}\par\medskip
With T\diamo{}T\club{} only T\heart{} remains. An opponent with a ten is one of the best reasons to bet big, and top set just removed two of the three available tens. With 2\heart{}2\club{} all three remain. The pocket deuces invite a big call while the board still looks safe to a ten.\par
Bottom set also has more to lose when the board runs out badly. A later ten can make a full house for a hand like T6. On many runouts a previously willing customer becomes cautious. The opportunity to collect value can expire even when your three deuces remain good.\par
\topic{What to practise}
Start with the two sets and the nines. Guess which one would lose most by checking. Return to the previous EV table to grade the guess. The distinction between 59\% and 80\% checking for the two nines is a much smaller training priority.\par
\par\smallskip\noindent\emph{For this deal.} When the best hand removes the most natural calls, try a smaller price or a trap. Check the EV of waiting.\par
\Needspace{17\baselineskip}\section{What position does for a pair}\label{sec:107}
\contextline{K\spade{} 7\heart{} 2\diamo{}   /   Same pocket nines, different board}
\par\medskip\noindent\begin{minipage}{\linewidth}\captionof{table}{Exact combinations, action frequencies (\%).}\label{data:fl1}\small\setlength{\tabcolsep}{4pt}\renewcommand{\arraystretch}{1.22}\setlength{\parindent}{0pt}
\noindent\begin{tabular*}{\linewidth}{@{\extracolsep{\fill}}lrrrrrrr@{}}\toprule \textbf{Hand} & \textbf{Weight} & \textbf{Check} & \textbf{B33} & \textbf{B50} & \textbf{B75} & \textbf{B125} & \textbf{Jam}\\\midrule 
9\diamo{} 9\club{} & 0.957 & 3.5 & 88.8 & 7.4 & 0.3 & 0.0 & 0.0\\
9\spade{} 9\heart{} & 0.957 & 24.3 & 70.3 & 5.2 & 0.2 & 0.0 & 0.0\\
Q\spade{} J\spade{} & 0.961 & 0.3 & 95.8 & 3.6 & 0.3 & 0.1 & 0.0\\
Q\club{} J\club{} & 0.961 & 59.1 & 38.3 & 2.4 & 0.1 & 0.1 & 0.0\\
A\club{} Q\club{} & 1.000 & 2.3 & 87.9 & 9.7 & 0.0 & 0.0 & 0.0\\
J\spade{} J\heart{} & 1.000 & 24.0 & 69.2 & 6.6 & 0.1 & 0.0 & 0.0\\
K\diamo{} K\club{} & 1.000 & 2.3 & 94.2 & 3.4 & 0.1 & 0.0 & 0.0\\
2\heart{} 2\club{} & 0.197 & 0.0 & 80.4 & 16.1 & 2.1 & 1.4 & 0.0\\
8\diamo{} 8\club{} & 0.945 & 13.2 & 78.7 & 7.7 & 0.3 & 0.0 & 0.0\\
\bottomrule\end{tabular*}\par \end{minipage}\par\medskip
The nines still lose to top pair. Yet the small bet now attracts substantial action from the weaker part of the blind’s range. A seven, a deuce or an unpaired ace need not beat a king to continue against the button’s wide small bet.\par
Compare the two clubs in Q\club{}J\club{} with Q\spade{}J\spade{}. Clubs cannot make a flush on this rainbow board with two cards to come. Spades can. The paired nines have no comparable backdoor flush on either version. Their suits can still remove specific hands in the other range.\par
\topic{Two questions for a medium hand}
If you bet and get called, name a good turn on which you would bet again. If you check instead, name a turn probe you can comfortably call. A hand can be a one-street value bet now and a good bluff-catcher later. That flexibility is one reason middling pairs mix.\par
A large change in frequency between two boards tells you where the solver put the hands. Use action values to decide how rigidly to copy it.\par
\par\smallskip\noindent\emph{For this deal.} Try the cheapest useful price before concluding that a medium pair needs to check.\par
\Needspace{18\baselineskip}\section{Four versions of queen-jack}\label{sec:108}
\contextline{K\spade{} 7\heart{} 2\diamo{}   /   BB checks, BTN bets 1.8 bb into 5.5}
\par\medskip\noindent\begin{minipage}{\linewidth}\captionof{table}{BB response by exact suit (\%).}\label{data:fl2}\small\setlength{\tabcolsep}{4pt}\renewcommand{\arraystretch}{1.22}\setlength{\parindent}{0pt}
\noindent\begin{tabular*}{\linewidth}{@{\extracolsep{\fill}}lrrrrr@{}}\toprule \textbf{Hand} & \textbf{Weight} & \textbf{Fold} & \textbf{Call} & \textbf{Raise} & \textbf{Jam}\\\midrule 
Q\heart{} J\heart{} & 0.933 & 0.0 & 45.6 & 54.4 & 0.0\\
Q\spade{} J\spade{} & 0.938 & 0.0 & 68.0 & 31.9 & 0.0\\
Q\diamo{} J\diamo{} & 0.939 & 0.0 & 44.1 & 55.8 & 0.0\\
Q\club{} J\club{} & 0.945 & 40.2 & 43.0 & 16.8 & 0.0\\
Q\heart{} J\club{} & 0.683 & 63.1 & 36.6 & 0.2 & 0.0\\
J\heart{} T\heart{} & 0.404 & 0.0 & 5.1 & 94.9 & 0.0\\
T\club{} 9\club{} & 0.233 & 45.7 & 17.4 & 37.0 & 0.0\\
K\diamo{} Q\club{} & 0.652 & 0.0 & 48.3 & 51.7 & 0.0\\
K\heart{} J\club{} & 0.607 & 0.0 & 74.3 & 25.7 & 0.0\\
7\club{} 6\club{} & 0.602 & 0.0 & 98.8 & 1.2 & 0.0\\
\bottomrule\end{tabular*}\par \end{minipage}\par\medskip
Q\heart{}J\heart{}, Q\spade{}J\spade{} and Q\diamo{}J\diamo{} can all make a runner-runner flush. Q\club{}J\club{} cannot. Every version can still make a straight through an ace and ten or a ten and nine. The backdoor flush gives the first three a second way to improve on the turn.\par
With Q\heart{}J\heart{}, ten remaining hearts bring a real flush draw. Some of those cards also affect the rank structure. Count the union once. With Q\club{}J\club{}, a club turn leaves at most two clubs on the final board. The hand has lost a whole family of future bluffs.\par
The solver prices a Q\heart{}J\heart{} call around 0.39 bb and the smaller raise around 0.40 bb. For Q\club{}J\club{} the call is worth around 0.02 bb. The clearest lesson concerns the value of continuing with the backdoor. The choice between calling and raising it is close.\par
\par\smallskip\noindent\emph{For this deal.} On a rainbow flop identify the missing suit. Suited cards in that suit have no backdoor flush.\par
\Needspace{16\baselineskip}\section{Raising a pair that needs protection}\label{sec:109}
\contextline{7\spade{} 5\heart{} 3\diamo{}   /   BB faces B33 from BTN}
\par\medskip\noindent\begin{minipage}{\linewidth}\captionof{table}{BB response by exact suit (\%).}\label{data:fl3}\small\setlength{\tabcolsep}{4pt}\renewcommand{\arraystretch}{1.22}\setlength{\parindent}{0pt}
\noindent\begin{tabular*}{\linewidth}{@{\extracolsep{\fill}}lrrrrr@{}}\toprule \textbf{Hand} & \textbf{Weight} & \textbf{Fold} & \textbf{Call} & \textbf{Raise} & \textbf{Jam}\\\midrule 
Q\heart{} 7\heart{} & 0.527 & 0.0 & 21.5 & 78.5 & 0.0\\
Q\diamo{} 7\diamo{} & 0.473 & 0.0 & 3.9 & 96.2 & 0.0\\
Q\club{} 7\club{} & 0.626 & 0.0 & 99.1 & 0.9 & 0.0\\
A\club{} 7\heart{} & 0.345 & 0.0 & 76.1 & 23.9 & 0.0\\
K\club{} 7\club{} & 0.512 & 0.0 & 98.7 & 1.3 & 0.0\\
8\spade{} 8\heart{} & 0.371 & 0.0 & 48.0 & 52.0 & 0.0\\
6\spade{} 4\spade{} & 0.407 & 0.0 & 1.5 & 98.5 & 0.0\\
6\club{} 5\club{} & 0.289 & 0.0 & 98.7 & 1.3 & 0.0\\
\bottomrule\end{tabular*}\par \end{minipage}\par\medskip
A queen beside a seven beats many hands that can call or improve. A raise can collect from draws and deny overcards a cheap shot. It can also isolate the seven against better hands. Which turns would you be willing to barrel after a call?\par
Q\diamo{}7\diamo{} has a route through two more diamonds. Q\club{}7\club{} does not. They look wildly different in the strategy table. The smaller raise and call are worth about 3.56 and 3.55 bb with diamonds. With clubs the pair earns about 2.90 by raising and 2.92 by calling.\par
Backdoors can supply good hands for a raising range without making the alternative expensive. Both combinations gain enormously by continuing versus folding. The first goal is to avoid losing that continuation value. The fine mix can wait.\par
Notice 6\spade{}4\spade{}. The made straight can stand behind aggressive pairs and bluffs. With 6\club{}5\club{}, a pair and a gutshot to a four usually call. Having outs is a reason to continue. It does not settle how.\par
\par\smallskip\noindent\emph{For this deal.} Build a raising range from hands that welcome action and hands that benefit from folds. Do not assume every draw belongs in it.\par
\Needspace{15\baselineskip}\section{A draw has a check value}\label{sec:110}
\contextline{K\spade{} Q\heart{} 4\heart{}   /   BTN after BB checks}
\par\medskip\noindent\begin{minipage}{\linewidth}\captionof{table}{Exact combinations, action frequencies (\%).}\label{data:fl6}\small\setlength{\tabcolsep}{4pt}\renewcommand{\arraystretch}{1.22}\setlength{\parindent}{0pt}
\noindent\begin{tabular*}{\linewidth}{@{\extracolsep{\fill}}lrrrrrrr@{}}\toprule \textbf{Hand} & \textbf{Weight} & \textbf{Check} & \textbf{B33} & \textbf{B50} & \textbf{B75} & \textbf{B125} & \textbf{Jam}\\\midrule 
A\spade{} J\spade{} & 1.000 & 7.8 & 38.5 & 23.1 & 27.5 & 3.1 & 0.0\\
A\diamo{} J\diamo{} & 1.000 & 84.0 & 14.9 & 0.3 & 0.4 & 0.3 & 0.0\\
A\heart{} J\heart{} & 1.000 & 4.4 & 11.8 & 11.2 & 23.9 & 48.6 & 0.0\\
A\club{} J\club{} & 1.000 & 84.0 & 14.9 & 0.3 & 0.4 & 0.3 & 0.0\\
T\heart{} 9\heart{} & 0.914 & 0.0 & 3.0 & 0.9 & 13.8 & 82.3 & 0.0\\
T\spade{} 9\spade{} & 0.914 & 26.8 & 36.3 & 18.3 & 3.7 & 14.8 & 0.0\\
T\diamo{} 9\diamo{} & 0.914 & 67.4 & 5.8 & 1.6 & 11.0 & 14.2 & 0.0\\
\bottomrule\end{tabular*}\par \end{minipage}\par\medskip
Every AJ has a gutshot to broadway. The spades also have a backdoor flush. The hearts have the nut flush draw. Diamonds and clubs can make no flush. An ace may already beat weaker draws, so a free turn is a real alternative.\par
Compare A\spade{}J\spade{} with A\diamo{}J\diamo{}. The backdoor is completed only about 4\% of the time before conditioning on the opponent. The more frequent event is picking up a flush draw on the turn, about ten cards out of 47. That creates a second-barrel candidate on many cards that leave the diamond hand little changed.\par
The visible strategy difference is large. Yet for the spades, check and the smaller bets all return roughly 2.97 to 2.98 bb. In diamonds the comparable choices are near 2.43 bb. A draw can raise the value of both actions.\par
Ask which better hands fold now, whether a raise forces a painful fold, and which turns let you barrel. A nut draw that can call a raise and an inferior draw that must fold to one can have very different incentives.\par
\par\smallskip\noindent\emph{For this deal.} Evaluate the option of seeing the next card for free. More outs can make both a check and a bet stronger.\par
\Needspace{20\baselineskip}\section{What a flop bet leaves behind}\label{sec:111}
\contextline{K\spade{} 9\heart{} 2\diamo{}   /   BTN chooses the first price}
\par\medskip\noindent\begin{minipage}{\linewidth}\captionof{table}{Exact suits, requested hand weight and action mix (\%).}\label{data:fo1}\small\setlength{\tabcolsep}{4pt}\renewcommand{\arraystretch}{1.22}\setlength{\parindent}{0pt}
\noindent\begin{tabular*}{\linewidth}{@{\extracolsep{\fill}}lrrrrrrr@{}}\toprule \textbf{Hand} & \textbf{Weight} & \textbf{X} & \textbf{B33} & \textbf{B50} & \textbf{B75} & \textbf{B125} & \textbf{Jam}\\\midrule 
K\heart{} J\club{} & 0.973 & 25.1 & 67.5 & 6.7 & 0.6 & 0.1 & 0.0\\
K\heart{} T\heart{} & 1.000 & 50.9 & 47.7 & 1.0 & 0.4 & 0.0 & 0.0\\
K\club{} 8\club{} & 0.918 & 27.4 & 51.9 & 13.2 & 7.5 & 0.0 & 0.0\\
K\club{} Q\club{} & 1.000 & 18.2 & 71.8 & 6.6 & 2.9 & 0.5 & 0.0\\
A\club{} K\heart{} & 1.000 & 25.7 & 61.2 & 8.7 & 4.3 & 0.1 & 0.0\\
K\heart{} 7\heart{} & 0.957 & 1.9 & 87.5 & 9.6 & 0.9 & 0.0 & 0.0\\
A\spade{} A\diamo{} & 1.000 & 16.9 & 58.8 & 13.7 & 9.9 & 0.6 & 0.0\\
Q\heart{} J\club{} & 0.984 & 19.2 & 68.6 & 5.4 & 6.7 & 0.1 & 0.0\\
T\club{} 8\heart{} & 0.848 & 6.9 & 92.1 & 0.8 & 0.1 & 0.0 & 0.0\\
9\diamo{} 9\club{} & 0.957 & 4.1 & 89.8 & 4.2 & 1.8 & 0.0 & 0.0\\
9\spade{} 8\spade{} & 0.914 & 1.1 & 98.2 & 0.7 & 0.0 & 0.0 & 0.0\\
A\club{} 9\club{} & 0.981 & 0.5 & 96.7 & 2.5 & 0.2 & 0.0 & 0.0\\
\bottomrule\end{tabular*}\par \end{minipage}\par\medskip
We will follow this board to the end. K\heart{}J\club{} is usually willing to bet. K\heart{}T\heart{} checks a substantial fraction. A\club{}9\club{} frequently bets small, even though it loses to a king. These hands can share a price without sharing a plan.\par
A call against B33 can come from a lower pair or an unpaired hand that has enough turns to continue. The blind has no reason to fold every queen-jack just because a king is possible. The cheap invitation creates a pot in which the button can still find another value bet on many turns.\par
Now imagine B75. The cost of continuing narrows the field, and the button itself rarely chooses that first bet on this board. Studying the branch is valuable for comparing ranges. Its low reach means it deserves less training time than the main line.\par
Before reading on, consider the turn. Which card suits the button better after the bigger flop bet, an ace or a nine? Which seat will want to lead?\par
\par\smallskip\noindent\emph{For this deal.} Write separate lists for the hands you bet and those the opponent calls. Both lists change when the price changes.\par
\Needspace{20\baselineskip}\section{A call is a filter}\label{sec:112}
\contextline{Three flops   /   Before the turn is dealt}
\par\medskip\noindent\begin{minipage}{\linewidth}\captionof{table}{Before the turn card and after it (\%).}\label{data:filter}\small\setlength{\tabcolsep}{4pt}\renewcommand{\arraystretch}{1.22}\setlength{\parindent}{0pt}
\noindent\begin{tabular*}{\linewidth}{@{\extracolsep{\fill}}lrrrrrr@{}}\toprule \textbf{Flop} & \textbf{Size} & \textbf{Rank} & \textbf{BTN holds} & \textbf{BB holds} & \textbf{BB lead} & \textbf{BTN bet}\\\midrule 
K\spade{} 9\heart{} 2\diamo{} & 33 & A & 32.1 & 26.6 & 0.2 & 54.2\\
K\spade{} 9\heart{} 2\diamo{} & 75 & A & 34.8 & 15.4 & 0.1 & 76.4\\
K\spade{} 9\heart{} 2\diamo{} & 33 & 9 & 14.9 & 25.3 & 24.8 & 37.6\\
K\spade{} 9\heart{} 2\diamo{} & 75 & 9 & 11.4 & 33.5 & 52.0 & 26.4\\
K\spade{} 9\heart{} 2\diamo{} & 33 & 2 & 2.1 & 2.7 & 0.4 & 52.1\\
K\spade{} 9\heart{} 2\diamo{} & 75 & 2 & 3.6 & 3.8 & 0.7 & 48.8\\
A\spade{} J\heart{} 2\diamo{} & 33 & A & 31.8 & 32.2 & 0.4 & 55.8\\
A\spade{} J\heart{} 2\diamo{} & 75 & A & 37.8 & 44.1 & 1.5 & 32.0\\
8\spade{} 6\heart{} 4\diamo{} & 33 & A & 29.5 & 35.7 & 0.6 & 41.4\\
8\spade{} 6\heart{} 4\diamo{} & 75 & A & 18.7 & 27.4 & 3.1 & 38.5\\
8\spade{} 6\heart{} 4\diamo{} & 33 & T & 19.4 & 13.7 & 0.1 & 66.8\\
8\spade{} 6\heart{} 4\diamo{} & 75 & T & 25.6 & 14.1 & 0.2 & 70.6\\
\bottomrule\end{tabular*}\par \end{minipage}\par\medskip
The two holds columns estimate the percentage of the flop betting and calling ranges containing the named rank. They use class weights before the turn card is removed. Lead and bet then average the solver decisions on all turns of that rank. A held rank can mean a pocket pair or one card.\par
On K92, after the larger bet, about one third of BB calls contain a nine. Only about one ninth of BTN bets do. A turn nine can therefore move a thick band of the blind’s medium hands above the bettor’s overpairs. A deuce pairs the board too, but very few hands contain one.\par
On AJ2 the ace changes sides with the price. After B33 almost equal portions hold an ace. After B75 the caller retains more. The larger flop bet also changes who has strong kickers and which unpaired bluffs remain. Rank concentration is one clue, never the complete value calculation.\par
\par\smallskip\noindent\emph{For this deal.} Identify the rank the caller retained disproportionately. Fear a card that improves that band of hands.\par
\Needspace{20\baselineskip}\section{The second bet on a quiet five}\label{sec:113}
\contextline{K\spade{} 9\heart{} 2\diamo{} 5\club{}   /   BTN bet 1.8 bb, BB called and checked}
\par\medskip\noindent\begin{minipage}{\linewidth}\captionof{table}{Exact suits, requested hand weight and action mix (\%).}\label{data:fo0}\small\setlength{\tabcolsep}{4pt}\renewcommand{\arraystretch}{1.22}\setlength{\parindent}{0pt}
\noindent\begin{tabular*}{\linewidth}{@{\extracolsep{\fill}}lrrrrrr@{}}\toprule \textbf{Hand} & \textbf{Weight} & \textbf{X} & \textbf{B33} & \textbf{B75} & \textbf{B125} & \textbf{Jam}\\\midrule 
K\heart{} J\club{} & 0.656 & 56.4 & 0.8 & 37.7 & 5.1 & 0.0\\
K\heart{} T\heart{} & 0.477 & 42.0 & 1.9 & 51.5 & 4.5 & 0.0\\
K\club{} 8\club{} & 0.477 & 52.2 & 1.9 & 45.6 & 0.3 & 0.0\\
K\club{} Q\club{} & 0.718 & 0.9 & 2.5 & 62.6 & 34.0 & 0.0\\
A\club{} K\heart{} & 0.612 & 68.2 & 0.9 & 2.0 & 28.9 & 0.0\\
K\heart{} 7\heart{} & 0.837 & 86.0 & 0.7 & 13.3 & 0.1 & 0.0\\
A\spade{} A\diamo{} & 0.588 & 0.0 & 0.1 & 18.5 & 81.5 & 0.0\\
Q\heart{} J\club{} & 0.675 & 28.2 & 1.8 & 63.6 & 6.4 & 0.0\\
T\club{} 8\heart{} & 0.781 & 39.2 & 1.7 & 48.7 & 10.5 & 0.0\\
9\diamo{} 9\club{} & 0.859 & 0.0 & 5.3 & 9.9 & 84.9 & 0.0\\
9\spade{} 8\spade{} & 0.898 & 99.2 & 0.8 & 0.1 & 0.0 & 0.0\\
A\club{} 9\club{} & 0.948 & 6.3 & 15.2 & 78.4 & 0.1 & 0.0\\
\bottomrule\end{tabular*}\par \end{minipage}\par\medskip
A five introduces wheel and low straight possibilities without bringing a flush draw. The absence of a possible flush by the river makes it easier to isolate the rank effects. AA and the set take a large price. Many kings mix, and even the top kicker can check.\par
Look at A\club{}9\club{} and 9\spade{}8\spade{}. The ace-nine can collect from weaker nines now. It removes some AK from a hypothetical unrestricted range, but BB has no AK here. Invoking that blocker would explain precisely nothing. Instead examine the weaker hands that pay and the overcards denied a free river.\par
The small size draws little aggregate use. The river comparison includes that less frequent turn history. Low-reach branches are a useful sensitivity check, with weaker claims to practical importance.\par
\par\smallskip\noindent\emph{For this deal.} Before citing a blocker, verify its target survived preflop and the flop.\par
\Needspace{17\baselineskip}\section{Defending against the second bet}\label{sec:114}
\contextline{K\spade{} 9\heart{} 2\diamo{} 5\club{}   /   BB faces 6.8 bb into 9.1 bb}
\par\medskip\noindent\begin{minipage}{\linewidth}\captionof{table}{BB response (\%).}\label{data:fo9}\small\setlength{\tabcolsep}{4pt}\renewcommand{\arraystretch}{1.22}\setlength{\parindent}{0pt}
\noindent\begin{tabular*}{\linewidth}{@{\extracolsep{\fill}}lrrrrr@{}}\toprule \textbf{Hand} & \textbf{Weight} & \textbf{Fold} & \textbf{Call} & \textbf{Raise} & \textbf{Jam}\\\midrule 
A\club{} 9\club{} & 0.856 & 0.0 & 99.9 & 0.1 & 0.0\\
Q\club{} 9\club{} & 0.993 & 0.0 & 100.0 & 0.0 & 0.0\\
J\club{} 9\club{} & 0.837 & 0.1 & 99.9 & 0.0 & 0.0\\
T\club{} 9\club{} & 0.232 & 0.3 & 99.7 & 0.0 & 0.0\\
K\heart{} T\heart{} & 0.393 & 0.0 & 100.0 & 0.0 & 0.0\\
K\club{} 8\club{} & 0.725 & 0.0 & 97.6 & 2.4 & 0.0\\
Q\heart{} J\club{} & 0.374 & 27.4 & 56.6 & 15.9 & 0.0\\
9\diamo{} 9\club{} & 0.459 & 0.0 & 52.8 & 47.2 & 0.0\\
9\spade{} 8\spade{} & 0.501 & 0.2 & 99.0 & 0.8 & 0.0\\
\bottomrule\end{tabular*}\par \end{minipage}\par\medskip
The blind folds a large part of the range that called the flop. The nines shown here survive. Against the same button after a 3 bb bet, the whole range folds only about 22\%, and raises more often. At 6.8 bb the fold rate is 44.6\%. The large bet removes many of the hands that could have paid a thin river value bet.\par
\topic{Count the ways a marginal call can win}
With A9 the nine can already beat unpaired bluffs. An ace can make two pair but may also give the bettor a better two pair with AK. A nine can give you trips while improving K9 to a boat. Drawing to five nominal outs is a poor description of this hand.\par
With QJ the ten is the obvious direct improvement. You can also win against a lower missed bluff if the river checks through. BB acts first. If it wants to turn queen-high into a bluff, it must lead or face a bet and raise.\par
Check the remaining stack. Paying this turn does not require a promise to pay a third barrel.\par
\par\smallskip\noindent\emph{For this deal.} A turn call buys a river decision. List one card you will defend and one price that would make you reconsider.\par
\Needspace{9\baselineskip}\section{Runout map. What nine outs buy}\label{sec:115}
\contextline{BB defending a flush draw   /   After calling B33 on a two-tone flop}
Nine nominal outs with one card to come imply roughly 9 in 46, or 19.6\%. Calling three quarters pot needs 30\% if the hand ends there before rake. Facing 125\% it needs about 35.7\%. Future winnings, an existing pair or the ability to win unimproved must bridge the gap.\par
\par\medskip\noindent\begin{minipage}{\linewidth}\captionof{table}{Turn flush draws vs the most-used size after B33 and call (\%).}\label{data:drawprice}\small\setlength{\tabcolsep}{4pt}\renewcommand{\arraystretch}{1.22}\setlength{\parindent}{0pt}
\footnotesize\setlength{\tabcolsep}{2pt}\noindent\begin{tabular*}{\linewidth}{@{\extracolsep{\fill}}lrrrrr@{}}\toprule \textbf{Flop} & \textbf{Price} & \textbf{Extra} & \textbf{Cards} & \textbf{Fold} & \textbf{Call}\\\midrule 
A\spade{} 7\spade{} 2\heart{} & 125 & Nut only & 18 & 0.1 & 99.6\\
A\spade{} 7\spade{} 2\heart{} & 125 & Other bare & 20 & 79.1 & 20.2\\
A\spade{} 7\spade{} 2\heart{} & 125 & Pair + & 20 & 0.0 & 93.7\\
A\spade{} 7\spade{} 2\heart{} & 125 & Straight draw + & 20 & 4.8 & 58.8\\
K\spade{} Q\heart{} 4\heart{} & 75 & Nut only & 3 & 0.0 & 87.8\\
K\spade{} Q\heart{} 4\heart{} & 75 & Other bare & 4 & 95.7 & 0.0\\
K\spade{} Q\heart{} 4\heart{} & 75 & Pair + & 4 & 0.0 & 94.3\\
K\spade{} Q\heart{} 4\heart{} & 75 & Straight draw + & 4 & 0.0 & 39.1\\
K\spade{} Q\heart{} 4\heart{} & 125 & Nut only & 11 & 0.0 & 94.4\\
K\spade{} Q\heart{} 4\heart{} & 125 & Other bare & 11 & 98.5 & 0.0\\
K\spade{} Q\heart{} 4\heart{} & 125 & Pair + & 11 & 0.0 & 93.8\\
K\spade{} Q\heart{} 4\heart{} & 125 & Straight draw + & 11 & 0.0 & 56.3\\
J\spade{} 9\spade{} 7\heart{} & 75 & Nut only & 4 & 0.0 & 95.8\\
J\spade{} 9\spade{} 7\heart{} & 75 & Other bare & 6 & 87.8 & 11.7\\
J\spade{} 9\spade{} 7\heart{} & 75 & Pair + & 6 & 0.0 & 90.4\\
J\spade{} 9\spade{} 7\heart{} & 75 & Straight draw + & 6 & 8.6 & 38.5\\
J\spade{} 9\spade{} 7\heart{} & 125 & Nut only & 10 & 0.0 & 99.2\\
J\spade{} 9\spade{} 7\heart{} & 125 & Other bare & 10 & 89.5 & 6.9\\
J\spade{} 9\spade{} 7\heart{} & 125 & Pair + & 12 & 0.6 & 95.0\\
J\spade{} 9\spade{} 7\heart{} & 125 & Straight draw + & 12 & 41.0 & 27.6\\
\bottomrule\end{tabular*}\par \end{minipage}\par\medskip
The rows separate pairs first, then straight draws, then the highest outstanding flush card. Remaining bare draws can have overcards. The Cards column counts distinct turn representatives with that class. Here turns are unpaired and miss the original suit. They can add other draws. Sizes are the most used at each node. The last two columns omit raises.\par
\par\smallskip\noindent\emph{For this deal.} A flop call buys one card. Reprice the next one. Discount dirty outs and ask who can pay you when the draw becomes obvious.\par
\Needspace{18\baselineskip}\section{Inside a probe}\label{sec:116}
\contextline{K\spade{} 9\heart{} 2\diamo{} 5\club{}   /   Flop checked through, BB acts first}
\par\medskip\noindent\begin{minipage}{\linewidth}\captionof{table}{Exact suits, requested hand weight and action mix (\%).}\label{data:fo7}\small\setlength{\tabcolsep}{4pt}\renewcommand{\arraystretch}{1.22}\setlength{\parindent}{0pt}
\noindent\begin{tabular*}{\linewidth}{@{\extracolsep{\fill}}lrrrrrr@{}}\toprule \textbf{Hand} & \textbf{Weight} & \textbf{X} & \textbf{B33} & \textbf{B75} & \textbf{B125} & \textbf{Jam}\\\midrule 
Q\club{} 9\club{} & 0.998 & 67.0 & 32.9 & 0.1 & 0.0 & 0.0\\
J\club{} 9\club{} & 0.841 & 77.7 & 22.2 & 0.1 & 0.0 & 0.0\\
T\club{} 9\club{} & 0.233 & 70.5 & 29.5 & 0.0 & 0.0 & 0.0\\
K\heart{} T\heart{} & 0.510 & 57.6 & 7.4 & 13.4 & 21.5 & 0.0\\
K\club{} 8\club{} & 0.997 & 27.7 & 43.7 & 27.6 & 1.0 & 0.0\\
Q\heart{} J\club{} & 0.681 & 23.4 & 25.4 & 14.7 & 36.4 & 0.0\\
T\club{} 8\heart{} & 0.023 & 99.7 & 0.3 & 0.0 & 0.0 & 0.0\\
9\diamo{} 9\club{} & 0.653 & 12.7 & 2.4 & 27.6 & 57.3 & 0.0\\
9\spade{} 8\spade{} & 0.506 & 94.9 & 5.0 & 0.0 & 0.0 & 0.0\\
A\club{} 9\club{} & 0.996 & 62.4 & 28.7 & 8.8 & 0.2 & 0.0\\
\bottomrule\end{tabular*}\par \end{minipage}\par\medskip
The strongest hands have a reason to collect now. A set does not want to watch a medium pair check behind twice. Q\heart{}J\club{} can move better high cards out and still has a ten for a straight. A nine has a different concern. Many of the hands it beats are exactly the hands it might want to leave available for a delayed bluff.\par
Compare Q\club{}9\club{} with 9\spade{}8\spade{}. The stronger kicker has a wider set of worse nines to target. With 98, an eight can improve the hand, but it can also make a straight for 76. The low kicker is not a licence to assume a clean five-out draw.\par
The T\club{}8\heart{} row is thinly represented. Before constructing a general bluffing rule from it, inspect how often it called preflop and how frequently the flop was checked. A solver can return a precise-looking policy for a hand with almost no influence on the overall result.\par
\par\smallskip\noindent\emph{For this deal.} Probe when you can name the hand that would check behind and still pay you, or the better hand you can move out.\par
\Needspace{18\baselineskip}\section{Delayed value and delayed bluffs}\label{sec:117}
\contextline{K\spade{} 9\heart{} 2\diamo{} 5\club{}   /   BTN sees a second BB check}
\par\medskip\noindent\begin{minipage}{\linewidth}\captionof{table}{Exact suits, requested hand weight and action mix (\%).}\label{data:fo8}\small\setlength{\tabcolsep}{4pt}\renewcommand{\arraystretch}{1.22}\setlength{\parindent}{0pt}
\noindent\begin{tabular*}{\linewidth}{@{\extracolsep{\fill}}lrrrrrr@{}}\toprule \textbf{Hand} & \textbf{Weight} & \textbf{X} & \textbf{B33} & \textbf{B75} & \textbf{B125} & \textbf{Jam}\\\midrule 
Q\club{} 9\club{} & 0.393 & 24.0 & 2.7 & 73.3 & 0.0 & 0.0\\
J\club{} 9\club{} & 0.332 & 40.3 & 4.2 & 55.5 & 0.0 & 0.0\\
T\club{} 9\club{} & 0.495 & 92.4 & 7.5 & 0.1 & 0.0 & 0.0\\
K\heart{} T\heart{} & 0.509 & 1.2 & 3.3 & 66.6 & 28.9 & 0.0\\
K\club{} 8\club{} & 0.251 & 85.0 & 6.9 & 8.1 & 0.0 & 0.0\\
Q\heart{} J\club{} & 0.189 & 0.4 & 4.0 & 89.1 & 6.4 & 0.0\\
T\club{} 8\heart{} & 0.059 & 23.2 & 18.4 & 57.3 & 1.1 & 0.0\\
9\diamo{} 9\club{} & 0.039 & 0.0 & 15.9 & 19.5 & 64.6 & 0.0\\
9\spade{} 8\spade{} & 0.010 & 98.9 & 1.0 & 0.1 & 0.0 & 0.0\\
A\club{} 9\club{} & 0.005 & 87.4 & 0.9 & 11.2 & 0.5 & 0.0\\
\bottomrule\end{tabular*}\par \end{minipage}\par\medskip
A second check can leave the button room to value bet a king that took a free card earlier. Look at the contrast between K\heart{}T\heart{} and K\club{}8\club{}. The weaker king can remain in the pot as a bluff-catcher. A check also limits exposure to a check-raise.\par
The earlier check changes the identity of the bluffs. Q\heart{}J\club{} kept a gutshot and can now pressure hands like ace-high. A nine often has enough showdown value to let that bluffing opportunity pass.\par
Compare the preceding probe example carefully. The two Q\heart{}J\club{} rows belong to different seats. Each received different information and arrived through a different preflop choice. Their weights are not interchangeable.\par
The delayed-bet strategy for other cards is in Chapter IV. Pick an ace, a nine and a deuce and predict where the button is most willing to reopen the betting.\par
\par\smallskip\noindent\emph{For this deal.} Ask which worse pair will call now that was unlikely to pay two bets. A skipped street can turn a check into value.\par
\Needspace{9\baselineskip}\section{Runout map. A third card of the same suit}\label{sec:118}
\contextline{BTN vs BB   /   Flop B33 and call}
The most visible change on a flush-completing turn can be the amount invested. On J\spade{} 9\spade{} 7\heart{}, the button still bets close to half the time when a spade falls. The share of the entire range betting small rises from 9.5\% on the other turns to 31.4\% on spades. Read across the row before inferring that a dangerous card stops the betting.\par
\par\medskip\noindent\begin{minipage}{\linewidth}\captionof{table}{Turn after a flop check, B33 and call (\%).}\label{data:flush}\small\setlength{\tabcolsep}{4pt}\renewcommand{\arraystretch}{1.22}\setlength{\parindent}{0pt}
\noindent
\par \end{minipage}\par\medskip
\par\medskip\noindent\begin{minipage}{\linewidth}\setlength{\parskip}{0pt}
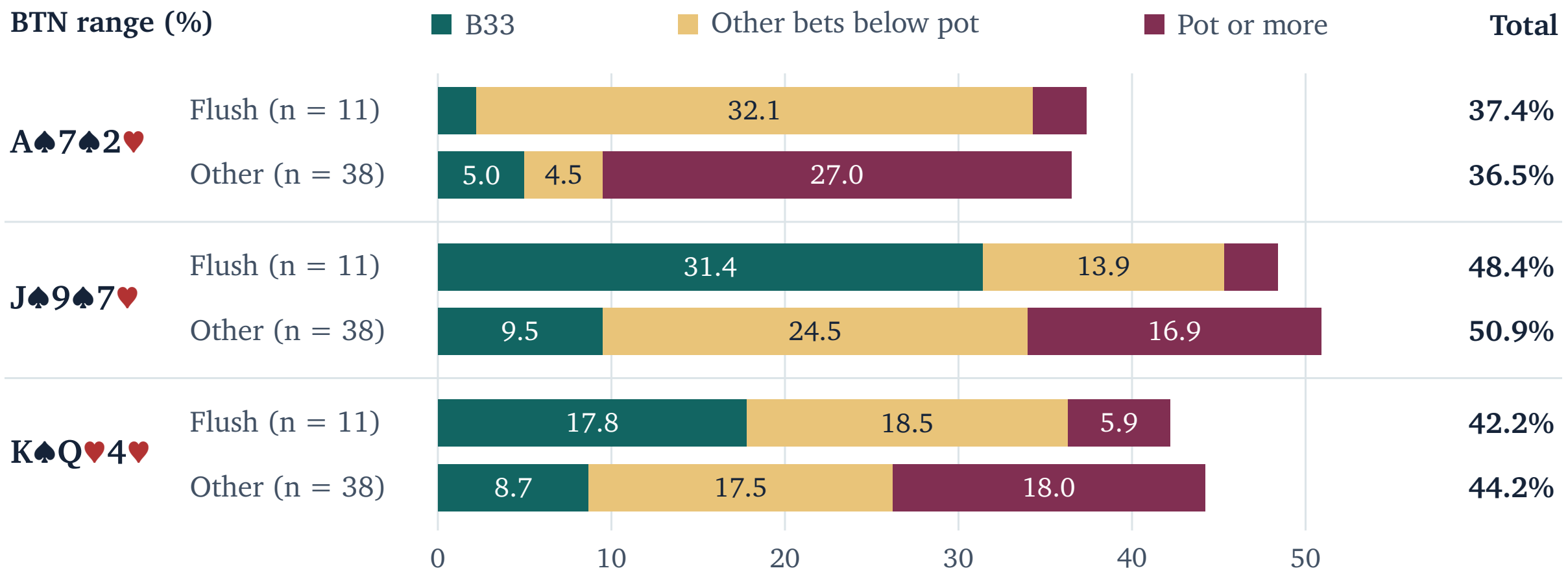
\captionof{figure}{When the flush arrives, the button often changes its price while betting at a similar rate.}\label{plot:flush}\par\noindent\centering%
\end{minipage}\par\medskip
With A\spade{}J\diamo{} on a low spade, top pair has a redraw to the ace-high flush. A\heart{}J\diamo{} lacks that protection. With two spades the blind may already have a flush and has less reason to fear an overpair betting for value. Charging a lone high spade can still pay, yet taking a large price with an ordinary jack risks isolating it against much stronger hands.\par
The first two rows are rainbow baselines. On two-tone flops the split includes pairing cards and overcards. Each group therefore changes ranks as well as suits. The results describe the actual mix of turns in each group.\par
\par\smallskip\noindent\emph{For this deal.} When the flush arrives, identify made flushes, one-card redraws and vulnerable pairs separately. Reconsider the price before changing the frequency.\par
\Needspace{9\baselineskip}\section{One card below the line}\label{sec:119}
\contextline{BTN vs BB   /   K\spade{} 9\heart{} 2\diamo{}   5\club{}   3\spade{}   /   Two bets called}
You have K\heart{}J\club{}. The big blind checks. There is 22.7 bb in the middle. You bet a third of the pot on the flop and three quarters on the turn. Would you bet again? Write down two hands you expect to pay. Then change your jack to the ten of hearts.\par
\par\medskip\noindent\begin{minipage}{\linewidth}\captionof{table}{River actions (\%) and best bet minus check (bb).}\label{data:ln1}\small\setlength{\tabcolsep}{4pt}\renewcommand{\arraystretch}{1.22}\setlength{\parindent}{0pt}
\noindent\begin{tabular*}{\linewidth}{@{\extracolsep{\fill}}lrrrrrrr@{}}\toprule \textbf{Seat} & \textbf{Hand} & \textbf{Weight} & \textbf{X} & \textbf{B33} & \textbf{B75} & \textbf{X EV} & \textbf{Bet edge}\\\midrule 
BTN & K\club{} Q\club{} & 0.4499 & 0.0 & 0.1 & 94.4 & 19.13 & 1.85\\
SB & K\club{} Q\club{} & 0.1750 & 0.2 & 0.5 & 99.2 & 20.87 & 0.16\\
BTN & K\heart{} J\club{} & 0.2476 & 0.0 & 56.0 & 44.0 & 18.41 & 0.58\\
SB & K\heart{} J\club{} & 0.1784 & 0.0 & 99.8 & 0.2 & 18.75 & 0.59\\
BTN & K\heart{} T\heart{} & 0.2457 & 97.1 & 2.9 & 0.1 & 17.22 & -0.10\\
SB & K\heart{} T\heart{} & 0.1345 & 0.0 & 99.9 & 0.0 & 16.79 & 0.76\\
BTN & K\club{} 8\club{} & 0.2172 & 99.8 & 0.1 & 0.0 & 16.09 & -0.38\\
SB & K\club{} 8\club{} & 0.0586 & 18.3 & 81.7 & 0.0 & 15.77 & 0.08\\
BTN & K\heart{} 7\heart{} & 0.1114 & 98.8 & 0.1 & 0.0 & 15.95 & -0.21\\
SB & K\heart{} 7\heart{} & 0.0028 & 97.7 & 1.7 & 0.0 & 15.16 & -0.37\\
\bottomrule\end{tabular*}\par \end{minipage}\par\medskip
Read the BTN rows first. The jack bets almost every time. The ten usually checks. The eight gives up the opportunity to bet almost completely. Each is top pair. None faces a possible flush. The river does complete A4 and 64, so calling it a complete blank would hide two important hands.\par
\topic{What changed at the boundary?}
KJ can collect from KT. KT has lost that customer and now pays KJ. A few kickers can move a substantial slice of the other range from one side of the ledger to the other. A raise can also take away a showdown you would have won.\par
The SB rows are a preview. These are separate games with the same percentage sizes. In the blinds, checking gives the other player a decision. Look at what happens to KT.\par
\textbf{Bet edge} is the best available betting action’s EV minus check EV, using every available size. A negative value favours checking. Weight measures how strongly this combination reaches the node within its own strategy.\par
\par\smallskip\noindent\emph{For this deal.} Before betting a pair, name the best worse hand you expect to call. Take one pip off your kicker and ask again.\par
\Needspace{12\baselineskip}\section{The effect of a skipped street}\label{sec:120}
\contextline{K\spade{} 9\heart{} 2\diamo{} 5\club{}   /   BTN vs BB, four histories}
\par\medskip\noindent\begin{minipage}{\linewidth}\captionof{table}{Same four board cards, all 48 rivers (\%).}\label{data:tree}\small\setlength{\tabcolsep}{4pt}\renewcommand{\arraystretch}{1.22}\setlength{\parindent}{0pt}
\noindent\begin{tabular*}{\linewidth}{@{\extracolsep{\fill}}lrrrrrr@{}}\toprule \textbf{Line} & \textbf{Pot} & \textbf{BB bet} & \textbf{BB B33} & \textbf{BTN bet} & \textbf{BTN B33} & \textbf{BTN 100+}\\\midrule 
xx/xx & 5.50 & 44.5 & 27.5 & 48.5 & 11.6 & 7.1\\
xb1.8c/xx & 9.10 & 47.1 & 28.1 & 40.2 & 6.6 & 2.8\\
xb1.8c/xb6.8c & 22.70 & 3.5 & 3.1 & 44.9 & 4.6 & 19.5\\
xb4.1c/xb10.3c & 34.30 & 3.1 & 1.7 & 47.4 & 4.4 & 28.5\\
\bottomrule\end{tabular*}\par \end{minipage}\par\medskip
A striking difference appears in the first decision. After a small flop bet and a turn check-through the blind bets 47\% of rivers. After calling a large turn barrel, it bets fewer than 4\%. For the button, the change in total betting after a check is much smaller. Its pot-sized or larger bets increase sharply.\par
Consider the blind holding J9. When the button checks back the five, hands such as ace-high, a pocket pair below the nine or a weaker nine may still be available to pay one small river bet. A check risks receiving no bet from any of them. A second barrel asks some of those hands to put another 6.8 bb into 9.1 bb before the river is dealt. The hands that choose to make that bet are also different.\par
With two bets called the button has already built a pot. The hands at the top can ask for a large final payment. A weak pair can take its showdown. That division helps explain why the size mix changes more than the total.\par
\par\smallskip\noindent\emph{For this deal.} Keep a record of the street that went unpriced. It often tells you which hands can still pay a final small bet.\par
\Needspace{17\baselineskip}\section{A nine that wants a call}\label{sec:121}
\contextline{K\spade{} 9\heart{} 2\diamo{} 5\club{} 3\spade{}   /   BB called B33, turn checked through}
\par\medskip\noindent\begin{minipage}{\linewidth}\captionof{table}{Exact suits, requested hand weight and action mix (\%).}\label{data:fo2}\small\setlength{\tabcolsep}{4pt}\renewcommand{\arraystretch}{1.22}\setlength{\parindent}{0pt}
\noindent
\par \end{minipage}\par\medskip
J\club{}9\club{}, Q\club{}9\club{} and T\club{}9\club{} all make the small bet almost always. A set of nines uses it too. This matters to the blind holding one pair. If every strong hand took a different size, the button could attack a cheap bet much more freely.\par
\par\medskip\noindent\begin{minipage}{\linewidth}\captionof{table}{BB first after a turn check-through, EV in bb.}\label{data:thinEV}\small\setlength{\tabcolsep}{4pt}\renewcommand{\arraystretch}{1.22}\setlength{\parindent}{0pt}
\noindent%
\par \end{minipage}\par\medskip
J\club{}9\club{} earns 5.62 bb with B33, compared with 5.39 by checking. At B75 almost that entire improvement disappears. The benefit of getting paid more by each caller has to compensate for losing calls altogether and for playing a larger pot against superior hands.\par
Compare 9\spade{}8\spade{}. Its kicker beats fewer of the nines that can call. The difference between B33 and checking shrinks to about a hundredth of a blind. In training, finding the first bet with J9 is more useful than replicating the mix with 98.\par
\par\smallskip\noindent\emph{For this deal.} A thin value bet needs a customer at the proposed price. Start with the strongest inferior pair and work down.\par
\Needspace{18\baselineskip}\section{What an unbet flop preserves}\label{sec:122}
\contextline{K\spade{} 9\heart{} 2\diamo{} 5\club{} 3\spade{}   /   Both streets checked through}
\par\medskip\noindent\begin{minipage}{\linewidth}\captionof{table}{Exact suits, requested hand weight and action mix (\%).}\label{data:fo3}\small\setlength{\tabcolsep}{4pt}\renewcommand{\arraystretch}{1.22}\setlength{\parindent}{0pt}
\noindent\begin{tabular*}{\linewidth}{@{\extracolsep{\fill}}lrrrrrr@{}}\toprule \textbf{Hand} & \textbf{Weight} & \textbf{X} & \textbf{B33} & \textbf{B75} & \textbf{B125} & \textbf{Jam}\\\midrule 
Q\club{} 9\club{} & 0.669 & 25.8 & 37.4 & 36.4 & 0.4 & 0.0\\
J\club{} 9\club{} & 0.654 & 38.6 & 7.7 & 53.6 & 0.1 & 0.0\\
T\club{} 9\club{} & 0.164 & 1.6 & 51.8 & 46.6 & 0.0 & 0.0\\
K\heart{} T\heart{} & 0.294 & 27.8 & 1.6 & 1.9 & 68.6 & 0.0\\
K\club{} 8\club{} & 0.276 & 26.3 & 19.2 & 0.3 & 54.2 & 0.0\\
Q\heart{} J\club{} & 0.160 & 43.2 & 26.5 & 27.9 & 2.4 & 0.0\\
T\club{} 8\heart{} & 0.023 & 56.6 & 22.6 & 3.6 & 17.2 & 0.0\\
9\diamo{} 9\club{} & 0.083 & 0.2 & 25.7 & 57.1 & 17.0 & 0.0\\
9\spade{} 8\spade{} & 0.480 & 0.8 & 95.4 & 3.8 & 0.0 & 0.0\\
A\club{} 9\club{} & 0.621 & 35.0 & 14.4 & 36.5 & 14.1 & 0.0\\
\bottomrule\end{tabular*}\par \end{minipage}\par\medskip
There are only 5.5 bb in the pot now. A three-quarter-pot bet is about 4.1 bb. In the previous example a third was about 3 bb. The percentage more than doubles while the cost to call increases by just over a blind.\par
The blind also bypassed a chance to probe the turn. Its remaining nines have passed a different test. A previously quiet K\heart{}T\heart{} can ask for more than the pot from a player who twice declined to value bet. Some worse kings can call. If the betting range includes enough misses, a nine may have to pay too.\par
Look at 9\spade{}8\spade{}. In the previous line it checked more than half the time. Here it almost always makes a modest bet. This is a useful warning against grouping every river after a quiet turn into one category.\par
\par\smallskip\noindent\emph{For this deal.} Say the amount in chips as well as in pots. Then ask which prior decision selected each player’s current range.\par
\Needspace{21\baselineskip}\section{Which pair changes the lead?}\label{sec:123}
\contextline{K\spade{} 9\heart{} 2\diamo{} 5\club{}   /   B33 called, B75 called}
\par\medskip\noindent\begin{minipage}{\linewidth}\captionof{figure}{K\spade{} 9\heart{} 2\diamo{} 5\club{} after B33 and B75. All suits (\%).}\label{data:runout}\small\setlength{\tabcolsep}{4pt}\renewcommand{\arraystretch}{1.22}\setlength{\parindent}{0pt}
\setlength{\fboxsep}{2pt}\setlength{\tabcolsep}{1.3pt}\noindent
\par \end{minipage}\par\medskip
\par\medskip\noindent\begin{minipage}{\linewidth}\setlength{\parskip}{0pt}\noindent{\small\textbf{A river nine promotes the caller’s second pairs}}\par\noindent\centering%
\end{minipage}\par\medskip
When a nine arrives, BB leads about 39\% and BTN bets only 24\% after a check. On a five the blind almost always checks and the button bets around half the time. Both cards pair the board. Only one promotes the large group of second pairs that could afford both calls.\par
On a river nine, KJ now holds kings and nines. It still beats TT, but a hand such as T9 has jumped from a potential customer to trips. K9 has a full house. On a river king the weak kings that paid the turn also improve, and KJ can still beat KT. On a deuce the second pairs generally stay below KJ.\par
A second distinction concerns the \textbf{price}. The button bets at similar total rates on a queen and a seven. On a queen it puts a much larger fraction into overbets. JT makes a straight on the queen, KQ makes two pair, and a marginal king has a different set of customers.\par
\par\smallskip\noindent\emph{For this deal.} A board pair is a promotion. Identify the pair that actually survived the previous price and the hand it now passes.\par
\Needspace{14\baselineskip}\section{Counting the hands that pay}\label{sec:124}
\contextline{K\spade{} 9\heart{} 2\diamo{} 5\club{} 3\spade{}   /   BTN bets 17 into 22.7 after B33 and B75}
\par\medskip\noindent\begin{minipage}{\linewidth}\captionof{table}{After removing both hole cards, response as \% of available range.}\label{data:call}\small\setlength{\tabcolsep}{4pt}\renewcommand{\arraystretch}{1.22}\setlength{\parindent}{0pt}
\noindent\begin{tabular*}{\linewidth}{@{\extracolsep{\fill}}lrrrrrr@{}}\toprule \textbf{Hand} & \textbf{Fold} & \textbf{Call worse} & \textbf{Tie} & \textbf{Call better} & \textbf{Raise} & \textbf{Eq vs calls}\\\midrule 
K\club{} Q\club{} & 50.3 & 33.5 & 2.0 & 3.5 & 10.7 & 88.5\\
K\heart{} J\club{} & 51.3 & 28.3 & 3.6 & 5.9 & 10.9 & 79.6\\
K\heart{} T\heart{} & 51.6 & 23.8 & 2.6 & 11.1 & 10.8 & 66.9\\
K\club{} 8\club{} & 50.8 & 20.4 & 2.4 & 16.1 & 10.2 & 55.5\\
K\heart{} 7\heart{} & 52.0 & 18.8 & 1.8 & 16.9 & 10.4 & 52.5\\
T\club{} 8\heart{} & 44.7 & 0.0 & 0.0 & 44.1 & 11.2 & 0.0\\
\bottomrule\end{tabular*}\par \end{minipage}\par\medskip
Each row starts again with all legal blind combinations, removes the two cards shown at left, then weights each remaining holding by its presence and response. The five response columns share one denominator. Only the final column conditions on a call. A tie is worth half a win.\par
The blind folds about as often to K\heart{}J\club{} as to K\heart{}T\heart{}. Even the raise frequencies are remarkably similar. The movement is inside the calling range. About 28\% of the entire available range calls and loses to KJ. Fewer than 24\% do so against KT. The fraction that calls and wins nearly doubles.\par
The ten still wins two thirds of the pot on average \textbf{when called}. A rule that asks only for a majority against calls recommends betting. It overlooks the value of closing the action, particularly against hands that can raise as a bluff.\par
Contrast T\club{}8\heart{}. It wins nothing on a call. Its blockers also leave fewer folds than the kings receive. The average fold rate for the node would overstate its prospects.\par
\par\smallskip\noindent\emph{For this deal.} Treat the call distribution as one component of the bet. Keep the option of checking and the cost of a raise in the comparison.\par
\Needspace{9\baselineskip}\section{Reconstructing the bet in chips}\label{sec:125}
\contextline{BTN value betting   /   A direct check of the solver’s output}
Let P be the current pot, b the bet and f, c and r the probabilities of a fold, call and raise. Let w be the unconditional probability of a winning call plus half the probability of a tying call, from the bettor’s perspective. N deducts rake in big blinds. If the bettor folds to every raise, the payoff from this point is\par
\begin{equation}\label{eq:bet}
 V_{\mathrm{bet/fold}} = f\,N(P)+w\,N(P+2b)-b(c+r),
 \qquad N(y)=y-\min(0.05y,4).
\end{equation}
The uncalled bet comes back on a fold. When called, the bettor receives a share of the net pot and has paid b. A bet followed by a fold to a raise loses b. These figures exclude previous investments, which are identical for every option.\par
\par\medskip\noindent\begin{minipage}{\linewidth}\captionof{table}{Weighted contributions in bb, folding to any raise.}\label{data:ledger}\small\setlength{\tabcolsep}{4pt}\renewcommand{\arraystretch}{1.22}\setlength{\parindent}{0pt}
\noindent\begin{tabular*}{\linewidth}{@{\extracolsep{\fill}}lrrrrrrr@{}}\toprule \textbf{Hand} & \textbf{Folds} & \textbf{Calls} & \textbf{Raises} & \textbf{Sum} & \textbf{B75 EV} & \textbf{X EV} & \textbf{B75 gain}\\\midrule 
K\club{} Q\club{} & 10.84 & 11.95 & -1.82 & 20.97 & 20.97 & 19.13 & 1.85\\
K\heart{} J\club{} & 11.06 & 9.78 & -1.85 & 18.99 & 18.98 & 18.41 & 0.58\\
K\heart{} T\heart{} & 11.12 & 7.15 & -1.84 & 16.43 & 16.42 & 17.22 & -0.81\\
K\club{} 8\club{} & 10.95 & 5.03 & -1.74 & 14.24 & 14.23 & 16.09 & -1.86\\
K\heart{} 7\heart{} & 11.22 & 4.24 & -1.77 & 13.70 & 13.68 & 15.95 & -2.27\\
\bottomrule\end{tabular*}\par \end{minipage}\par\medskip
With K\heart{}T\heart{} the fold branch contributes 11.12 bb. Calls contribute 7.15 after the bet is paid. Raises cost 1.84. The result is about 16.43, against a free showdown worth 17.22. With K\heart{}J\club{} most of the improvement comes from calls. Its showdown value also rises, though by less.\par
The simple reconstruction agrees with the returned B75 values to within 0.02 bb for these hands. It would understate the value of a hand that can profitably continue against raises. A smaller bet with KT earns 17.12, much closer to checking.\par
\par\smallskip\noindent\emph{For this deal.} For a marginal river bet, write three contributions in chips and subtract the check value. The sign of that difference decides the comparison.\par
\Needspace{18\baselineskip}\section{Repricing the turn}\label{sec:126}
\contextline{Same river   /   B33 called on both earlier streets}
\par\medskip\noindent\begin{minipage}{\linewidth}\captionof{table}{River actions (\%) and best bet minus check (bb).}\label{data:ln0}\small\setlength{\tabcolsep}{4pt}\renewcommand{\arraystretch}{1.22}\setlength{\parindent}{0pt}
\noindent\begin{tabular*}{\linewidth}{@{\extracolsep{\fill}}lrrrrrrr@{}}\toprule \textbf{Seat} & \textbf{Hand} & \textbf{Weight} & \textbf{X} & \textbf{B33} & \textbf{B75} & \textbf{X EV} & \textbf{Bet edge}\\\midrule 
BTN & K\club{} Q\club{} & 0.0182 & 0.0 & 0.0 & 0.7 & 13.32 & 2.54\\
SB & K\club{} Q\club{} & 0.0724 & 14.8 & 73.5 & 10.0 & 16.06 & 0.09\\
BTN & K\heart{} J\club{} & 0.0052 & 0.0 & 0.1 & 99.3 & 13.05 & 1.81\\
SB & K\heart{} J\club{} & 0.0994 & 4.0 & 6.7 & 89.1 & 15.49 & 0.01\\
BTN & K\heart{} T\heart{} & 0.0092 & 0.0 & 1.0 & 99.0 & 12.54 & 1.10\\
SB & K\heart{} T\heart{} & 0.0952 & 0.1 & 3.6 & 96.2 & 14.37 & 0.18\\
BTN & K\club{} 8\club{} & 0.0090 & 0.0 & 33.7 & 66.2 & 12.03 & 0.55\\
SB & K\club{} 8\club{} & 0.1301 & 19.3 & 67.4 & 13.3 & 13.37 & -0.02\\
BTN & K\heart{} 7\heart{} & 0.0055 & 0.0 & 99.2 & 0.8 & 12.00 & 0.47\\
SB & K\heart{} 7\heart{} & 0.1484 & 0.2 & 99.4 & 0.4 & 12.85 & 0.14\\
\bottomrule\end{tabular*}\par \end{minipage}\par\medskip
The button now has only 15.1 bb in the pot. K\heart{}T\heart{} takes B75 almost always when it gets here. A striking change comes with an important qualification. The hand has a weight of 0.0092 in this line, compared with 0.2457 after the larger turn size. It seldom chooses the route that produces this opportunity.\par
\par\medskip\noindent\begin{minipage}{\linewidth}\captionof{table}{After removing both hole cards, response as \% of available range.}\label{data:short}\small\setlength{\tabcolsep}{4pt}\renewcommand{\arraystretch}{1.22}\setlength{\parindent}{0pt}
\noindent\begin{tabular*}{\linewidth}{@{\extracolsep{\fill}}lrrrrrr@{}}\toprule \textbf{Hand} & \textbf{Fold} & \textbf{Call worse} & \textbf{Tie} & \textbf{Call better} & \textbf{Raise} & \textbf{Eq vs calls}\\\midrule 
K\club{} Q\club{} & 51.8 & 38.0 & 1.0 & 2.3 & 6.9 & 93.1\\
K\heart{} J\club{} & 53.0 & 34.0 & 2.2 & 3.1 & 7.7 & 89.2\\
K\heart{} T\heart{} & 52.4 & 30.7 & 2.8 & 6.4 & 7.7 & 80.4\\
K\club{} 8\club{} & 51.6 & 28.9 & 1.6 & 11.2 & 6.7 & 71.3\\
K\heart{} 7\heart{} & 52.9 & 27.7 & 1.2 & 10.8 & 7.4 & 71.3\\
T\club{} 8\heart{} & 48.4 & 0.0 & 0.0 & 43.0 & 8.6 & 0.0\\
\bottomrule\end{tabular*}\par \end{minipage}\par\medskip
Facing the same fraction on the river, the blind calls with a worse hand about 31\% of the time against KT, up from 24\%. Better calls fall from 11\% to 6\%, and raises decline too. A cheaper turn has preserved a more attractive range for the bettor.\par
The last column of the first table uses the best bet of any size. The two displayed bet columns can leave a large remainder. With K\club{}Q\club{} the button frequently uses a size above B75.\par
\par\smallskip\noindent\emph{For this deal.} A hand may value bet enthusiastically after a line it almost never takes. Check how it got there before practising that line.\par
\Needspace{9\baselineskip}\section{Pricing the last decision from the small blind}\label{sec:127}
\contextline{SB vs BB   /   K\spade{} 9\heart{} 2\diamo{} 5\club{} 3\spade{}   /   B33 and B75 called}
The small blind has bet 2 bb and 7.5 bb. The pot is 25 bb and the next bet is 8.3. The blind with K\heart{}T\heart{} earns 16.79 by checking and about 17.55 with its preferred bet. Checking exposes the hand to another decision.\par
\par\medskip\noindent\begin{minipage}{\linewidth}\captionof{table}{After removing both hole cards, response as \% of available range.}\label{data:block}\small\setlength{\tabcolsep}{4pt}\renewcommand{\arraystretch}{1.22}\setlength{\parindent}{0pt}
\noindent\begin{tabular*}{\linewidth}{@{\extracolsep{\fill}}lrrrrrr@{}}\toprule \textbf{Hand} & \textbf{Fold} & \textbf{Call worse} & \textbf{Tie} & \textbf{Call better} & \textbf{Raise} & \textbf{Eq vs calls}\\\midrule 
K\club{} Q\club{} & 30.5 & 48.1 & 1.8 & 1.7 & 17.9 & 94.9\\
K\heart{} J\club{} & 31.1 & 42.9 & 3.7 & 4.4 & 17.9 & 87.7\\
K\heart{} T\heart{} & 30.2 & 39.5 & 2.7 & 9.3 & 18.2 & 79.3\\
K\club{} 8\club{} & 32.0 & 33.3 & 3.6 & 13.6 & 17.5 & 69.6\\
K\heart{} 7\heart{} & 31.5 & 32.2 & 1.2 & 17.8 & 17.2 & 64.0\\
T\club{} 8\heart{} & 25.9 & 0.0 & 0.0 & 54.6 & 19.5 & 0.0\\
\bottomrule\end{tabular*}\par \end{minipage}\par\medskip
A small bet attracts worse calls from almost 40\% of the available range. It also gets raised about 18\% of the time. Calling this a blocking bet can encourage the false impression that the bettor has bought a guaranteed cheap showdown. The other player retains the right to raise.\par
Compare K\club{}8\club{}. Worse calls still outnumber better calls by a wide margin, yet the best bet improves on checking by just 0.08 bb. A check can induce bluffs, and a bet can force a difficult response to aggression. Both enter the comparison.\par
The button case used different preflop ranges and a different starting pot. Matching the fractions keeps the history recognisable. The separate seat-swap experiment is better suited to isolating position.\par
\par\smallskip\noindent\emph{For this deal.} Out of position, compare betting with the entire check-and-respond strategy. Decide how to face a raise before choosing the price.\par
\Needspace{20\baselineskip}\section{Twelve rivers for one kicker}\label{sec:128}
\contextline{K\spade{} 9\heart{} 2\diamo{} 5\club{}   /   B33 on the flop, then B33 or B75}
\par\medskip\noindent\begin{minipage}{\linewidth}\captionof{figure}{Range bet (\%) followed by K\heart{} J\club{} bet (\%).}\label{data:twelve}\small\setlength{\tabcolsep}{4pt}\renewcommand{\arraystretch}{1.22}\setlength{\parindent}{0pt}
\footnotesize\setlength{\tabcolsep}{2pt}\setlength{\fboxsep}{2pt}\setlength{\tabcolsep}{1.3pt}\noindent
\par \end{minipage}\par\medskip
\par\medskip\noindent\begin{minipage}{\linewidth}\setlength{\parskip}{0pt}
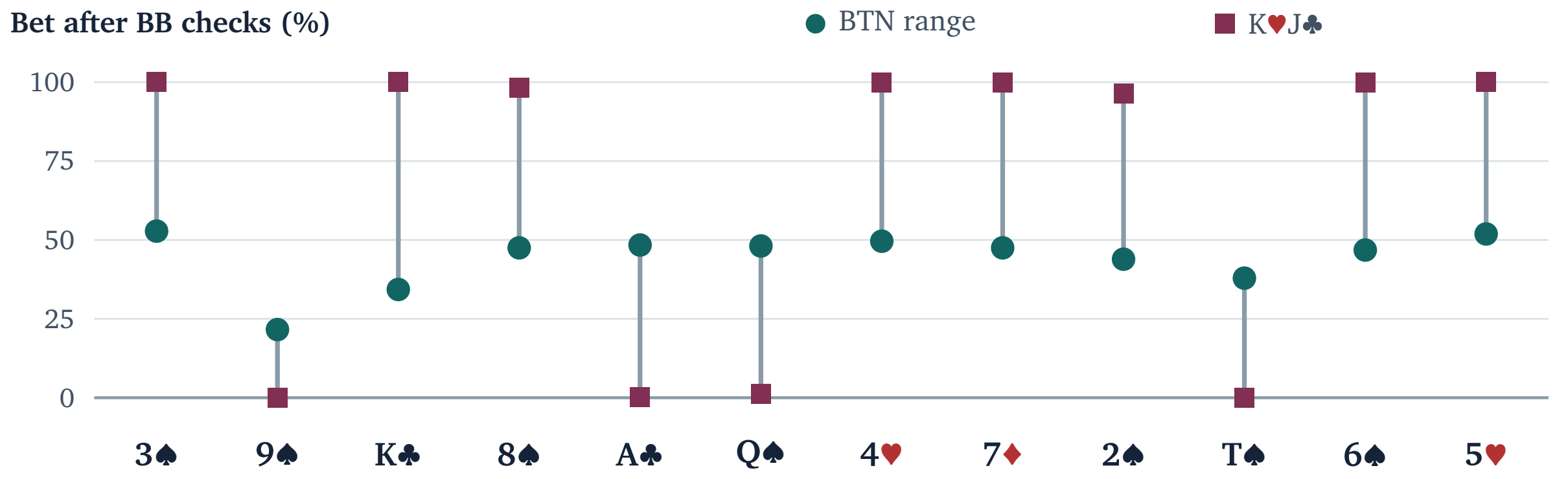
\captionof{figure}{After B75 on the turn, BTN still bets 48\% on Q\spade{}. With K\heart{}J\club{} it bets just 1.2\%.}\label{plot:kicker}\par\noindent\centering%
\end{minipage}\par\medskip
Read the first four columns as the whole betting range, the last four as K\heart{}J\club{}. IP is BTN against BB after a check. SB acts first against BB. The number in each heading is the turn percentage. The twelve cards are selected comparisons.\par
On Q\spade{} after the larger turn bet, BTN still bets almost half the range. K\heart{}J\club{} almost completely stops. A worse king such as KT may face a difficult call, KQ has improved and JT has arrived. A queen can also give a former draw one pair. A plausible new caller does not guarantee enough extra calls to offset the stronger hands.\par
A\club{} is more severe. The king loses top pair. A5 has made two pair, and floated ace-high hands that continued on the five may have improved. In the small blind the cost of a check changes the decision again.\par
\par\smallskip\noindent\emph{For this deal.} Predict the direction of the whole range and of your own combination separately. A good betting card can be a poor card for your hand.\par
\Needspace{21\baselineskip}\section{The bet you actually face}\label{sec:129}
\contextline{K\spade{} 9\heart{} 2\diamo{} 5\club{} 3\spade{}   /   BB faces BTN after B33 and B75}
\par\medskip\noindent\begin{minipage}{\linewidth}\captionof{table}{BTN weighted combinations before removing the BB cards.}\label{data:bucket}\small\setlength{\tabcolsep}{4pt}\renewcommand{\arraystretch}{1.22}\setlength{\parindent}{0pt}
\noindent\begin{tabular*}{\linewidth}{@{\extracolsep{\fill}}lrrrrrr@{}}\toprule \textbf{Rank} & \textbf{At node} & \textbf{Check} & \textbf{B33} & \textbf{B75} & \textbf{B125} & \textbf{Jam}\\\midrule 
AK & 2.29 & 0.00 & 0.01 & 1.59 & 0.69 & 0.00\\
KQ & 4.46 & 0.00 & 0.00 & 3.91 & 0.55 & 0.00\\
KJ & 3.28 & 0.00 & 1.25 & 2.03 & 0.00 & 0.00\\
KT & 2.23 & 1.97 & 0.24 & 0.00 & 0.00 & 0.01\\
AA & 1.66 & 0.00 & 0.00 & 0.62 & 1.04 & 0.00\\
K9 & 3.49 & 0.00 & 0.09 & 1.35 & 0.70 & 1.35\\
A4 & 1.85 & 0.00 & 0.04 & 0.32 & 0.54 & 0.96\\
QJ & 5.21 & 5.20 & 0.00 & 0.00 & 0.00 & 0.00\\
QT & 3.52 & 3.17 & 0.01 & 0.26 & 0.07 & 0.01\\
JT & 3.12 & 2.23 & 0.26 & 0.53 & 0.07 & 0.02\\
J8 & 1.21 & 0.31 & 0.09 & 0.48 & 0.25 & 0.08\\
T8 & 2.43 & 0.44 & 0.02 & 1.41 & 0.31 & 0.25\\
A6 & 2.05 & 0.80 & 0.00 & 0.23 & 0.44 & 0.58\\
\bottomrule\end{tabular*}\par \end{minipage}\par\medskip
The natural story for QJ is attractive. It could bet twice with a gutshot and now has only queen-high. Yet of 5.21 weighted combinations at the decision, 5.20 check. Many draws give up after missing. Queen-high can still beat some missed hands, and holding a queen interferes with some potential folds.\par
T8 sends 1.41 of its 2.43 combinations into B75. A4 made a straight and often chooses a much larger price. Even the obvious value hands divide the work. KQ is a major contributor to B75. KT contributes almost nothing there. K9 uses three substantial prices.\par
These rows show selected rank pairs. For each, the weight at the node is divided across the available actions before accounting for the defender’s private cards. A common mistake is to count all the possible hands in a preflop chart that would like to be paid on this river. That misses both the earlier filters and the choice of price.\par
\par\smallskip\noindent\emph{For this deal.} Build a bluff-catching range against one size. Ask which missed hands get to this river and which of those actually fire.\par
\Needspace{9\baselineskip}\section{The price of calling}\label{sec:130}
\contextline{BB faces 17 into 22.7   /   Folding is worth zero from this point}
At showdown let W, T and L be the remaining weighted masses that the defender beats, ties and loses to. First remove both private cards from the opponent’s holdings. Multiply each surviving combination’s weight by its frequency of choosing B75. With the same net-pot convention as before,\par
\begin{equation}\label{eq:call}
 V_{\mathrm{call}}=\frac{W+T/2}{W+T+L}\,N(P+2b)-b .
\end{equation}
A call makes the gross pot 56.7. After 2.835 bb of rake the defender competes for 53.865. A call needs 17 divided by 53.865, or 31.56\% equity. Omitting rake would make a hand with 30\% look good enough.\par
\par\medskip\noindent\begin{minipage}{\linewidth}\captionof{table}{Weighted combinations that lose to, tie or beat BB. EV in bb.}\label{data:blocks}\small\setlength{\tabcolsep}{4pt}\renewcommand{\arraystretch}{1.22}\setlength{\parindent}{0pt}
\noindent\begin{tabular*}{\linewidth}{@{\extracolsep{\fill}}lrrrrrrr@{}}\toprule \textbf{BB holds} & \textbf{Win} & \textbf{Tie} & \textbf{Lose} & \textbf{Eq \%} & \textbf{Rebuilt} & \textbf{Fisher} & \textbf{Fold \%}\\\midrule 
A\club{} 9\club{} & 4.61 & 0.00 & 9.74 & 32.1 & 0.29 & 0.29 & 1.3\\
Q\club{} 9\club{} & 4.34 & 0.00 & 9.44 & 31.5 & -0.03 & -0.03 & 70.9\\
J\club{} 9\club{} & 4.21 & 0.00 & 9.91 & 29.8 & -0.96 & -0.96 & 99.9\\
T\club{} 9\club{} & 3.62 & 0.00 & 10.42 & 25.8 & -3.11 & -3.11 & 100.0\\
K\heart{} T\heart{} & 4.13 & 0.00 & 7.38 & 35.9 & 2.33 & 2.33 & 0.0\\
K\club{} 8\club{} & 4.05 & 0.00 & 5.72 & 41.5 & 5.33 & 5.33 & 0.0\\
K\heart{} 4\heart{} & 4.58 & 0.00 & 7.32 & 38.5 & 3.75 & 3.75 & 0.0\\
\bottomrule\end{tabular*}\par \end{minipage}\par\medskip
A\club{}9\club{} clears the price. Q\club{}9\club{} falls just short and the estimated difference is tiny. J\club{}9\club{} gives up almost a blind by calling. T\club{}9\club{} gives up more than three. These hands all beat practically the same types of bets. Their different values come largely from how many of each type remain.\par
The reconstructed EV uses an independent showdown evaluation of the returned combinations. It agrees with the solver’s call value to within 0.005 bb in each row. This tests the arithmetic and interpretation of the output. The underlying strategy is common to both calculations.\par
\par\smallskip\noindent\emph{For this deal.} Round a close call mentally only after allowing for rake. Even a fraction of a blind can move the threshold at the margin.\par
\Needspace{12\baselineskip}\section{A ten removes the wrong hands}\label{sec:131}
\contextline{Holding 9\club{} fixed   /   The second card’s contribution to B75}
\par\medskip\noindent\begin{minipage}{\linewidth}\captionof{table}{Combinations excluded by the kicker, with 9\club{} already removed.}\label{data:remove}\small\setlength{\tabcolsep}{4pt}\renewcommand{\arraystretch}{1.22}\setlength{\parindent}{0pt}
\noindent\begin{tabular*}{\linewidth}{@{\extracolsep{\fill}}lrrrr@{}}\toprule \textbf{Card} & \textbf{Worse removed} & \textbf{Largest group} & \textbf{Better removed} & \textbf{Largest group}\\\midrule 
A\club{} & 0.015 & A6 0.011 & 0.682 & AA 0.375\\
Q\club{} & 0.280 & Q8 0.151 & 0.984 & KQ 0.984\\
J\club{} & 0.417 & JT 0.202 & 0.512 & KJ 0.512\\
T\club{} & 0.999 & T8 0.763 & 0.000 & KT 0.000\\
\bottomrule\end{tabular*}\par \end{minipage}\par\medskip
The clubs have no flush on this board. Their importance comes from exact holdings in the earlier strategy. Starting from a common 9\club{}, count the bets that disappear when one more card is specified. Worse and better refer to the bettor’s showdown hand against the resulting pair of nines.\par
T\club{} removes almost one full weighted combination of worse bets. About 0.76 comes from T8 alone. It hardly affects the better bets. The tempting argument that a ten blocks KT fails because KT rarely bets 17. A\club{}, by contrast, removes some AA and AK while barely touching the hands the nine beats.\par
Q\club{} removes more better hands than A\club{} does. Why does it still make the weaker call? It also removes 0.28 worse hands. When better bets outnumber bluffs by more than two to one, giving up a bluff hurts more than removing one value hand helps. The ratio decides.\par
\par\smallskip\noindent\emph{For this deal.} Before crediting a blocker, identify the exact value hand it removes at this price. Then look for the most frequent bluff it removes as well.\par
\Needspace{9\baselineskip}\section{How fragile is a bluff-catch?}\label{sec:132}
\contextline{A sensitivity analysis holding the superior bets fixed}
Suppose an opponent reaches this same river and retains the same superior hands at B75. Multiply the weight of all bets that lose to the specified catcher by a common factor. Renormalise the resulting betting range. These are separate hypothetical opponents for each row. This exercise makes no claim about how often actual NL50 players bluff.\par
\par\medskip\noindent\begin{minipage}{\linewidth}\captionof{table}{Call EV in bb as the weight of inferior bets changes.}\label{data:sensitive}\small\setlength{\tabcolsep}{4pt}\renewcommand{\arraystretch}{1.22}\setlength{\parindent}{0pt}
\noindent\begin{tabular*}{\linewidth}{@{\extracolsep{\fill}}lrrrrrr@{}}\toprule \textbf{BB holds} & \textbf{×0.75} & \textbf{×0.90} & \textbf{×1} & \textbf{×1.10} & \textbf{×1.25} & \textbf{Break-even}\\\midrule 
A\club{} 9\club{} & -2.90 & -0.92 & 0.29 & 1.43 & 3.01 & 0.975\\
Q\club{} 9\club{} & -3.19 & -1.23 & -0.03 & 1.10 & 2.66 & 1.003\\
J\club{} 9\club{} & -4.00 & -2.12 & -0.96 & 0.14 & 1.66 & 1.087\\
T\club{} 9\club{} & -5.86 & -4.17 & -3.11 & -2.10 & -0.69 & 1.327\\
\bottomrule\end{tabular*}\par \end{minipage}\par\medskip
Against A\club{}9\club{}, a 10\% proportional reduction in the inferior bets changes the call from a gain of 0.29 to a loss of 0.92. In contrast, even adding 25\% to the inferior bets leaves T\club{}9\club{} short of a call. Its break-even multiplier is 1.327.\par
A read such as “this player bluffs too much” needs a second question. Which missed hands are added? If the additions are chiefly T8, a defender holding a ten sees fewer of them. Uniform scaling is a starting point. Targeted deviations would require changing the individual hand weights.\par
\par\smallskip\noindent\emph{For this deal.} Use a weak read to break a close tie. Moving a hand several blinds across the boundary requires a larger and more specific deviation.\par
\Needspace{19\baselineskip}\section{A change of price and a change of plan}\label{sec:133}
\contextline{Three river sizes   /   BB against the button}
\par\medskip\noindent\begin{minipage}{\linewidth}\captionof{table}{Facing the third barrel. EV above folding in bb.}\label{data:catch}\small\setlength{\tabcolsep}{4pt}\renewcommand{\arraystretch}{1.22}\setlength{\parindent}{0pt}
\noindent\begin{tabular*}{\linewidth}{@{\extracolsep{\fill}}lrrrrr@{}}\toprule \textbf{Hand} & \textbf{Call 33} & \textbf{Call 75} & \textbf{Call 125} & \textbf{Raise vs 75} & \textbf{Jam vs 75}\\\midrule 
A\club{} 9\club{} & 0.24 & 0.29 & -0.26 & -1.17 & -1.75\\
Q\club{} 9\club{} & 0.18 & -0.03 & -2.47 & -1.07 & -1.81\\
J\club{} 9\club{} & -0.17 & -0.96 & -3.53 & -1.86 & -2.38\\
T\club{} 9\club{} & -0.25 & -3.11 & -3.44 & -3.98 & -3.83\\
9\club{} 7\club{} & -0.07 & -1.16 & -3.70 & -1.66 & -1.85\\
K\heart{} 4\heart{} & 5.07 & 3.75 & 0.77 & 3.09 & 3.78\\
K\heart{} T\heart{} & 7.21 & 2.33 & 0.35 & 1.16 & 1.94\\
K\club{} 8\club{} & 3.64 & 5.33 & -0.04 & 4.85 & 4.97\\
K\diamo{} Q\club{} & 23.98 & 13.44 & 1.47 & 10.37 & 11.48\\
Q\heart{} J\club{} & -0.27 & -2.38 & -11.98 & -3.36 & -5.94\\
K\club{} 9\club{} & 25.50 & 32.59 & 33.84 & 37.13 & 37.64\\
\bottomrule\end{tabular*}\par \end{minipage}\par\medskip
K\club{}8\club{} earns more by calling B75 than by calling B33. K\heart{}T\heart{} shows the reverse pattern. A larger size raises the equity required to call. It also selects a different betting range. The value of calling need not decline monotonically across the bets offered by the solver.\par
The last columns compare raising to 45.3 and moving in for 88.9 against B75. K\club{}9\club{} beats enough of the hands that will continue to make the extra money attractive. A\club{}9\club{} has a small profitable call and a clearly losing shove. J\club{}9\club{} has a losing call and an even worse shove.\par
K\heart{}4\heart{} is a better candidate for a different reason. It can win by calling. If it raises, some hands that beat it can fold. A four removes both kinds of straight and a king removes several strong two-pair hands. To decide whether to spend the extra chips, we need the calling range after the shove.\par
\par\smallskip\noindent\emph{For this deal.} A poor call is a reason to consider folding. A raise needs its own evidence about the hands that continue.\par
\Needspace{14\baselineskip}\section{When a pair becomes a bluff}\label{sec:134}
\contextline{BB check-shoves 88.9 over 17   /   BTN responds}
\par\medskip\noindent\begin{minipage}{\linewidth}\captionof{table}{After removing both hole cards, response as \% of available range.}\label{data:jam}\small\setlength{\tabcolsep}{4pt}\renewcommand{\arraystretch}{1.22}\setlength{\parindent}{0pt}
\noindent\begin{tabular*}{\linewidth}{@{\extracolsep{\fill}}lrrrrrr@{}}\toprule \textbf{Hand} & \textbf{Fold} & \textbf{Call worse} & \textbf{Tie} & \textbf{Call better} & \textbf{Raise} & \textbf{Eq vs calls}\\\midrule 
A\club{} 9\club{} & 69.3 & 0.0 & 0.0 & 30.7 & 0.0 & 0.0\\
Q\club{} 9\club{} & 69.2 & 0.0 & 0.0 & 30.8 & 0.0 & 0.0\\
J\club{} 9\club{} & 68.8 & 0.0 & 0.0 & 31.2 & 0.0 & 0.0\\
T\club{} 9\club{} & 67.6 & 0.0 & 0.0 & 32.4 & 0.0 & 0.0\\
K\heart{} 4\heart{} & 73.7 & 0.0 & 0.0 & 26.3 & 0.0 & 0.0\\
K\club{} 9\club{} & 76.9 & 14.0 & 2.4 & 6.7 & 0.0 & 65.7\\
\bottomrule\end{tabular*}\par \end{minipage}\par\medskip
When the button folds, the blind wins the 22.7 bb pot plus 17, less 2.835 of rake on the matched 56.7. A shove with no equity when called risks 88.9 to gain 36.865. It needs about 70.7\% folds just to break even.\par
A\club{}9\club{} obtains 69.3\%. K\heart{}4\heart{} obtains 73.7\%. Neither has meaningful equity against a call. With K4 the extra folds lift the shove to 3.78 bb. There is still a profitable call worth 3.75. The difference is tiny. The returned policy shoves about 40\% and calls almost all the rest.\par
K\club{}9\club{} is different. It receives more folds, yet still has 65.7\% equity when called. Some inferior hands can pay the full amount. Classifying every aggressive play with a blocker as a bluff would miss this distinction.\par
\par\smallskip\noindent\emph{For this deal.} For a bluff-raise compare against folding and calling. When the call is good, zero is too low a hurdle.\par
\Needspace{16\baselineskip}\section{A missed draw with showdown value}\label{sec:135}
\contextline{J\spade{} 9\spade{} 7\heart{} 2\diamo{} 3\club{}   /   BTN after B33 and B125 are called}
\par\medskip\noindent\begin{minipage}{\linewidth}\captionof{table}{BTN after BB checks. Weight, bet frequency and action EV in bb.}\label{data:qt}\small\setlength{\tabcolsep}{4pt}\renewcommand{\arraystretch}{1.22}\setlength{\parindent}{0pt}
\noindent\begin{tabular*}{\linewidth}{@{\extracolsep{\fill}}lrrrrrr@{}}\toprule \textbf{Hand} & \textbf{Weight} & \textbf{Bet \%} & \textbf{X} & \textbf{B75} & \textbf{B125} & \textbf{Jam}\\\midrule 
Q\heart{} T\heart{} & 0.0186 & 76.0 & 0.13 & 0.03 & 0.12 & 0.15\\
Q\spade{} T\heart{} & 0.0233 & 31.8 & 0.18 & -0.11 & 0.25 & -0.05\\
Q\heart{} T\spade{} & 0.0122 & 18.9 & 0.13 & -0.37 & -0.54 & -0.03\\
Q\spade{} T\spade{} & 0.0887 & 0.3 & 0.18 & -0.53 & -0.42 & -0.24\\
A\spade{} K\spade{} & 0.0066 & 24.9 & 0.51 & -0.32 & 0.66 & -0.89\\
K\spade{} Q\spade{} & 0.0038 & 2.4 & 0.49 & -0.62 & 0.31 & -1.45\\
8\spade{} 6\spade{} & 0.0607 & 70.4 & 0.00 & -0.59 & 0.00 & 0.17\\
A\heart{} 5\heart{} & 0.0002 & 99.2 & 0.62 & 1.12 & 1.45 & 0.54\\
\bottomrule\end{tabular*}\par \end{minipage}\par\medskip
Q\heart{}T\heart{} could have made a straight with an eight or a king. The river misses. It bets 76\% in this solution, though the best aggressive option improves on checking by only about 0.01 bb. Q\spade{}T\spade{} almost always checks. With these suits a B125 bluff loses about 0.60 bb relative to checking.\par
A missed spade in the bettor’s hand can take away a missed draw that the blind would otherwise release. There is a second effect. Some queen-high hands already win against the bottom of the checking range. The cheapest way to beat a lower missed draw is to check behind.\par
Now inspect 8\spade{}6\spade{}. It has virtually no showdown value, removes some T8 straights and still bets about 70\%. The two spades alone do not settle the decision. The A\heart{}5\heart{} row carries a weight of just 0.0002. Its spectacular frequency provides little practical evidence.\par
\par\smallskip\noindent\emph{For this deal.} Start by naming the hands you beat for free. A missed draw with no showdown value can make a better bluff than a higher missed draw.\par
\Needspace{14\baselineskip}\section{The value of checking a strong ace}\label{sec:136}
\contextline{BB three-bet to 12   /   A\spade{} 7\spade{} 2\heart{} 9\diamo{} 3\club{}   /   B25 and B75 called}
\par\medskip\noindent\begin{minipage}{\linewidth}\captionof{table}{River at SPR 0.59 (\%).}\label{data:fo4}\small\setlength{\tabcolsep}{4pt}\renewcommand{\arraystretch}{1.22}\setlength{\parindent}{0pt}
\noindent\begin{tabular*}{\linewidth}{@{\extracolsep{\fill}}lrrrr@{}}\toprule \textbf{Hand} & \textbf{Weight} & \textbf{X} & \textbf{B33} & \textbf{Jam}\\\midrule 
A\club{} K\heart{} & 0.041 & 18.3 & 0.1 & 81.6\\
A\heart{} K\diamo{} & 0.010 & 4.9 & 0.0 & 95.1\\
A\diamo{} Q\heart{} & 0.023 & 16.7 & 0.1 & 83.2\\
A\club{} Q\club{} & 0.048 & 22.7 & 3.7 & 73.7\\
K\spade{} Q\spade{} & 0.019 & 100.0 & 0.0 & 0.0\\
7\heart{} 7\club{} & 0.051 & 0.0 & 0.0 & 100.0\\
\bottomrule\end{tabular*}\par \end{minipage}\par\medskip
\par\medskip\noindent\begin{minipage}{\linewidth}\captionof{table}{BB decision in bb, 91.7 in the middle.}\label{data:handO}\small\setlength{\tabcolsep}{4pt}\renewcommand{\arraystretch}{1.22}\setlength{\parindent}{0pt}
\noindent\begin{tabular*}{\linewidth}{@{\extracolsep{\fill}}lrrr@{}}\toprule \textbf{Hand} & \textbf{Check} & \textbf{B33} & \textbf{Jam}\\\midrule 
A\club{} K\heart{} & 70.20 & 69.34 & 70.16\\
A\heart{} K\diamo{} & 76.83 & 73.89 & 76.86\\
A\diamo{} Q\heart{} & 68.77 & 67.25 & 68.81\\
A\club{} Q\club{} & 65.75 & 65.77 & 65.77\\
K\spade{} Q\spade{} & 0.00 & -4.84 & -2.74\\
7\heart{} 7\club{} & 94.83 & 92.79 & 97.99\\
\bottomrule\end{tabular*}\par \end{minipage}\par\medskip
The action mix strongly favours shoving with A\club{}K\heart{}. The EV estimates for checking and shoving are almost identical. A check preserves the opportunity to catch a bluff from a missed spade draw. A shove charges a weaker ace that might take a free showdown. Those two ways of making money nearly balance.\par
A set of sevens gains more than three blinds by shoving over checking in this case. A check lets too many hands with one pair close the action. K\spade{}Q\spade{} has missed. Its shove costs 2.74 bb relative to giving up, despite its lack of showdown value in this seat.\par
The two AK combinations also have different check values. Each rules out a different collection of the button’s suited hands. Exact suits can matter after the flush has missed.\par
\par\smallskip\noindent\emph{For this deal.} Compare the gain from a direct call with the gain from inducing a bluff. A frequent shove with top pair may be very close to checking.\par
\Needspace{12\baselineskip}\section{Why the blind can fold so often}\label{sec:137}
\contextline{B25 and B75 called   /   BB checks, BTN can jam 54.4 into 91.7}
\par\medskip\noindent\begin{minipage}{\linewidth}\captionof{table}{BB 3-bet, B25 and B75 called. BB checks the river.}\label{data:mdf}\small\setlength{\tabcolsep}{4pt}\renewcommand{\arraystretch}{1.22}\setlength{\parindent}{0pt}
\noindent\begin{tabular*}{\linewidth}{@{\extracolsep{\fill}}lrrrrr@{}}\toprule \textbf{Board} & \textbf{BB X \%} & \textbf{BTN B33} & \textbf{BTN jam} & \textbf{Jam nodes} & \textbf{BB fold \%}\\\midrule 
A\spade{} 7\spade{} 2\heart{} 9\diamo{} & 41.0 & 9.1 & 45.8 & 45 & 74.2\\
A\spade{} 7\spade{} 2\heart{} K\diamo{} & 34.7 & 10.0 & 45.5 & 43 & 80.2\\
K\spade{} 9\heart{} 2\diamo{} A\club{} & 36.7 & 8.5 & 45.9 & 45 & 81.9\\
8\spade{} 6\heart{} 4\diamo{} K\club{} & 39.8 & 3.2 & 55.1 & 48 & 75.4\\
\bottomrule\end{tabular*}\par \end{minipage}\par\medskip
Ignoring rake, a zero-equity bluff of this size needs roughly 37\% folds. The observed average folds against the jam look far higher. The final column averages only over river nodes with the response available, counted in the preceding column. It is a board average, without weighting by the likelihood of a check and shove.\par
On the specific 3\club{} river after A\spade{} 7\spade{} 2\heart{} 9\diamo{}, the blind folds 80.54\% of the checking range. Yet some hands deliberately left there can call quite profitably.\par
\par\medskip\noindent\begin{minipage}{\linewidth}\captionof{table}{BB after checking and facing a shove, EV in bb.}\label{data:trap}\small\setlength{\tabcolsep}{4pt}\renewcommand{\arraystretch}{1.22}\setlength{\parindent}{0pt}
\noindent
\par \end{minipage}\par\medskip
\par\medskip\noindent\begin{minipage}{\linewidth}\setlength{\parskip}{0pt}
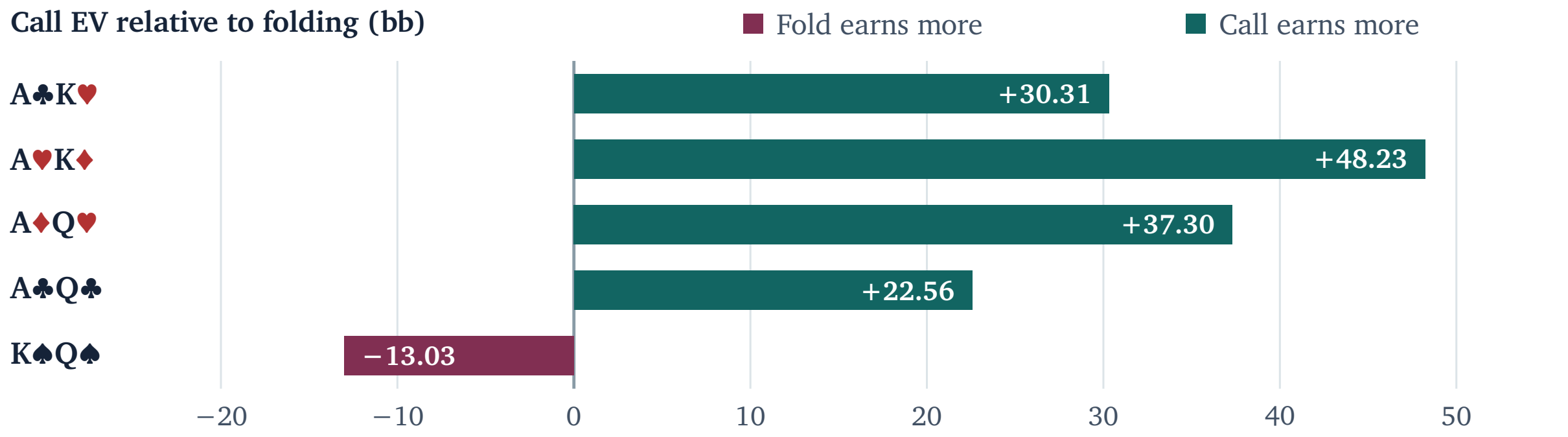
\captionof{figure}{After checking the 3\club{} river, BB can call a shove profitably with each of these four aces.}\label{plot:trap}\par\noindent\centering%
\end{minipage}\par\medskip
A formula for minimum defence asks when a worthless bluff breaks even. The button cannot add an arbitrary supply of worthless hands. It has already called twice. Many hands that could force a fold would also win by checking, and a strong blind hand can collect more by shoving directly. A high fold percentage alone cannot diagnose a strategic mistake.\par
\par\smallskip\noindent\emph{For this deal.} Before calling wider to satisfy a formula, count the plausible bluffs that survived both prices. Then price their alternative of checking.\par
\Needspace{18\baselineskip}\section{Two missed spade draws, opposite decisions}\label{sec:138}
\contextline{BTN after the BB check   /   A\spade{} 7\spade{} 2\heart{} 9\diamo{} 3\club{}}
\par\medskip\noindent\begin{minipage}{\linewidth}\captionof{table}{River at SPR 0.59 (\%).}\label{data:fo6}\small\setlength{\tabcolsep}{4pt}\renewcommand{\arraystretch}{1.22}\setlength{\parindent}{0pt}
\noindent\begin{tabular*}{\linewidth}{@{\extracolsep{\fill}}lrrrr@{}}\toprule \textbf{Hand} & \textbf{Weight} & \textbf{X} & \textbf{B33} & \textbf{Jam}\\\midrule 
A\heart{} J\heart{} & 0.798 & 99.5 & 0.3 & 0.1\\
A\diamo{} T\diamo{} & 0.945 & 51.2 & 39.9 & 8.9\\
A\heart{} T\heart{} & 0.999 & 76.9 & 22.9 & 0.2\\
A\club{} 8\club{} & 0.566 & 33.3 & 36.3 & 30.4\\
A\heart{} 5\heart{} & 0.408 & 99.1 & 0.7 & 0.2\\
9\club{} 8\club{} & 0.222 & 100.0 & 0.0 & 0.0\\
K\spade{} Q\spade{} & 0.893 & 100.0 & 0.0 & 0.0\\
K\spade{} J\spade{} & 0.942 & 52.1 & 43.6 & 4.3\\
J\spade{} T\spade{} & 0.909 & 0.0 & 0.2 & 99.8\\
7\heart{} 7\club{} & 0.801 & 0.0 & 49.7 & 50.3\\
\bottomrule\end{tabular*}\par \end{minipage}\par\medskip
\par\medskip\noindent\begin{minipage}{\linewidth}\captionof{table}{BTN after BB checks, EV in bb.}\label{data:handI}\small\setlength{\tabcolsep}{4pt}\renewcommand{\arraystretch}{1.22}\setlength{\parindent}{0pt}
\noindent\begin{tabular*}{\linewidth}{@{\extracolsep{\fill}}lrrr@{}}\toprule \textbf{Hand} & \textbf{Check} & \textbf{B33} & \textbf{Jam}\\\midrule 
A\heart{} J\heart{} & 79.60 & 79.22 & 79.04\\
A\diamo{} T\diamo{} & 80.63 & 80.66 & 80.61\\
A\heart{} T\heart{} & 79.18 & 79.23 & 78.74\\
A\club{} 8\club{} & 80.74 & 80.78 & 80.76\\
A\heart{} 5\heart{} & 80.11 & 79.86 & 79.71\\
9\club{} 8\club{} & 73.54 & 68.92 & 68.95\\
K\spade{} Q\spade{} & 63.70 & 52.15 & 53.16\\
K\spade{} J\spade{} & 26.19 & 26.17 & 26.02\\
J\spade{} T\spade{} & 2.77 & 26.32 & 27.82\\
7\heart{} 7\club{} & 87.69 & 97.09 & 97.10\\
\bottomrule\end{tabular*}\par \end{minipage}\par\medskip
K\spade{}Q\spade{} can take a free showdown worth 63.70 bb. If a lower missed draw folds to a shove, the button often wins money that it already owned in expectation. If an ace calls, the extra 54.4 is lost. Shoving costs 10.54 bb relative to checking.\par
J\spade{}T\spade{} wins little at showdown. Forcing K\spade{}Q\spade{} to fold would be valuable to this hand, even though forcing J\spade{}T\spade{} to fold does little for K\spade{}Q\spade{}. The shove improves on checking by 25.05 bb. This is a large decision even in a pot of 91.7.\par
The same K\spade{}Q\spade{} had a check value close to zero in the blind. The button paid twice and the blind bet twice. These histories delivered two different groups of missed draws to showdown.\par
\par\smallskip\noindent\emph{For this deal.} Ask which folds change the winner. Against a check full of missed draws, king-high can be a valuable bluff-catcher without facing a bet.\par
\clearpage
\phantomsection

\end{document}